\documentclass[final,onefignum,onetabnum]{siamart251216}

\usepackage{cite}
\usepackage{amssymb,amsfonts} % add amsmath explicitly
\usepackage{mathtools}
\usepackage{algorithm}
\usepackage{algorithmic}
\usepackage{graphicx}
\usepackage{textcomp}
\usepackage{upgreek}
\usepackage{xcolor}
\usepackage{caption}
\usepackage{subcaption}
\usepackage{dblfloatfix}
\usepackage{stmaryrd}
\usepackage{bbm}
\usepackage{placeins}
\usepackage{array}
\usepackage{arydshln}
\usepackage{enumitem}

\ifpdf
\DeclareGraphicsExtensions{.eps,.pdf,.png,.jpg}
\else
\DeclareGraphicsExtensions{.eps}
\fi

\newsiamremark{assumption}{Assumption}
\crefname{assumption}{Assumption}{Assumptions}

\newsiamremark{remark}{Remark}

\newsiamremark{example}{Example}

\newcommand{\state}{\ensuremath{\mathit{X}}}

\newcommand{\RNum}[1]{\uppercase\expandafter{\romannumeral #1\relax}}

\newcommand{\probP}{\text{I\kern-0.15em P}}
\newcommand{\expE}{\text{I\kern-0.15em E}}

\newcommand{\dynamicA}{\ensuremath{\mathit{A}_*}}
\newcommand{\controlB}{\ensuremath{\mathit{B}_*}}
\newcommand{\extendedmatrix}{\ensuremath{\Theta}_*}
\newcommand{\actionU}{\ensuremath{\mathit{U}}}
\newcommand{\extendedstate}{\ensuremath{\mathit{Z}}}
\newcommand{\statecost}{\ensuremath{\mathit{Q}_x}}
\newcommand{\actioncost}{\ensuremath{\mathit{Q}_u}}
\newcommand{\discount}{\ensuremath{\gamma}}
\newcommand{\dimstate}{\ensuremath{p}}
\newcommand{\dimaction}{\ensuremath{q}}
\newcommand{\dimnoise}{\ensuremath{r}}
\newcommand{\finishtime}{\ensuremath{\mathit{T}}}
\newcommand{\idtime}{\ensuremath{\mathit{T}}}

\newcommand{\WeinerPP}{\ensuremath{\mathit{\mathbb{W}}}}
\newcommand{\numberofpieces}{\ensuremath{\mathit{M}}}
\newcommand{\lengthofdiscrete}{\ensuremath{\epsilon}}
\newcommand{\normalinput}{\ensuremath{\mathit{\mathbb{U}}}}
\newcommand{\sampleparameter}{\ensuremath{\widehat{\Theta}}}
\newcommand{\numberofrealization}{\ensuremath{\mathit{N}}}
\newcommand{\stabilitymargin}{\ensuremath{\varrho}}
\newcommand{\closedOpt}{\ensuremath{\mathit{D}_*}}
\newcommand{\dttime}{\ensuremath{\tau}}

\newcommand{\dtnumber}{\ensuremath{\mathit{N}}}

\newcommand{\rhotestparameter}{\ensuremath{\rho}_0}
\newcommand{\etatestparameter}{\ensuremath{\eta}}
\newcommand{\regnumberofpieces}{\ensuremath{\mathit{M}}}

\newcommand{\initialstatebound}{\ensuremath{\mathit{c}_0}}

\makeatletter
\def\@tvsp{\mathchoice{{}\mkern-4.5mu}{{}\mkern-4.5mu}{{}\mkern-2.5mu}{}}
\def\ltrivert{\left|\@tvsp\left|\@tvsp\left|}
\def\rtrivert{\right|\@tvsp\right|\@tvsp\right|}
\makeatother
\newcommand\tnorm[1]{\lVert#1\rVert}
\newcommand{\finaltime}{\ensuremath{\mathit{T}}}

\renewcommand{\arraystretch}{1.1}

\headers{A Comprehensive Analysis of Learning-Based Control Policies}{R. S. Hafshejani and M. K. S. Faradonbeh}

\title{A Comprehensive Analysis of Learning-Based Control Policies for Stochastic Continuous-Time Systems%
	\thanks{Submitted to the editors DATE.}}

\author{%
	Reza Sadeghi Hafshejani
	\and
	Mohamad Kazem Shirani Faradonbeh%
	\thanks{Department of Mathematics, Southern Methodist University, Dallas, TX 75205
		(\email{rezas@smu.edu}, \email{mohamadksf@smu.edu}).}
}

\usepackage{amsopn}

\usepackage{subfiles}

\ifpdf
\hypersetup{
	pdftitle={A Comprehensive Analysis of Learning-Based Control Policies for Stochastic Continuous-Time Systems},
	pdfauthor={Reza Sadeghi Hafshejani and Mohamad Kazem Shirani Faradonbeh}
}
\fi

\makeatletter
\providecommand*{\l@part}{}
\providecommand*{\l@chapter}{}
\providecommand*{\l@section}{}
\providecommand*{\l@subsection}{}
\providecommand*{\l@subsubsection}{}
\providecommand*{\l@paragraph}{}
\providecommand*{\l@subparagraph}{}
\providecommand*{\l@figure}{}
\providecommand*{\l@table}{}
\makeatother

\usepackage{tocloft}

\makeatletter
\providecommand{\contentsname}{Contents}
\renewcommand{\tableofcontents}{%
	\section*{\contentsname}%
	\@starttoc{toc}%
}
\makeatother

\begin{document}

\maketitle

\begin{abstract}
	While learning-based policies for linear control systems received a lot of attentions in recent literature, a unified policy-design with a full analysis is not currently available. This paper integrates the design components of adaptive stabilization, instability monitoring, and efficient regulation, and analyzes effects of all different quantities including dimension, number and lengths of trajectories, controllability, stability margin, and discount rate. We present an algorithm to stabilize a completely unknown continuous-time system and to minimize the cost function. Then, we establish theoretical performance guarantees: (i) the chance of failed stabilization decays exponentially with the total length of all trajectories, (ii)  system (in)stability can be judged with a high confidence by only observing the state vector, via four different methods that we propose, and (iii) the finite-time regret analysis is performed for both cases of averaged and discounted quadratic costs, specifying the roles of all involved quantities and how the lengths and the number of trajectories compensate for one another. To obtain these results, we develop multiple technical tools for quantifying anti-concentration of random matrices that (un)stable dynamics generate, and for establishing tight high-probability approximation of state processes under strong statistical dependencies, among others. As the key steps in our analysis are fairly general, we expect them to extend to more involved settings such as non-linear or time-variant dynamical systems. Finally, the theoretical findings are illustrated via extensive numerical experiments, where we also study resilience of the presented results against various data deficiencies and model misspecifications.
\end{abstract}


	\section{Introduction}
	
	Continuous-time stochastic systems provide a fundamental framework for
	sequential decision-making in uncertain environments, particularly when
	decisions must be updated at high frequency. Applications include
	autonomous navigation, robotics, and high-frequency trading. These
	settings have driven growing interest in continuous-time reinforcement
	learning and its analysis through stochastic calculus and differential
	equations~\cite{wang2020reinforcement,zhao2023policy,han2023choquet}.

	A major advantage of model-free reinforcement learning is its flexibility
	in handling complex and poorly structured
	environments~\cite{sutton1998reinforcement}. This flexibility, however,
	often comes at the expense of data
	efficiency~\cite{janner2019trust,chua2018deep}. In many practical systems,
	collecting large amounts of data is expensive, time-consuming, or even
	unsafe, which limits the applicability of purely model-free
	approaches~\cite{garcia2015comprehensive,dulac2021challenges,m2023model}.
	These challenges have renewed interest in model-based reinforcement
	learning and stochastic control methods, which incorporate structural
	information about the underlying dynamics to improve learning efficiency,
	particularly in low-data
	regimes~\cite{janner2019trust,chua2018deep,m2023model,wang2020reinforcement}.
	In this context, stochastic linear systems provide a fundamental and
	tractable model class. They are central to classical control theory,
	provide useful approximations of more complex nonlinear dynamics, and
	serve as building blocks for broader learning and control
	frameworks~\cite{wang2020reinforcement,m2023model}.

	Early work on adaptive control of continuous-time stochastic linear
	systems focuses primarily on asymptotic estimation and control.
	Consistency of least-squares estimation is established under persistent
	excitation and boundedness of the state
	process~\cite{mandl1988consistency}. Subsequent methods combine
	regularized weighted least squares, diminishing excitation, and
	certainty equivalence to obtain consistent parameter estimates and
	asymptotically optimal long-run average
	cost~\cite{duncan1992least,duncan1999adaptive,chen1996stochastic}.
	More recently, alternating certainty-equivalence feedback policies
	achieve similar results under suitable identifiability
	conditions~\cite{caines1993performance,caines2019stochastic}, with a
	later variant removing the gain-resetting mechanism of these
	algorithms~\cite{levanony2024stochastic}. These results, however, remain
	largely asymptotic and generally do not quantify finite-time estimation
	or stabilization, state growth during learning, or controller failure
	probabilities before convergence.

	More recent work develops non-asymptotic analyses in both online and
	offline settings. A policy differentiation framework provides explicit
	convergence and finite-time regret bounds in expectation and with high
	probability, while eigenvalue perturbation analysis shows that coarse
	parameter estimates can suffice for
	stabilization~\cite{faradonbeh2023online,faradonbeh2022bayesian}. These regret guarantees are
	subsequently sharpened, although access to an initial stabilizing policy
	remains necessary~\cite{zhou2026finite}. For learning from multiple
	independent trajectories, logarithmic regret is established for episodic
	finite-horizon control under a strong self-exploration
	condition~\cite{basei2022logarithmic}. Entropy-regularized stochastic
	policies later remove this condition through injected excitation while
	achieving square-root regret up to logarithmic
	factors~\cite{szpruch2024optimal}. Thus, existing
	finite-time approaches either require an initial stabilizing
	policy~\cite{faradonbeh2022bayesian,faradonbeh2023online,zhou2026finite}
	or multiple independent
	trajectories~\cite{basei2022logarithmic,szpruch2024optimal}. At the same time, recent advances in unstable system identification show
	that learning unstable dynamics poses fundamentally different challenges,
	including distinct estimation rates, conditions for consistency, and the
	analytical tools required~\cite{faradonbeh2018finite,hafshejani2025effect,modi2024joint,modi2022big}.

	This paper develops a finite-time framework for learning and control of
	unknown continuous-time stochastic linear systems without an initial
	stabilizing policy. The analysis applies to any number of independent
	realizations, covering both single- and multi-trajectory settings.
	The algorithm begins with an initial stabilization phase to learn a stabilizing
	controller and then proceeds to adaptive regulation that progressively
	refines parameter estimation toward optimal control performance.
	
	Since controllers synthesized from imperfect parameter estimates may
	fail to stabilize the true system, the framework incorporates instability
	monitoring throughout regulation. Related work studies early-warning
	indicators based on statistical signatures such as increased variance
	and autocorrelation~\cite{scheffer2009early,dakos2012methods,ghanavati2015identifying},
	as well as safety verification and filtering using barrier certificates
	and control barrier
	functions~\cite{salamati2022data,santoyo2021barrier,clark2021verification,lin2026stochastic}.
	These methods can signal proximity to instability or enforce probabilistic
	safety, but do not directly test closed-loop stability from finite data
	with explicit control of false positive and false negative errors. We
	develop trajectory-based instability tests that provide such finite-time
	guarantees.

	Control of unstable systems presents several fundamental challenges.
	First, in unstable regimes, the state magnitude can grow rapidly, leading
	to poorly distributed observations and ill-conditioned estimation
	problems~\cite{hafshejani2025effect,faradonbeh2023online,modi2022big}.
	We address this challenge through randomized excitation, with the
	analysis showing that stronger excitation improves the information
	available for learning and enables reliable estimation even from a
	single trajectory. We also identify a phenomenon that we call
	\emph{signal saturation}: stronger excitation improves the
	stabilization rate, however, this improvement eventually saturates.

	A second challenge is distinguishing stable from unstable behavior when
	the system operates close to the stability boundary. Such operation is
	often unavoidable in applications such as power systems, where high
	infrastructure utilization can bring the system closer to
	instability~\cite{ghanavati2015identifying}.
	At the same time, potential instabilities must be signaled early enough to prevent
	catastrophic behavior~\cite{scheffer2009early,dakos2012methods,ghanavati2015identifying}.
	We develop trajectory-based tests for distinguishing stable and unstable
	behavior from limited data, including systems close to the stability
	boundary, and derive explicit finite-time bounds on
	false positive and false negative errors. 
	
	Finally, the controller must balance information acquisition and control
	performance through the excitation signal. Existing adaptive-control
	and learning-based methods typically employ diminishing excitation,
	allowing persistent parameter estimation while limiting its effect on
	control
	performance~\cite{duncan1992least,duncan1999adaptive,faradonbeh2023online,szpruch2024optimal}.
	Under discounted quadratic costs, this balance changes as discounting
	reduces the cost of future exploration and the effective time horizon
	for regulation. This leads to different regulation strategies, including
	the excitation magnitude and parameter-update schedules.

	The main contributions of this work are finite-time guarantees for
	stabilization, instability monitoring, and regulation of unknown
	continuous-time stochastic linear systems. We characterize the
	stabilization failure probability in terms of the available data, system
	dimension, noise magnitude, and eigenstructure of the dynamics, and
	develop instability-monitoring procedures with
	explicit bounds on false positive and false negative errors. The analysis
	applies to single- and multi-trajectory settings and establishes explicit
	regulation regret bounds for averaged and discounted quadratic control
	objectives. Extensive numerical experiments validate the theoretical
	results across different system and design parameters and examine
	reliability under missing data, heavy-tailed disturbances, order
	misspecification, unobserved state components, and structural breaks.

	Together, these results provide a framework for reliable learning and control in uncertain environments, where learning efficiency and closed-loop stability are essential. The remainder of the
	paper is organized as follows. Section~\ref{sec:formulation} presents the
	problem formulation and preliminary results. Section~\ref{sec:design}
	describes the algorithm, while Section~\ref{sec:performance guarantee}
	establishes its theoretical guarantees. Section~\ref{sec:numerical}
	provides numerical experiments supporting the theoretical results, and
	Section~\ref{sec:reliability} examines reliability under model
	misspecifications and data imperfections. Finally,
	Section~\ref{sec:conclusion} gives concluding remarks. Proofs are deferred to the appendices due to space
	constraints.

	\paragraph{\textbf{Notation}}
	For a vector $v\in\mathbb{R}^m$, $\lVert v\rVert$ denotes its Euclidean
	norm. For a matrix $A$, $A^\top$ denotes its transpose, $\lVert A\rVert$
	its operator norm, and $\lambda_{\max}(A)$ an eigenvalue of $A$ with
	largest real part. For symmetric matrices, $A\succeq B$ means that
	$A-B$ is positive semidefinite. We write
	$\mathbb{I}_m\in\mathbb{R}^{m\times m}$ for the identity matrix. For $z\in\mathbb C$, let $\Re\{z\}$ denote its real part, while for
	$a,b\in\mathbb R$, we write $a\wedge b=\min(a,b)$. For a set $S$, let
	$\mathbbm{1}_{S}(x)$ denote its indicator, taking $1$ if $x\in S$ and
	$0$ otherwise. A matrix-valued random variable
	$\Theta\in\mathbb{R}^{m\times n}$ has a normal distribution with mean
	$\Gamma\in\mathbb{R}^{m\times n}$ and covariance
	$\Sigma\in\mathbb{R}^{m\times m}$, written
	$\Theta\sim\mathbb{N}\left(\Gamma,\Sigma\right)$, if its columns are
	independent multivariate normal random vectors with means given by the
	corresponding columns of $\Gamma$ and common covariance $\Sigma$. Finally, let $D_{\mathrm{KL}}(a\|b)$ denote the Kullback--Leibler divergence
	between Bernoulli distributions with parameters $a$ and $b$.

	\section{Problem Formulation}
	\label{sec:formulation}	
	We study an adaptive control problem for a stochastic linear system governed by the stochastic differential equation (SDE)
	\begin{equation}
		\label{the fundamental sde}
		d\state_s
		=
		\bigl(
		\dynamicA\state_s
		+
		\controlB\actionU_s
		\bigr)\,ds
		+
		C_s\,d\WeinerPP_s,
	\end{equation}
	with initial condition $\state_0$. In \eqref{the fundamental sde},
	$\state_s\in\mathbb{R}^{\dimstate}$ is the system state and
	$\actionU_s\in\mathbb{R}^{\dimaction}$ is the control input. The process
	$\WeinerPP_s\in\mathbb{R}^{\dimnoise}$ is a standard Wiener process on
	the filtered probability space
	$(\Omega,\mathcal F,\{\mathcal F_s\}_{s\geq0},\mathbb P)$. The control
	process is adapted to $\{\mathcal F_s\}_{s\geq0}$. The matrices $\dynamicA\in\mathbb{R}^{\dimstate\times\dimstate}$ and $\controlB\in\mathbb{R}^{\dimstate\times\dimaction}$ denote the system and control matrices, respectively, while $C_s\in\mathbb{R}^{\dimstate\times\dimnoise}$ is a time-dependent noise coefficient matrix characterizing the intensity of the stochastic disturbance and satisfying
	\begin{equation}
		\label{eq:upper-bound-C}
		\lVert C_s\rVert\leq c,
		\qquad \text{for all}\qquad s\geq0,
	\end{equation}
	for some constant $c>0$. Throughout the paper, $\dynamicA$, $\controlB$, and $C_s$ are all unknown. Moreover, we do not impose any assumptions on the eigenstructure of $\dynamicA$. Thus, the open-loop dynamics may be unstable. Before proceeding, we introduce the following controllability condition.
	
	\begin{assumption}
		\label{assumption 1}
		There exists a constant $\kappa>0$ such that
		\begin{equation}
			\label{ineq for assumption 1}
			\int_{0}^{1}
			e^{\dynamicA s}
			\controlB
			\controlB^\top
			e^{\dynamicA^\top s}
			ds
			\succeq \kappa\mathbb{I}_{\dimstate}.
		\end{equation}
	\end{assumption}
	
	\begin{remark}
		The matrix on the left-hand side of \eqref{ineq for assumption 1} is the
		finite-horizon controllability Gramian of $(\dynamicA,\controlB)$.
		Its positive definiteness is equivalent to controllability of the
		associated deterministic linear system
		\cite{chen1984linear,antsaklis2007linear}. In the setting considered here, this condition ensures that suitable
		control inputs can excite every direction of the state space, with
		$\kappa$ quantifying the degree of excitability.
	\end{remark}
	The objective is to design control policies that minimize a
	quadratic cost. A policy $\pi$ selects an
	$\{\mathcal F_t\}$-progressively measurable control $\actionU^\pi$ such
	that, for each $t\geq0$,
	\[
	\actionU_t^\pi
	=
	\pi
	\Bigl(
	t,
	\{\state_s^\pi:0\leq s\leq t\},
	\{\actionU_s^\pi:0\leq s<t\}
	\Bigr).
	\]
	Let $\state^\pi$ be the state process induced by $\pi$. The running cost
	of $\pi$ at time $s$ is
	\begin{equation}
		\label{running cost definition}
		c_\pi(s)
		=
		(\state_s^\pi)^\top\statecost\state_s^\pi
		+
		(\actionU_s^\pi)^\top\actioncost\actionU_s^\pi.
	\end{equation}
	Here, $\statecost\in\mathbb{R}^{\dimstate\times\dimstate}$ and
	$\actioncost\in\mathbb{R}^{\dimaction\times\dimaction}$ are known
	positive definite state and control cost matrices, respectively. We
	omit policy superscripts when clear from context. Let $\discount\geq0$ be the discount rate. Given $\state_0=x$, define
	for $\discount>0$ the discounted cost
	\begin{equation*}
		\mathcal J_\pi(x)
		=
		\mathbb E
		\left[
		\int_0^\infty
		e^{-2\discount s}
		c_\pi(s)\,ds
		\right].
	\end{equation*}
	For $\discount=0$, define the average cost
	\begin{equation*}
		\mathcal J_\pi(x)
		=
		\limsup_{T\to\infty}
		\frac{1}{T}
		\mathbb E
		\left[
		\int_0^T c_\pi(s)\,ds
		\right].
	\end{equation*}
	Let $\Pi_\discount(x)$ denote the policies under which
	\eqref{the fundamental sde}, with $\state_0=x$, admits a unique strong
	solution and $\mathcal J_\pi(x)$ is finite. When $\discount=0$, policies
	in $\Pi_0(x)$ are additionally required to be mean-square stable,
	i.e., $\sup_{s\geq0}\mathbb E\|\state_s^\pi\|^2<\infty$.
	Every policy corresponding to a stabilizing linear feedback belongs to
	this class, which is therefore nonempty by
	\eqref{ineq for assumption 1}. For a fixed discount rate
	$\discount\geq0$, a policy $\pi_*$ is optimal if, for every
	$x\in\mathbb{R}^{\dimstate}$,
	\begin{equation}
		\label{optimal policy definition}
		\mathcal J_{\pi_*}(x)
		=
		\inf_{\pi\in\Pi_\discount(x)}
		\mathcal J_\pi(x).
	\end{equation}
	
	Define
	$\extendedmatrix^\top=[\dynamicA,\controlB]$ and
	$\extendedstate_s^\top=[\state_s^\top,\actionU_s^\top]$. Then
	\eqref{the fundamental sde} becomes
	\begin{equation}
		\label{fundamental sde 2}
		d\state_s
		=
		\extendedmatrix^\top\extendedstate_s\,ds
		+
		C_s\,d\WeinerPP_s.
	\end{equation}
	For $\Theta^\top=[A,B]$ with $(A,B)$ stabilizable, let
	$P_\discount(\Theta)$ denote the unique symmetric positive-semidefinite
	solution of the algebraic Riccati equation
	\begin{equation}
		\label{riccati equation}
		\left(
		A-\discount\mathbb{I}_{\dimstate}
		\right)^\top
		P_\discount(\Theta)
		+
		P_\discount(\Theta)
		\left(
		A-\discount\mathbb{I}_{\dimstate}
		\right)
		-
		P_\discount(\Theta)
		B
		\actioncost^{-1}
		B^\top
		P_\discount(\Theta)
		+
		\statecost
		=
		0.
	\end{equation}
	The associated feedback gain is
	\begin{equation}
		\label{optimal feedback gain}
		K_\discount(\Theta)
		=
		-\actioncost^{-1}B^\top P_\discount(\Theta).
	\end{equation}
	The following result characterizes the optimal policy and cost.
	
	\begin{lemma}
		\label{optimal cost theorem}
		The infimum in \eqref{optimal policy definition} is attained by the
		policy $\pi_*$ whose induced control satisfies
		$\actionU_s^{\pi_*}=K_\discount(\extendedmatrix)\state_s^{\pi_*}$.
		The corresponding cost is
		\begin{equation*}
			\mathcal J_{\pi_*}(x)
			=
			\begin{cases}
				x^\top P_\discount(\extendedmatrix)x
				+
				\int_0^\infty
				e^{-2\discount s}
				\operatorname{tr}
				\!\left(
				P_\discount(\extendedmatrix)C_sC_s^\top
				\right)ds,
				& \discount>0,\\[1mm]
				\limsup_{T\to\infty}
				\frac{1}{T}
				\int_0^T
				\operatorname{tr}
				\!\left(
				P_0(\extendedmatrix)C_sC_s^\top
				\right)ds,
				& \discount=0.
			\end{cases}
		\end{equation*}
		Moreover, we have
		$\Re\!\Bigl\{
		\lambda_{\max}\!\Bigl(
		\dynamicA+\controlB K_\discount(\extendedmatrix)
		\Bigr)
		\Bigr\}
		<
		\discount$.
	\end{lemma}
	
	Thus, all eigenvalues of the optimal closed-loop matrix
	$\dynamicA+\controlB K_{\discount}(\extendedmatrix)$ lie strictly to the
	left of $\Re\{z\}=\discount$. When $\discount=0$, we omit the subscript
	and write $K(\extendedmatrix)$, in which case the optimal closed loop is
	stable in the classical sense. 
	
	To simplify the presentation, the algorithm and the accompanying
	stabilization and instability-monitoring results are developed for the
	undiscounted case $\discount=0$. The same methodology extends to the
	discounted setting by replacing the boundary $\Re\{z\}=0$ with
	$\Re\{z\}=\discount$. These modifications are discussed in
	Remark~\ref{remark:discounted_detection}.

\section{Algorithm Design}
\label{sec:design}
In this section, we develop an adaptive control algorithm for $N$
independent realizations of the system~\eqref{the fundamental sde}. The algorithm and its theoretical guarantees
also cover the single-trajectory setting by taking $N=1$. Let
$0<T_0<T_1<T_2<\cdots$ denote the update times at which new data are
incorporated and the feedback policy is updated. During the initial
phase $[0,T_0]$, each realization is driven by a randomized
piecewise-constant control input to enhance excitation and collect data
for parameter estimation. At $T_0$, data from all $N$ realizations are
pooled to construct a Gaussian parameter-sampling distribution,
from which a sample is drawn to synthesize the Riccati-based feedback gain \eqref{optimal feedback gain}. During subsequent phases, the
controller is applied together with additional excitation. At each $T_n$, for $n\geq0$, the sampling distribution
and feedback controller are updated using all data up to $T_n$.

Because controllers synthesized from imperfect parameter estimates can
produce unstable closed-loop dynamics, the algorithm incorporates
stability monitoring during regulation. Following each update time
$T_n$, a trajectory segment of length $\dttime$ is used to assess
the deployed feedback policy. If instability is signaled and another
full monitoring window remains before $T_{n+1}$, a new parameter sample
is drawn from the latest sampling distribution and the controller is
recomputed. Let $T_{n+1}-T_n\geq\dttime$ and define
$m_n=\lfloor(T_{n+1}-T_n)/\dttime\rfloor$ and
$\tau_{n,j}=T_n+j\dttime$ for $n\geq0$ and $j=0,\ldots,m_n$.
The instability indicator $\mathsf{Alarm}$ is defined in
\eqref{eq:instability-alarm}. We first present the algorithm and then describe its stabilization and monitoring
components. 

\begin{algorithm}
	\caption{Adaptive Stabilization--Regulation with Instability Monitoring}
	\label{alg:adaptive-control}
	\begin{algorithmic}[1]
		
		\STATE \textbf{Input:}
		Stabilization time $T_0$, update times $\{T_n\}_{n\geq1}$, monitoring window $\dttime$,
		matrices $\Gamma_0,\Sigma_0$, and excitation magnitudes
		$\{\sigma_n^2\}_{n\geq0}$.
		
		\STATE \textbf{Initial stabilization}
		\STATE For $s\in[0,T_0)$, apply
		\eqref{design of the piecwise control}.
		
		\STATE \textbf{Regulation and instability monitoring}
		\FOR{$n=0,1,2,\ldots$}
		
		\STATE Update $\Gamma(T_n)$ and $\Sigma(T_n)$ according to
		\eqref{belief mean}.
		\STATE Draw $\sampleparameter_n$ according to
		\eqref{belief update}.
		\STATE Let $K_n=K(\sampleparameter_n)$.
		
		\FOR{$j=0,\ldots,m_n-1$}
		
		\STATE For $s\in[\tau_{n,j},\tau_{n,j+1})$, apply
		\eqref{design of the piecwise control for regulation}
		with $K_n$.
		
		\IF{$\mathsf{Alarm}(\tau_{n,j},\tau_{n,j+1})=0$}
		\STATE \textbf{break}
		\ENDIF
		
		\IF{$j<m_n-1$}
		\STATE Redraw $\sampleparameter_n$ according to
		\eqref{belief update}.
		\STATE Let $K_n=K(\sampleparameter_n)$.
		\ENDIF
		
		\ENDFOR
		
		\STATE For $s\in[\tau_{n,j+1},T_{n+1})$, apply
		\eqref{design of the piecwise control for regulation}
		with $K_n$.
		
		\ENDFOR
	\end{algorithmic}
\end{algorithm}

\subsection{Parameter Estimation and Policy Update}

The algorithm constructs a Gaussian parameter-sampling distribution
and updates it at the scheduled times $T_0,T_1,\ldots$ using the
available state--input observations. For each
realization $i=1,\ldots,N$, divide the initial
interval $[0,T_0]$ into $\numberofpieces$ subintervals of length
$\lengthofdiscrete$, so that
$T_0=\numberofpieces\lengthofdiscrete$. For each
$j=1,\ldots,\numberofpieces$ and $i=1,\ldots,N$, let
$\normalinput_j^{(i)}
\sim\mathbb{N}(0_{\dimaction},\mathbb{I}_{\dimaction})$ be independent
standard Gaussian inputs. On each subinterval
$I_j=[(j-1)\lengthofdiscrete,j\lengthofdiscrete)$, the control is held
constant at $\sigma_0\normalinput_j^{(i)}$, where $\sigma_0>0$ is a
design parameter. Thus, the input is
\begin{equation}
	\label{design of the piecwise control}
	\actionU_s^{(i)}
	=
	\sum_{j=1}^{\numberofpieces}
	\sigma_0\normalinput_j^{(i)}
	\mathbbm{1}_{I_j}(s).
\end{equation}
Substituting this control into \eqref{the fundamental sde} gives
\begin{equation}
\label{eq:state under excitation}
\state_t^{(i)}
=
e^{\dynamicA t}\state_0^{(i)}
+
\sum_{j=1}^{\numberofpieces}
\sigma_0
\int_0^t
e^{\dynamicA(t-s)}
\controlB\normalinput_j^{(i)}
\mathbbm{1}_{I_j}(s)\,ds
+
\int_0^t
e^{\dynamicA(t-s)}
C_s\,d\WeinerPP_s^{(i)}.
\end{equation}
Here, $\state_0^{(i)}$ and $\WeinerPP_s^{(i)}$ denote the initial
condition and Wiener process for realization $i$, respectively.
The initial conditions may vary across realizations but satisfy
$\lVert\state_0^{(i)}\rVert\leq c_0$ for some constant $c_0>0$. The observations collected during this initial phase and subsequent
regulation phases are used to update the sampling distribution as follows.
Recalling
$\extendedstate_s^\top=[\state_s^\top,\actionU_s^\top]$,
for $n\geq0$ define
\begin{equation}
	\label{belief mean}
	\begin{aligned}
		\Sigma(T_n)
		&=
		\Sigma_0
		+
		\sum_{i=1}^{N}
		\int_0^{T_n}
		\extendedstate_s^{(i)}
		(\extendedstate_s^{(i)})^\top\,ds,\\
		\Gamma(T_n)
		&=
		\Sigma(T_n)^{-1}
		\left(
		\Sigma_0\Gamma_0
		+
		\sum_{i=1}^{N}
		\int_0^{T_n}
		\extendedstate_s^{(i)}
		\,d(\state_s^{(i)})^\top
		\right).
	\end{aligned}
\end{equation}

Here, $\Gamma_0$ is an arbitrary initial mean of the same dimension as
$\extendedmatrix$, and $\Sigma_0$ is an arbitrary positive semidefinite
matrix of dimension
$(\dimstate+\dimaction)\times(\dimstate+\dimaction)$.
For example, one may take $\Gamma_0=0$ and
$\Sigma_0=\mathbb{I}_{\dimstate+\dimaction}$. Given the observations over $[0,T_n]$, the parameter sample is drawn
from the Gaussian distribution
\begin{equation}
	\label{belief update}
	\sampleparameter_n 
	\sim
	\mathbb{N}
	\left(
	\Gamma(T_n),c^2\Sigma(T_n)^{-1}
	\right).
\end{equation}

The factor $c^2$ places the belief-sampling variance on the process-noise
scale. Exact knowledge of $c$ is unnecessary and any conservative value
satisfying \eqref{eq:upper-bound-C} may be used in the algorithm. Let $K_n=K(\sampleparameter_n)$, where the feedback gain is defined by
\eqref{optimal feedback gain}. For $i=1,\ldots,N$ and $n\geq0$, the regulation input is
\begin{equation}
	\label{design of the piecwise control for regulation}
	\actionU_s^{(i)}
	=
	K_n\state_s^{(i)}
	+
	\sum_{j=1}^{\regnumberofpieces}
	\sigma_n\normalinput_{n,j}^{(i)}
	\mathbbm{1}_{I_{n,j}}(s),
\end{equation}
where the intervals $I_{n,j}$ with
$j=1,\ldots,\regnumberofpieces$ partition $[T_n,T_{n+1})$
as in the initial phase, and the
$\normalinput_{n,j}^{(i)}$ are newly drawn independent standard
Gaussian inputs. 
At $T_{n+1}$, update the sampling distribution using
\eqref{belief mean} and \eqref{belief update}, draw
$\sampleparameter_{n+1}$, and repeat
the procedure over the next phase.

\begin{remark}
	The mean $\Gamma(T_n)$ in \eqref{belief mean} coincides with the
	continuous-time least-squares estimator when $\Gamma_0=0$ and
	$\Sigma_0=0$, provided the data covariance matrix is invertible.
	To illustrate this connection, suppose that instead
	of observing the trajectories $\state_s$ and
	$\actionU_s$, one only has access to samples at times $kh$, with
	$k=0,1,\ldots,J$ and $Jh=T_n$. For sufficiently small $h$,
	the dynamics \eqref{fundamental sde 2} give
	\[
	\state_{(k+1)h}^{(i)}
	-
	\state_{kh}^{(i)}
	\approx
	\left(
	\extendedmatrix^\top\extendedstate_{kh}^{(i)}
	\right)h
	+
	C_{kh}
	\left(
	\WeinerPP_{(k+1)h}^{(i)}
	-
	\WeinerPP_{kh}^{(i)}
	\right).
	\]
	A natural estimator of $\extendedmatrix$ is therefore obtained
	from the least-squares problem
	\[
	\min_{\Theta}
	\sum_{i=1}^{N}
	\sum_{k=0}^{J-1}
	\left\lVert
	\state_{(k+1)h}^{(i)}
	-
	\state_{kh}^{(i)}
	-
	\left(
	\Theta^\top\extendedstate_{kh}^{(i)}
	\right)h
	\right\rVert^2.
	\]
	Formally, $\Gamma(T_n)$ in \eqref{belief mean} can be viewed as the
	continuous-time limit of this discrete-time least-squares
	estimator as $h$ tends to zero with $Jh=T_n$.
\end{remark}

\subsection{Instability Monitoring Tests}

The feedback gains deployed after the initial phase stabilize the system
whenever the sampled parameters are sufficiently close to the true
model. Estimation errors, however, may produce unstable closed-loop
dynamics. We therefore monitor stability after deploying each newly
synthesized feedback controller. Following each update time $T_n$, the algorithm assesses the stability
of the deployed gain using trajectory segments of length $\dttime$.

Consider $N$ realizations observed over a monitoring interval
$[t,t+\dttime]$ on which the deployed gain $K_n$ remains fixed. In Algorithm~\ref{alg:adaptive-control},
$t=\tau_{n,j}$ and $t+\dttime=\tau_{n,j+1}$.
Let $D=\dynamicA+\controlB K_n$ denote the corresponding
closed-loop dynamics.
When $D$ is stable, we define the \emph{false positive} error as
\begin{equation*}
	\alpha
	=
	\mathbb{P}
	\left(
	\text{incorrectly declaring the closed-loop system unstable}
	\right).
\end{equation*}
When $D$ is unstable or marginally stable, the \emph{false negative}
error is
\begin{equation*}
	\beta
	=
	\mathbb{P}
	\left(
	\text{incorrectly declaring the closed-loop system stable}
	\right).
\end{equation*}

For realization $i$, let $\state_t^{(i)}$ and
$\state_{t+\dttime}^{(i)}$ denote the initial and terminal states
of the monitoring interval, respectively, and let $V_i(\dttime)$
denote the sample covariance matrix over that interval:
\[
V_i(\dttime)
=
\int_t^{t+\dttime}
\state_s^{(i)}
(\state_s^{(i)})^\top\,ds.
\]
The first two test statistics are based on the covariance matrix
and are defined as
\begin{equation}
	\label{final test1}
	S_1=
	\begin{cases}
		\text{stable},
		&
		\text{if}\qquad
		\dfrac{1}{\dtnumber}
		\displaystyle\sum_{i=1}^{\dtnumber}
		\mathbbm{1}_{(\etatestparameter,\infty)}
		\!\left(
		\dfrac{\lVert V_i(\dttime)\rVert}{\dttime}
		\right)
		\le
		\rhotestparameter,
		\\[1.2ex]
		\text{unstable},
		&
		\text{otherwise},
	\end{cases}
\end{equation}
and
\begin{equation}
	\label{final test2}
	S_2=
	\begin{cases}
		\text{stable},
		&
		\text{if}\qquad
		\dfrac{1}{\dtnumber}
		\displaystyle\sum_{i=1}^{\dtnumber}
		\dfrac{\lVert V_i(\dttime)\rVert}{\dttime}
		\le
		\etatestparameter,
		\\[1.2ex]
		\text{unstable},
		&
		\text{otherwise}.
	\end{cases}
\end{equation}

In addition, we consider two test statistics based on state energy,
represented by the squared state norm, over
$[t,t+\dttime]$:
\begin{equation}
	\label{final test3}
	S_3=
	\begin{cases}
		\text{stable},
		&
		\text{if}\qquad
		\dfrac{1}{\dtnumber}
		\displaystyle\sum_{i=1}^{\dtnumber}
		\left(
		\lVert\state_{t+\dttime}^{(i)}\rVert^2
		-
		\lVert\state_t^{(i)}\rVert^2
		\right)
		\le
		\etatestparameter,
		\\[1.2ex]
		\text{unstable},
		&
		\text{otherwise},
	\end{cases}
\end{equation}
and
\begin{equation}
	\label{final test4}
	S_4=
	\begin{cases}
		\text{stable},
		&
		\text{if}\qquad
		\dfrac{1}{\dtnumber}
		\displaystyle\sum_{i=1}^{\dtnumber}
		\mathbbm{1}_{(\etatestparameter,\infty)}
		\!\left(
		\lVert\state_{t+\dttime}^{(i)}\rVert^2
		-
		\lVert\state_t^{(i)}\rVert^2
		\right)
		\le
		\rhotestparameter,
		\\[1.2ex]
		\text{unstable},
		&
		\text{otherwise}.
	\end{cases}
\end{equation}

Fix one of Tests~\eqref{final test1}--\eqref{final test4}
for use in Algorithm~\ref{alg:adaptive-control}, and define
\begin{equation}
	\label{eq:instability-alarm}
	\mathsf{Alarm}(t,t+\dttime)
	=
	\begin{cases}
		1, & \text{if the selected test returns \emph{unstable}},\\
		0, & \text{otherwise}.
	\end{cases}
\end{equation}

Here, $\etatestparameter>0$ and $0<\rhotestparameter<1$ are design
parameters controlling the tradeoff between false positive and false
negative errors. For a single trajectory, the two covariance-based
tests coincide and compare the normalized sample covariance norm with
$\etatestparameter$, while the two state-based tests also coincide and
compare the change in state energy with $\etatestparameter$.
Instability is signaled when the corresponding quantity exceeds the
threshold. With multiple trajectories, $S_2$ and $S_3$ average these
quantities and compare the result with $\etatestparameter$, whereas
$S_1$ and $S_4$ compute the fraction of trajectories exceeding
$\etatestparameter$ and compare it with $\rhotestparameter$. In general,
increasing either design threshold makes instability harder to signal,
reducing false positives while increasing false negatives, and making
threshold selection an important part of the test design.

\begin{remark}
	\label{remark:discounted_detection}
	The test statistics above are formulated for classical stability,
	where all eigenvalues of the closed-loop dynamics matrix $D$ have
	strictly negative real parts. The same procedures extend to the
	discounted setting by replacing $\state_s$ with the discounted state
	$e^{-\discount s}\state_s$ in all four tests. The resulting tests
	determine whether the eigenvalues of $D$ lie strictly to the left of
	the line $\Re\{z\}=\discount$, thereby testing stability and
	instability relative to the discounted performance criterion.
\end{remark}

	\section{Theoretical Guarantees}
	\label{sec:performance guarantee}
	This section establishes performance guarantees for Algorithm~\ref{alg:adaptive-control}. We first bound the stabilization failure probability, then analyze the false positive and false negative errors of the instability monitoring procedures~\eqref{final test1}--\eqref{final test4}, and finally establish regulation regret bounds.

	\subsection{Finite-Time Stabilization}
	
	Theorem~\ref{theorem for stabilization} characterizes the stabilization
	failure probability in terms of the available data and model and design
	parameters. Let $T$ denote
	the stabilization horizon, $\sampleparameter^\top=[\widehat A,\widehat B]$
	the parameter sample drawn at that horizon, and $\sigma^2$ the
	corresponding excitation magnitude. Moreover, let $\mathcal{S}$ denote the set of stabilizing pairs $\mathcal{S}=\left\{(A,B):(A,B)\text{ is stabilizable}\right\}$, and define the stabilization failure
	event
	\begin{equation}
		\label{failure stabilization event}
		\mathcal E
		=
		\left\{
		\omega\in\Omega:
		\left(\widehat A(\omega),\widehat B(\omega)\right)\notin\mathcal S
		\ \text{or}\
		\Re\!\left\{
		\lambda_{\max}\!\left(
		\dynamicA+\controlB K(\sampleparameter(\omega))
		\right)
		\right\}\geq0
		\right\}.
	\end{equation}

\begin{theorem}
	\label{theorem for stabilization}
	For the event $\mathcal{E}$ defined above, we have
	\[
	\log\mathbb{P}(\mathcal{E})
	\leq
	-\overline{c}
	NT
	\left[
	\frac{
		\stabilitymargin^2
		\sigma^2
		\left(
		\kappa\lengthofdiscrete\wedge1
		\right)
	}{
		(\dimstate+\dimaction)c^2
	}
	\wedge1
	\right],
	\]
	for all $\sigma^2\geq\underline{\sigma}^2$, where
	\[
	\underline{\sigma}^2
	=
	\underline{c}
	\frac{
		(\dimstate+\dimaction)c^2
		(1+\log N)
	}{
		\stabilitymargin^2
		\left(
		\kappa\lengthofdiscrete\wedge1
		\right)
		N
	}.
	\]
	Here, $\stabilitymargin$ is the stability margin in
	\eqref{explicit stability radius}, and the constants
	$\underline{c}$ and $\overline{c}$ are defined in
	\eqref{explicit stabilization lower constant} and
	\eqref{explicit stabilization upper constant}, respectively.
\end{theorem}

Theorem~\ref{theorem for stabilization} shows that, once the minimum
excitation requirement is met, the stabilization failure probability
decreases exponentially with the total amount of data $NT$. Thus, fewer
independent realizations observed for a longer horizon can provide a
comparable stabilization guarantee to more realizations observed for a
shorter horizon. This remains true despite the strong statistical
dependence within each state trajectory induced by system instability.

The theorem also isolates the effects of the model and design
parameters. The rate improves with excitation magnitude $\sigma^2$,
excitability coefficient $\kappa$ in
\eqref{ineq for assumption 1}, and stability margin $\stabilitymargin$,
which quantifies the radius around $\extendedmatrix$ within which
(inaccurate) parameter estimates suffice to stabilize the true dynamics. In contrast, increasing the
dimension $\dimstate+\dimaction$ or noise intensity $c$ in
\eqref{eq:upper-bound-C} deteriorates the rate. The two minimums show that the benefits of excitability and excitation
saturate. Increasing $\kappa$ improves the conditioning of the state
covariance but not of the input covariance, so its benefit to the joint
covariance is limited. The second minimum reflects \emph{signal
saturation}: increasing $\sigma^2$ improves the rate only until it
reaches the order of $NT$. Intuitively, by
\eqref{eq:state under excitation}, increasing $\sigma$ amplifies the
excitation term relative to the noise, but on each $I_j$ this term
contains the response to the current input, so $\state_t^{(i)}$ and
$\actionU_t^{(i)}$ become increasingly correlated and add little
information for jointly estimating $\dynamicA$ and $\controlB$, unlike
when only $\dynamicA$ is estimated~\cite{hafshejani2025effect}.

Finally, $\underline{\sigma}^2$ quantifies the minimum excitation required for
the guarantee. It increases with dimension and noise intensity,
reflecting the additional information needed to stabilize
higher-dimensional or noisier systems, while greater excitability and a larger stability margin reduce the required excitation. Increasing
the number of independent realizations similarly relaxes this
requirement while improving the stabilization rate exponentially.
	
\begin{figure}[t]
		\centering
		\setlength{\tabcolsep}{2pt}
		\renewcommand{\arraystretch}{1.05}
		
		\begin{tabular}{c c c}
			&
			$\log\mathbb{P}(\mathcal{E})$ vs.\ $T$ (fixed $N$)
			&
			$\log\mathbb{P}(\mathcal{E})$ vs.\ $N$ (fixed $T$)
			\\
			
			\rotatebox{90}{} &
			\includegraphics[width=0.48\textwidth]{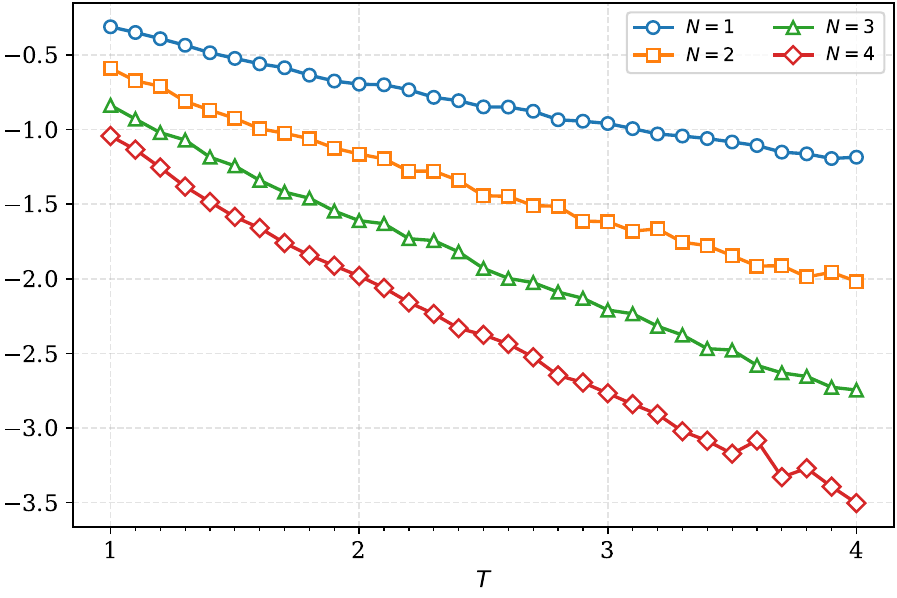}
			&
			\includegraphics[width=0.48\textwidth]{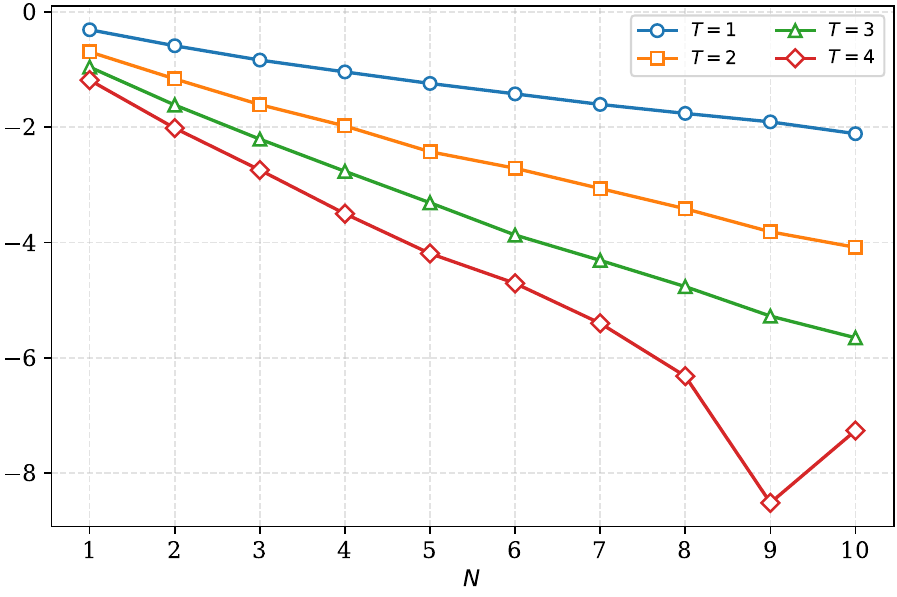}
		\end{tabular}
		
		\caption{
			Logarithm of the stabilization failure probability, computed over
			$10000$ independent runs for the unstable inverted pendulum system in
			\eqref{eq:inverted-pendulum-matrix}. The failure probability decreases
			exponentially with both the trajectory length $T$ (left) and the number
			of independent trajectories $N$ (right), exhibiting the linear decay
			of $\log\mathbb{P}(\mathcal{E})$ established in
			Theorem~\ref{theorem for stabilization}.
		}
		
		\label{fig:stabilization-failure real}
	\end{figure}

	To illustrate these guarantees numerically, we consider the
	inverted pendulum system in \cite{gazdovs2014introducing}, with dynamics
	and input matrices $\dynamicA$ and $\controlB$ and noise matrix $C$:
	\begin{equation}
		\label{eq:inverted-pendulum-matrix}
		\dynamicA =
		\begin{bmatrix}
			-1.67 & 4.66 & 3.5 \\
			4     & 0    & 0   \\
			0     & 2    & 0
		\end{bmatrix},
		\qquad
		\controlB =
		\begin{bmatrix} 0.2 \\ 0 \\ 0 \end{bmatrix},
		\qquad
		C =
		\begin{bmatrix} 0.0 \\ 0.0 \\ 0.5 \end{bmatrix}.
	\end{equation}
	This system is open-loop unstable, with
	$\Re\{\lambda_{\max}(\dynamicA)\}=4.2558$, and its state magnitude
	reaches the order of $10^9$ within approximately $5$ seconds, making
	rapid stabilization essential. We therefore consider
	$N=1,2,\ldots,10$ independent realizations and short observation
	horizons $T=1,1.1,\ldots,4$ seconds, with the fine resolution capturing
	the effect of small increases in observation time. For each $(N,T)$,
	we perform $10000$ independent runs of Algorithm~\ref{alg:adaptive-control}
	and estimate the stabilization failure probability.
	We report $\log\mathbb{P}(\mathcal{E})$ to examine its scaling
	with the available data. Figure~\ref{fig:stabilization-failure real}
	shows a clear linear decrease with both $N$ and $T$, confirming the
	behavior established by Theorem~\ref{theorem for stabilization}.
	Hereafter, all logarithms are taken in the natural base.

	\subsection{Finite-Time Instability Monitoring}

Next, we characterize the performance of Tests~\eqref{final test1}--\eqref{final test4}. Let
$D=\dynamicA+\controlB K(\sampleparameter)$ denote the true closed-loop
matrix during monitoring, and consider a Jordan decomposition $D=PJP^{-1}.$
Here
$J=\operatorname{diag}(J_1,\ldots,J_m),$
where each $J_b\in\mathbb C^{l_b\times l_b}$ is a Jordan block of the form
$J_b=\lambda_b\mathbb I_{l_b}+N_b$, with $N_b$ having ones on the first
superdiagonal and zeros elsewhere.

Under stable dynamics, define
$\underline\lambda=\Re\{\lambda_{\max}(D)\}<0$ and let
$l_{\mathrm s}$ be the largest Jordan-block size of $D$. Under unstable or marginally stable
dynamics, define
$\overline\lambda=\Re\{\lambda_{\max}(D)\}\geq0$ and let
$l_{\mathrm u}$ be the largest Jordan-block size associated with an
eigenvalue whose real part equals $\overline\lambda$.
Suppose first that $D$ is stable. Define
$R_D=e\tnorm{P}\tnorm{P^{-1}}$. Expanding each Jordan block and using $N_b^{l_b}=0$ gives
\[
\tnorm{e^{Dt}}
\leq
R_D(1+t^{l_{\mathrm s}-1})e^{\underline\lambda t},
\qquad \text{for all}\qquad t\geq0.
\]
Let
$G_{\lengthofdiscrete}
=\int_0^{\lengthofdiscrete}e^{Ds}\controlB\,ds$
and
$\overline G_{\lengthofdiscrete}
=
R_D\tnorm{\controlB}
\int_0^{\lengthofdiscrete}
(1+s^{l_{\mathrm s}-1})e^{\underline\lambda s}\,ds$,
so that
$\tnorm{G_{\lengthofdiscrete}}
\leq\overline G_{\lengthofdiscrete}$.
Since $\underline\lambda<0$, the following quantities are finite. Define $R_{\mathrm s}
=
\sigma^2R_{\mathrm{s},\normalinput}
+
c^2R_{\mathrm{s},\WeinerPP},$ where

\begin{equation}
	\label{main stable covariance constants}
	\begin{aligned}
		R_{\mathrm{s},\normalinput}
		&=
		R_D^2\tnorm{G_{\lengthofdiscrete}}^2
		\sum_{k=0}^{\infty}
		\left(1+(k\lengthofdiscrete)^{l_{\mathrm s}-1}\right)^2
		e^{2\underline\lambda k\lengthofdiscrete},
		\\
		R_{\mathrm{s},\WeinerPP}
		&=
		R_D^2
		\int_0^\infty
		\left(1+t^{l_{\mathrm s}-1}\right)^2
		e^{2\underline\lambda t}\,dt.
	\end{aligned}
\end{equation}

When $D$ is unstable, let the constant $R_{\mathrm u}>0$ be defined in
\eqref{common unstable detection constant}.
For either proportion-based Test~$S_1$ or $S_4$, let
$\alpha^{(i)}$ and $\beta^{(i)}$ denote the false positive and
false negative errors obtained by applying the test to
trajectory $i$. Thus, when $D$ is stable
\[
\alpha^{(i)}
=
\mathbb P
\left(\text{the test incorrectly signals instability on trajectory $i$}
\right).
\]
When $D$ is unstable or marginally stable
\[
\beta^{(i)}
=
\mathbb P
\left(
\text{the test incorrectly signals stability on trajectory $i$}
\right).
\]
These error probabilities may depend on the initial states. Moreover, define
\begin{equation*}
	\overline\alpha
	=
	\max_{1\leq i\leq N}\alpha^{(i)},
	\qquad\text{and}\qquad
	\overline\beta
	=
	\max_{1\leq i\leq N}\beta^{(i)}.
\end{equation*}
Let $\dttime_0$ be given in
\eqref{main detection minimum horizon}. Suppose $\overline{\lambda}>0$ and the initial energies
satisfy $\tnorm{\state_0^{(i)}}^2\leq E_0$ for all $i=1,\ldots,N$.
We remove these constraints in the more detailed Theorem~\ref{detect theorem detailed}.
\begin{theorem}
	\label{thm:detect}
	For any
	$\dttime\geq\dttime_0$ and $\eta$ satisfying
	\begin{equation}
		\label{detect admissible threshold}
		2R_{\mathrm s}\dimstate
		<
		\eta,
		\qquad\text{and}\qquad
		\frac{\eta+E_0}{
			\sigma^2R_{\mathrm u}
			\dttime^{2l_{\mathrm u}-3}
			e^{2\overline\lambda\dttime}
		}
		\leq
		e^{-2},
	\end{equation}
	the false positive and false negative errors of Tests~$S_2$ in \eqref{final test2} and $S_3$ in \eqref{final test3}
	satisfy
	\begin{align}
		\log\alpha
		&\leq
		-\frac{N}{64}
		\left[
		\frac{
			(\eta-2R_{\mathrm s}\dimstate)^2
		}{
			R_{\mathrm s}^2\dimstate
		}
		\wedge
		\frac{
			\eta-2R_{\mathrm s}\dimstate
		}{
			R_{\mathrm s}
		}
		\right],
		\label{main average false positive rate}
		\\
		\log\beta
		&\leq
		-\frac{N}{4}
		\log\left(
		\frac{
			\sigma^2R_{\mathrm u}
			\dttime^{2l_{\mathrm u}-3}
			e^{2\overline\lambda\dttime}
		}{
			\eta+E_0
		}
		\right).
		\label{main average false negative rate}
	\end{align}
	For proportion-based Tests~$S_1$ in \eqref{final test1} and $S_4$ in \eqref{final test4}, each
	$\alpha^{(i)}$ and $\beta^{(i)}$ satisfies
	\eqref{main average false positive rate} and
	\eqref{main average false negative rate}, respectively, with $N=1$.
	Moreover, if $\overline\alpha
	<
	\rhotestparameter
	<
	1-\overline\beta,$
	then we have
	\[
	\log\alpha
	\leq
	-ND_{\mathrm{KL}}
	\left(
	\rhotestparameter
	\middle\|
	\overline\alpha
	\right)
	\qquad\text{and}\qquad
	\log\beta
	\leq
	-ND_{\mathrm{KL}}
	\left(
	\rhotestparameter
	\middle\|
	1-\overline\beta
	\right).
	\]
\end{theorem}
Theorem~\ref{detect theorem detailed} gives sharper test-specific bounds
and admissible threshold regions, covers the marginally stable case
$\overline\lambda=0$, and removes the bound on the initial energies.

For the average-based tests, the false positive bound in
\eqref{main average false positive rate} has Bernstein form,
it is quadratic in the threshold gap
$\eta-2R_{\mathrm s}\dimstate$ for moderate deviations and linear for
large deviations. The single-trajectory false positive errors obey the
same bound with $N=1$, and so does $\overline\alpha$. Increasing $\eta$
improves these bounds but deteriorates the false negative bound in
\eqref{main average false negative rate}, including its $N=1$ versions
underlying $\overline\beta$. For the proportion-based tests, admissibility further requires
$\overline\alpha<\rhotestparameter<1-\overline\beta$, and the rates
depend on the two separations. Therefore, increasing $\rhotestparameter$ improves the
false positive and deteriorates the false negative rates.

The rates in \eqref{main average false positive rate}--\eqref{main average false negative rate} and the admissible region in
\eqref{detect admissible threshold} also show the effects of the model
and design parameters. On the stable side, the relevant scale is
$R_{\mathrm s}\dimstate$, where
$R_{\mathrm s}
=
\sigma^2R_{\mathrm{s},\normalinput}
+
c^2R_{\mathrm{s},\WeinerPP}$,
and therefore depends on the state dimension, excitation level, and
process-noise intensity. The constants
$R_{\mathrm{s},\normalinput}$ and $R_{\mathrm{s},\WeinerPP}$ in \eqref{main stable covariance constants} also depend
on the stable closed-loop eigenstructure, increasing as
$\underline\lambda$ approaches zero from below or the corresponding
Jordan blocks become larger. Consequently, as $\underline\lambda$
approaches zero from below or $\overline\lambda$ approaches zero from
above, the monitoring rates deteriorate and the admissible region narrows. This
reflects the greater difficulty of distinguishing stable and unstable
dynamics near the stability boundary, where the corresponding
trajectories and test statistics exhibit similar growth behavior.

Although the admissible region in
\eqref{detect admissible threshold} depends on unknown model quantities,
its scaling suggests a threshold requiring no such knowledge. The
stable scale grows with $\sigma^2\dimstate$, while the unstable scale is
proportional to $\sigma^2$ and grows exponentially with
$\dttime$. This motivates a threshold linear in $\sigma^2$,
$\dimstate$, and $\dttime$. Consider
$\eta=\sigma^2\dimstate\dttime$, together with
$\rhotestparameter=1/2$. Whenever this threshold exceeds the stable
boundary $2R_{\mathrm s}\dimstate$ and $\eta+E_0$ remains below the
unstable boundary
$e^{-2}\sigma^2R_{\mathrm u}\dttime^{2l_{\mathrm u}-3}
e^{2\overline\lambda\dttime}$ in
\eqref{detect admissible threshold}, both rates in
\eqref{main average false positive rate} and
\eqref{main average false negative rate} apply. Thus, $\log\alpha$
decreases linearly in $\eta$ and hence in $\dttime$, while $\log\beta$
decreases at a rate proportional to $2\overline\lambda\dttime$, up to
logarithmic and initial-energy terms.
	
\begin{figure}[t]
		\centering
		\setlength{\tabcolsep}{2pt}
		\renewcommand{\arraystretch}{1.05}
		
		\begin{tabular}{c c c}
			&
			$\log(\alpha+\beta)$ vs.\ $\dttime$
			&
			$\log(\alpha+\beta)$ vs.\ $N$
			\\
			
			\rotatebox{90}{} &
			\includegraphics[width=0.48\textwidth]{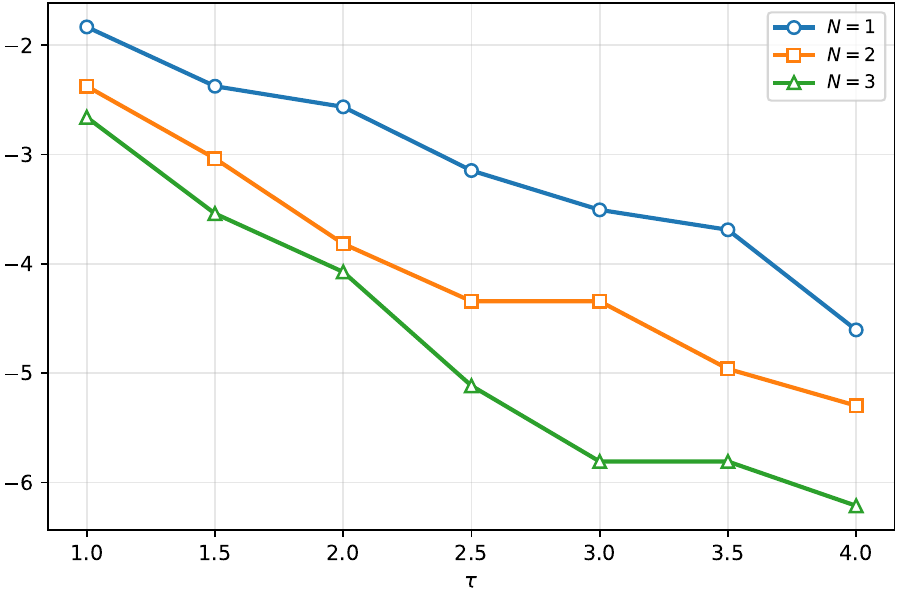}
			&
			\includegraphics[width=0.48\textwidth]{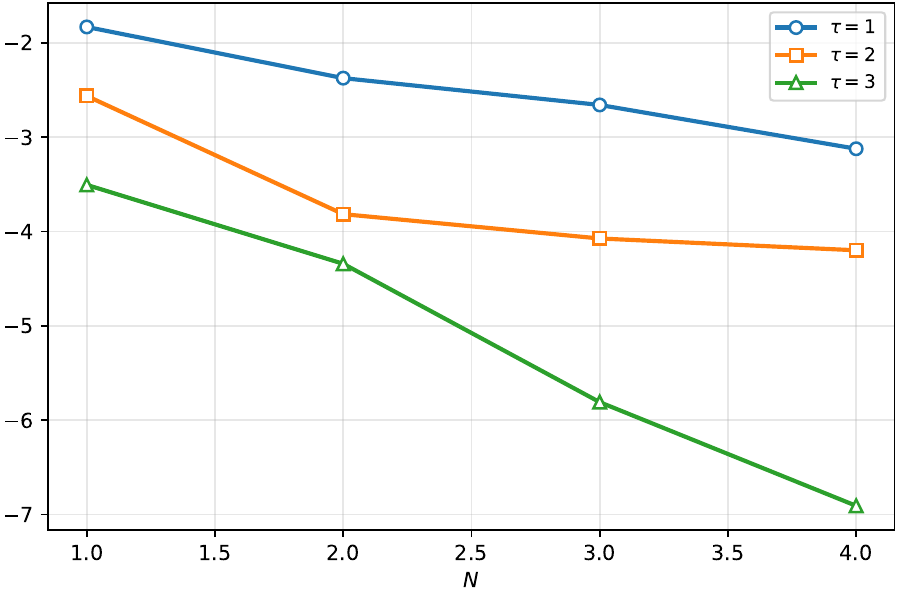}
		\end{tabular}
		
		\caption{
			Performance of Test~$S_3$~\eqref{final test3} for instability monitoring
			of the inverted pendulum system in \eqref{eq:inverted-pendulum-matrix}, with
			$\overline{\lambda}=4.2558$ and $\underline{\lambda}=-0.3928$. Using
			the threshold $\eta=3\dttime$, $\log(\alpha+\beta)$ decreases
			approximately linearly with both the monitoring horizon $\dttime$
			(left) and the number of independent trajectories $N$ (right),
			consistent with the decay established in Theorem~\ref{thm:detect}.
		}
		
		\label{fig:detection-failure real}
	\end{figure}

	We illustrate these results numerically for Test~\eqref{final test3}
	using the inverted pendulum system in
	\eqref{eq:inverted-pendulum-matrix}. For the unstable dynamics, we use the original matrix, with
	$\overline{\lambda}=4.2558$, while in the stable case a stabilizing
	feedback policy yields $\underline{\lambda}=-0.3928$. For each displayed $(N,\dttime)$ pair, we perform $1000$ independent
	runs and estimate $\alpha+\beta$ using
	$\eta=3\dttime=\sigma^2\dimstate\dttime$. Figure~\ref{fig:detection-failure real} shows that
	$\log(\alpha+\beta)$ decreases approximately linearly with both $N$
	and $\dttime$, consistent with the theoretical decay rate. More
	challenging regimes with $\underline{\lambda}$ and
	$\overline{\lambda}$ closer to zero are examined in
	Section~\ref{sec:numerical}.

\subsection{Adaptive Regulation}

Finally, we analyze the regret of
Algorithm \ref{alg:adaptive-control}. To prevent state blow-up during
regulation, we begin with a stabilizing
policy that need not be optimal and may, for example, be obtained
through the stabilization phase of Algorithm~\ref{alg:adaptive-control}.
Let $T_0>1$ denote the first policy-update time. The subsequent
regulation episodes are $[T_n,T_{n+1})$, where for $n=0,1,\ldots,$ 
\begin{equation*}
	T_n
	=
	\begin{cases}
		T_0^{n+1} & \text{if}\qquad \discount=0, \\
		T_0+n\Delta & \text{otherwise},
	\end{cases}
\end{equation*}
and $\Delta>0$ is chosen so that
$\discount\Delta=\mathcal{O}(1)$ in the discounted case. Let $\pi$
denote the adaptive policy that, during episode $n$, applies
\begin{equation*}
	\actionU_t^{\pi,(i)}
	=
	K_n\state_t^{\pi,(i)}+\normalinput_t^{(i)},
	\qquad\text{for}\qquad
	i=1,\ldots,N,
\end{equation*}
where $K_n=K_{\discount}(\sampleparameter_n)$ is the feedback gain in
\eqref{optimal feedback gain} associated with $\sampleparameter_n$.
The $\normalinput_t^{(i)}$ are independent piecewise-constant Gaussian
inputs with
\begin{equation*}
	\mathbb{E}
	\left[
	\normalinput_t^{(i)}
	(\normalinput_t^{(i)})^\top
	\right]
	=
	\sigma_n^2\mathbb{I}_{\dimaction},
	\qquad
	\text{where}\qquad
	\sigma_n^2
	=
	\begin{cases}
		\dfrac{\sigma^2}{\sqrt{NT_n}}
		& \text{if}\qquad \discount=0, \\[2mm]
		\dfrac{\sigma^2 e^{\discount T_n}}{\sqrt{NT_n}}
		& \text{otherwise}.
	\end{cases}
\end{equation*}

Let $\pi_*$ be the optimal policy in
Lemma~\ref{optimal cost theorem}, whose input is the linear feedback
$K_\discount(\extendedmatrix)\state_t^{\pi_*}$. For each realization $i$, construct
the state--input trajectories of $\pi$ and $\pi_*$,
$(\state_t^{\pi,(i)},\actionU_t^{\pi,(i)})$ and
$(\state_t^{\pi_*,(i)},\actionU_t^{\pi_*,(i)})$,
from the same initial condition and driving Wiener process. Let
$c_\pi^{(i)}(t)$ and $c_{\pi_*}^{(i)}(t)$ be the corresponding
running costs defined in \eqref{running cost definition}. The
realized regret averaged over $N$ independent realizations on $[0,T]$ is
\begin{equation}
	\label{eq:average-regret-definition-main}
	\overline{\mathcal{R}}_{\pi}(T)
	=
	\frac{1}{N}
	\sum_{i=1}^N
	\int_0^T
	e^{-2\discount t}
	\left[
	c_{\pi}^{(i)}(t)-c_{\pi_*}^{(i)}(t)
	\right]
	\,dt.
\end{equation}

\begin{theorem}
	\label{regulation-theorem}
	Under the above regulation setting, for every $\delta\in(0,1)$,
	with probability at least $1-\delta$, the following bounds hold.
	When $\discount=0$,
	\begin{equation*}
		\overline{\mathcal{R}}_{\pi}(T)
		=
		\mathcal{O}
		\left(
		w_{\pi}
		\sqrt{\frac{T}{N}}
		\log\left(\frac{NT}{\delta}\right)
		\right).
	\end{equation*}
	When $\discount>0$, 
	\begin{equation*}
		\sup_{T\geq1}
		\overline{\mathcal{R}}_{\pi}(T)
		=
		\mathcal{O}
		\left(
		\frac{w_{\pi}}{\sqrt{N\discount}}
		\left[
		1+
		\log\left(
		\frac{N(1+\discount^{-1})}{\delta}
		\right)
		\right]
		\right),
	\end{equation*}
	where
	\begin{equation*}
		w_{\pi}
		=
		\sigma^2\lambda_{\max}(\actioncost)
		+
		\frac{
			(\dimstate+\dimaction)c^2L_K^2
			\lambda_{\max}(\actioncost)
		}{
			\kappa\sigma^2
		}.
	\end{equation*}
\end{theorem}

Here, $L_K$ is a local Lipschitz constant of the optimal feedback map
associated with the continuous-time algebraic Riccati equation. The
existence of such a constant follows from standard perturbation results
for algebraic Riccati equations
\cite{sun1998perturbation,kenney1990sensitivity}.

Theorem~\ref{regulation-theorem} shows that, in the undiscounted case,
the average regret in \eqref{eq:average-regret-definition-main} grows at
most as $\sqrt{T/N}\log(NT)$, up to confidence and problem-dependent
factors. In the discounted case, regret is uniformly bounded, with the
proof showing convergence to a finite random limit exponentially in
$T$, up to square-root and logarithmic factors.

The discounted and undiscounted rates are also consistent as
$\discount$ approaches zero. Indeed, the discount factor
$e^{-2\discount t}$ introduces the characteristic time scale
$\discount^{-1}$, beyond which it becomes exponentially small.
Evaluating the undiscounted regret rate at
$T\asymp\discount^{-1}$ yields $(N\discount)^{-1/2}$ up to logarithmic
factors, matching the discounted bound. Here,
$T\asymp\discount^{-1}$ means that the two quantities are of the same
order. Thus, although the two settings use different episode schedules
and their bounds do not converge pointwise, their regret rates agree
under this effective-horizon correspondence.

We observe that $\sigma^2$ appears in both terms of $w_{\pi}$ with
opposing effects. Stronger excitation increases the control effort,
as reflected in the first term, while improving parameter estimation
and thereby reducing the second. This captures the tradeoff between
control performance and information acquisition during adaptive
regulation.

We next examine the regulation performance of
Algorithm~\ref{alg:adaptive-control} in the undiscounted setting
$\discount=0$ using the inverted pendulum system
\eqref{eq:inverted-pendulum-matrix}. Each run uses $N=4$ independent
trajectories. The optimal policy yields closed-loop eigenvalues with
real parts $-4.476$, $-4.231$, and $-1.482$, while the initial
stabilizing policy adopted here is suboptimal, with corresponding
values $-0.5$, $-0.4$, and $-0.3$.

\begin{figure}[t]
	\centering
	\includegraphics[width=0.75\textwidth]{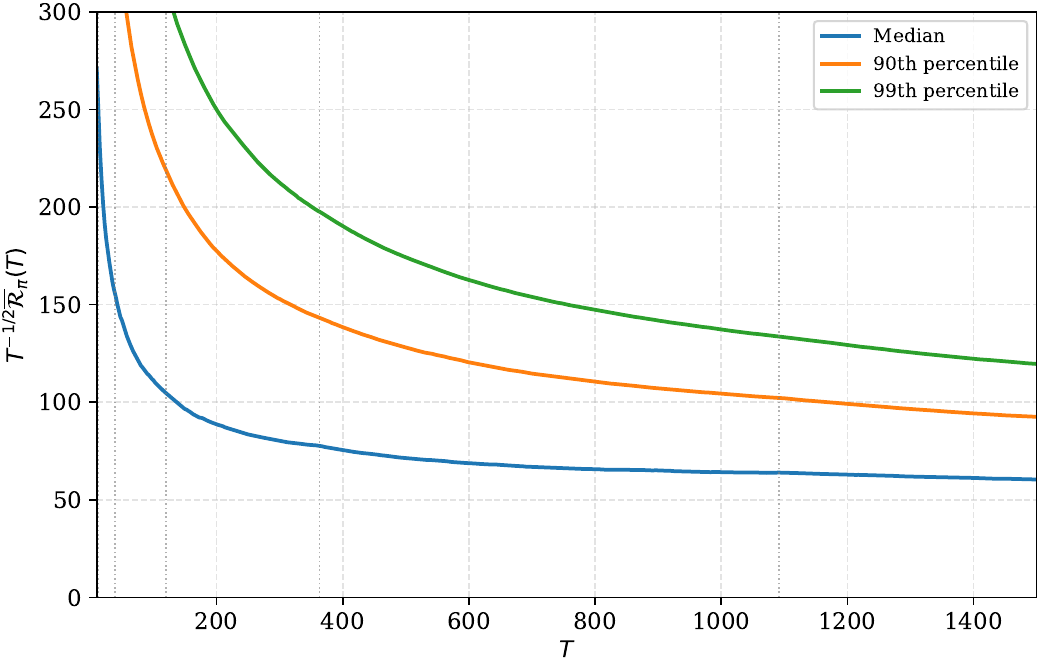}
	\caption{
		Scaled average regret
		$T^{-1/2}\overline{\mathcal{R}}_{\pi}(T)$, with
		$\overline{\mathcal{R}}_{\pi}(T)$ defined in
		\eqref{eq:average-regret-definition-main}, for
		Algorithm~\ref{alg:adaptive-control} with $N=4$ trajectories. The
		median, $90$th, and $99$th percentiles across $300$ runs are shown.
		The curves approach constant levels, consistent with
		Theorem~\ref{regulation-theorem}.
	}
	\label{fig:regulation real}
\end{figure}

Figure~\ref{fig:regulation real} shows the scaled average regret
$T^{-1/2}\overline{\mathcal{R}}_{\pi}(T)$, computed with $N=4$
trajectories across $300$ runs and summarized by the median, $90$th,
and $99$th percentiles. As the parameter estimates improve, the scaled regret decreases toward
a nearly constant level, consistent with the regret scaling in
Theorem~\ref{regulation-theorem}.

	\section{Numerical Experiments}
	\label{sec:numerical}
	This section numerically validates the stabilization and
	instability-monitoring guarantees of Algorithm~\ref{alg:adaptive-control}
	established in Section~\ref{sec:performance guarantee} across different
	model and design parameters.
	
	\subsection{Stabilization Performance}
	
	For the inverted pendulum system~\eqref{eq:inverted-pendulum-matrix}, we
	further examine the effects of data availability, dimension, noise
	intensity $c$ in \eqref{eq:upper-bound-C}, and excitation magnitude $\sigma^2$ on stabilization.
	The experiments consider $N=1,2,\ldots,10$ realizations and horizons
	$T=1,1.1,\ldots,4$ seconds, with $\mathbb{P}(\mathcal{E})$ estimated
	from $10000$ runs of Algorithm~\ref{alg:adaptive-control} for each
	configuration.
	
\begin{figure}[!t]
	\centering
	\includegraphics[width=0.90\textwidth]{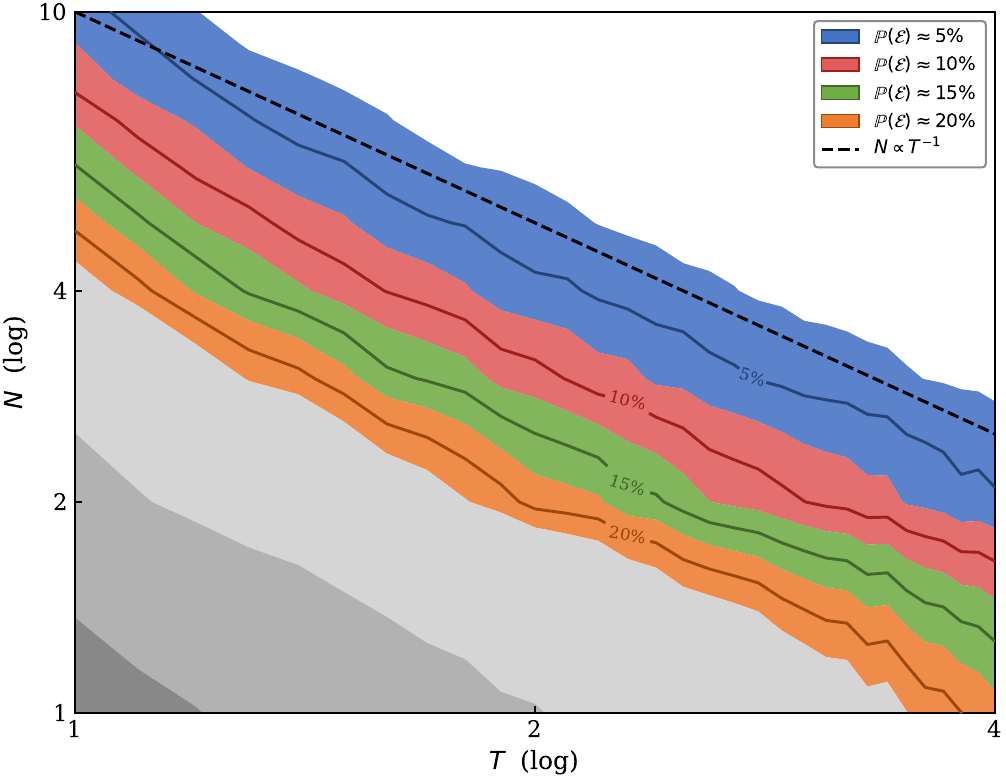}
	\caption{
		Level sets of the stabilization failure probability
		$\mathbb{P}(\mathcal{E})$ for the inverted pendulum system in
		\eqref{eq:inverted-pendulum-matrix} over the $N$--$T$ grid on a
		log--log scale. Their linear structure closely follows
		$N\propto T^{-1}$. This agrees with the $NT$ scaling in
		Theorem~\ref{theorem for stabilization} and shows that longer
		trajectories can compensate for fewer independent realizations.
	}
	\label{fig:stabilization-failure level sets}
\end{figure}

	A central implication of Theorem~\ref{theorem for stabilization} is that
	the failure probability scales with the total amount of data $NT$.
	Figure~\ref{fig:stabilization-failure level sets} examines this dependence
	directly through the level sets of $\mathbb{P}(\mathcal{E})$ over the
	$N$--$T$ grid on a log--log scale. The level sets align closely with
	$N\propto T^{-1}$, reflecting the $NT$ scaling in the theorem. They
	therefore illustrate that extending the observation horizon remains
	informative even under the strong statistical dependence within each
	trajectory induced by system instability.

\begin{figure}[!t]
		\centering
		\setlength{\tabcolsep}{2pt}
		\renewcommand{\arraystretch}{1.05}
		
		\begin{tabular}{c c c}
			
			& $\log\mathbb{P}(\mathcal{E})$ vs.\ $1/(p+q)$ 
			& $\log\mathbb{P}(\mathcal{E})$ vs.\ $NT$  \\

			&
			\includegraphics[width=0.48\textwidth]{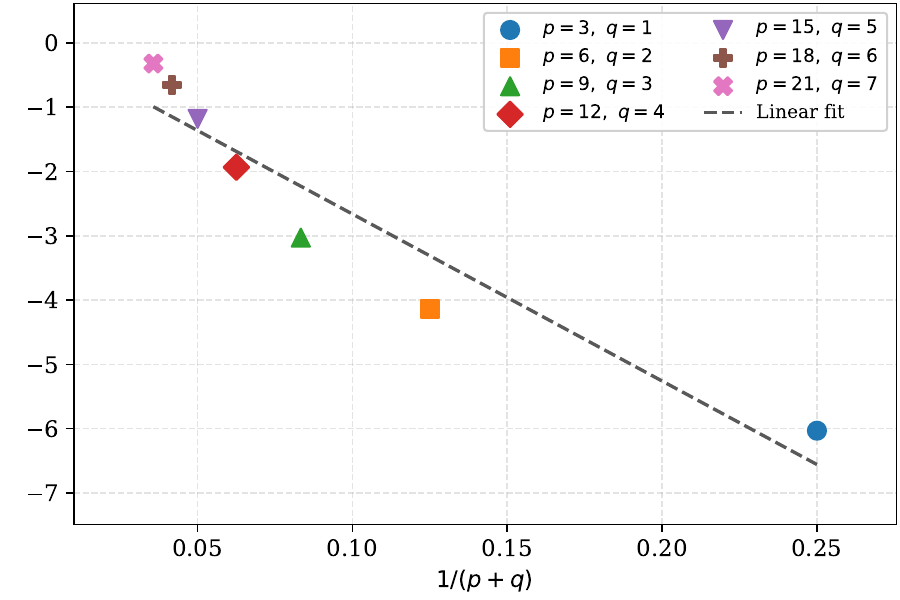}
			&
			\includegraphics[width=0.48\textwidth]{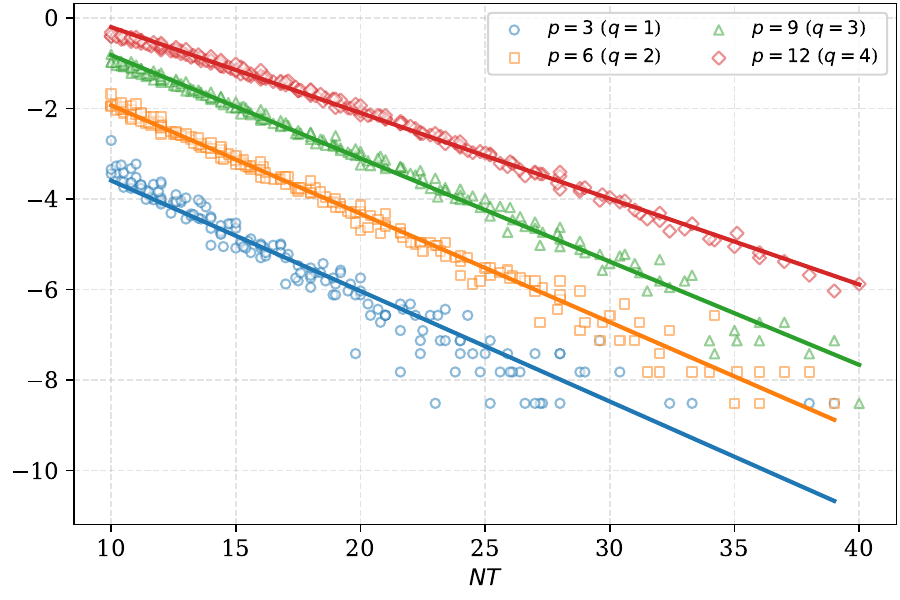}

		\end{tabular}
		
		\caption{
			Dependence of the stabilization failure probability on system dimension
			for block-diagonal extensions of the inverted pendulum system in
			\eqref{eq:inverted-pendulum-matrix}. For fixed $N$ and $T$, the left
			panel shows a nearly linear relation between
			$\log\mathbb{P}(\mathcal{E})$ and
			$1/(\dimstate+\dimaction)$. The right panel shows the decay with $NT$
			across dimensions. 
		}
		\label{fig:log error comparative1}
	\end{figure}

	We next consider the effect of system dimension on stabilization. To
	construct higher-dimensional systems, we form block-diagonal copies of
	the inverted pendulum matrices $\dynamicA$, $\controlB$, and $C$ in
	\eqref{eq:inverted-pendulum-matrix}. The estimation and stabilization
	are applied to the full dynamics and do not exploit the block-diagonal
	structure. The left panel of
	Figure~\ref{fig:log error comparative1} plots
	$\log\mathbb{P}(\mathcal{E})$ against
	$1/(\dimstate+\dimaction)$ for $N=10$ and $T=2$, showing a nearly linear
	relation in agreement with the inverse dimension dependence in
	Theorem~\ref{theorem for stabilization}. Similar behavior is observed
	for other $(N,T)$ pairs. The right panel plots
	$\log\mathbb{P}(\mathcal{E})$ against $NT$ across dimensions
	and all $(N,T)$ combinations, with multiple points corresponding to the
	same value of $NT$. The linear dependence on $NT$ is preserved across
	dimensions, while stabilization becomes more challenging as the
	dimension increases.
	
\begin{figure}[!t]
		\centering
		\setlength{\tabcolsep}{2pt}
		\renewcommand{\arraystretch}{1.05}
		
		\begin{tabular}{c c c}
			&
			$\log\mathbb{P}(\mathcal{E})$ vs.\ $\sigma^2$
			&
			$\log\mathbb{P}(\mathcal{E})$ vs.\ $T$ (fixed SNR)
			\\
			
			\rotatebox{90}{} &
			\includegraphics[width=0.48\textwidth]{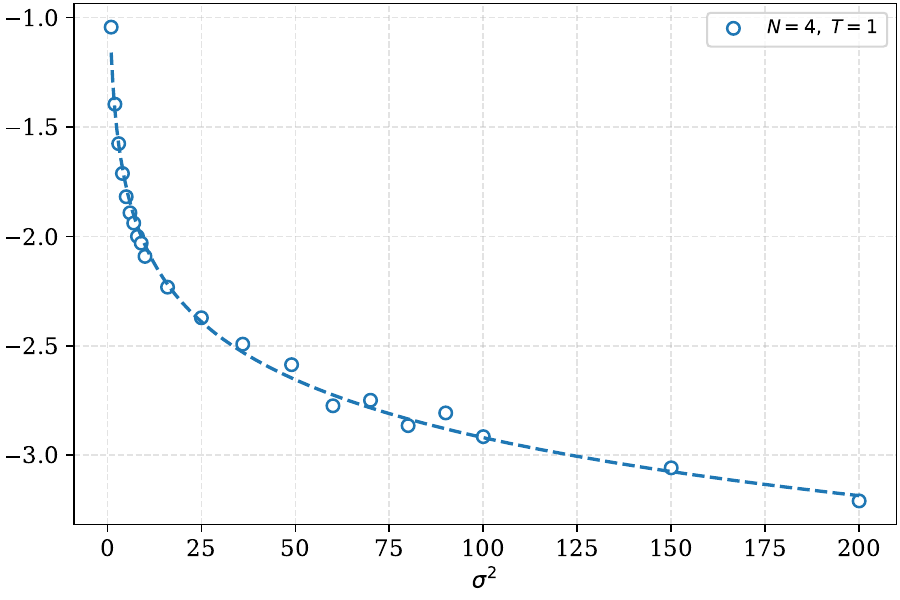}
			&
			\includegraphics[width=0.48\textwidth]{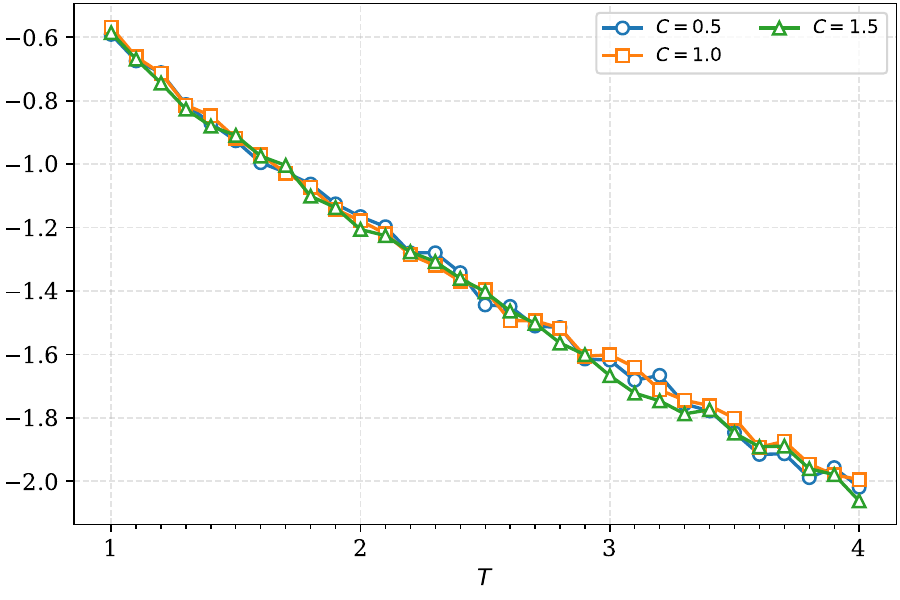}
		\end{tabular}
		
		\caption{
			Effect of excitation magnitude and noise intensity on the
			stabilization failure probability. Left: for $N=4$ and $T=1$, stronger
			excitation reduces the failure probability with diminishing returns,
			illustrating signal saturation. Right: for fixed signal-to-noise
			ratio $\sigma/c$, the curves nearly coincide, so stabilization
			depends primarily on this ratio, as reflected in
			Theorem~\ref{theorem for stabilization}.
			}
		\label{fig:log error comparative2}
	\end{figure}

	Finally, Figure~\ref{fig:log error comparative2} examines excitation
	and noise. The left panel plots $\log\mathbb{P}(\mathcal{E})$ against
	$\sigma^2$ for $N=4$ and $T=1$: stronger excitation reduces the failure
	probability, but with diminishing returns, illustrating the signal
	saturation captured by the second minimum in
	Theorem~\ref{theorem for stabilization}. Other $(N,T)$ pairs display a similar behavior. The right panel considers
	noise intensities and excitation magnitudes with the same
	signal-to-noise ratio. The near overlap of the curves reflects the
	dependence on this ratio, showing how stronger excitation can
	compensate for higher noise intensity.

\subsection{Instability Monitoring Performance}

Next, we examine the instability-monitoring procedures across threshold
choices and levels of closed-loop stability and instability. For
convenience, the statistics $S_1,\ldots,S_4$ in
\eqref{final test1}--\eqref{final test4} are referred to as
Tests~1--4, respectively. Theorem~\ref{thm:detect} states that as
$\underline{\lambda}$ and $\overline{\lambda}$ approach zero, the
monitoring rates deteriorate and the admissible region narrows, making
stable and unstable closed-loop dynamics more difficult to distinguish.
To vary these levels, we use a linear system from nuclear reactor
modeling~\cite{kerlin2019dynamics} as the closed-loop dynamics,
\begin{equation}
	\label{nuclear reactor dynamics}
	D =
	\begin{bmatrix}
		-1 & 0 & -z \\
		2 & -2 & 0 \\
		0 & 3 & -3
	\end{bmatrix},
\end{equation}
where $z$ controls the dominant eigenvalue. We use the same control and
noise matrices as before. We first consider
$\overline{\lambda}=0.175$ for $z=13$ and
$\underline{\lambda}=-0.214$ for $z=7$ and $\sigma^2 = 1$, where the stable and unstable
dynamics are relatively easy to distinguish.

\begin{figure}[!t]
	\centering
	\setlength{\tabcolsep}{2pt}
	\renewcommand{\arraystretch}{1.08}
	
	\begin{tabular}{c c c}
		
		&
		$\log(\alpha+\beta)$ vs.\ $\dttime$ (fixed $N$)
		&
		$\log(\alpha+\beta)$ vs.\ $N$ (fixed $\dttime$)
		\\
		
		&
		\includegraphics[width=0.48\textwidth]{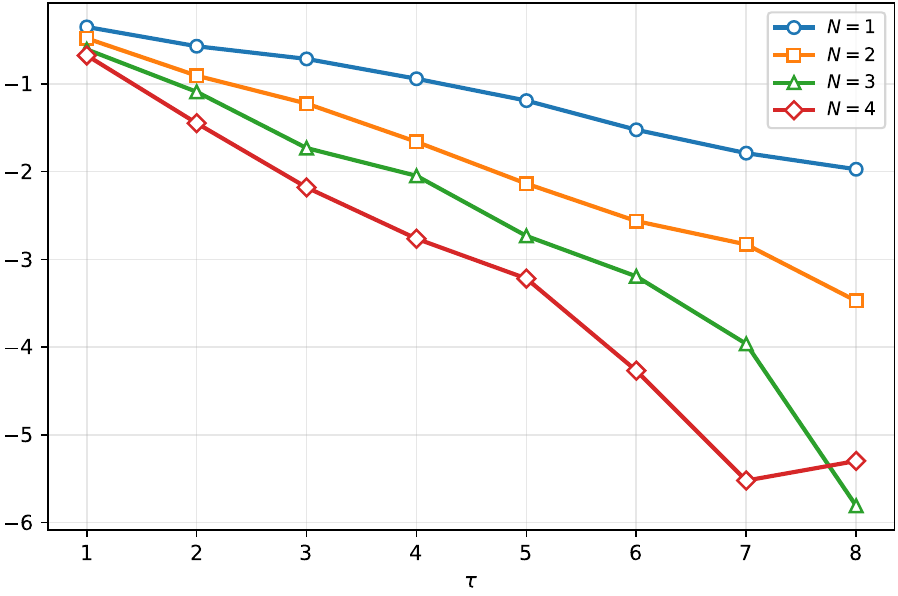}
		&
		\includegraphics[width=0.48\textwidth]{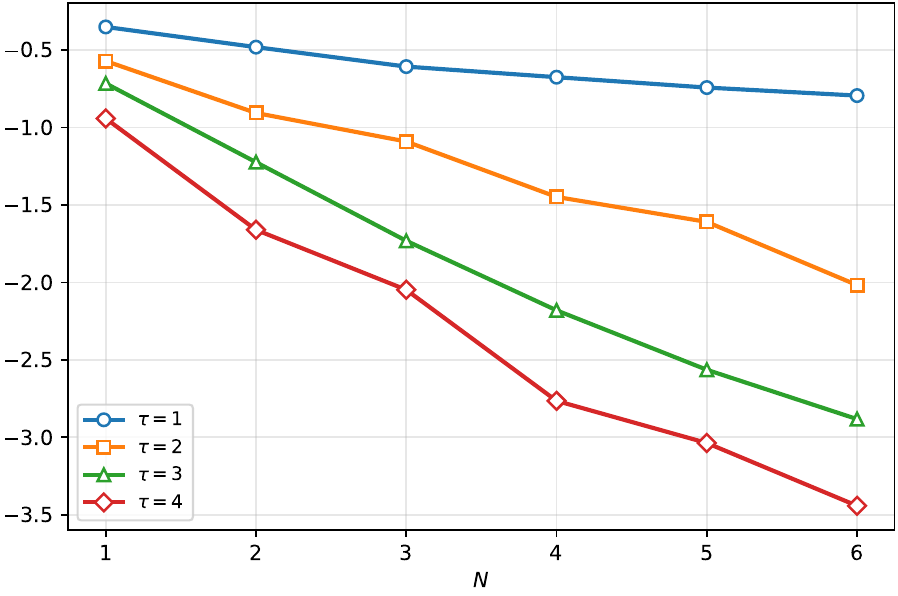}
		\\
		
		&
		\includegraphics[width=0.48\textwidth]{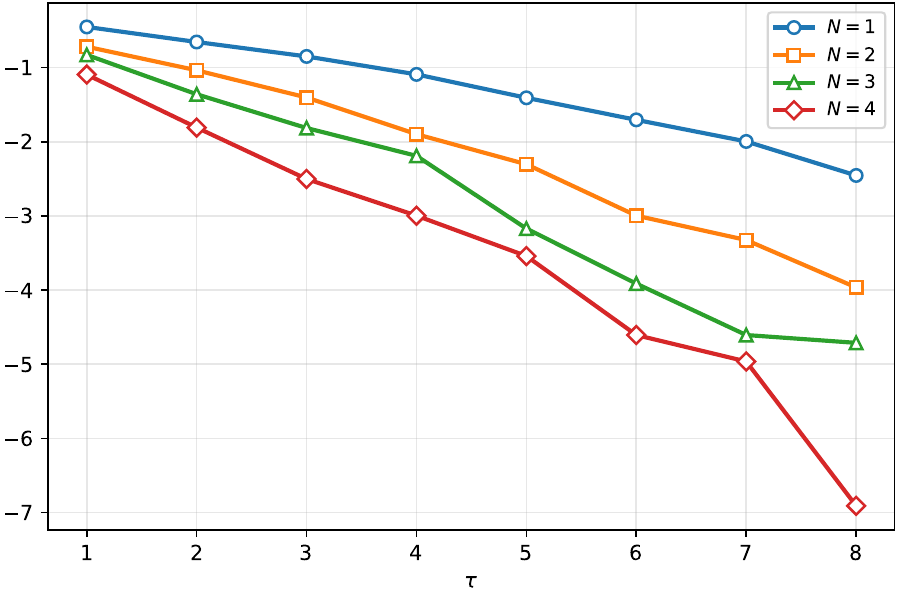}
		&
		\includegraphics[width=0.48\textwidth]{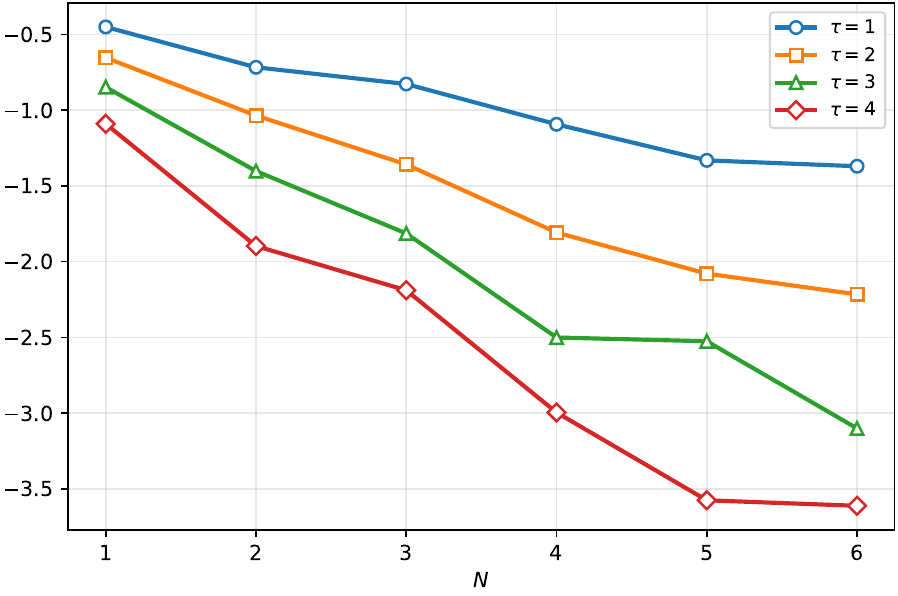}
		\\
		
	\end{tabular}
	
	\caption{
		Performance of the average-based Tests~2~\eqref{final test2} and
		3~\eqref{final test3} for instability monitoring with
		$\overline{\lambda}=0.175$, $\underline{\lambda}=-0.214$, and threshold
		$\eta=3\dttime$. Tests~2 and~3 are in the top and bottom rows,
		respectively. The approximately linear decrease of
		$\log(\alpha+\beta)$ with both $\dttime$ for fixed $N$ (left) and $N$
		for fixed $\dttime$ (right) is consistent with
		Theorem~\ref{thm:detect}.
	}
	\label{fig:log-total-error-tests}
\end{figure}

Figures~\ref{fig:log-total-error-tests} and
\ref{fig:log-total-error-tests 3,4} show $\log(\alpha+\beta)$ versus
$\dttime$ and $N$ for Tests~2 and~3 and Tests~1 and~4, respectively.
We use
$\eta=3\dttime$ with $\rhotestparameter=1/2$, and estimate errors
from $1000$ independent runs. In every case, the error
decreases approximately linearly with the monitoring horizon and number
of trajectories, consistent with Theorem \ref{thm:detect}.

\begin{figure}[!t]
	\centering
	\setlength{\tabcolsep}{2pt}
	\renewcommand{\arraystretch}{1.08}
	
	\begin{tabular}{c c c}
		
		&
		$\log(\alpha+\beta)$ vs.\ $\dttime$ (fixed $N$)
		&
		$\log(\alpha+\beta)$ vs.\ $N$ (fixed $\dttime$)
		\\
		
		&
		\includegraphics[width=0.48\textwidth]{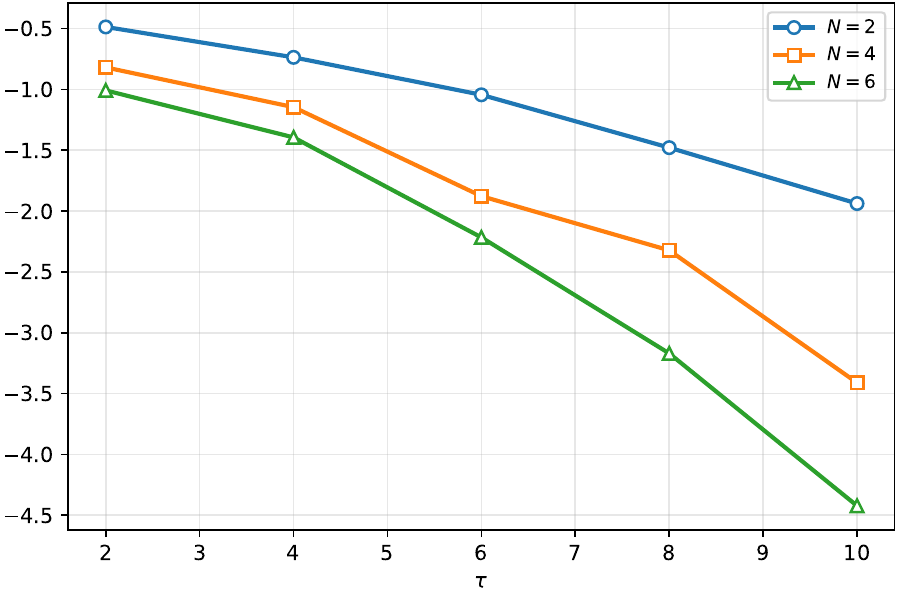}
		&
		\includegraphics[width=0.48\textwidth]{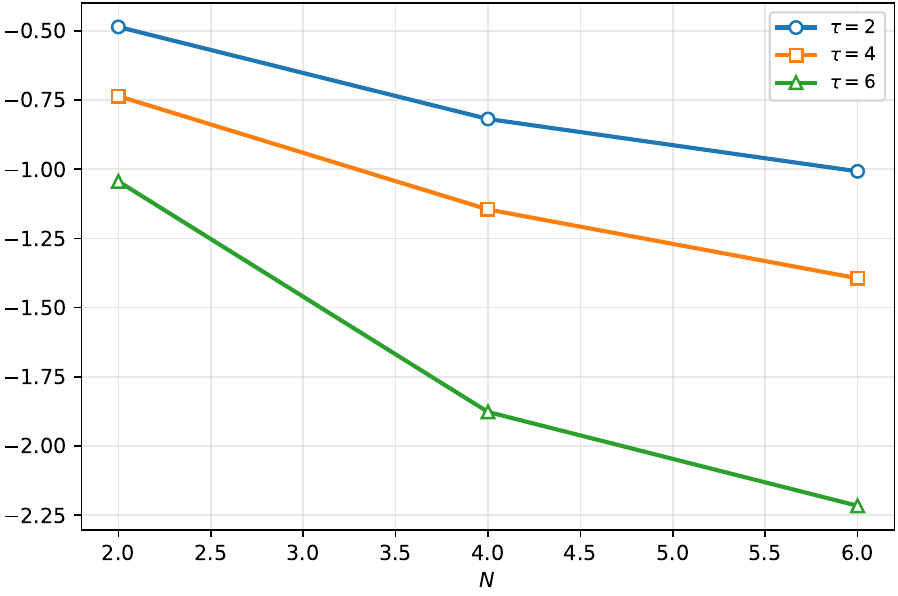}
		\\
		
		&
		\includegraphics[width=0.48\textwidth]{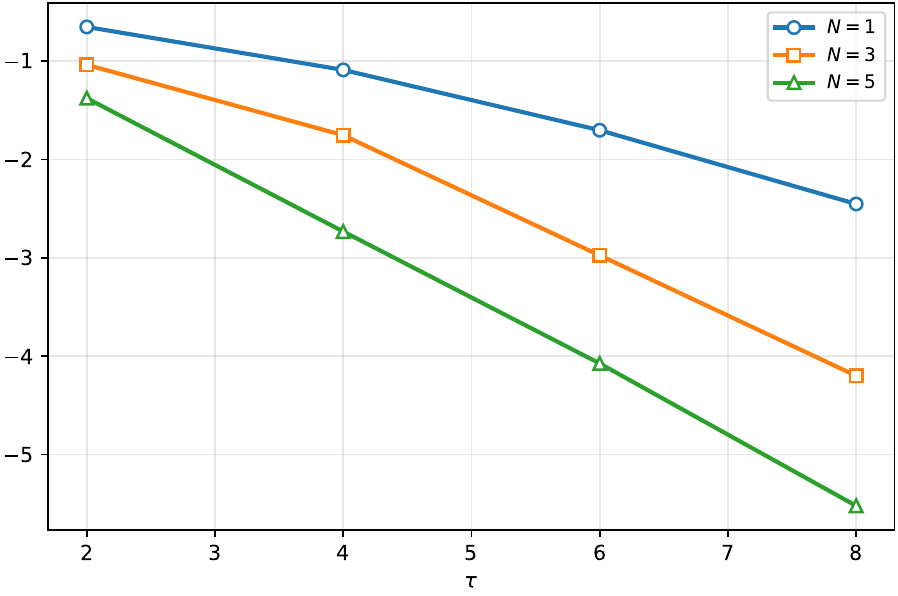}
		&
		\includegraphics[width=0.48\textwidth]{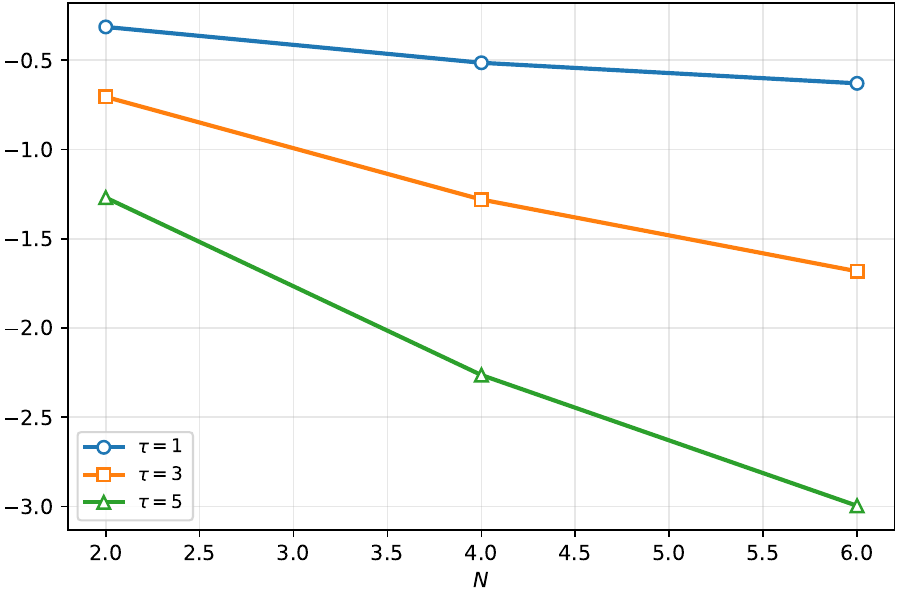}
		\\
		
	\end{tabular}
	
	\caption{
		Performance of the proportion-based Tests~1~\eqref{final test1} and
		4~\eqref{final test4} for instability monitoring with
		$\overline{\lambda}=0.175$, $\underline{\lambda}=-0.214$,
		$\eta=3\dttime$, and $\rhotestparameter=1/2$. Tests~1 and~4 are in the
		top and bottom rows, respectively. The linear decrease of
		$\log(\alpha+\beta)$ with $\dttime$ for fixed $N$ (left) and $N$ for
		fixed $\dttime$ (right) reflects the decay established in
		Theorem~\ref{thm:detect}.
	}
	\label{fig:log-total-error-tests 3,4}
\end{figure}

\begin{figure}[ht]
	\centering
	\setlength{\tabcolsep}{2pt}
	\renewcommand{\arraystretch}{1.08}
	
	\begin{tabular}{c c}
		
		$\log(\alpha+\beta)$ vs.\ $\dttime$
		&
		$\log(\alpha+\beta)$ vs.\ $\dttime$
		\\
		
		\includegraphics[width=0.48\textwidth]{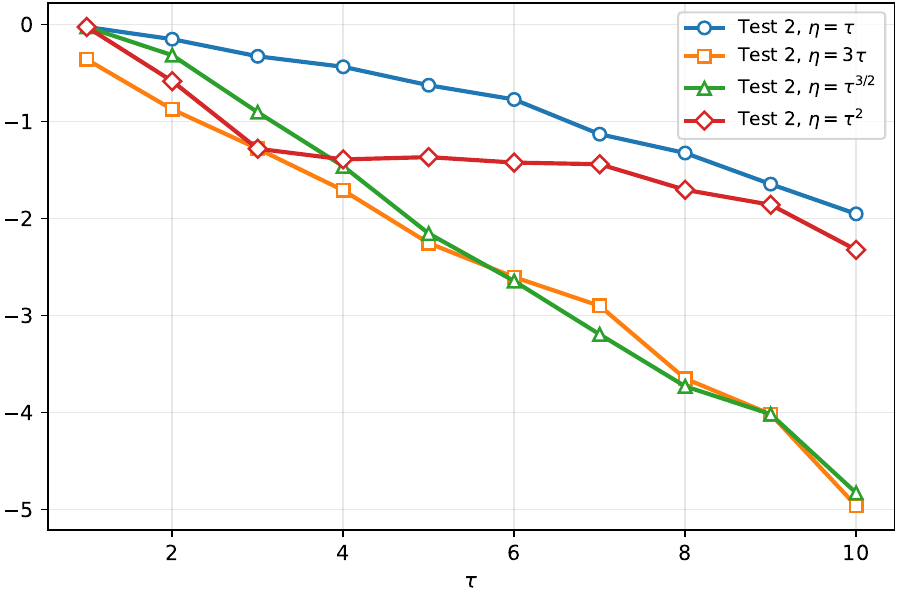}
		&
		\includegraphics[width=0.48\textwidth]{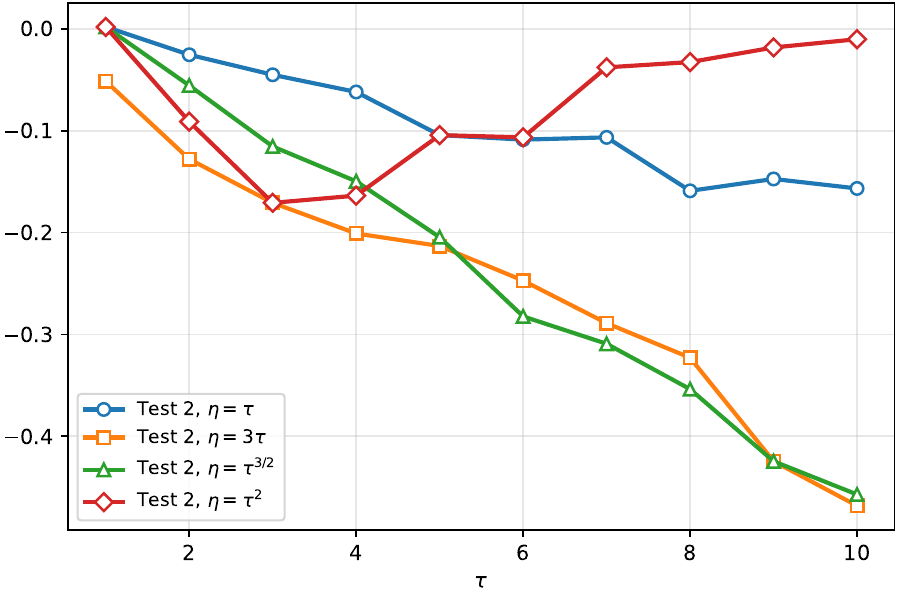}
		\\
		
		\includegraphics[width=0.48\textwidth]{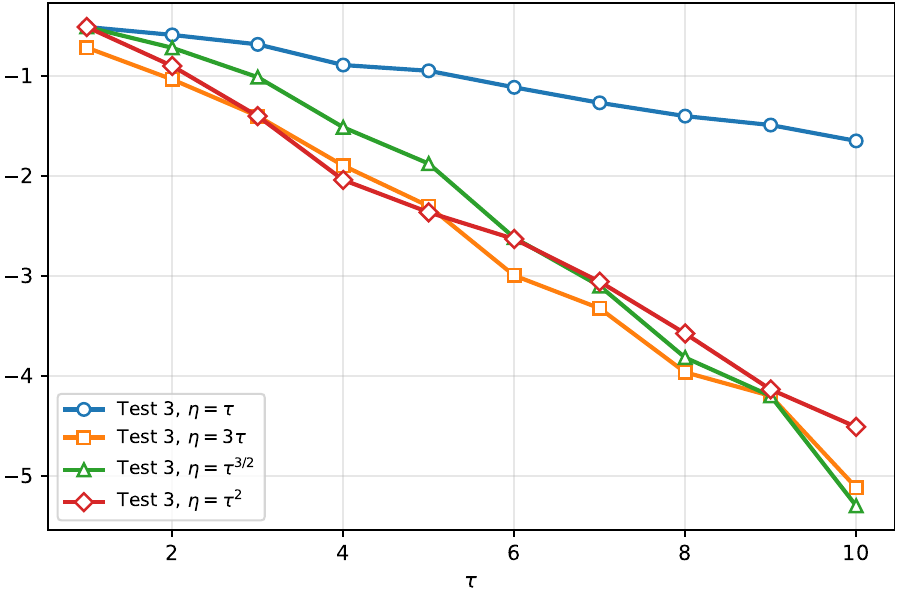}
		&
		\includegraphics[width=0.48\textwidth]{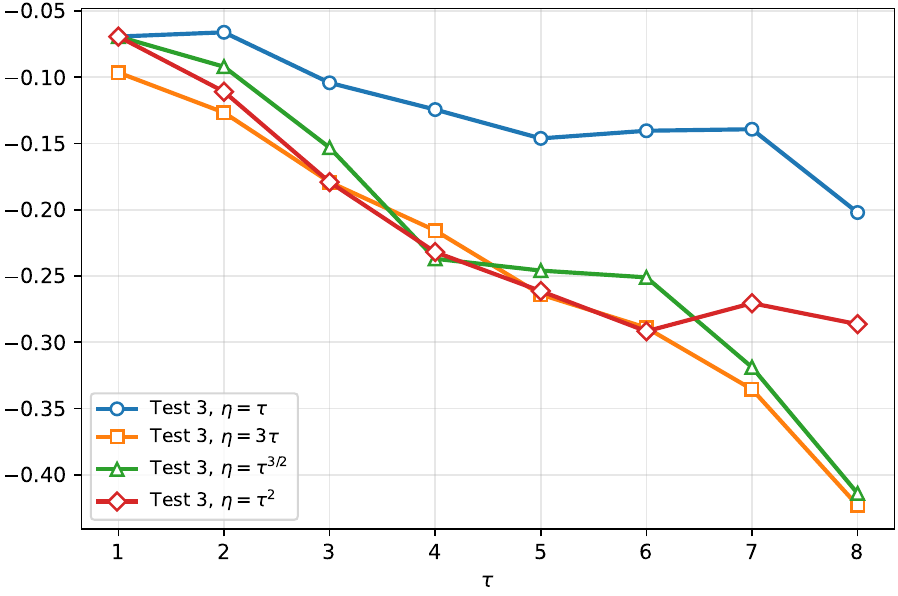}
		
	\end{tabular}
	
	\caption{
		Performance of Tests~2~\eqref{final test2} and
		3~\eqref{final test3}, shown in the top and bottom rows, respectively,
		under different thresholds $\eta$. For the system in
		\eqref{nuclear reactor dynamics}, the left and right panels use
		$(\overline{\lambda},\underline{\lambda})=(0.175,-0.214)$ and
		$(0,-0.066)$, respectively. Test~2 performs best at intermediate
		thresholds, while Test~3 remains effective over a broader range. The
		slower error decay in the right panels reflects the dependence on the
		closed-loop eigenstructure characterized in
		Theorem~\ref{thm:detect}.
	}
	\label{fig:log-error-comparative-eta-rule}
\end{figure}

We next examine the effect of the threshold $\eta$ on monitoring
performance. In addition to the setting above, we consider a more
challenging case of \eqref{nuclear reactor dynamics} with $\overline{\lambda}=0$ for $z=10$ and
$\underline{\lambda}=-0.066$ for $z=9$. Thus, the dominant
eigenvalue is zero in the unstable case and close to zero in the stable
case, making the stable and unstable
dynamics more difficult to distinguish.
Figure~\ref{fig:log-error-comparative-eta-rule} compares
Tests~2 and~3 under $\eta=\dttime$, $3\dttime$,
$\dttime^{3/2}$, and $\dttime^2$ in both settings.

Test~2 performs best at the intermediate thresholds
$\eta=3\dttime$ and $\eta=\dttime^{3/2}$, and deteriorates when the
threshold is too small or too large. Test~3 remains effective for
$\eta=3\dttime$, $\dttime^{3/2}$, and $\dttime^2$, indicating a broader
admissible range consistent with the sharper test-specific results in
Theorem~\ref{detect theorem detailed}. The similar performance of
Test~3 across these thresholds suggests that the false negative error
dominates: increasing $\eta$ improves the false positive error but
barely changes $\alpha+\beta$. These results support
$\eta=\sigma^2\dimstate\dttime=3\dttime$ as a practical threshold
across the stability levels considered here. The slower decay in the
more challenging setting is consistent with the dependence on
$\underline{\lambda}$ and $\overline{\lambda}$ in
Theorem~\ref{thm:detect}.

\begin{figure}[ht]
	\centering
	\setlength{\tabcolsep}{2pt}
	\renewcommand{\arraystretch}{1.08}
	
	\begin{tabular}{c c}
		
		$\log(\alpha+\beta)$ vs.\ $\dttime$
		&
		$\log(\alpha+\beta)$ vs.\ $\dttime$
		\\[2mm]
		
		\includegraphics[width=0.48\textwidth]{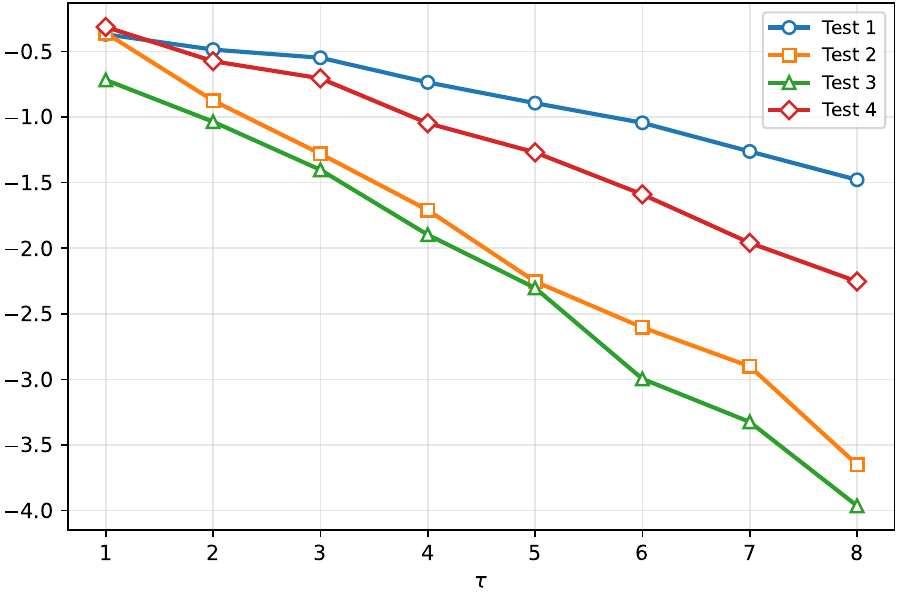}
		&
		\includegraphics[width=0.48\textwidth]{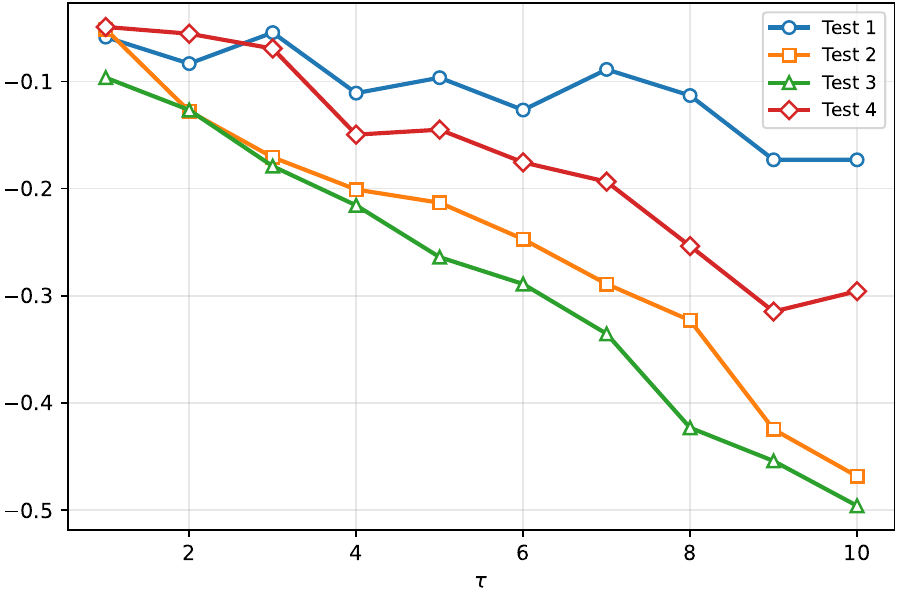}
		\\
		
	\end{tabular}
	
	\caption{
		Comparison of Tests~1--4 in
		\eqref{final test1}--\eqref{final test4} for
		$(\overline{\lambda},\underline{\lambda})=(0.175,-0.214)$
		(left) and $(0,-0.066)$ (right), with
		$\eta=3\dttime$ and $\rhotestparameter=1/2$. The average-based
		Tests~2 and~3 achieve lower total error $\alpha+\beta$ than the
		proportion-based Tests~1 and~4.
	}
	\label{fig:log-error-comparative-regimes}
\end{figure}

Finally, Figure~\ref{fig:log-error-comparative-regimes} compares all four
tests in the two settings. Tests~2 and~3 consistently outperform
Tests~1 and~4. The former average the covariance- and state-based
statistics directly, whereas the latter reduce each trajectory to a
binary threshold exceedance before aggregation. Tests~2 and~3 therefore
retain more information from the trajectories and achieve stronger
monitoring performance.

	\section{Reliability under Misspecification}
	\label{sec:reliability}
	
	This section studies the reliability of Algorithm~\ref{alg:adaptive-control}
	under misspecifications. We examine
	stabilization and instability-monitoring performance under missing data,
	heavy-tailed noise, order misspecification, unobserved state components,
	and structural breaks. These experiments also suggest directions for
	extending the theoretical framework. Heavy-tailed disturbances are studied
	in discrete-time adaptive control~\cite{faradonbeh2020optimism,faradonbeh2017finite},
	unobserved state components motivate exploiting structure in
	higher-dimensional systems~\cite{fattahi2021learning}, and structural
	breaks motivate extensions to time-varying dynamics with abrupt
	changes~\cite{luo2022dynamic}.

	\subsection{Missing Data}
	
\begin{figure}[!t]
		\centering
		\setlength{\tabcolsep}{2pt}
		\renewcommand{\arraystretch}{1.05}
		
		\begin{tabular}{c c c}
			&
			$\log\mathbb{P}(\mathcal{E})$ vs.\ $T$ (fixed $N$)
			&
			$\log\mathbb{P}(\mathcal{E})$ vs.\ $N$ (fixed $T$)
			\\
			
			\rotatebox{90}{} &
			\includegraphics[width=0.48\textwidth]{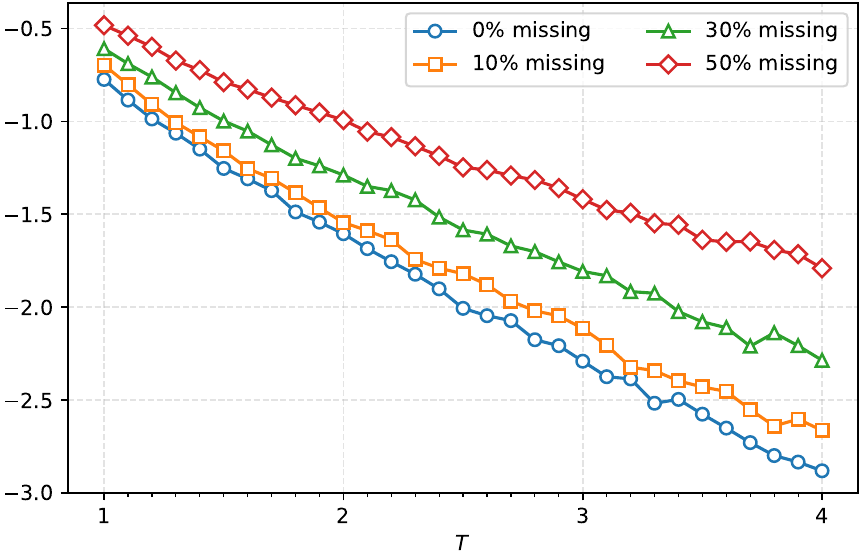}
			&
			\includegraphics[width=0.48\textwidth]{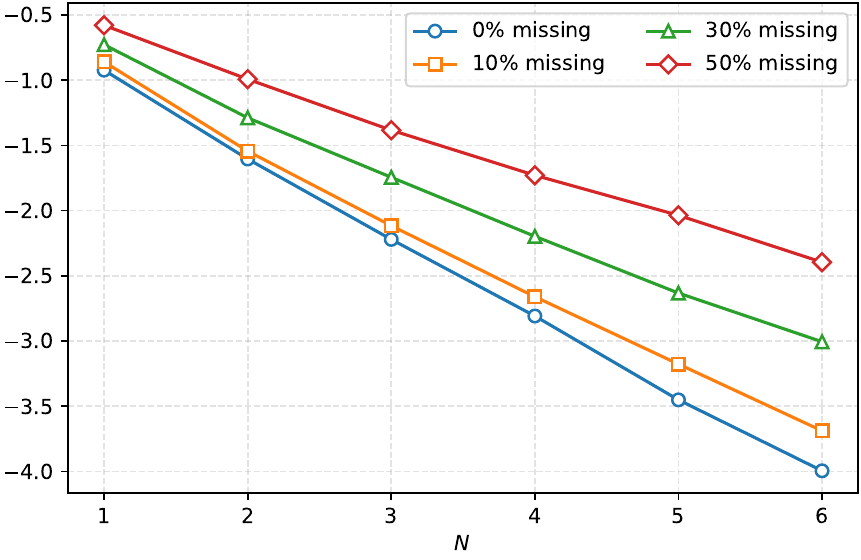}
		\end{tabular}
		
		\caption{
			Stabilization failure probability for the inverted pendulum system in
			\eqref{eq:inverted-pendulum-matrix} under random missing observations,
			with missing-data fractions $0\%$, $10\%$, $30\%$, and $50\%$. The
			logarithmic failure probability decreases with $T$ for fixed $N=2$
			(left) and with $N$ for fixed $T=2$ (right), while increasing missing
			data degrades performance.
		}
		\label{fig:log error missing}
	\end{figure}

	We first examine the reliability of the stabilization procedure under
	missing data. Using the inverted pendulum system in
	\eqref{eq:inverted-pendulum-matrix}, Figure~\ref{fig:log error missing}
	considers $0\%$, $10\%$, $30\%$, and $50\%$ missing state--input
	observations. For each trajectory, observations are removed uniformly at
	random and the parameter update in Algorithm~\ref{alg:adaptive-control}
	uses only the remaining data. The results indicate that stabilization
	performance is governed primarily by the amount of available data, with
	degradation roughly corresponding to the fraction removed. Consecutive
	blocks of missing observations produce nearly identical results and are
	therefore omitted.
	
\begin{figure}[!ht]
		\centering
		\setlength{\tabcolsep}{2pt}
		\renewcommand{\arraystretch}{1.05}
		
		\begin{tabular}{c c c}
			
			&
			$\log(\alpha+\beta)$ vs.\ $\dttime$ (Tests 1, 2)
			&
			$\log(\alpha+\beta)$ vs.\ $\dttime$ (Tests 3, 4)
			\\
			
			&
			\includegraphics[width=0.48\textwidth]{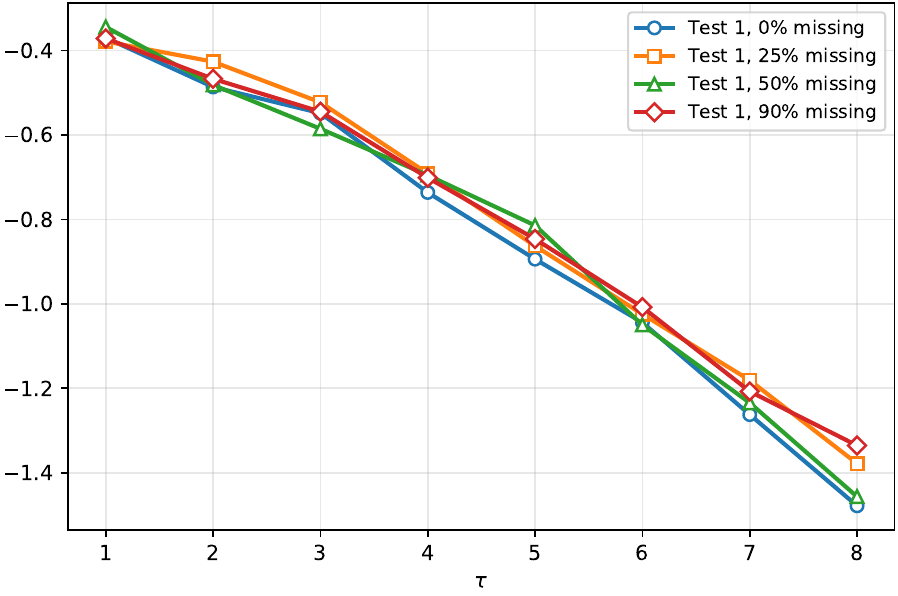}
			&
			\includegraphics[width=0.48\textwidth]{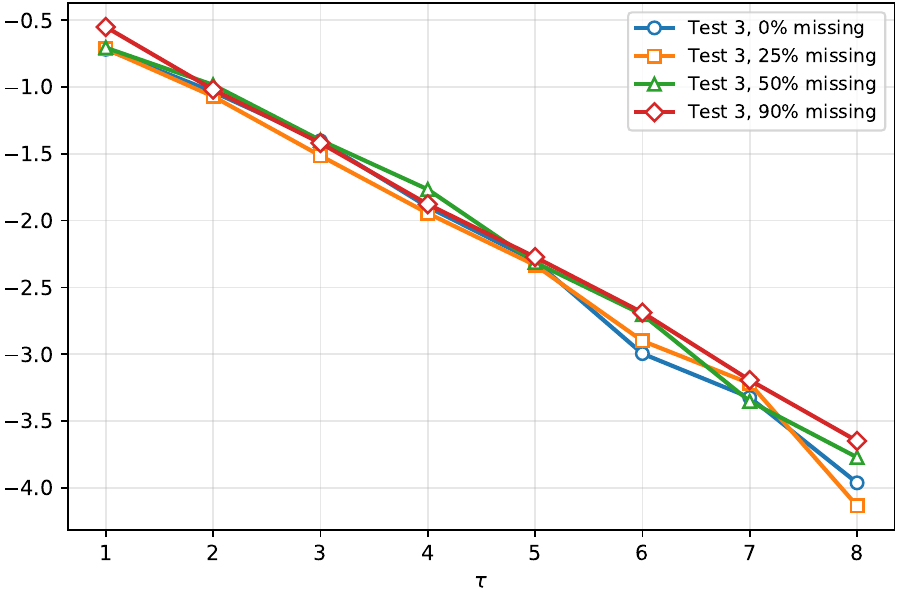}
			\\
			
			&
			\includegraphics[width=0.48\textwidth]{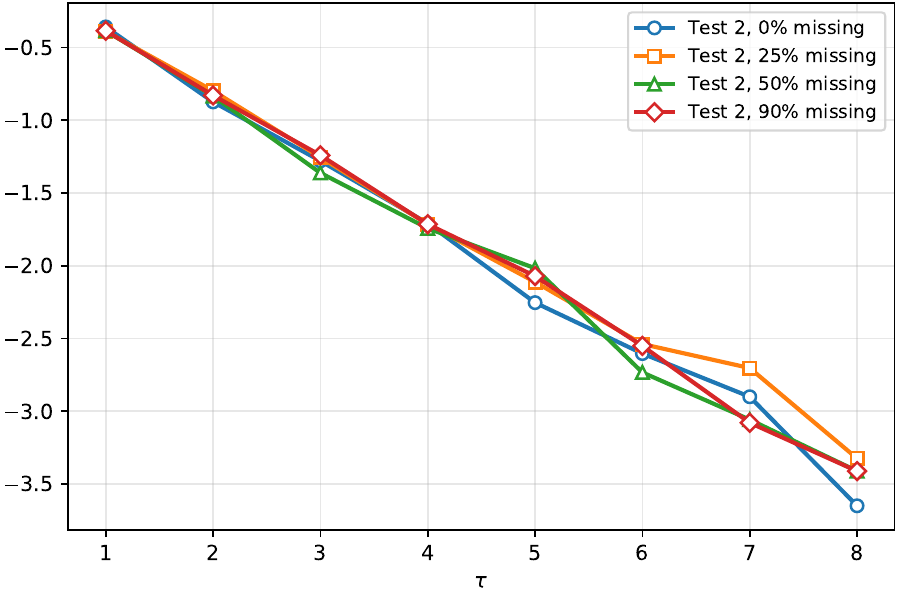}
			&
			\includegraphics[width=0.48\textwidth]{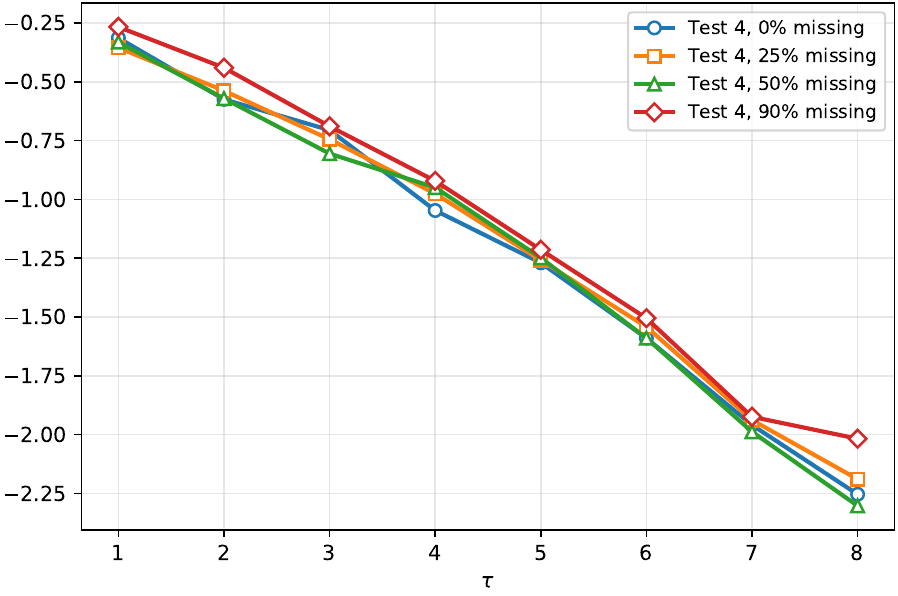}
			
		\end{tabular}
		
		\caption{
			Performance of Tests~1--4 for instability monitoring of
			\eqref{nuclear reactor dynamics}, with
			$\overline{\lambda}=0.175$, $\underline{\lambda}=-0.214$, and
			$0\%$, $25\%$, $50\%$, and $90\%$ randomly missing observations.
			The tests remain reliable, with $\log(\alpha+\beta)$ largely unaffected
			even at $90\%$ missing data.
		}
		\label{fig:log alpha plus beta missing}
	\end{figure}

	We next examine the reliability of all four instability-monitoring
	tests under missing data. In Figure~\ref{fig:log alpha plus beta missing},
	$0\%$, $25\%$, $50\%$, and $90\%$ of the observations are removed
	uniformly at random along each trajectory. The threshold is
	$\eta=3\dttime$, with $\dttime$ replaced by the effective horizon:
	the portion of the monitoring horizon with available data for
	Tests~1 and~2, and the time between the first and last available
	observations for Tests~3 and~4. The figure shows
	$\log(\alpha+\beta)$ versus $\dttime$ for the closed-loop
	dynamics~\eqref{nuclear reactor dynamics}, with
	$\overline{\lambda}=0.175$ and $\underline{\lambda}=-0.214$.
	All four tests remain reliable under substantial missing data, with no
	noticeable degradation even when $90\%$ of the observations are removed.
	
	\subsection{Heavy-Tailed Disturbances}
	
\begin{figure}[t]
		\centering
		\setlength{\tabcolsep}{2pt}
		\renewcommand{\arraystretch}{1.05}
		
		\begin{tabular}{c c c}
			&
			$\log\mathbb{P}(\mathcal{E})$ vs.\ $T$ (fixed $N$)
			&
			$\log\mathbb{P}(\mathcal{E})$ vs.\ $N$ (fixed $T$)
			\\
			
			\rotatebox{90}{} &
			\includegraphics[width=0.48\textwidth]{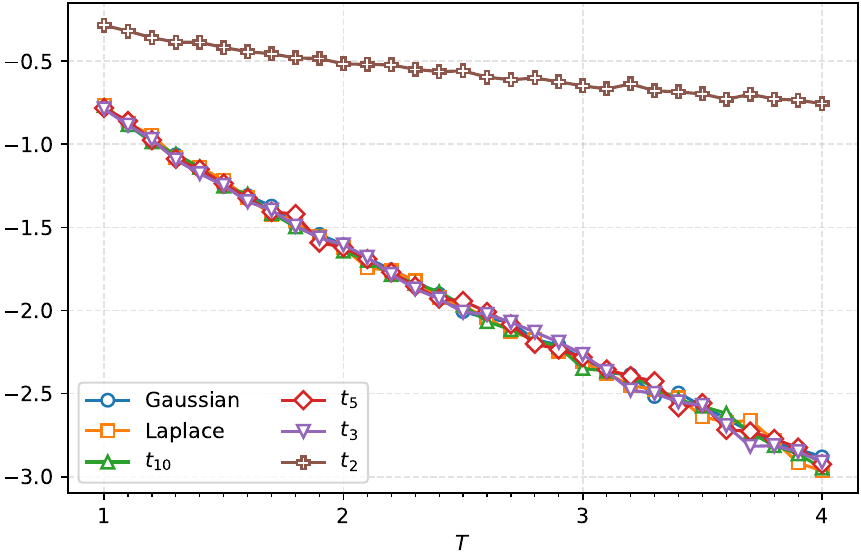}
			&
			\includegraphics[width=0.48\textwidth]{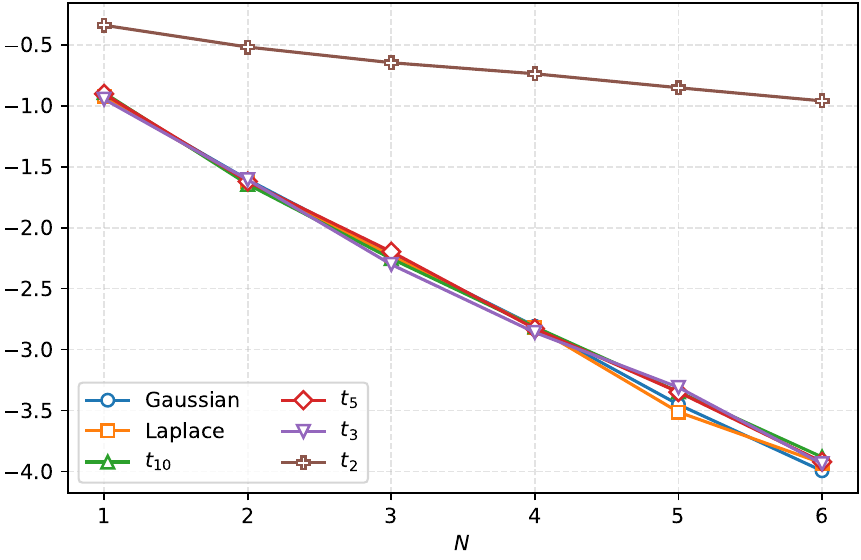}
		\end{tabular}
		
		\caption{
			Stabilization failure probability for the inverted pendulum
			system in \eqref{eq:inverted-pendulum-matrix} under Gaussian, Laplace,
			$t_{10}$, $t_5$, $t_3$, and $t_2$ process noise. The decay of
			$\log\mathbb{P}(\mathcal{E})$ with $T$ for $N=2$ (left) and with $N$
			for $T=2$ (right) is nearly identical from Gaussian through $t_3$,
			with noticeable degradation only under $t_2$ noise.
		}
		\label{fig:log error heavytail}
	\end{figure}

	We next assess the effect of heavy-tailed process noise on stabilization
	of the inverted pendulum system in \eqref{eq:inverted-pendulum-matrix}.
	Gaussian, Laplace, $t_{10}$, $t_5$, $t_3$, and $t_2$ disturbances are
	considered, ordered by increasing tail heaviness. All finite-variance
	disturbances are normalized to unit variance, while the standard $t_2$
	distribution is retained as an infinite-variance stress test. The same
	Gaussian piecewise-constant control input is used throughout.
	Figure~\ref{fig:log error heavytail} shows
	$\log\mathbb{P}(\mathcal{E})$ versus $T$ for $N=2$ (left) and versus
	$N$ for $T=2$ (right). The failure probability decays at nearly identical rates from Gaussian
	through $t_3$ noise, showing little sensitivity to tail heaviness over
	this range, while $t_2$ noise noticeably degrades stabilization.
	
\begin{figure}[ht]
		\centering
		\setlength{\tabcolsep}{2pt}
		\renewcommand{\arraystretch}{1.05}
		
		\begin{tabular}{c c c}
			&
			$\log(\alpha+\beta)$ vs.\ $\dttime$
			&
			$\log(\alpha+\beta)$ vs.\ $N$
			\\
			
			\rotatebox{90}{} &
			\includegraphics[width=0.48\textwidth]{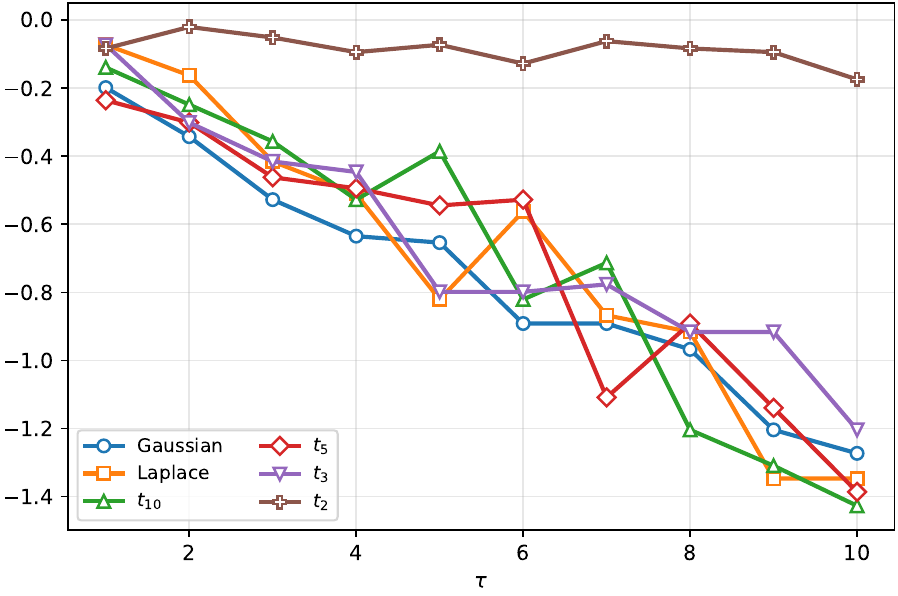}
			&
			\includegraphics[width=0.48\textwidth]{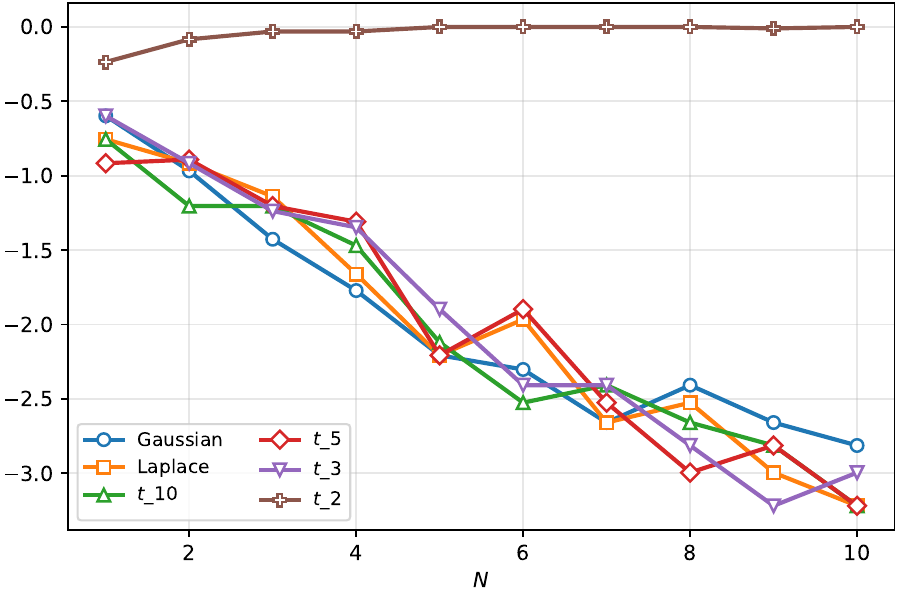}
		\end{tabular}
		
		\caption{
			Performance of Test~3~\eqref{final test3} for instability monitoring of
			the dynamics in \eqref{nuclear reactor dynamics}, with
			$\overline{\lambda}=0.175$ and $\underline{\lambda}=-0.214$, under
			Gaussian, Laplace, $t_{10}$, $t_5$, $t_3$, and $t_2$ process noise.
			The decay of $\log(\alpha+\beta)$ with $\dttime$ for $N=2$ (left)
			and with $N$ for $\dttime=4$ (right) remains comparable through $t_3$,
			with degradation only under $t_2$ noise.
		}
		\label{fig:heavytail detection-failure}
	\end{figure}

	For instability monitoring, Figure~\ref{fig:heavytail detection-failure}
	considers Test~3 for the closed-loop dynamics in
	\eqref{nuclear reactor dynamics}, with
	$\overline{\lambda}=0.175$ and $\underline{\lambda}=-0.214$.
	It shows $\log(\alpha+\beta)$ versus $\dttime$ for $N=2$ (left)
	and versus $N$ for $\dttime=4$ (right), with $\eta=3\dttime$.
	The error follows a similar pattern, with little degradation through
	$t_3$ and noticeable deterioration only under $t_2$ noise.
	
	\subsection{Order Misspecification}
	\label{order misspecification}
	
	Higher-order differential equations can be represented as
	higher-dimensional first-order systems by augmenting the state with
	successive derivatives~\cite{boyce2017elementary}. When
	Algorithm~\ref{alg:adaptive-control} is used to stabilize such a system,
	misspecifying its dynamical order means that estimation and feedback
	synthesis are performed using a state representation of incorrect
	dimension. We examine this mismatch using the third-order nonlinear
	oscillator introduced in~\cite{moore1966thermally} to model thermally
	induced oscillatory instability in fluids,
	$\dddot{x}+\ddot{x}+(\mu-R+Rx^2)\dot{x}+\mu x=u$, where $R$ and $\mu$ are model parameters and $u$ is an external forcing
	input. Linearizing around the origin, setting
	$X=[x,\dot{x},\ddot{x}]^\top$, and adding a stochastic disturbance gives
	\begin{equation}
		\label{eq:order misspecification dynamics}
		A_*
		=
		\begin{bmatrix}
			0 & 1 & 0\\
			0 & 0 & 1\\
			-\mu & R-\mu & -1
		\end{bmatrix},
		\qquad
		B_*
		=
		\begin{bmatrix}
			0\\
			0\\
			1
		\end{bmatrix},
		\qquad
		C
		=
		\begin{bmatrix}
			1\\
			0\\
			0
		\end{bmatrix}.
	\end{equation}
	We take $\mu=2$ and $R=15$, yielding
	$\Re\{\lambda_{\max}(A_*)\}=3.0488$ and an instability level comparable
	to the other systems considered. Other parameter choices give similar
	results. We use the same input design as in the preceding stabilization
	experiments.
	
We consider three representations of the same third-order physical
system. Let $Y_t^{[p]}$ denote the state representation of dimension
$p$ supplied to the algorithm. Exact specification retains the complete
derivative state
$Y_t^{[3]}=X_t=[x_t,\dot{x}_t,\ddot{x}_t]^\top$.
Underspecification instead uses
$Y_t^{[2]}=[x_t,\dot{x}_t]^\top$ and omits the highest-order state
$\ddot{x}_t$ needed to represent~\eqref{eq:order misspecification dynamics}
exactly. For overspecification, we introduce
$\dot q_t=x_t-q_t$ and use $Y_t^{[4]}=[X_t^\top,q_t]^\top$ to add a
redundant dynamical coordinate without altering the physical system.
In each case, estimation and feedback synthesis use $Y_t^{[p]}$ while
the resulting control is applied to the true
system~\eqref{eq:order misspecification dynamics}.
	
\begin{figure}[!t]
		\centering
		\setlength{\tabcolsep}{2pt}
		\renewcommand{\arraystretch}{1.05}
		
		\begin{tabular}{c c c}
			
			& $\log\mathbb{P}(\mathcal{E})$ vs.\ $T$ (fixed $N$)
			& $\log\mathbb{P}(\mathcal{E})$ vs.\ $N$ (fixed $T$) \\
			
			&
			\includegraphics[width=0.48\textwidth]{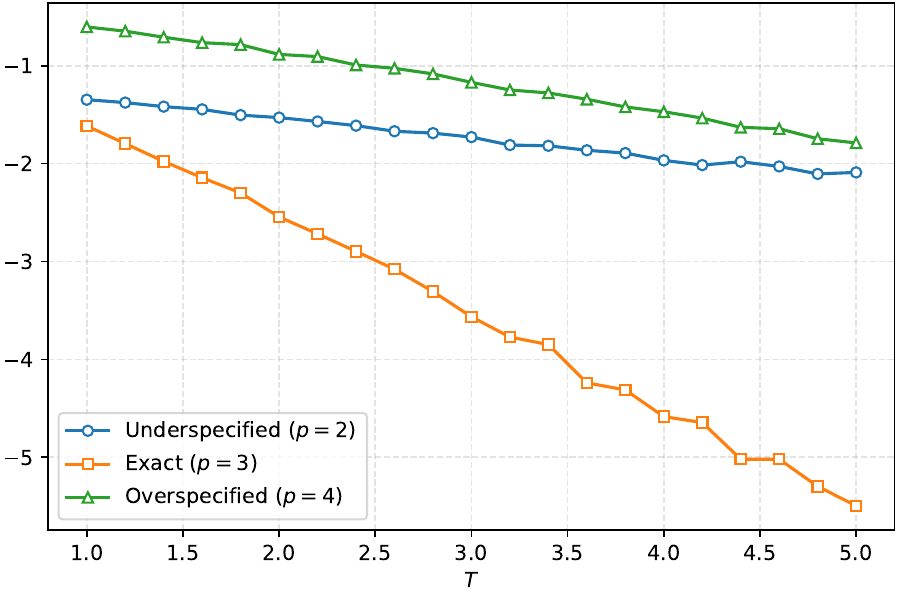}
			&
			\includegraphics[width=0.48\textwidth]{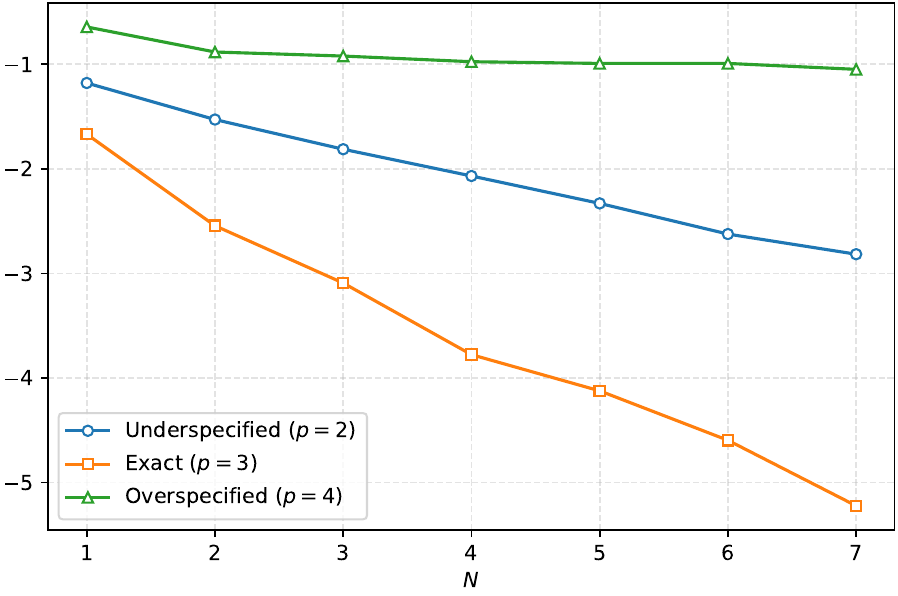}
			
		\end{tabular}
		
		\caption{
			Stabilization failure probability for the system in
			\eqref{eq:order misspecification dynamics} under assumed orders
			$p=2,3,4$, corresponding to under-, exact, and overspecification.
			The decay of $\log\mathbb{P}(\mathcal{E})$ with $T$ for fixed $N=2$
			(left) and $N$ for fixed $T=2$ (right) is fastest under exact
			specification, while both order mismatches degrade stabilization.
		}
		\label{fig:order misspecification}
	\end{figure}

	Figure~\ref{fig:order misspecification} compares stabilization under the
	three orders. Exact specification gives the fastest decay of
	the failure probability, while both under- and overspecification
	deteriorate the decay rate and stabilization performance.
	
	For instability monitoring, we isolate representation mismatch from
	controller synthesis by fixing the true three-dimensional dynamics and
	applying linear feedback gains that yield stable and unstable closed
	loops with $\underline{\lambda}=-0.5$ and
	$\overline{\lambda}=0.6020$, respectively. We then vary only the state
	representation supplied to the monitor, using $Y_t^{[2]}$,
	$Y_t^{[3]}$, or $Y_t^{[4]}$ as defined above. Hence, the underlying
	closed-loop dynamics and their stability labels remain fixed across the
	three specifications.
	
\begin{figure}[!ht]
		\centering
		\setlength{\tabcolsep}{2pt}
		\renewcommand{\arraystretch}{1.05}
		
		\begin{tabular}{c c c}
			
			& $\log(\alpha+\beta)$ vs.\ $\dttime$ (fixed $N$)
			& $\log(\alpha+\beta)$ vs.\ $N$ (fixed $\dttime$) \\
			
			&
			\includegraphics[width=0.48\textwidth]{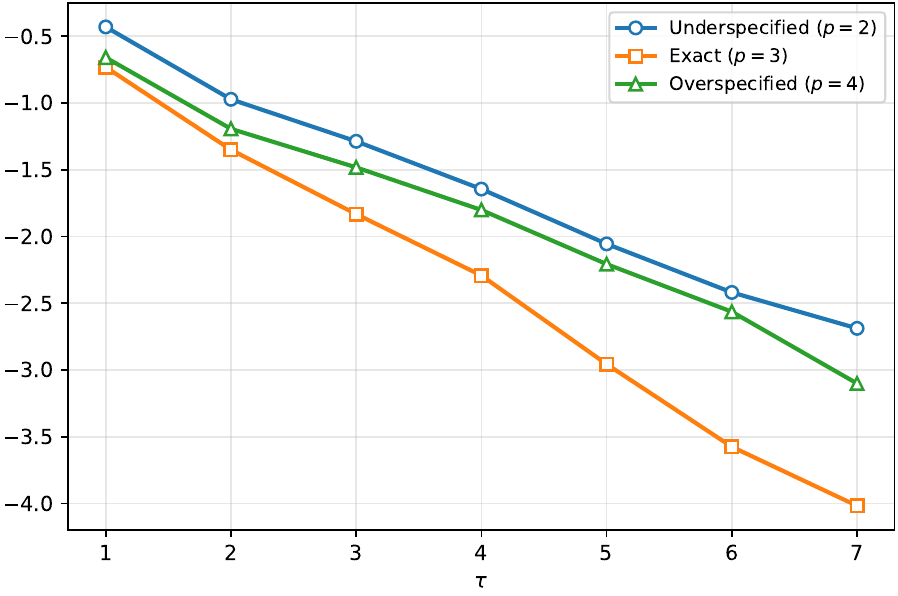}
			&
			\includegraphics[width=0.48\textwidth]{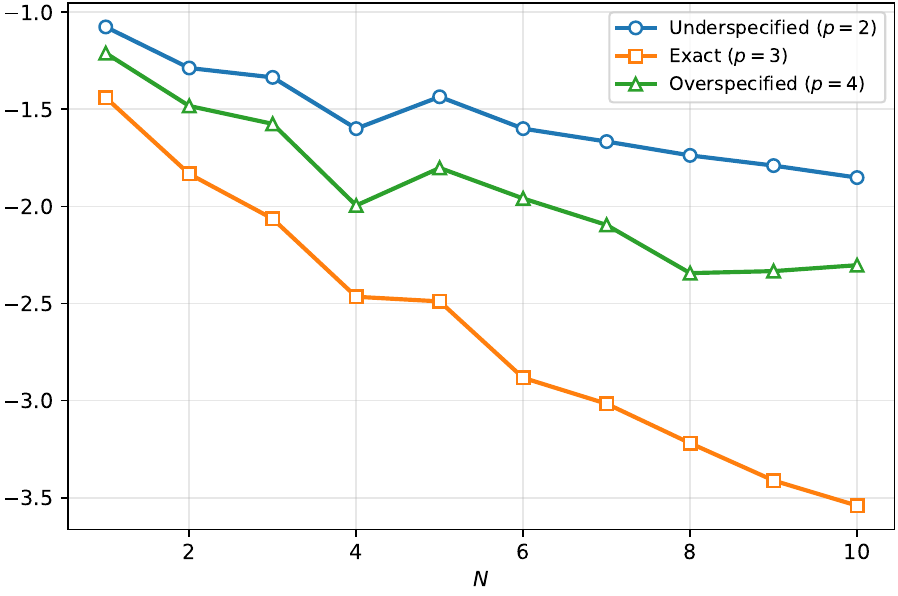}
			
		\end{tabular}
		
		\caption{
			Performance of Test~3~\eqref{final test3} for the
			system in \eqref{eq:order misspecification dynamics} under order
			misspecification, with assumed orders $p=2,3,4$, for
			$\underline{\lambda}=-0.5$, $\overline{\lambda}=0.6020$, and
			$\eta=\sigma^2p\dttime$. The decay of $\log(\alpha+\beta)$ with
			$\dttime$ for fixed $N=2$ (left) and $N$ for fixed $\dttime=2$
			(right) is strongest under exact specification but persists under
			both order mismatches.
		}
		\label{fig:order misspecification instability monitoring}
	\end{figure}

	Figure~\ref{fig:order misspecification instability monitoring} shows
	Test~3 in \eqref{final test3} with $\eta=\sigma^2p\dttime$ for
	representation dimension $p\in\{2,3,4\}$. The monitoring
	error decreases with $\dttime$ and $N$ under all three
	specifications, with exact specification performing best. Under- and
	overspecification reduce performance to some extent but preserve the
	overall error decay.
	
	\subsection{Unobserved State Components}
	\label{unobserved state components}
	
	A related state-representation mismatch occurs when some components of
	the true state are unavailable to the algorithm, even when the full
	system order is known. For
	stabilization, observing only two components of the three-dimensional
	inverted pendulum system in \eqref{eq:inverted-pendulum-matrix} does not
	yield a meaningful range of outcomes, since the resulting controllers
	fail to stabilize the full system for every observed pair. We therefore
	construct a four-dimensional system whose first three coordinates follow
	the inverted pendulum dynamics and whose additional state $x_4$ is
	unobserved. Its dynamics matrix is
	\begin{equation}
		\label{eq:unobserved state dynamics}
		\widetilde{A}
		=
		\begin{bmatrix}
			\dynamicA & \chi_c e_1\\
			\chi_r e_1^\top & \zeta
		\end{bmatrix},
		\qquad\text{where}\qquad
		e_1=[1,0,0]^\top.
	\end{equation}
	The matrices $\widetilde{B}$ and $\widetilde{C}$ are obtained by
	appending a zero row to their original counterparts. The parameter
	$\zeta$ determines the intrinsic stability of $x_4$, while $\chi_c$
	and $\chi_r$ control its coupling with the observed state $x_1$.
	
	Estimation and feedback synthesis use only $x_1,x_2,x_3$, while the
	resulting control is applied to the full four-dimensional system. We
	take $\zeta<0$ and nonzero coupling, giving a stable unobserved
	component that influences the observed dynamics without being directly
	available for estimation or control.
	
\begin{figure}[!t]
		\centering
		\setlength{\tabcolsep}{2pt}
		\renewcommand{\arraystretch}{1.05}
		
		\begin{tabular}{c c c}
			
			& $\log\mathbb{P}(\mathcal{E})$ vs.\ $T$ (fixed $N$)
			& $\log\mathbb{P}(\mathcal{E})$ vs.\ $N$ (fixed $T$) \\
			
			&
			\includegraphics[width=0.48\textwidth]{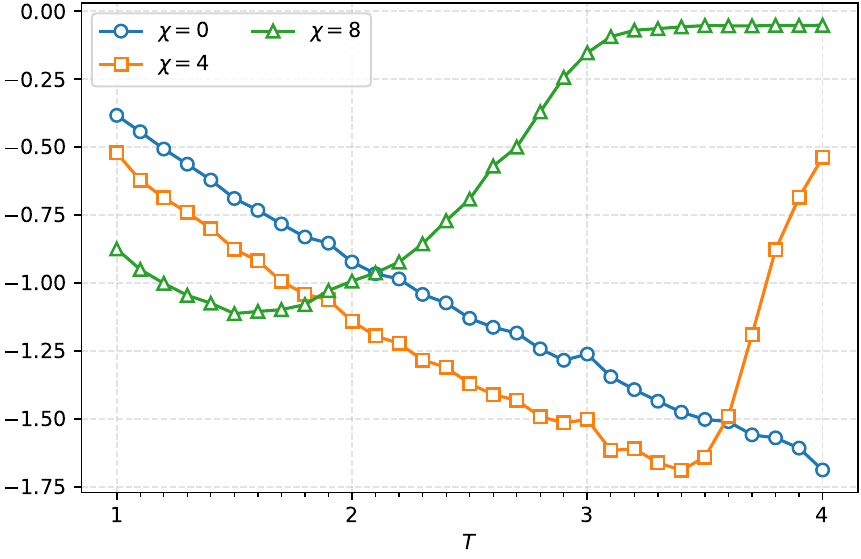}
			&
			\includegraphics[width=0.48\textwidth]{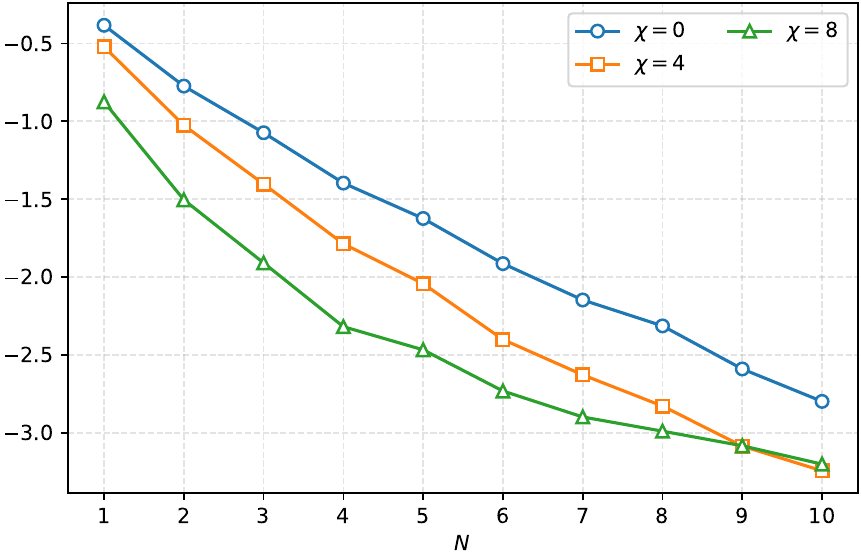}
			
		\end{tabular}
		
		\caption{
			Stabilization failure probability for
			\eqref{eq:unobserved state dynamics} with $\zeta=-1$ and
			$\chi_r=\chi_c=\chi$. The decay of
			$\log\mathbb{P}(\mathcal{E})$ with $T$ for fixed $N=1$ (left) and
			$N$ for fixed $T=1$ (right) deteriorates as $\chi$ increases,
			reflecting the growing influence of the unobserved state.
		}
		\label{fig:log error partial observation}
	\end{figure}

	Figure~\ref{fig:log error partial observation} sets $\zeta=-1$ and
	$\chi_r=\chi_c=\chi$. For $\chi=0$, the stabilization failure
	probability retains its linear decay on the logarithmic scale. As
	$\chi$ increases, the decay slows and eventually reverses, showing
	how stronger coupling to the unobserved component degrades
	stabilization.
	
\begin{figure}[ht]
		\centering
		\setlength{\tabcolsep}{2pt}
		\renewcommand{\arraystretch}{1.05}
		
		\begin{tabular}{c c c}
			&
			$\log(\alpha+\beta)$ vs.\ $\dttime$
			&
			$\log(\alpha+\beta)$ vs.\ $N$
			\\
			
			\rotatebox{90}{} &
			\includegraphics[width=0.48\textwidth]{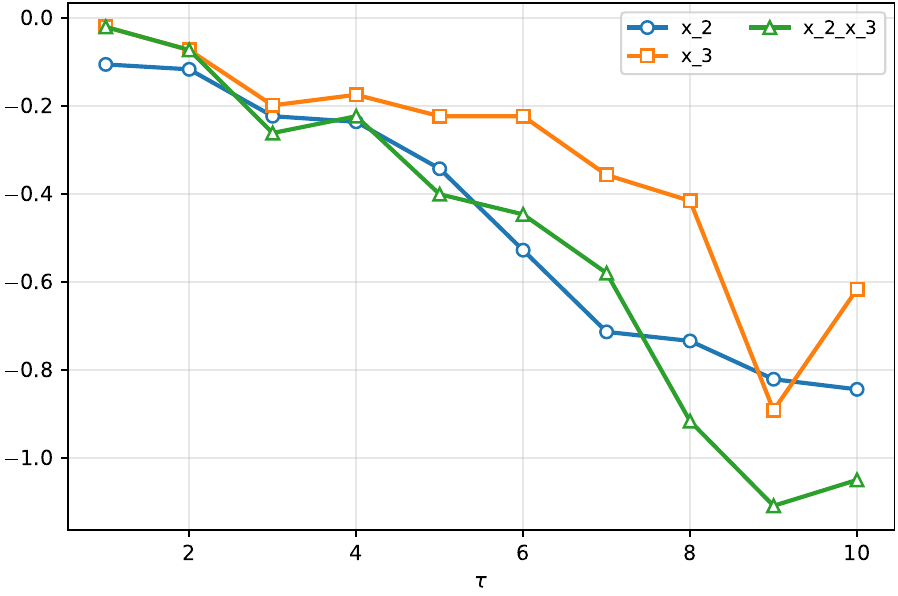}
			&
			\includegraphics[width=0.48\textwidth]{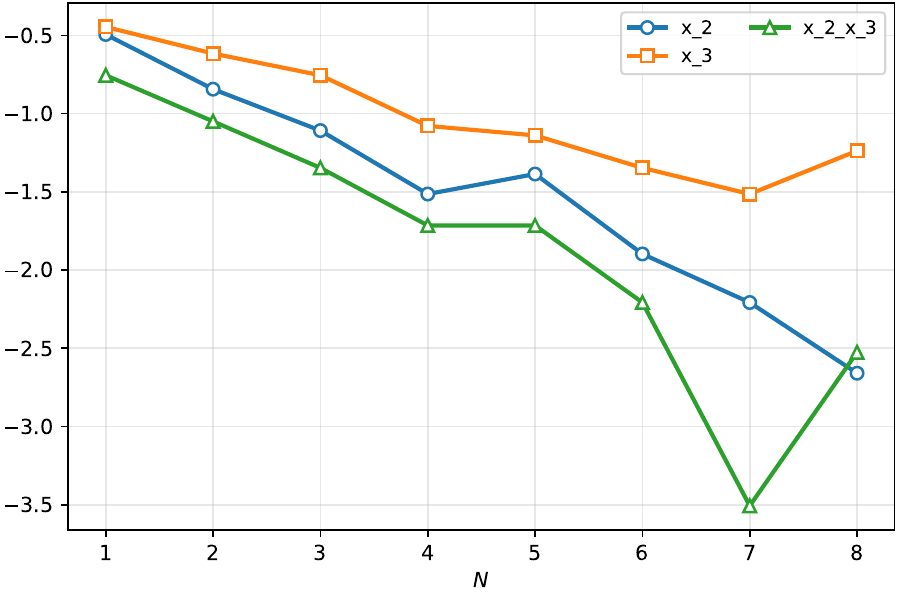}
		\end{tabular}
		
		\caption{
			Performance of Test~3~\eqref{final test3} for the
			dynamics in \eqref{nuclear reactor dynamics} with
			$\overline{\lambda}=0.175$, $\underline{\lambda}=-0.214$, and
			$\eta=\sigma^2p\dttime$ for $p$ observed components. The decay of
			$\log(\alpha+\beta)$ with $\dttime$ for fixed $N=2$ (left) and $N$
			for fixed $\dttime=8$ (right) persists when observing $(x_2,x_3)$,
			$x_2$, or $x_3$ and deteriorates most when only $x_3$ is observed.
		}
		\label{fig:partial obs detection-failure}
	\end{figure}

	For instability monitoring, we apply Test~3 to the
	dynamics in \eqref{nuclear reactor dynamics} with
	$\overline{\lambda}=0.175$ and $\underline{\lambda}=-0.214$ when
	observing $(x_2,x_3)$, $x_2$, or $x_3$. The threshold is
	$\eta=\sigma^2p\dttime$ for $p$ observed components.
	Figure~\ref{fig:partial obs detection-failure} shows that the monitoring
	error decreases with both $\dttime$ and $N$ in all three cases and
	degrades most when only $x_3$ is observed.
	
	\subsection{Structural Breaks}
	\label{structural breaks}
	
	We finally examine the reliability of stabilization and instability
	monitoring when the dynamics change abruptly during observation.
	Structural breaks are challenging for stabilization because the
	parameter update pools data collected before and after the change.
	Pre-break observations no longer represent the post-break system, so
	their inclusion can bias estimation toward the pre-break dynamics and
	impede recovery, depending on the timing and nature of the break.
	
\begin{figure}[t]
		\centering
		\setlength{\tabcolsep}{2pt}
		\renewcommand{\arraystretch}{1.05}
		
		\begin{tabular}{c c c}
			&
			Break 1, $\log\mathbb{P}(\mathcal{E})$ vs.\ break time
			&
			Break 2, $\log\mathbb{P}(\mathcal{E})$ vs.\ break time
			\\
			
			\rotatebox{90}{} &
			\includegraphics[width=0.48\textwidth]{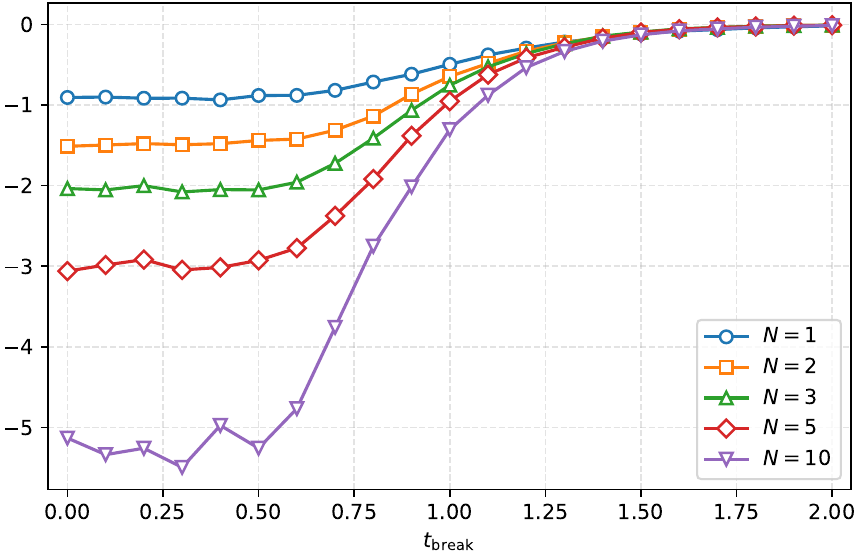}
			&
			\includegraphics[width=0.48\textwidth]{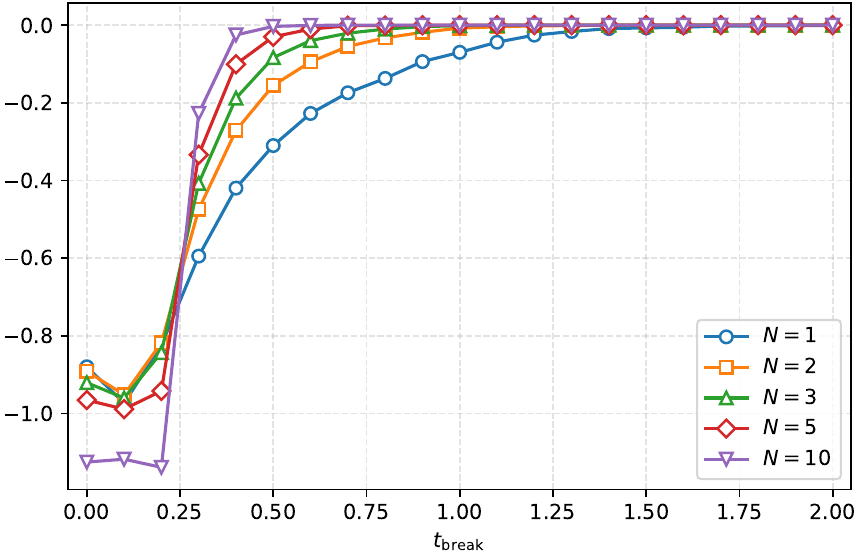}
		\end{tabular}
		
		\caption{
			Stabilization failure probability for the inverted pendulum
			system in \eqref{eq:inverted-pendulum-matrix} versus break time
			with $T=4$ and several values of $N$. Break~1 (left) changes
			$[\dynamicA]_{12}$ from $4.66$ to $0$, while Break~2 (right)
			changes $[\dynamicA]_{13}$ from $3.5$ to $0$. Recovery
			deteriorates for later breaks and depends on the
			nature of the change.
		}
		\label{fig:structural break stabilization-failure}
	\end{figure}

	Figure~\ref{fig:structural break stabilization-failure} considers two
	breaks in the inverted pendulum system in \eqref{eq:inverted-pendulum-matrix}.
	Break~1 changes $[\dynamicA]_{12}$ from $4.66$ to $0$ and yields
	$\Re\{\lambda_{\max}(\dynamicA)\}=2.5698$. Break~2 changes
	$[\dynamicA]_{13}$ from $3.5$ to $0$ and yields
	$\Re\{\lambda_{\max}(\dynamicA)\}=3.5624$. With $T=4$, recovery from
	Break~1 is reliable when the change occurs within roughly the first
	$0.5$ seconds but deteriorates for later breaks. Break~2 is considerably
	more damaging, demonstrating the strong dependence on the nature of the
	break.
	
\begin{figure}[!t]
		\centering
		\setlength{\tabcolsep}{2pt}
		\renewcommand{\arraystretch}{1.05}
		
		\begin{tabular}{c c c}
			&
			Stable-to-unstable: $\log \beta$ vs.\ break time
			&
			Unstable-to-stable: $\log \alpha$ vs.\ break time
			\\
			
			\rotatebox{90}{} &
			\includegraphics[width=0.48\textwidth]{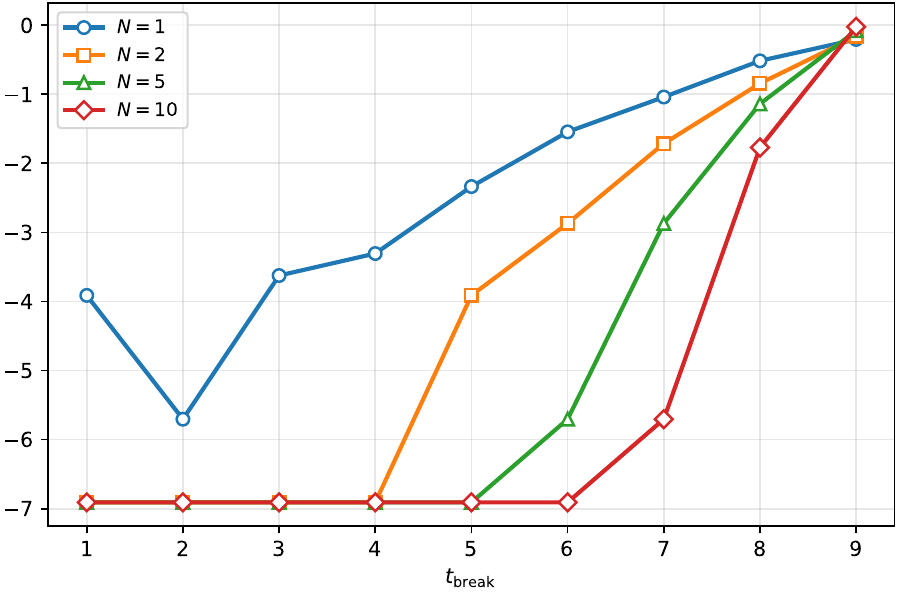}
			&
			\includegraphics[width=0.48\textwidth]{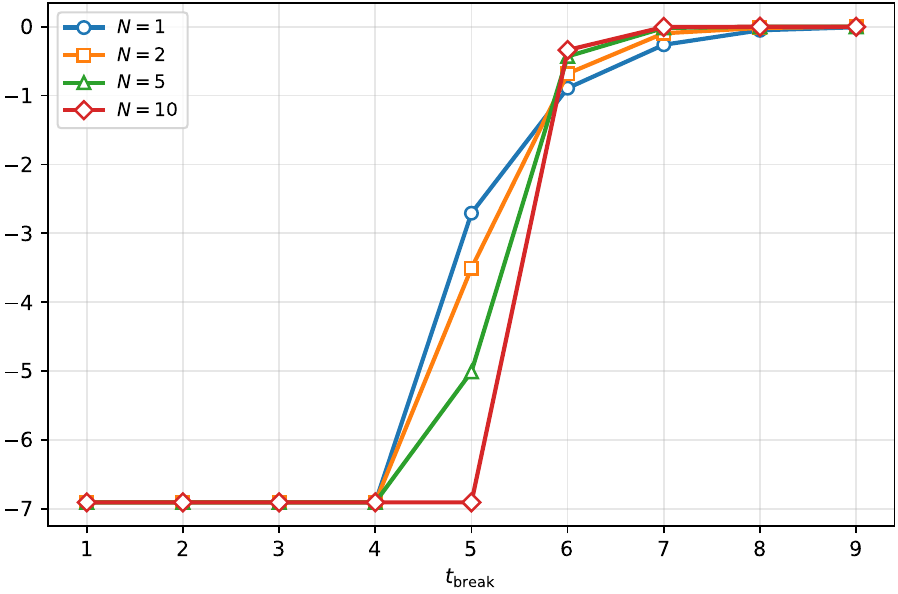}
		\end{tabular}
		
		\caption{
			Performance of Test~3~\eqref{final test3} for the
			dynamics in \eqref{nuclear reactor dynamics} under structural breaks
			with $\dttime=10$ and $\eta=3\dttime$. The stable-to-unstable
			break (left) shows $\log\beta$, while the unstable-to-stable break
			(right) shows $\log\alpha$. Monitoring remains reliable for break
			times before roughly $5$ in both cases.
		}
		\label{fig:structural break detection-failure}
	\end{figure}

	For instability monitoring, we focus on breaks that cross the stability
	boundary. Figure~\ref{fig:structural break detection-failure} considers
	Test~3 for the closed-loop dynamics in \eqref{nuclear reactor dynamics}
	under stable-to-unstable and unstable-to-stable breaks with
	$\dttime=10$ and $\eta=3\dttime$. The post-break dynamics determine
	the true label, making $\beta$ the relevant error in the former case
	and $\alpha$ in the latter. In both cases, monitoring remains reliable
	for break times before roughly $5$. Values near $-7$ correspond to zero
	empirical error, with a small numerical offset used only to evaluate
	the logarithm.
	
\section{Concluding Remarks}
\label{sec:conclusion}

This paper establishes finite-time guarantees for stabilization and
instability monitoring, together with adaptive-regulation regret bounds,
without an initial stabilizing policy and for any number of
trajectories. The bounds expose the effects of the available data and the
model and design parameters. The experiments in
Section~\ref{sec:reliability} motivate extending this theory beyond the
standard setting.

One direction concerns incomplete or high-dimensional state information.
Sparsity, weak coupling, or approximate decoupling may enable reliable
learning and control without observing every component. Discrete-time
results obtain favorable sample complexity under such
structure~\cite{fattahi2021learning}. The order-misspecification and unobserved-state
experiments motivate corresponding continuous-time extensions.

A second direction concerns changing or related dynamics. Joint learning
could transfer information across systems with shared
structure~\cite{modi2024joint}, while time-varying methods could address slowly
drifting or infrequently changing dynamics~\cite{yu2023online} and abrupt
structural changes~\cite{luo2022dynamic}. Our experiments illustrate the
difficulty created when past data cease to represent the current system.

Finally, the heavy-tailed experiments motivate analysis beyond bounded
or light-tailed disturbances. Finite-time guarantees exist for discrete-time
adaptive control under heavy-tailed
noise~\cite{faradonbeh2020optimism,faradonbeh2017finite}. Continuous-time
analogues require suitable concentration and martingale tools.

\phantomsection        % gives hyperref a proper anchor for this page

\setcounter{tocdepth}{2}
\pagebreak
\tableofcontents

\FloatBarrier

\appendix

	\section{Stabilization Guarantees}
	\label{app:stabilization}
	
	\subsection*{Notation}
	\label{app:stabilization-notation}

	For a vector $v\in\mathbb{R}^k$, $\tnorm{v}$ denotes the Euclidean
	norm and $\tnorm{v}_p$ the usual $\ell_p$ norm. For a matrix $M$, $\tnorm{M}$ denotes the operator
	norm, $\tnorm{M}_F$ the Frobenius norm, and $\tnorm{M}_\infty$ the
	maximum absolute row-sum norm. For a matrix $P$, $P^*$ denotes its
	conjugate transpose. More generally,
	$\tnorm{M}_{p\to q}=\sup_{\tnorm{x}_p=1}\tnorm{Mx}_q$.
	Unless a subscript indicates otherwise, $\tnorm{\cdot}$ denotes the
	Euclidean norm for vectors and the operator norm for matrices. For a
	Hilbert space $\mathcal H$, $\langle\cdot,\cdot\rangle_{\mathcal H}$
	and $\tnorm{\cdot}_{\mathcal H}$ denote its inner product and norm.
	For an operator $\mathcal K$ on a Hilbert space,
	$\tnorm{\mathcal K}_{\mathrm{HS}}$ denotes its Hilbert--Schmidt norm
	and $\operatorname{tr}(\mathcal K)$ its trace. Moreover, $|\cdot|$ denotes either absolute value or the
	cardinality of a finite set, as clear from context. For a continuous
	local martingale $M$, $\langle M\rangle_t$ denotes its quadratic
	variation. We write $a\wedge b=\min(a,b)$ and
	$a\vee b=\max(a,b)$.

	\subsection{Identification Analysis}
	\label{app:identification-analysis}
	
	In the following, we establish three lemmas on self-normalization and upper and lower
	high-probability bounds for the sample covariance matrix. We then state
	the identification lemma, which characterizes belief-distribution
	concentration, and finally prove the stabilization theorem,
	Theorem~\ref{theorem for stabilization}.

	\subsubsection{Self-Normalization}
	\label{app:self-normalization}

	\begin{lemma}[Maximal exponential inequality]
		\label{maximal exponential inequality}
		Let $\{M_t\}_{t\geq0}$ be a real-valued continuous local martingale with
		$M_0=0$. If, for some $t_0,\nu>0$,
		\begin{equation*}
			\left\langle M\right\rangle_t
			\leq
			\nu^2,
			\qquad\text{for all}\qquad
			0\leq t\leq t_0,
		\end{equation*}
		almost surely, then, for every $x>0$,
		\begin{equation}
			\label{two sided maximal exponential inequality}
			\mathbb{P}
			\left(
			\sup_{0\leq t\leq t_0}
			|M_t|
			\geq x
			\right)
			\leq
			2\exp
			\left\{
			-\frac{x^2}{2\nu^2}
			\right\}.
		\end{equation}
	\end{lemma}
	
	\begin{proof}
		Fix $\theta>0$. Since $M_t$ is a continuous local
		martingale, the process
		\begin{equation*}
			\mathcal{M}_t(\theta)
			=
			\exp
			\left\{
			\theta M_t
			-
			\frac{\theta^2}{2}
			\left\langle M\right\rangle_t
			\right\}
		\end{equation*}
		is a nonnegative local martingale and hence a supermartingale.
		
		Define the stopping time
		\begin{equation*}
			\tau
			=
			\inf
			\left\{
			t\in[0,t_0]:
			M_t\geq x
			\right\}
			\wedge t_0.
		\end{equation*}
		On the event
		\begin{equation*}
			\left\{
			\sup_{0\leq t\leq t_0}M_t\geq x
			\right\},
		\end{equation*}
		continuity of $M_t$ implies that $M_\tau=x$, while $\left\langle M\right\rangle_\tau
		\leq
		\nu^2.$
		Therefore,
		\begin{align*}
			1
			&\geq
			\mathbb{E}
			\left[
			\mathcal{M}_\tau(\theta)
			\right] \notag\\
			&\geq
			\mathbb{E}
			\left[
			\mathcal{M}_\tau(\theta)
			\mathbbm{1}
			\left\{
			\sup_{0\leq t\leq t_0}M_t\geq x
			\right\}
			\right] \notag\\
			&\geq
			\exp
			\left\{
			\theta x
			-
			\frac{\theta^2\nu^2}{2}
			\right\}
			\mathbb{P}
			\left(
			\sup_{0\leq t\leq t_0}M_t\geq x
			\right).
\end{align*}
		Hence,
		\begin{equation*}
			\mathbb{P}
			\left(
			\sup_{0\leq t\leq t_0}M_t\geq x
			\right)
			\leq
			\exp
			\left\{
			-\theta x
			+
			\frac{\theta^2\nu^2}{2}
			\right\}.
		\end{equation*}
		Choosing
		\[
		\theta
		=
		\frac{x}{\nu^2}
		\]
		gives
		\begin{equation}
			\label{one sided maximal exponential inequality}
			\mathbb{P}
			\left(
			\sup_{0\leq t\leq t_0}M_t\geq x
			\right)
			\leq
			\exp
			\left\{
			-\frac{x^2}{2\nu^2}
			\right\}.
		\end{equation}
		Applying \eqref{one sided maximal exponential inequality} to
		$-M_t$ and using the union bound yields
		\eqref{two sided maximal exponential inequality}.
	\end{proof}

	Let $\{\xi_t\}_{t\geq0}$ be an
	$\mathbb{R}^d$-valued predictable process satisfying
	\[
	\int_0^t
	\tnorm{\xi_s}^2\,ds
	<
	\infty
	\]
	almost surely for every $t\geq0$. Fix a positive definite matrix
	$V$, and define
	\begin{equation}
		\label{definition of Vt and St}
		V_t
		=
		\int_0^t
		\xi_s\xi_s^\top\,ds,
		\qquad
		S_t
		=
		\int_0^t
		\xi_s\,d\WeinerPP_s^\top,
		\qquad\text{and}\qquad
		\bar V_t
		=
		V_t+V.
	\end{equation}
	We first establish two auxiliary results.
	\begin{lemma}
		\label{self-normalization prop1}
		Let $w\in\mathcal{S}^{\dimnoise-1}$ and $\theta\in
		\mathbb{R}^{d}.$
		For $t\geq0$, define
		\begin{equation*}
			M_t^\theta
			=
			\exp
			\left\{
			\int_0^t
			\theta^\top\xi_s
			\,d\WeinerPP_s^\top w
			-
			\frac{1}{2}
			\int_0^t
			\theta^\top
			\xi_s\xi_s^\top
			\theta\,ds
			\right\}.
		\end{equation*}
		Then $\{M_t^\theta\}_{t\geq0}$ is a nonnegative local
		martingale and hence a supermartingale. In particular, for
		every stopping time $\tau$,
		\begin{equation*}
			\mathbb{E}
			\left[
			M_\tau^\theta
			\right]
			\leq
			1.
		\end{equation*}
	\end{lemma}
	\begin{proof}
		Define the scalar continuous local martingale
		\begin{equation*}
			L_t^\theta
			=
			\int_0^t
			\theta^\top\xi_s
			\,d\WeinerPP_s^\top w.
		\end{equation*}
		Since $\tnorm{w}=1$, its quadratic variation is
		\begin{align*}
			\left\langle L^\theta\right\rangle_t
			&=
			\int_0^t
			(\theta^\top\xi_s)^2
			\tnorm{w}^2\,ds
			\notag\\
			&=
			\int_0^t
			(\theta^\top\xi_s)^2\,ds
			\notag\\
			&=
			\int_0^t
			\theta^\top
			\xi_s\xi_s^\top
			\theta\,ds,
\end{align*}
		
		Applying Itô's formula to
		\[
		M_t^\theta
		=
		\exp
		\left\{
		L_t^\theta
		-
		\frac12
		\langle L^\theta\rangle_t
		\right\},
		\]
		yields
		\[
		dM_t^\theta
		=
		M_t^\theta\,dL_t^\theta,
		\qquad\text{with}\qquad
		M_0^\theta=1.
		\]
		Therefore,
		\[
		M_t^\theta
		=
		1+
		\int_0^t
		M_s^\theta\,dL_s^\theta,
		\]
		which is an Itô integral. Hence $\{M_t^\theta\}_{t\geq0}$ is a
		nonnegative continuous local martingale and thus a supermartingale.
		For a stopping time $\tau$, the stopped process
		\[
		M_{t\wedge\tau}^\theta
		\]
		is also a nonnegative supermartingale. Thus,
		\[
		\mathbb{E}
		\left[
		M_{t\wedge\tau}^\theta
		\right]
		\leq
		M_0^\theta
		=
		1.
		\]
		Letting $t\rightarrow\infty$ and applying Fatou's lemma gives
		\[
		\mathbb{E}
		\left[
		M_\tau^\theta
		\right]
		\leq
		\liminf_{t\rightarrow\infty}
		\mathbb{E}
		\left[
		M_{t\wedge\tau}^\theta
		\right]
		\leq
		1.
		\]
	\end{proof}
\begin{lemma}
	\label{self-normalization prop2}
	Let $w\in\mathcal{S}^{\dimnoise-1}$
	and $\tau$ be a stopping time with respect to
	$\{\mathcal{F}_t\}_{t\geq0}$. Let $V$ be an arbitrary positive
	definite $d\times d$ matrix and define
	\[
	\bar V_t
	=
	V_t+V.
	\]
	Then, for every $\delta\in(0,1)$, with probability at least
	$1-\delta$,
	\begin{equation}
		\label{fixed direction self normalization}
		\tnorm{S_\tau w}_{\bar V_\tau^{-1}}^2
		\leq
		2\log
		\left(
		\frac{
			\det(\bar V_\tau)^{1/2}
		}{
			\delta\det(V)^{1/2}
		}
		\right).
	\end{equation}
\end{lemma}

	\begin{proof}
		Let $\Theta
		\sim
		\mathbb{N}
		\left(
		0,
		V^{-1}
		\right)$
		be independent of the filtration, and denote its density by
		$f$. Define the mixture
		\[
		M_t
		=
		\int_{\mathbb{R}^{d}}
		M_t^\theta f(\theta)\,d\theta.
		\]
		By Tonelli's theorem and
		Lemma~\ref{self-normalization prop1},
		\begin{equation}
			\label{mixture expectation bound}
			\mathbb{E}[M_\tau]
			=
			\int_{\mathbb{R}^{d}}
			\mathbb{E}
			\left[
			M_\tau^\theta
			\right]
			f(\theta)\,d\theta
			\leq
			1.
		\end{equation}
		Using the density of $\Theta$ and the definitions of $S_t$ and
		$V_t$, we obtain
		\[
		M_t
		=
		\frac{\det(V)^{1/2}}
		{(2\pi)^{d/2}}
		\int_{\mathbb{R}^{d}}
		\exp
		\left\{
		\theta^\top S_tw
		-
		\frac{1}{2}
		\theta^\top\bar V_t\theta
		\right\}
		d\theta.
		\]
		Completing the square gives
		\begin{align*}
			\theta^\top S_tw
			-
			\frac{1}{2}\theta^\top\bar V_t\theta
			={}&
			-\frac{1}{2}
			\left(
			\theta-\bar V_t^{-1}S_tw
			\right)^\top
			\bar V_t
			\left(
			\theta-\bar V_t^{-1}S_tw
			\right)\\
			&+
			\frac{1}{2}
			w^\top S_t^\top
			\bar V_t^{-1}
			S_tw.
		\end{align*}
		Evaluating the resulting Gaussian integral yields
		\begin{equation*}
			M_t
			=
			\left(
			\frac{\det(V)}
			{\det(\bar V_t)}
			\right)^{1/2}
			\exp
			\left\{
			\frac{1}{2}
			w^\top S_t^\top
			\bar V_t^{-1}
			S_tw
			\right\}.
		\end{equation*}
		Therefore, by the explicit expression for the mixture process,
		\[
		M_\tau
		=
		\left(
		\frac{\det(V)}
		{\det(\bar V_\tau)}
		\right)^{1/2}
		\exp
		\left\{
		\frac{1}{2}
		\tnorm{S_\tau w}_{\bar V_\tau^{-1}}^2
		\right\}.
		\]
		Consequently,
		\[
		\left\{
		\tnorm{S_\tau w}_{\bar V_\tau^{-1}}^2
		\geq
		2\log
		\left(
		\frac{
			\det(\bar V_\tau)^{1/2}
		}{
			\delta\det(V)^{1/2}
		}
		\right)
		\right\}
		=
		\left\{
		M_\tau\geq\frac{1}{\delta}
		\right\}.
		\]
		By Markov's inequality and
		\eqref{mixture expectation bound},
		\[
		\mathbb{P}
		\left(
		M_\tau\geq\frac{1}{\delta}
		\right)
		\leq
		\delta\mathbb{E}[M_\tau]
		\leq
		\delta.
		\]
		This proves \eqref{fixed direction self normalization}.
	\end{proof}
	
	The following lemma gives a uniform bound for the normalized
	martingale $S_t$. 
	\begin{lemma}
		\label{self normalization lemma}
		Let $S_t$ and $V_t$ be defined in
		\eqref{definition of Vt and St}. Let $V$ be an arbitrary
		positive definite $d\times d$ matrix and define $\bar V_t
		=
		V_t+V.$
		Then, for every $\delta\in(0,1)$, with probability at least
		$1-\delta$,
		\begin{equation}
			\label{self normal equation}
			\tnorm{\bar V_t^{-1/2}S_t}^2
			\leq
			8\log
			\left(
			\frac{
				5^{\dimnoise}
				\det(\bar V_t)^{1/2}
			}{
				\delta\det(V)^{1/2}
			}
			\right)
			\qquad
			\text{for all}\qquad t\geq0.
		\end{equation}
	\end{lemma}

	\begin{proof}
		Let $\mathcal{N}_{1/2}$ be a $1/2$-net of the unit sphere
		$\mathcal{S}^{\dimnoise-1}$ satisfying $\left|
		\mathcal{N}_{1/2}
		\right|
		\leq
		5^{\dimnoise},$
		whose existence follows from
		Lemma~\ref{no. of points in epsilon net}. Fix
		$w\in\mathcal{N}_{1/2}$ and define
		\begin{equation*}
			h_t(\delta)
			=
			2\log
			\left(
			\frac{
				5^{\dimnoise}
				\det(\bar V_t)^{1/2}
			}{
				\delta\det(V)^{1/2}
			}
			\right).
		\end{equation*}
		Consider the first-passage time
		\begin{equation*}
			\tau_w
			=
			\inf
			\left\{
			t\geq0:
			w^\top
			S_t^\top\bar V_t^{-1}S_tw
			\geq
			h_t(\delta)
			\right\}.
		\end{equation*}
		This is the hitting time of a closed set by a continuous
		adapted process, hence a stopping time. Because the process is
		continuous, on $\{\tau_w<\infty\}$ we have
		\[
		w^\top S_{\tau_w}^\top
		\bar V_{\tau_w}^{-1}S_{\tau_w}w
		=
		h_{\tau_w}(\delta).
		\]
		Applying Lemma~\ref{self-normalization prop2}
		at the stopping time $\tau_w$ with confidence level $\frac{\delta}{5^{\dimnoise}}$
		yields
		\begin{equation*}
			\mathbb{P}
			\left(
			w^\top S_t^\top\bar V_t^{-1}S_tw
			\geq
			h_t(\delta)
			\text{ for some }t\geq0
			\right)
			=
			\mathbb{P}(\tau_w<\infty)
			\leq
			\frac{\delta}{5^{\dimnoise}}.
		\end{equation*}
		
		For any matrix $A\in
		\mathbb{R}^{d\times\dimnoise},$
		the $1/2$-net approximation in
		Lemma~\ref{vershynin} gives
		\[
		\tnorm{A}
		\leq
		2
		\max_{w\in\mathcal{N}_{1/2}}
		\tnorm{Aw}.
		\]
		Applying this inequality to $A
		=
		\bar V_t^{-1/2}S_t$
		yields
		\[
		\tnorm{\bar V_t^{-1/2}S_t}^2
		\leq
		4
		\max_{w\in\mathcal{N}_{1/2}}
		w^\top
		S_t^\top\bar V_t^{-1}S_tw.
		\]
		Consequently,
		\begin{align*}
			&\mathbb{P}
			\left(
			\tnorm{\bar V_t^{-1/2}S_t}^2
			\geq
			8\log
			\left(
			\frac{
				5^{\dimnoise}
				\det(\bar V_t)^{1/2}
			}{
				\delta\det(V)^{1/2}
			}
			\right)
			\text{ for some }t\geq0
			\right)\\
			&\quad\leq
			\sum_{w\in\mathcal{N}_{1/2}}
			\mathbb{P}
			\left(
			w^\top S_t^\top\bar V_t^{-1}S_tw
			\geq
			h_t(\delta)
			\text{ for some }t\geq0
			\right)\\
			&\quad\leq
			\left|
			\mathcal{N}_{1/2}
			\right|
			\frac{\delta}{5^{\dimnoise}}
			\leq
			\delta.
		\end{align*}
		This proves \eqref{self normal equation}.
	\end{proof}

	\subsubsection{Upper Bound on the Sample Covariance}
	\label{app:covariance-upper-bound}

In this subsection, we derive high-probability upper bounds for the state
and state--input sample covariance matrices. We begin with the state
sample covariance matrix
\[
V_T = \int_{0}^{T} \state_t \state_t^\top \, dt,
\]
where $\state_t$ denotes the state process associated with the system
\eqref{the fundamental sde}, and then extend the result to the
state--input covariance matrix. The analysis is carried out for a single
continuous trajectory. The key
idea is to obtain uniform bounds on the magnitude of the state process,
which in turn yield the desired covariance bounds.

\begin{lemma}
	\label{eigmaxlemma}
	Suppose that the initial state satisfies $\tnorm{\state_0}_{\infty}
	\leq
	\initialstatebound,$
	and that $C_t$ is deterministic and uniformly bounded according to
	\[
	\sup_{t\geq 0}
	\tnorm{C_t}
	\leq
	c.
	\]
	Consider the piecewise-constant random control input
	\begin{equation}
		\label{piecewise control}
		\actionU_t
		=
		\sum_{j=1}^{\numberofpieces}
		\normalinput_j
		\mathbbm{1}
		\left\{
		t\in
		\left[
		(j-1)\lengthofdiscrete,
		j\lengthofdiscrete
		\right)
		\right\},
	\end{equation}
	where $	\idtime
	=
	\numberofpieces\lengthofdiscrete,$ and $	\normalinput_j
	\overset{\mathrm{i.i.d.}}{\sim}
	\mathbb{N}
	\left(
	0,
	\sigma^2\mathbb{I}_{\dimaction}
	\right).$
	Let
	\[
	V_{\idtime}
	=
	\int_0^{\idtime}
	\state_t\state_t^\top\,dt.
	\]
	For every $\delta\in(0,1)$, with probability at least
	$1-\delta$,
	\begin{equation}
		\label{general eigmax bound}
		\lambda_{\max}(V_{\idtime})
		\leq
		\idtime
		\left[
		K_{\lengthofdiscrete}
		b_{\state}(\idtime,\delta)
		+
		B_{\lengthofdiscrete}
		b_{\actionU}(\idtime,\delta)
		+
		b_{\WeinerPP}(\idtime,\delta)
		\right]^2,
	\end{equation}
	where
	\begin{align}
		K_{\lengthofdiscrete}
		&=
		\sup_{0\leq s\leq\lengthofdiscrete}
		\tnorm{e^{\dynamicA s}},
		\label{definition local semigroup bound}\\
		B_{\lengthofdiscrete}
		&=
		\sup_{0\leq u\leq\lengthofdiscrete}
		\tnorm{
			\int_0^u
			e^{\dynamicA(u-s)}
			\controlB\,ds
		},
		\nonumber\\
		b_{\actionU}(\idtime,\delta)
		&=
		2\sigma
		\sqrt{
			2\log
			\left(
			\frac{
				4\numberofpieces 5^{\dimaction}
			}{
				\delta
			}
			\right)
		},
		\label{definition input innovation bound}\\
		b_{\WeinerPP}(\idtime,\delta)
		&=
		2K_{\lengthofdiscrete}
		\nu_{\lengthofdiscrete}
		\sqrt{
			2\log
			\left(
			\frac{
				4\numberofpieces 5^{\dimstate}
			}{
				\delta
			}
			\right)
		},
		\nonumber\\
		\nu_{\lengthofdiscrete}^2
		&=
		c^2
		\int_0^{\lengthofdiscrete}
		\tnorm{e^{-\dynamicA s}}^2\,ds,
		\nonumber
	\end{align}
	and
	\begin{equation}
		\label{definition state grid bound}
		b_{\state}(\idtime,\delta)
		=
		R_{\dynamicA}
		\left[
		\Phi_0(\idtime)\initialstatebound
		+
		\Phi_1(\idtime,\lengthofdiscrete)
		\left(
		B_{\lengthofdiscrete}
		b_{\actionU}(\idtime,\delta)
		+
		b_{\WeinerPP}(\idtime,\delta)
		\right)
		\right],
	\end{equation}
	with
	\begin{align}
		R_{\dynamicA}
		&=
		e
		\tnorm{P}
		\tnorm{P^{-1}},
		\label{definition R A}\\
		\Phi_0(\idtime)
		&=
		\sup_{0\leq t\leq\idtime}
		\left(
		1+t^{l_{\dynamicA}-1}
		\right)
		e^{\lambda_{\dynamicA}t},
		\nonumber\\
		\Phi_1(\idtime,\lengthofdiscrete)
		&=
		\max_{1\leq j\leq\numberofpieces}
		\sum_{k=1}^{j}
		\left(
		1+
		\left(
		(j-k)\lengthofdiscrete
		\right)^{l_{\dynamicA}-1}
		\right)
		e^{
			\lambda_{\dynamicA}
			(j-k)\lengthofdiscrete
		}.
		\label{definition Phi one}
	\end{align}
	Here, $\dynamicA=PJP^{-1}$ is the canonical Jordan decomposition,
	$l_{\dynamicA}$ is the largest Jordan-block size of $\dynamicA$, and
	$\lambda_{\dynamicA}=\Re\{\lambda_{\max}(\dynamicA)\}$.
\end{lemma}

	\begin{proof}
		Write the Jordan decomposition
		$\dynamicA=PJP^{-1}$, where $J$ is block diagonal
		\[
		J =
		\begin{bmatrix}
			J_{1} &\cdots & 0\\
			\vdots& \ddots & \vdots\\
			0&\cdots & J_{k}
		\end{bmatrix},
		\qquad\text{with}\qquad
		J_i =
		\begin{bmatrix}
			\lambda_i & 1 & 0 &\cdots & 0\\
			0 & \lambda_i & 1&\cdots & 0\\
			\vdots & \vdots & \vdots&\ddots & \vdots \\
			0 & 0 & 0&\cdots & \lambda_i
		\end{bmatrix},
		\]
		and each Jordan block $J_i$ has $\lambda_i$ on the main
		diagonal, ones on the first superdiagonal, and zeros elsewhere.
		Moreover, $e^{Jt}$ is composed of blocks of the form
		\[
		e^{J_i t}
		=
		e^{\lambda_i t}
		\begin{bmatrix}
			1 & t & \frac{t^2}{2!} &\cdots & \frac{t^{l_i-1}}{(l_i-1)!}\\
			0 & 1 & t&\cdots & \frac{t^{l_i-2}}{(l_i-2)!}\\
			\vdots & \vdots & \vdots&\ddots & \vdots \\
			0 & 0 & 0&\cdots & 1
		\end{bmatrix}.
		\]
		Therefore,
		\[
		\tnorm{e^{Jt}}
		\leq
		e^{\lambda_{\dynamicA}t}
		\left(
		1+\dots+\frac{t^{l_{\dynamicA}-1}}{(l_{\dynamicA}-1)!}
		\right)
		\leq
		e
		\left(
		1+t^{l_{\dynamicA}-1}
		\right)
		e^{\lambda_{\dynamicA}t},
		\]
		where the last inequality follows from
		\[
		1+\frac{1}{2}+\dots+\frac{1}{(l_{\dynamicA}-1)!}
		\leq e.
		\]
		Thus,
		\begin{equation}
			\label{semigroup Jordan bound}
			\tnorm{e^{\dynamicA t}}
			\leq
			R_{\dynamicA}
			\left(
			1+t^{l_{\dynamicA}-1}
			\right)
			e^{\lambda_{\dynamicA}t},
			\qquad\text{for all}\qquad
			t\geq0,
		\end{equation}
		with $R_{\dynamicA}$ as in \eqref{definition R A}.
		
		Let $t_j=j\lengthofdiscrete$ for
		$j=0,\ldots,\numberofpieces$. Substituting the piecewise-constant
		control \eqref{piecewise control} into the state equation gives the
		solution
		\[
		\state_t
		=
		e^{\dynamicA t}\state_0
		+
		\int_0^t
		e^{\dynamicA(t-s)}
		\controlB\actionU_s\,ds
		+
		\int_0^t
		e^{\dynamicA(t-s)}
		C_s\,d\WeinerPP_s.
		\]
		We bound $\state_{t_j}$ at the grid points first, then control the
		fluctuation between consecutive grid points. For
		$j=0,\ldots,\numberofpieces-1$, define
		\[
		G_{\lengthofdiscrete}
		=
		\int_0^{\lengthofdiscrete}
		e^{\dynamicA(\lengthofdiscrete-s)}
		\controlB\,ds,
		\]
		and
		\[
		\xi_{j+1}
		=
		\int_{t_j}^{t_{j+1}}
		e^{\dynamicA(t_{j+1}-s)}
		C_s\,d\WeinerPP_s.
		\]
		Then
		\[
		\state_{t_{j+1}}
		=
		e^{\dynamicA\lengthofdiscrete}\state_{t_j}
		+
		G_{\lengthofdiscrete}\normalinput_{j+1}
		+
		\xi_{j+1},
		\]
		and iterating produces
		\begin{equation}
			\label{iterated grid recursion}
			\state_{t_j}
			=
			e^{\dynamicA t_j}\state_0
			+
			\sum_{k=1}^{j}
			e^{\dynamicA(t_j-t_k)}
			G_{\lengthofdiscrete}
			\normalinput_k
			+
			\sum_{k=1}^{j}
			e^{\dynamicA(t_j-t_k)}
			\xi_k.
		\end{equation}
		
		Next we get simultaneous high-probability control of both random
		terms in the above expression via the same covering-net device. For a
		fixed unit vector $v\in\mathbb{R}^{\dimaction}$,
		$v^\top\normalinput_k\sim\mathbb{N}(0,\sigma^2)$, so
		\[
		\mathbb{P}
		\left(
		|v^\top\normalinput_k|>x
		\right)
		\leq
		2\exp
		\left\{
		-\frac{x^2}{2\sigma^2}
		\right\}.
		\]
		Let $\mathcal{N}_{1/2}^{\dimaction}$ be a $1/2$-net of the unit
		sphere in $\mathbb{R}^{\dimaction}$:
		$|\mathcal{N}_{1/2}^{\dimaction}|\leq5^{\dimaction}$ by
		Lemma~\ref{no. of points in epsilon net}, and
		$\tnorm{x}\leq
		2\max_{v\in\mathcal{N}_{1/2}^{\dimaction}}|v^\top x|$
		for every $x$ by Lemma~\ref{vershynin}. A union bound over the
		$\numberofpieces$ inputs and the net then gives
		\begin{equation*}
			\mathbb{P}
			\left(
			\max_{1\leq k\leq\numberofpieces}
			\tnorm{\normalinput_k}
			>
			b_{\actionU}(\idtime,\delta)
			\right)
			\leq
			\frac{\delta}{2}.
		\end{equation*}
		
		For $j=0,\ldots,\numberofpieces-1$ and
		$u\in[0,\lengthofdiscrete]$, define
		\[
		Z_j(u)
		=
		\int_{t_j}^{t_j+u}
		e^{\dynamicA(t_j+u-s)}
		C_s\,d\WeinerPP_s.
		\]
		Factoring out $e^{\dynamicA u}$ yields
		\[
		Z_j(u)
		=
		e^{\dynamicA u}M_j(u),
		\]
		where
		\[
		M_j(u)
		=
		\int_{t_j}^{t_j+u}
		e^{-\dynamicA(s-t_j)}
		C_s\,d\WeinerPP_s.
		\]
		
		For a fixed unit vector $v\in\mathbb{R}^{\dimstate}$,
		$v^\top M_j(u)$ is a centered continuous Gaussian martingale with
		quadratic variation
		\begin{align*}
			\left\langle
			v^\top M_j
			\right\rangle_u
			&=
			\int_{t_j}^{t_j+u}
			\tnorm{
				C_s^\top
				e^{-\dynamicA^\top(s-t_j)}
				v
			}^2\,ds\\
			&\leq
			c^2
			\int_0^{u}
			\tnorm{
				e^{-\dynamicA^\top s}v
			}^2\,ds
			\leq
			c^2
			\int_0^{\lengthofdiscrete}
			\tnorm{e^{-\dynamicA s}}^2\,ds
			=
			\nu_{\lengthofdiscrete}^2.
		\end{align*}
		Therefore, applying
		Lemma~\ref{maximal exponential inequality} to the continuous
		martingale
		$\{v^\top M_j(u)\}_{0\leq u\leq\lengthofdiscrete}$ gives
		\[
		\mathbb{P}
		\left(
		\sup_{0\leq u\leq\lengthofdiscrete}
		|v^\top M_j(u)|
		\geq x
		\right)
		\leq
		2\exp
		\left\{
		-\frac{x^2}
		{2\nu_{\lengthofdiscrete}^2}
		\right\}.
		\]
		
		The same net argument as above, now over a $1/2$-net
		$\mathcal{N}_{1/2}^{\dimstate}$ of the unit sphere in
		$\mathbb{R}^{\dimstate}$, with
		$|\mathcal{N}_{1/2}^{\dimstate}|\leq5^{\dimstate}$, combined with
		$\tnorm{Z_j(u)}
		\leq K_{\lengthofdiscrete}\tnorm{M_j(u)}$
		and a union bound over the net and the $\numberofpieces$ intervals,
		gives
		\begin{equation*}
			\mathbb{P}
			\left(
			\max_{0\leq j<\numberofpieces}
			\sup_{0\leq u\leq\lengthofdiscrete}
			\tnorm{Z_j(u)}
			>
			b_{\WeinerPP}(\idtime,\delta)
			\right)
			\leq
			\frac{\delta}{2}.
		\end{equation*}
		Since $\xi_{j+1}=Z_j(\lengthofdiscrete)$, this also gives
		\[
		\max_{1\leq k\leq\numberofpieces}
		\tnorm{\xi_k}
		\leq
		b_{\WeinerPP}(\idtime,\delta).
		\]
		
		By a union bound over the two events above, each of probability at
		most $\delta/2$, with probability at least $1-\delta$ both
		\[
		\max_{1\leq k\leq\numberofpieces}
		\tnorm{\normalinput_k}
		\leq
		b_{\actionU}(\idtime,\delta)
		\qquad\text{and}\qquad
		\max_{0\leq j<\numberofpieces}
		\sup_{0\leq u\leq\lengthofdiscrete}
		\tnorm{Z_j(u)}
		\leq
		b_{\WeinerPP}(\idtime,\delta)
		\]
		hold simultaneously. On this event,
		\eqref{iterated grid recursion} together with
		\eqref{semigroup Jordan bound} gives
		\begin{align*}
			\tnorm{\state_{t_j}}
			\leq{}&
			R_{\dynamicA}
			\left(
			1+t_j^{l_{\dynamicA}-1}
			\right)
			e^{\lambda_{\dynamicA}t_j}
			\initialstatebound\\
			&+
			R_{\dynamicA}
			\sum_{k=1}^{j}
			\left(
			1+
			(t_j-t_k)^{l_{\dynamicA}-1}
			\right)
			e^{\lambda_{\dynamicA}(t_j-t_k)}\\
			&\qquad\qquad\times
			\left(
			B_{\lengthofdiscrete}
			b_{\actionU}(\idtime,\delta)
			+
			b_{\WeinerPP}(\idtime,\delta)
			\right).
		\end{align*}
		By the definitions of $\Phi_0$, $\Phi_1$, and
		$b_{\state}(\idtime,\delta)$,
		\begin{equation}
			\label{uniform grid state bound}
			\max_{0\leq j\leq\numberofpieces}
			\tnorm{\state_{t_j}}
			\leq
			b_{\state}(\idtime,\delta).
		\end{equation}
		
		It remains to control the state between grid points. Fix
		$j\in\{0,\ldots,\numberofpieces-1\}$ and write $t=t_j+u$ for
		$u\in[0,\lengthofdiscrete]$. The solution on
		$[t_j,t_j+u]$ gives
		\[
		\state_{t_j+u}
		=
		e^{\dynamicA u}\state_{t_j}
		+
		\int_0^u
		e^{\dynamicA(u-s)}
		\controlB\normalinput_{j+1}\,ds
		+
		Z_j(u),
		\]
		so that
		\[
		\tnorm{\state_{t_j+u}}
		\leq
		K_{\lengthofdiscrete}
		\tnorm{\state_{t_j}}
		+
		B_{\lengthofdiscrete}
		\tnorm{\normalinput_{j+1}}
		+
		\tnorm{Z_j(u)}.
		\]
		Combining this with \eqref{uniform grid state bound} and the
		simultaneous bounds on $\normalinput_j$ and $Z_j(u)$ yields, with
		probability at least $1-\delta$,
		\begin{equation}
			\label{uniform continuous state bound}
			\sup_{0\leq t\leq\idtime}
			\tnorm{\state_t}
			\leq
			K_{\lengthofdiscrete}
			b_{\state}(\idtime,\delta)
			+
			B_{\lengthofdiscrete}
			b_{\actionU}(\idtime,\delta)
			+
			b_{\WeinerPP}(\idtime,\delta).
		\end{equation}
		
		Finally, since $V_{\idtime}$ is positive semidefinite,
		\[
		\lambda_{\max}(V_{\idtime})
		\leq
		\operatorname{tr}(V_{\idtime})
		=
		\int_0^{\idtime}\tnorm{\state_t}^2\,dt
		\leq
		\idtime
		\sup_{0\leq t\leq\idtime}
		\tnorm{\state_t}^2,
		\]
		and substituting \eqref{uniform continuous state bound} proves
		\eqref{general eigmax bound}.
	\end{proof}

	The following lemma gives high-probability upper and lower bounds for the
	input sample covariance matrix.
	
	\begin{lemma}
		\label{upper and lower bounds for the input sample covariance matrix}
		Consider the random control input defined in
		\eqref{design of the piecwise control}. For every $\delta\in(0,1)$, there
		exists $T_0$ such that, for all $T\geq T_0$, with probability at least
		$1-\delta$,
		\[
		\frac{\sigma^2T}{2}\mathbb I_{\dimaction}
		\preceq
		\int_0^T \actionU_t\actionU_t^\top\,dt
		\preceq
		\frac{3\sigma^2T}{2}\mathbb I_{\dimaction}.
		\]
	\end{lemma}
	
	\begin{proof}
		Suppose the random control input is applied over $M$ intervals of
		length $\lengthofdiscrete$, so that $T=M\lengthofdiscrete$. Then
		\[
		\int_0^T \actionU_t\actionU_t^\top\,dt
		=
		T
		\left(
		\frac{1}{M}\sum_{i=1}^M
		\normalinput_i\normalinput_i^\top
		\right).
		\]
		By Lemma~\ref{covariance matrix estimation vershynin}, for sufficiently
		large $M$, with probability at least $1-\delta$,
		\[
		\frac{\sigma^2}{2}\mathbb I_{\dimaction}
		\preceq
		\frac{1}{M}\sum_{i=1}^M
		\normalinput_i\normalinput_i^\top
		\preceq
		\frac{3\sigma^2}{2}\mathbb I_{\dimaction}.
		\]
		Since $M=T/\lengthofdiscrete$, the claim follows for all sufficiently large $T$.
	\end{proof}
	
	The next lemma relates the upper bound on the state--input sample covariance to its state and
	input components.
	
	\begin{lemma}
		\label{state input covariance upper bound}
		Let $\extendedstate_t=[\state_t^\top,\actionU_t^\top]^\top$. Then
		\[
		\lambda_{\max}\!\left(
		\int_0^T
		\extendedstate_t\extendedstate_t^\top\,dt
		\right)
		\leq
		\lambda_{\max}\!\left(
		\int_0^T\state_t\state_t^\top\,dt
		\right)
		+
		\lambda_{\max}\!\left(
		\int_0^T\actionU_t\actionU_t^\top\,dt
		\right).
		\]
	\end{lemma}
	
	\begin{proof}
		Let $v=[v_1^\top,v_2^\top]^\top$ be a unit vector. By the
		Cauchy--Schwarz inequality in $L^2([0,T])$,
		\[
		\begin{aligned}
			v^\top
			\left(
			\int_0^T
			\extendedstate_t\extendedstate_t^\top\,dt
			\right)v
			&=
			\int_0^T
			\left(
			v_1^\top\state_t+v_2^\top\actionU_t
			\right)^2dt
			\\
			&\leq
			\left(
			\sqrt{
				v_1^\top
				\left(
				\int_0^T\state_t\state_t^\top\,dt
				\right)v_1
			}
			+
			\sqrt{
				v_2^\top
				\left(
				\int_0^T\actionU_t\actionU_t^\top\,dt
				\right)v_2
			}
			\right)^2
			\\
			&\leq
			\left[
			\lambda_{\max}\!\left(
			\int_0^T\state_t\state_t^\top\,dt
			\right)
			+
			\lambda_{\max}\!\left(
			\int_0^T\actionU_t\actionU_t^\top\,dt
			\right)
			\right]
		\end{aligned}
		\]
		Since $\tnorm{v_1}^2+\tnorm{v_2}^2=1$, taking the supremum over
		unit vectors $v$ gives the result.
	\end{proof}

	\subsubsection{Lower Bound on the Sample Covariance}
	\label{app:covariance-lower-bound}In this subsection, we first establish controllability of fine-grid discretizations of
	controllable continuous-time systems. We then derive a linear lower bound on the state sample
	covariance matrix and extend it to the joint state--input covariance
	matrix.
\begin{lemma}
	\label{sampled controllability lemma}
	Let $(M,\controlB)$ be controllable and define
	\begin{equation*}
		\kappa_M
		=
		\lambda_{\min}
		\left(
		\int_0^1
		e^{Ms}\controlB\controlB^\top e^{M^\top s}\,ds
		\right)
		>0.
	\end{equation*}
	For $\lengthofdiscrete>0$, let
	\[
	F_{M,\lengthofdiscrete}=e^{M\lengthofdiscrete},
	\qquad
	G_{M,\lengthofdiscrete}
	=
	\int_0^{\lengthofdiscrete}
	e^{M(\lengthofdiscrete-s)}\controlB\,ds,
	\qquad\text{and}\qquad
	m_{\lengthofdiscrete}
	=
	\left\lfloor\frac1{\lengthofdiscrete}\right\rfloor.
	\]
	Then, for every sufficiently small $\lengthofdiscrete>0$,
	\begin{equation}
		\label{sampled controllability gramian bound}
		\sum_{r=0}^{m_{\lengthofdiscrete}-1}
		F_{M,\lengthofdiscrete}^r
		G_{M,\lengthofdiscrete}G_{M,\lengthofdiscrete}^\top
		(F_{M,\lengthofdiscrete}^\top)^r
		\succeq
		\frac{\kappa_M\lengthofdiscrete}{2}
		\mathbb I_{\dimstate}.
	\end{equation}
\end{lemma}

\begin{proof}
	Write $a=\tnorm{M}$ and $b=\tnorm{\controlB}$. The change of
	variables $s=\lengthofdiscrete u$ gives
	\[
	\overline G_{M,\lengthofdiscrete}
	=
	\frac{G_{M,\lengthofdiscrete}}{\lengthofdiscrete}
	=
	\int_0^1
	e^{M\lengthofdiscrete(1-u)}\controlB\,du.
	\]
	For $0\leq t\leq1$, the fundamental theorem of calculus and
	$\tnorm{e^{Mt}}\leq e^{at}$ give
	\[
	e^{Mt}-\mathbb I_{\dimstate}
	=
	\int_0^tMe^{Mr}\,dr,
	\qquad\text{and}\qquad
	\tnorm{e^{Mt}-\mathbb I_{\dimstate}}
	\leq
	ae^at.
	\]
	Consequently, for $0<\lengthofdiscrete\leq1$, we have
	\begin{align*}
	\tnorm{\overline G_{M,\lengthofdiscrete}-\controlB}
	&\leq
	\int_0^1
	ae^a\lengthofdiscrete(1-u)b\,du
	\leq
	ae^ab\lengthofdiscrete,\\
	\tnorm{\overline G_{M,\lengthofdiscrete}}
	&\leq
	\int_0^1e^{a\lengthofdiscrete(1-u)}b\,du
	\leq
	e^ab.
	\end{align*}
	Next, write
	\[
	\overline G_{M,\lengthofdiscrete}
	\overline G_{M,\lengthofdiscrete}^\top
	-
	\controlB\controlB^\top
	=
	(\overline G_{M,\lengthofdiscrete}-\controlB)
	\overline G_{M,\lengthofdiscrete}^\top
	+
	\controlB
	(\overline G_{M,\lengthofdiscrete}-\controlB)^\top.
	\]
	Thus, the triangle inequality and submultiplicativity give
	\begin{align*}
	&\tnorm{
	\overline G_{M,\lengthofdiscrete}
	\overline G_{M,\lengthofdiscrete}^\top
	-
	\controlB\controlB^\top
	}\\
	&\qquad\leq
	\tnorm{\overline G_{M,\lengthofdiscrete}-\controlB}
	\left(
	\tnorm{\overline G_{M,\lengthofdiscrete}}+b
	\right)
	\leq
	ae^a(e^a+1)b^2\lengthofdiscrete.
	\end{align*}
	Since $r\lengthofdiscrete\leq1$ for
	$0\leq r\leq m_{\lengthofdiscrete}$, the triangle inequality and
	$\tnorm{e^{Mr\lengthofdiscrete}}\leq e^a$ yield
	\begin{equation}
		\label{sampled input matrix approximation}
		\begin{aligned}
			&
			\left\|
			\lengthofdiscrete
			\sum_{r=0}^{m_{\lengthofdiscrete}-1}
			e^{Mr\lengthofdiscrete}
			\left(
			\overline G_{M,\lengthofdiscrete}
			\overline G_{M,\lengthofdiscrete}^\top
			-
			\controlB\controlB^\top
			\right)
			e^{M^\top r\lengthofdiscrete}
			\right\|
			\\
			&\qquad\leq
			\lengthofdiscrete
			\sum_{r=0}^{m_{\lengthofdiscrete}-1}
			e^{2a}
			\left\|
			\overline G_{M,\lengthofdiscrete}
			\overline G_{M,\lengthofdiscrete}^\top
			-
			\controlB\controlB^\top
			\right\|
			\\
			&\qquad\leq
			ae^{3a}(e^a+1)b^2\lengthofdiscrete.
		\end{aligned}
	\end{equation}
	Next, let $H(s)=e^{Ms}\controlB\controlB^\top e^{M^\top s}$.
	Differentiating gives
	\[
	H'(s)
	=
	Me^{Ms}\controlB\controlB^\top e^{M^\top s}
	+
	e^{Ms}\controlB\controlB^\top e^{M^\top s}M^\top,
	\]
	and therefore
	\[
	\sup_{0\leq s\leq1}\tnorm{H(s)}
	\leq
	e^{2a}b^2,
	\qquad\text{and}\qquad
	\sup_{0\leq s\leq1}\tnorm{H'(s)}
	\leq
	2ae^{2a}b^2.
	\]
	The mean-value bound
	$\tnorm{H(s)-H(r\lengthofdiscrete)}
	\leq2ae^{2a}b^2(s-r\lengthofdiscrete)$ gives, over
	$[0,m_{\lengthofdiscrete}\lengthofdiscrete]$,
	\[
	\left\|
	\lengthofdiscrete
	\sum_{r=0}^{m_{\lengthofdiscrete}-1}H(r\lengthofdiscrete)
	-
	\int_0^{m_{\lengthofdiscrete}\lengthofdiscrete}H(s)\,ds
	\right\|
	\leq
	2ae^{2a}b^2\lengthofdiscrete.
	\]
	For the remaining interval,
	$0\leq1-m_{\lengthofdiscrete}\lengthofdiscrete<\lengthofdiscrete$,
	so the omitted interval satisfies
	\[
	\left\|
	\int_{m_{\lengthofdiscrete}\lengthofdiscrete}^1H(s)\,ds
	\right\|
	\leq
	e^{2a}b^2\lengthofdiscrete.
	\]
	Together, these estimates give
	\begin{equation}
	\label{continuous gramian Riemann approximation}
	\left\|
	\lengthofdiscrete
	\sum_{r=0}^{m_{\lengthofdiscrete}-1}H(r\lengthofdiscrete)
	-
	\int_0^1H(s)\,ds
	\right\|
	\leq
	(2a+1)e^{2a}b^2\lengthofdiscrete.
	\end{equation}
	Finally, since $F_{M,\lengthofdiscrete}^r=e^{Mr\lengthofdiscrete}$ and
	$G_{M,\lengthofdiscrete}
	=\lengthofdiscrete\overline G_{M,\lengthofdiscrete}$, combining
	\eqref{sampled input matrix approximation} and
	\eqref{continuous gramian Riemann approximation} gives
	\[
	\left\|
	\frac1{\lengthofdiscrete}
	\sum_{r=0}^{m_{\lengthofdiscrete}-1}
	F_{M,\lengthofdiscrete}^r
	G_{M,\lengthofdiscrete}G_{M,\lengthofdiscrete}^\top
	(F_{M,\lengthofdiscrete}^\top)^r
	-
	\int_0^1H(s)\,ds
	\right\|
	\leq
	b_M\lengthofdiscrete,
	\]
	where
	\begin{equation*}
	b_M
	=
	b^2
	\left[
	ae^{3a}(e^a+1)+(2a+1)e^{2a}
	\right].
	\end{equation*}
	Denote the normalized sampled Gramian by
	\[
	W_{\lengthofdiscrete}
	=
	\frac1{\lengthofdiscrete}
	\sum_{r=0}^{m_{\lengthofdiscrete}-1}
	F_{M,\lengthofdiscrete}^r
	G_{M,\lengthofdiscrete}G_{M,\lengthofdiscrete}^\top
	(F_{M,\lengthofdiscrete}^\top)^r.
	\]
	If $0<\lengthofdiscrete\leq
	1\wedge\kappa_M/(2b_M)$, then
	$|x^\top Qx|\leq\tnorm{Q}\tnorm{x}^2$ gives, for every
	$x\in\mathbb R^{\dimstate}$,
	\begin{align*}
	x^\top W_{\lengthofdiscrete}x
	&\geq
	x^\top
	\left(
	\int_0^1H(s)\,ds
	\right)x
	-
	b_M\lengthofdiscrete\tnorm{x}^2\\
	&\geq
	(\kappa_M-b_M\lengthofdiscrete)\tnorm{x}^2
	\geq
	\frac{\kappa_M}{2}\tnorm{x}^2.
	\end{align*}
	Thus $W_{\lengthofdiscrete}\succeq
	(\kappa_M/2)\mathbb I_{\dimstate}$.
	Multiplying by $\lengthofdiscrete$ proves
	\eqref{sampled controllability gramian bound}.
\end{proof}

The next lemma gives high-probability lower bounds on the state covariance.
	
\begin{lemma}
	\label{minimum eigenvalue lemma}
	
	Define the aggregate state sample covariance matrix
	\[
	V_{\numberofrealization,T}
	=
	\sum_{i=1}^{\numberofrealization}
	\int_0^T
	\state_t^{(i)}
	(\state_t^{(i)})^\top
	\,dt.
	\]
	There exist positive constants $a_x$ and $b_x$ such that, for every sufficiently small fixed
	discretization mesh $\lengthofdiscrete>0$ and every
	$\delta\in(0,1)$, with probability at least $1-\delta$,
	\begin{equation*}
		V_{\numberofrealization,T}
		\succeq
		a_x
		\kappa
		\sigma^2
		\lengthofdiscrete
		\numberofrealization T
		\mathbb{I}_{\dimstate},
	\end{equation*}
	whenever
	\begin{equation}
		\label{state covariance minimum horizon}
		T\geq2(1+h_0)
	\end{equation}
	and
	\[
	\numberofrealization T
	\geq
	b_x
	\left(
	\dimstate
	+
	\log\left(\frac{1}{\delta}\right)
	\right),
	\]
	where $h_0>0$ is the fixed measurement-window length introduced in
	the proof. The constants $a_x$ and $b_x$ are given in
	\eqref{explicit state covariance lower constant} and
	\eqref{explicit state covariance sample constant}, respectively.
\end{lemma}

\begin{proof}
	The proof proceeds via a block excitation argument. We use the
	unit-length interval appearing in the excitability condition to
	generate fresh excitation and measure its contribution to the state
	over a subsequent interval of fixed length.
	
	Recall that the control input is piecewise constant on the grid of
	mesh size $\lengthofdiscrete$, that is,
	$\actionU_s^{(i)}=\normalinput_k^{(i)}$ for
	$s\in[k\lengthofdiscrete,(k+1)\lengthofdiscrete)$, where
	\[
	\normalinput_k^{(i)}
	\overset{\mathrm{i.i.d.}}{\sim}
	\mathbb{N}
	\left(
	0,
	\sigma^2\mathbb{I}_{\dimaction}
	\right)
	\]
	across $i$ and $k$, independently of the driving Wiener processes.
	The linear SDE \eqref{the fundamental sde}, for every
	$0\leq r\leq s$, gives
	\begin{equation}
		\label{vop formula}
		\state_s^{(i)}
		=
		e^{\dynamicA(s-r)}\state_r^{(i)}
		+
		\int_r^s
		e^{\dynamicA(s-\tau)}
		\controlB\actionU_\tau^{(i)}
		\,d\tau
		+
		\int_r^s
		e^{\dynamicA(s-\tau)}
		C_\tau\,d\WeinerPP_\tau^{(i)}.
	\end{equation}
	We use this expression repeatedly below to isolate the contribution
	of the control randomness to the state at various times.
	
	Apply Lemma~\ref{sampled controllability lemma} with
	$M=\dynamicA$. Assumption~\ref{assumption 1} gives
	$\kappa_{\dynamicA}\geq\kappa$, and hence
	\begin{equation}
		\label{lower bound discrete block gramian}
		\sum_{\ell=0}^{m_{\lengthofdiscrete}-1}
		F_{\dynamicA,\lengthofdiscrete}^{\ell}
		G_{\dynamicA,\lengthofdiscrete}
		G_{\dynamicA,\lengthofdiscrete}^\top
		(F_{\dynamicA,\lengthofdiscrete}^\top)^\ell
		\succeq
		\frac{\kappa\lengthofdiscrete}{2}
		\mathbb I_{\dimstate}.
	\end{equation}
	
	We next choose the length of the measurement interval. For $h>0$,
	define
	\[
	R_h
	=
	\frac{1}{\sqrt{h}}
	\int_0^h
	e^{\dynamicA s}\,ds.
	\]
	The expansion
	$h^{-1}\int_0^h e^{\dynamicA s}\,ds
	=\mathbb I_{\dimstate}+\mathcal O(h)$ shows that there exists a fixed
	$h_0>0$, depending only on $\dynamicA$, such that
	\begin{equation}
		\label{lower bound averaging matrix}
		R_hR_h^\top
		\succeq
		\frac{h}{4}
		\mathbb{I}_{\dimstate},
		\qquad
		0<h\leq h_0.
	\end{equation}
	To align the measurement interval with the control grid, set
	\[
	h_{\lengthofdiscrete}
	=
	\left\lfloor
	\frac{h_0}{\lengthofdiscrete}
	\right\rfloor
	\lengthofdiscrete.
	\]
	After decreasing the upper bound on $\lengthofdiscrete$ if
	necessary,
	\[
	\frac{h_0}{2}
	\leq
	h_{\lengthofdiscrete}
	\leq
	h_0.
	\]
	
	Now partition the observation interval of each realization into
	disjoint blocks of length $1+h_{\lengthofdiscrete}$. Let
	\[
	t_j
	=
	j(1+h_{\lengthofdiscrete}),
	\qquad
	j=0,1,\ldots,N_T-1,
	\]
	where
	\[
	N_T
	=
	\left\lfloor
	\frac{T}{1+h_{\lengthofdiscrete}}
	\right\rfloor.
	\]
	The first unit-length portion of each block is used to generate fresh
	excitation, and the final interval of length
	$h_{\lengthofdiscrete}$ is used to measure the resulting state
	energy.
	For brevity, write
	$F_{\lengthofdiscrete}=F_{\dynamicA,\lengthofdiscrete}$,
	$G_{\lengthofdiscrete}=G_{\dynamicA,\lengthofdiscrete}$, and
	$m=m_{\lengthofdiscrete}$. As before, we may suppose that
	$1/\lengthofdiscrete$ is an integer; otherwise, discarding the final
	partial control interval only changes fixed constants.
	
	Let
	\[
	m_0
	=
	\frac{h_{\lengthofdiscrete}}{\lengthofdiscrete},
	\qquad
	k_j
	=
	j(m+m_0)
	\]
	be, respectively, the number of control intervals in the measurement
	window and the control index at the beginning of the $j$th block.
	By \eqref{vop formula} applied on $[t_j,t_j+1]$, the component of
	$\state_{t_j+1}^{(i)}$ generated by the control inputs applied during
	that interval is
	\begin{equation}
		\label{definition block gaussian component}
		\Xi_j^{(i)}
		=
		\sum_{\ell=0}^{m-1}
		F_{\lengthofdiscrete}^{m-1-\ell}
		G_{\lengthofdiscrete}
		\normalinput_{k_j+\ell}^{(i)}.
	\end{equation}
	The vectors
	$\{\Xi_j^{(i)}\}_{i,j}$ are independent centered Gaussian random
	vectors, since different blocks and realizations involve disjoint
	collections of the independent control inputs. Moreover, reindexing
	$\ell\mapsto m-1-\ell$ in
	\eqref{definition block gaussian component} gives
	\begin{equation}
		\label{covariance block gaussian component}
		\begin{split}
			\operatorname{Cov}
			\left(
			\Xi_j^{(i)}
			\right)
			&=
			\sigma^2
			\mathcal{G}_{\lengthofdiscrete}
			\\
			&\succeq
			\frac{
				\kappa\sigma^2\lengthofdiscrete
			}{2}
			\mathbb{I}_{\dimstate},
		\end{split}
	\end{equation}
	where the inequality follows from
	\eqref{lower bound discrete block gramian}.
	
	Define the normalized state average over the final interval of the
	$j$th block by
	\begin{equation*}
		\Phi_j^{(i)}
		=
		\frac{1}{
			\sqrt{h_{\lengthofdiscrete}}
		}
		\int_{t_j+1}^{t_j+1+h_{\lengthofdiscrete}}
		\state_t^{(i)}\,dt.
	\end{equation*}
	By \eqref{vop formula} applied on $[t_j+1,t]$ for
	$t\in[t_j+1,t_j+1+h_{\lengthofdiscrete}]$, together with
	\eqref{definition block gaussian component}, the contribution of
	$\Xi_j^{(i)}$ to $\Phi_j^{(i)}$ is
	\[
	R_{h_{\lengthofdiscrete}}\Xi_j^{(i)}.
	\]
	By \eqref{lower bound averaging matrix},
	\[
	R_{h_{\lengthofdiscrete}}
	R_{h_{\lengthofdiscrete}}^\top
	\succeq
	\frac{h_{\lengthofdiscrete}}{4}
	\mathbb{I}_{\dimstate}
	\succeq
	\frac{h_0}{8}
	\mathbb{I}_{\dimstate}.
	\]
	Hence, conditionally on $\mathcal{F}_{t_j}^{(i)}$, the random vector
	$\Phi_j^{(i)}$ is Gaussian and its remaining randomness contains the
	independent contribution
	$R_{h_{\lengthofdiscrete}}\Xi_j^{(i)}$. Therefore,
	\begin{equation*}
		\operatorname{Cov}
		\left(
		\Phi_j^{(i)}
		\mid
		\mathcal{F}_{t_j}^{(i)}
		\right)
		\succeq
		\gamma_{\lengthofdiscrete}
		\mathbb{I}_{\dimstate},
	\end{equation*}
	where
	\begin{equation*}
		\gamma_{\lengthofdiscrete}
		=
		\frac{
			\kappa
			\sigma^2
			\lengthofdiscrete
			h_0
		}{16}.
	\end{equation*}
	
	We next obtain a uniform lower bound for the empirical covariance of
	the block averages. We
	exploit the joint Gaussian structure generated by the independent
	block excitations
	$\{\Xi_j^{(i)}\}$.
	
	Set
	\[
	E_{\lengthofdiscrete}
	=
	e^{\dynamicA(1+h_{\lengthofdiscrete})},
	\qquad
	n
	=
	\numberofrealization N_T,
	\]
	and let $Y_j^{(i)}$ denote the total contribution of
	$\Xi_0^{(i)},\ldots,\Xi_j^{(i)}$ to $\Phi_j^{(i)}$. An excitation
	generated in block $r$ propagates to block $j$ through
	$E_{\lengthofdiscrete}^{j-r}$, and hence
	\begin{equation*}
		Y_j^{(i)}
		=
		R_{h_{\lengthofdiscrete}}
		\sum_{r=0}^{j}
		E_{\lengthofdiscrete}^{j-r}
		\Xi_r^{(i)},
		\qquad
		j=0,\ldots,N_T-1.
	\end{equation*}
	Since
	$R_{h_{\lengthofdiscrete}}$ and
	$E_{\lengthofdiscrete}$ are both functions of $\dynamicA$, they
	commute. Therefore, with $Y_{-1}^{(i)}=0$,
	\begin{equation}
		\label{inverse block gaussian recursion}
		\Xi_j^{(i)}
		=
		R_{h_{\lengthofdiscrete}}^{-1}
		\left(
		Y_j^{(i)}
		-
		E_{\lengthofdiscrete}
		Y_{j-1}^{(i)}
		\right).
	\end{equation}
	
	For each realization, stack the vectors as
	\[
	Y^{(i)}
	=
	\begin{bmatrix}
		Y_0^{(i)}\\
		\vdots\\
		Y_{N_T-1}^{(i)}
	\end{bmatrix},
	\qquad
	\Xi^{(i)}
	=
	\begin{bmatrix}
		\Xi_0^{(i)}\\
		\vdots\\
		\Xi_{N_T-1}^{(i)}
	\end{bmatrix}.
	\]
	Then \eqref{inverse block gaussian recursion} can be written as
	\[
	\Xi^{(i)}
	=
	D_{\lengthofdiscrete}
	Y^{(i)},
	\]
	where $D_{\lengthofdiscrete}$ is block lower bidiagonal, with
	$R_{h_{\lengthofdiscrete}}^{-1}$ on its diagonal and
	$-R_{h_{\lengthofdiscrete}}^{-1}
	E_{\lengthofdiscrete}$ on its first subdiagonal. Thus
	\[
	\tnorm{D_{\lengthofdiscrete}}
	\leq
	\tnorm{
		R_{h_{\lengthofdiscrete}}^{-1}
	}
	\left(
	1+\tnorm{E_{\lengthofdiscrete}}
	\right).
	\]
	By \eqref{lower bound averaging matrix},
	\[
	\tnorm{
		R_{h_{\lengthofdiscrete}}^{-1}
	}^2
	\leq
	\frac{4}{h_{\lengthofdiscrete}}
	\leq
	\frac{8}{h_0}.
	\]
	Moreover, independence of the $\Xi_j^{(i)}$'s and
	\eqref{covariance block gaussian component} give
	\[
	\operatorname{Cov}
	\left(
	\Xi^{(i)}
	\right)
	\succeq
	\frac{
		\kappa\sigma^2\lengthofdiscrete
	}{2}
	\mathbb{I}_{N_T\dimstate}.
	\]
	Since
	$Y^{(i)}=
	D_{\lengthofdiscrete}^{-1}\Xi^{(i)}$,
	\begin{align*}
		\operatorname{Cov}
		\left(
		Y^{(i)}
		\right)
		&=
		D_{\lengthofdiscrete}^{-1}
		\operatorname{Cov}
		\left(
		\Xi^{(i)}
		\right)
		D_{\lengthofdiscrete}^{-\top}
		\notag\\
		&\succeq
		\frac{
			\kappa\sigma^2\lengthofdiscrete
		}{
			2
			\tnorm{D_{\lengthofdiscrete}}^2
		}
		\mathbb{I}_{N_T\dimstate}
		\notag\\
		&\succeq
		\frac{
			\gamma_{\lengthofdiscrete}
		}{
			\left(
			1+\tnorm{
				E_{\lengthofdiscrete}
			}
			\right)^2
		}
		\mathbb{I}_{N_T\dimstate}.
\end{align*}
	Define
	\begin{equation*}
		\alpha_{\lengthofdiscrete}
		=
		\frac{
			\gamma_{\lengthofdiscrete}
		}{
			\left(
			1+
			\tnorm{
				e^{\dynamicA(1+h_{\lengthofdiscrete})}
			}
			\right)^2
		}.
	\end{equation*}
	
	We now stack all realizations:
	\[
	Y
	=
	\begin{bmatrix}
		Y^{(1)}\\
		\vdots\\
		Y^{(\numberofrealization)}
	\end{bmatrix},
	\qquad
	\Xi
	=
	\begin{bmatrix}
		\Xi^{(1)}\\
		\vdots\\
		\Xi^{(\numberofrealization)}
	\end{bmatrix}.
	\]
	Since the realizations are independent,
	\[
	\operatorname{Cov}(Y)
	\succeq
	\alpha_{\lengthofdiscrete}
	\mathbb{I}_{n\dimstate}.
	\]
	
	Let $Z$ denote the stacked contribution to the block averages from
	all randomness other than the block excitations
	$\{\Xi_j^{(i)}\}_{i,j}$, so that
	\[
	\mathbf{\Phi}
	=
	\mathbf Y+Z,
	\]
	where
	$\mathbf Y\in\mathbb{R}^{n\times\dimstate}$ is obtained by
	reshaping $Y$, and
	\[
	\mathbf{\Phi}
	=
	\begin{bmatrix}
		(\Phi_0^{(1)})^\top\\
		\vdots\\
		(\Phi_{N_T-1}^{(1)})^\top\\
		\vdots\\
		(\Phi_0^{(\numberofrealization)})^\top\\
		\vdots\\
		(\Phi_{N_T-1}^{(\numberofrealization)})^\top
	\end{bmatrix}.
	\]
	By linearity of the dynamics, $Y$ depends only on the mutually
	independent control variables entering the block excitations, whereas
	$Z$ depends on the initial states, the Wiener processes, and the
	remaining control variables. These sources of randomness are
	independent, and hence
	\[
	Y\perp Z.
	\]
	
	Let
	$\Sigma_Y=\operatorname{Cov}(Y)$. Since
	\[
	\Sigma_Y
	\succeq
	\alpha_{\lengthofdiscrete}
	\mathbb{I}_{n\dimstate},
	\]
	we may construct independent Gaussian vectors
	\[
	\zeta
	\sim
	\mathbb{N}
	\left(
	0,
	\mathbb{I}_{n\dimstate}
	\right),
	\qquad
	Y'
	\sim
	\mathbb{N}
	\left(
	0,
	\Sigma_Y
	-
	\alpha_{\lengthofdiscrete}
	\mathbb{I}_{n\dimstate}
	\right),
	\]
	independently also of $Z$, such that
	\[
	Y
	\overset{d}{=}
	\sqrt{
		\alpha_{\lengthofdiscrete}
	}\,\zeta
	+
	Y'.
	\]
	Consequently,
	\begin{equation}
		\label{noncentered gaussian block matrix}
		\mathbf{\Phi}
		\overset{d}{=}
		M+
		\sqrt{
			\alpha_{\lengthofdiscrete}
		}\,G,
	\end{equation}
	where $G$ is the matrix obtained by reshaping $\zeta$ and hence has
	independent standard Gaussian entries, while $M$ consists of the
	reshaped $Y'$ together with $Z$. By construction,
	\[
	M\perp G.
	\]
	
	\medskip
	\noindent\textit{Smallest-singular-value bound.}
	We apply Lemmas~\ref{CGMT auxiliary lemma} and
	\ref{Gaussian Lipschitz concentration auxiliary lemma} to bound
	$\sigma_{\min}(\mathbf{\Phi})$.
	
	Let
	$\widetilde M\in\mathbb{R}^{n\times d}$ be deterministic, and let
	$\widetilde G\in\mathbb{R}^{n\times d}$ have independent standard
	Gaussian entries. Set
	\[
	S_{\mathbf w}
	=
	\left\{
	x\in\mathbb{R}^{d}:
	\tnorm{x}=1
	\right\},
	\qquad
	S_{\mathbf u}
	=
	\left\{
	y\in\mathbb{R}^{n}:
	\tnorm{y}=1
	\right\},
	\]
	and
	\[
	\psi(x,y)
	=
	y^\top\widetilde Mx.
	\]
	With this choice, the primary optimization in
	Lemma~\ref{CGMT auxiliary lemma} becomes
	\[
	\begin{aligned}
		\Phi(\widetilde G)
		&=
		\min_{x\in S_{\mathbf w}}
		\max_{y\in S_{\mathbf u}}
		\left(
		y^\top\widetilde Gx+\psi(x,y)
		\right)\\
		&=
		\min_{\tnorm{x}=1}
		\max_{\tnorm{y}=1}
		y^\top
		\left(
		\widetilde M+\widetilde G
		\right)x\\
		&=
		\sigma_{\min}
		\left(
		\widetilde M+\widetilde G
		\right).
	\end{aligned}
	\]
	
	By Lemma~\ref{CGMT auxiliary lemma}, for every $a\in\mathbb R$,
	\begin{equation}
		\label{cgmt application}
		\mathbb P
		\left(
		\Phi(\widetilde G)<a
		\right)
		\leq
		2\,
		\mathbb P
		\left(
		\phi(\zeta,\upsilon)\leq a
		\right),
	\end{equation}
	where
	$\zeta\in\mathbb{R}^n$ and
	$\upsilon\in\mathbb{R}^d$ are independent standard Gaussian
	vectors, and
	\[
	\begin{aligned}
		\phi(\zeta,\upsilon)
		&=
		\min_{\tnorm{x}=1}
		\max_{\tnorm{y}=1}
		\left(
		\zeta^\top y
		+
		\upsilon^\top x
		+
		y^\top\widetilde Mx
		\right).
	\end{aligned}
	\]
	
	We lower-bound $\phi(\zeta,\upsilon)$ by restricting the
	maximization over $y$. Let
	\[
	\widetilde M
	=
	U\Sigma V^\top
	\]
	be a thin singular value decomposition, where
	$U\in\mathbb R^{n\times r}$ and
	$r=\operatorname{rank}(\widetilde M)\leq d$, and let
	$U_\perp\in\mathbb R^{n\times(n-r)}$ have orthonormal columns
	spanning the orthogonal complement of the column space of $U$.
	Since $r\leq d$,
	\[
	n-r\geq n-d.
	\]
	For every $x$ satisfying $\tnorm{x}=1$, restricting the
	maximization to
	\[
	\left\{
	U_\perp v:\tnorm{v}=1
	\right\}
	\subseteq
	S_{\mathbf u}
	\]
	gives
	\[
	\begin{aligned}
		&
		\max_{\tnorm{y}=1}
		\left(
		\zeta^\top y
		+
		\upsilon^\top x
		+
		y^\top\widetilde Mx
		\right)\\
		&\qquad\geq
		\max_{\tnorm{v}=1}
		\left(
		\zeta^\top U_\perp v
		+
		\upsilon^\top x
		+
		(U_\perp v)^\top\widetilde Mx
		\right)\\
		&\qquad=
		\tnorm{U_\perp^\top\zeta}
		+
		\upsilon^\top x,
	\end{aligned}
	\]
	where the last equality follows from
	$U_\perp^\top U=0$. Minimizing over $x$ therefore yields
	\[
	\phi(\zeta,\upsilon)
	\geq
	\tnorm{U_\perp^\top\zeta}
	-
	\tnorm{\upsilon}.
	\]
	
	Since $U_\perp$ has orthonormal columns,
	\[
	\widetilde\zeta
	=
	U_\perp^\top\zeta
	\]
	is a standard Gaussian vector in $\mathbb R^k$, where
	\[
	k=n-r\geq n-d.
	\]
	The Gaussian Poincar\'e inequality gives
	\[
	\operatorname{Var}
	\left(
	\tnorm{\widetilde\zeta}
	\right)
	\leq1.
	\]
	Since
	$\mathbb E\tnorm{\widetilde\zeta}^2=k$,
	\[
	\left(
	\mathbb E\tnorm{\widetilde\zeta}
	\right)^2
	\geq
	k-1,
	\]
	and therefore
	\begin{equation*}
		\mathbb E
		\tnorm{\widetilde\zeta}
		\geq
		\sqrt{n-d}-1.
	\end{equation*}
	Jensen's inequality similarly gives
	\begin{equation*}
		\mathbb E
		\tnorm{\upsilon}
		\leq
		\sqrt d.
	\end{equation*}
	Combining these bounds,
	\begin{equation}
		\label{ao expectation bound}
		\mathbb E
		\left[
		\tnorm{\widetilde\zeta}
		-
		\tnorm{\upsilon}
		\right]
		\geq
		\sqrt{n-d}
		-
		\sqrt d
		-
		1.
	\end{equation}
	
	The map
	\[
	(u,v)
	\longmapsto
	\tnorm{u}-\tnorm{v}
	\]
	is $\sqrt{2}$-Lipschitz with respect to the Euclidean norm on the
	concatenated vector. Hence, by
	Lemma~\ref{Gaussian Lipschitz concentration auxiliary lemma}, for every
	$s>0$,
	\begin{equation}
		\label{ao concentration}
		\mathbb P
		\left(
		\tnorm{\widetilde\zeta}
		-
		\tnorm{\upsilon}
		<
		\mathbb E
		\left[
		\tnorm{\widetilde\zeta}
		-
		\tnorm{\upsilon}
		\right]
		-s
		\right)
		\leq
		\exp
		\left(
		-\frac{s^2}{4}
		\right).
	\end{equation}
	Combining
	\eqref{ao expectation bound} and
	\eqref{ao concentration}, and then applying
	\eqref{cgmt application}, gives
	\begin{equation}
		\label{noncentered gaussian singular value bound}
		\mathbb P
		\left(
		\sigma_{\min}
		\left(
		\widetilde M+\widetilde G
		\right)
		\geq
		\sqrt{n-d}
		-
		\sqrt d
		-
		1
		-
		s
		\right)
		\geq
		1
		-
		2
		\exp
		\left(
		-\frac{s^2}{4}
		\right).
	\end{equation}
	
	We apply
	\eqref{noncentered gaussian singular value bound}
	conditionally on $M$ in
	\eqref{noncentered gaussian block matrix}, with
	\[
	\widetilde M
	=
	\alpha_{\lengthofdiscrete}^{-1/2}M,
	\qquad
	\widetilde G
	=
	G,
	\qquad
	d=\dimstate.
	\]
	Since $M$ is independent of $G$, conditionally on $M$ the matrix
	$\alpha_{\lengthofdiscrete}^{-1/2}M$ is deterministic. Taking
	\[
	s
	=
	2\sqrt{
		\log\left(\frac{2}{\delta}\right)
	}
	\]
	gives, with probability at least $1-\delta$,
	\begin{equation}
		\label{smallest singular value block averages}
		\sigma_{\min}(\mathbf{\Phi})
		\geq
		\sqrt{\alpha_{\lengthofdiscrete}}
		\left[
		\sqrt{n-\dimstate}
		-
		\sqrt{\dimstate}
		-
		1
		-
		2\sqrt{
			\log\left(\frac{2}{\delta}\right)
		}
		\right].
	\end{equation}
	
	In particular, if
	\begin{equation}
		\label{sample size block excitation}
		n
		\geq
		64
		\left(
		\dimstate
		+
		\log\left(\frac{1}{\delta}\right)
		\right),
	\end{equation}
	then the bracket in
	\eqref{smallest singular value block averages} is at least
	$\sqrt n/4$. Hence
	\begin{equation}
		\label{lower bound block average covariance}
		\sum_{i=1}^{\numberofrealization}
		\sum_{j=0}^{N_T-1}
		\Phi_j^{(i)}
		(\Phi_j^{(i)})^\top
		=
		\mathbf{\Phi}^\top\mathbf{\Phi}
		\succeq
		\frac{
			\alpha_{\lengthofdiscrete}n
		}{16}
		\mathbb{I}_{\dimstate}.
	\end{equation}
	
	It remains to compare the block averages with the aggregate state
	sample covariance matrix. For every block, the matrix
	Cauchy--Schwarz inequality gives
	\[
	\Phi_j^{(i)}
	(\Phi_j^{(i)})^\top
	\preceq
	\int_{t_j+1}^{t_j+1+h_{\lengthofdiscrete}}
	\state_t^{(i)}
	(\state_t^{(i)})^\top
	\,dt.
	\]
	Since the measurement intervals are disjoint,
	\begin{equation}
		\label{state covariance dominates block averages}
		V_{\numberofrealization,T}
		\succeq
		\sum_{i=1}^{\numberofrealization}
		\sum_{j=0}^{N_T-1}
		\Phi_j^{(i)}
		(\Phi_j^{(i)})^\top.
	\end{equation}
	
	Define
	\begin{equation*}
	K_0
	=
	\sup_{0<h\leq h_0}
	\tnorm{
		e^{\dynamicA(1+h)}
	}.
	\end{equation*}
	By \eqref{semigroup Jordan bound},
	\[
	K_0
	\leq
	R_{\dynamicA}
	\sup_{0<h\leq h_0}
	\left(1+(1+h)^{l_{\dynamicA}-1}\right)
	e^{\lambda_{\dynamicA}(1+h)},
	\]
	where $R_{\dynamicA}$, $l_{\dynamicA}$, and
	$\lambda_{\dynamicA}$ are defined in Lemma~\ref{eigmaxlemma}.
	Then
	\[
	\alpha_{\lengthofdiscrete}
	\geq
	\frac{
		\kappa\sigma^2
		\lengthofdiscrete h_0
	}{
		16(1+K_0)^2
	}.
	\]
	Moreover, for $T\geq2(1+h_0)$,
	\[
	N_T
	=
	\left\lfloor
	\frac{T}{1+h_{\lengthofdiscrete}}
	\right\rfloor
	\geq
	\frac{T}{2(1+h_0)}.
	\]
	Combining
	\eqref{lower bound block average covariance} and
	\eqref{state covariance dominates block averages} therefore gives
	\[
	V_{\numberofrealization,T}
	\succeq
	a_x
	\kappa
	\sigma^2
	\lengthofdiscrete
	\numberofrealization T
	\mathbb{I}_{\dimstate},
	\]
	where
	\begin{equation}
	\label{explicit state covariance lower constant}
	a_x
	=
	\frac{
		h_0
	}{
		512
		(1+h_0)
		(1+K_0)^2
	}.
	\end{equation}
 Finally,
	\eqref{sample size block excitation} is implied by
	\[
	\numberofrealization T
	\geq
	b_x
	\left(
	\dimstate
	+
	\log\left(\frac{1}{\delta}\right)
	\right).
	\]
	Here one may take
	\begin{equation}
	\label{explicit state covariance sample constant}
	b_x
	=
	128(1+h_0).
	\end{equation}
	This proves the result.
\end{proof}

\begin{lemma}
	\label{linear growth of state input covariance}
	
	Let
	\begin{equation*}
		\mathcal{V}_{\numberofrealization,T}
		=
		\sum_{i=1}^{\numberofrealization}
		\int_0^T
		\begin{bmatrix}
			\state_t^{(i)}\\
			\actionU_t^{(i)}
		\end{bmatrix}
		\begin{bmatrix}
			\state_t^{(i)}\\
			\actionU_t^{(i)}
		\end{bmatrix}^{\!\top}
		dt,
	\end{equation*}
	and define $\chi_{\lengthofdiscrete}
	=
	\kappa\lengthofdiscrete\wedge1.$
	There exist positive constants $a_{\mathcal V}$, $b_{\mathcal V}$, and
	$\lengthofdiscrete_0$ such that, for every
	$0<\lengthofdiscrete<\lengthofdiscrete_0$ and
	$\delta\in(0,1)$, with probability at least $1-\delta$,
	\begin{equation*}
		\mathcal{V}_{\numberofrealization,T}
		\succeq
		a_{\mathcal V}
		\chi_{\lengthofdiscrete}
		\sigma^2
		\numberofrealization T
		\mathbb{I}_{\dimstate+\dimaction},
	\end{equation*}
	provided
	\begin{equation}
	\label{joint covariance sample size condition}
	\numberofrealization T
	\geq
	b_{\mathcal V}
	\left[
	\dimstate+\dimaction
	+
	\log\left(\frac{1}{\delta}\right)
	+
	\log\left(
	1+
	\frac{
		\initialstatebound^2+c^2
	}{
		\sigma^2
	}
	\right)
	\right]
	\end{equation}
	and $T$ satisfies \eqref{state covariance minimum horizon}. The constants
	$a_{\mathcal V}$, $b_{\mathcal V}$, and $\lengthofdiscrete_0$ are defined
	in \eqref{explicit joint covariance lower constant},
	\eqref{explicit joint covariance sample constant}, and
	\eqref{joint covariance sampling threshold}, respectively.
\end{lemma}

	\begin{proof}
		Write
		\begin{equation*}
			\mathcal{V}_{\numberofrealization,T}
			=
			\begin{bmatrix}
				V_{\numberofrealization,T}
				&
				M_{\numberofrealization,T}
				\\
				M_{\numberofrealization,T}^\top
				&
				W_{\numberofrealization,T}
			\end{bmatrix},
		\end{equation*}
		where
		\[
		V_{\numberofrealization,T}
		=
		\sum_{i=1}^{\numberofrealization}
		\int_0^T
		\state_t^{(i)}
		(\state_t^{(i)})^\top
		\,dt,
		\]
		\[
		W_{\numberofrealization,T}
		=
		\sum_{i=1}^{\numberofrealization}
		\int_0^T
		\actionU_t^{(i)}
		(\actionU_t^{(i)})^\top
		\,dt,
		\]
		and
		\[
		M_{\numberofrealization,T}
		=
		\sum_{i=1}^{\numberofrealization}
		\int_0^T
		\state_t^{(i)}
		(\actionU_t^{(i)})^\top
		\,dt.
		\]
		For
		$v=(v_1,v_2)
		\in
		\mathbb{R}^{\dimstate}
		\times
		\mathbb{R}^{\dimaction}$,
		\begin{equation}
			\label{quadratic form of state input covariance}
			\begin{split}
				v^\top
				\mathcal{V}_{\numberofrealization,T}
				v
				={}&
				v_1^\top
				V_{\numberofrealization,T}
				v_1
				+
				2v_1^\top
				M_{\numberofrealization,T}
				v_2\\
				&+
				v_2^\top
				W_{\numberofrealization,T}
				v_2.
			\end{split}
		\end{equation}
		Below, we lower bound the two diagonal blocks,
		$V_{\numberofrealization,T}$ and
		$W_{\numberofrealization,T}$, and then control the cross term
		$v_1^\top M_{\numberofrealization,T}v_2$.
		
		\medskip
		\noindent\textit{State covariance.}
		By Lemma~\ref{minimum eigenvalue lemma}, applied at confidence level
		$\delta/4$, on an event of probability at least $1-\delta/4$,
		\begin{equation}
			\label{state covariance lower bound for joint covariance}
			V_{\numberofrealization,T}
			\succeq
			a_x
			\kappa
			\lengthofdiscrete
			\sigma^2
			\numberofrealization T
			\mathbb{I}_{\dimstate}.
		\end{equation}
		
		\medskip
		\noindent\textit{Input covariance.}
		Let
		\[
		n_T
		=
		\left\lfloor
		\frac{T}{\lengthofdiscrete}
		\right\rfloor.
		\]
		Since
		$\actionU_t^{(i)}=\normalinput_k^{(i)}$
		on
		$[k\lengthofdiscrete,(k+1)\lengthofdiscrete)$,

		\begin{equation*}
				\begin{split}
				W_{\numberofrealization,T}
				={}&
				\lengthofdiscrete
				\sum_{i=1}^{\numberofrealization}
				\sum_{k=0}^{n_T-1}
				\normalinput_k^{(i)}
				(\normalinput_k^{(i)})^\top\\
				&+
				(T-n_T\lengthofdiscrete)
				\sum_{i=1}^{\numberofrealization}
				\normalinput_{n_T}^{(i)}
				(\normalinput_{n_T}^{(i)})^\top.
			\end{split}
		\end{equation*}

		The second term is positive semidefinite, so
		\[
		W_{\numberofrealization,T}
		\succeq
		\lengthofdiscrete
		\sum_{i=1}^{\numberofrealization}
		\sum_{k=0}^{n_T-1}
		\normalinput_k^{(i)}
		(\normalinput_k^{(i)})^\top.
		\]
		
		By Lemma~\ref{covariance matrix estimation vershynin} and a union
		bound, on an event of probability at least $1-\delta/4$,
		\begin{equation*}
			\frac{\sigma^2}{2}
			\mathbb{I}_{\dimaction}
			\preceq
			\frac{1}{
				\numberofrealization n_T
			}
			\sum_{i=1}^{\numberofrealization}
			\sum_{k=0}^{n_T-1}
			\normalinput_k^{(i)}
			(\normalinput_k^{(i)})^\top
			\preceq
			\frac{3\sigma^2}{2}
			\mathbb{I}_{\dimaction},
		\end{equation*}
		and
		\begin{equation}
			\label{aggregate gaussian input covariance upper bound}
			\frac{1}{\numberofrealization(n_T+1)}
			\sum_{i=1}^{\numberofrealization}
			\sum_{k=0}^{n_T}
			\normalinput_k^{(i)}
			(\normalinput_k^{(i)})^\top
			\preceq
			\frac{3\sigma^2}{2}
			\mathbb{I}_{\dimaction},
		\end{equation}
		provided
		\begin{equation}
		\label{gaussian input sample condition}
		\numberofrealization n_T
		\geq
		b_{\mathrm G}
		\left[
		\dimaction+\log\left(\frac8\delta\right)
		\right],
		\end{equation}
		where $b_{\mathrm G}>0$ is universal. In particular,
		\[
		W_{\numberofrealization,T}
		\succeq
		\frac{\sigma^2}{2}
		\numberofrealization n_T
		\lengthofdiscrete
		\mathbb{I}_{\dimaction}.
		\]
		For $T\geq2\lengthofdiscrete$,
		\[
		n_T\lengthofdiscrete
		\geq
		T-\lengthofdiscrete
		\geq
		\frac{T}{2},
		\]
		and consequently
		\begin{equation}
			\label{input covariance final lower bound}
			W_{\numberofrealization,T}
			\succeq
			\frac{
				\sigma^2
				\numberofrealization T
			}{4}
			\mathbb{I}_{\dimaction}.
		\end{equation}
		
		\medskip
		\noindent\textit{Cross covariance.}
		For
		$t\in
		[k\lengthofdiscrete,(k+1)\lengthofdiscrete)$,
		we have
		\[
		\state_t^{(i)}
		=
		e^{\dynamicA(t-k\lengthofdiscrete)}
		\state_{k\lengthofdiscrete}^{(i)}
		+
		\int_{k\lengthofdiscrete}^{t}
		e^{\dynamicA(t-s)}
		\controlB\normalinput_k^{(i)}
		\,ds
		+
		\int_{k\lengthofdiscrete}^{t}
		e^{\dynamicA(t-s)}
		C_s\,d\WeinerPP_s^{(i)}.
		\]
		Write
		\[
		\state_t^{(i)}
		=
		Y_t^{(i)}
		+
		\mathcal{E}_t^{(i)},
		\]
		where
		\begin{equation*}
			\begin{split}
				Y_t^{(i)}
				={}&
				e^{\dynamicA(t-k\lengthofdiscrete)}
				\state_{k\lengthofdiscrete}^{(i)}
				+
				\int_{k\lengthofdiscrete}^{t}
				e^{\dynamicA(t-s)}
				C_s\,d\WeinerPP_s^{(i)},\\
				\mathcal{E}_t^{(i)}
				={}&
				\int_{k\lengthofdiscrete}^{t}
				e^{\dynamicA(t-s)}
				\controlB\normalinput_k^{(i)}
				\,ds.
			\end{split}
		\end{equation*}
		The process $Y_t^{(i)}$ depends only on
		$\state_{k\lengthofdiscrete}^{(i)}$ and on the Wiener increments
		over the current interval, both independent of
		$\normalinput_k^{(i)}$. The remainder
		$\mathcal E_t^{(i)}$ carries the entire dependence of the state on
		the current input. Therefore,
		\begin{equation*}
			M_{\numberofrealization,T}
			=
			K_{\numberofrealization,T}
			+
			L_{\numberofrealization,T},
		\end{equation*}
		where
		\[
		K_{\numberofrealization,T}
		=
		\sum_{i=1}^{\numberofrealization}
		\sum_{k=0}^{n_T}
		\left(
		\int_{I_k}
		Y_t^{(i)}\,dt
		\right)
		(\normalinput_k^{(i)})^\top
		\]
		and
		\[
		L_{\numberofrealization,T}
		=
		\sum_{i=1}^{\numberofrealization}
		\sum_{k=0}^{n_T}
		\left(
		\int_{I_k}
		\mathcal E_t^{(i)}\,dt
		\right)
		(\normalinput_k^{(i)})^\top,
		\]
		with
		\[
		I_k
		=
		[k\lengthofdiscrete,
		((k+1)\lengthofdiscrete)\wedge T).
		\]
		
		Define the self-normalizer
		\[
		V_{\numberofrealization,T}^{Y}
		=
		\sum_{i=1}^{\numberofrealization}
		\sum_{k=0}^{n_T}
		\left(
		\int_{I_k}Y_t^{(i)}\,dt
		\right)
		\left(
		\int_{I_k}Y_t^{(i)}\,dt
		\right)^\top.
		\]
		We first derive the comparison
		\begin{equation}
			\label{V Y comparison for joint covariance}
			V_{\numberofrealization,T}^{Y}
			\preceq
			2\lengthofdiscrete
			V_{\numberofrealization,T}
			+
			2b_E
			\lengthofdiscrete^3
			\sigma^2
			\numberofrealization T
			\mathbb{I}_{\dimstate}.
		\end{equation}
		
		Indeed, since
		$Y_t^{(i)}=\state_t^{(i)}-\mathcal E_t^{(i)}$, we have
		\[
		Y_t^{(i)}
		(Y_t^{(i)})^\top
		\preceq
		2\state_t^{(i)}
		(\state_t^{(i)})^\top
		+
		2\mathcal E_t^{(i)}
		(\mathcal E_t^{(i)})^\top.
		\]
		For $0<\lengthofdiscrete\leq1$, let
		\begin{equation}
			\label{definition of local matrix exponential bound}
			E_{\dynamicA}
			=
			\sup_{0\leq s\leq1}
			\tnorm{e^{\dynamicA s}}
			\leq
			e^{\tnorm{\dynamicA}}.
		\end{equation}
		For
		$t=k\lengthofdiscrete+r$,
		$0\leq r\leq\lengthofdiscrete$, define
		\[
		H_r
		=
		\int_0^r
		e^{\dynamicA(r-s)}
		\controlB\,ds.
		\]
		Then
		\[
		\mathcal E_t^{(i)}
		=
		H_r\normalinput_k^{(i)},
		\qquad
		\tnorm{H_r}
		\leq
		E_{\dynamicA}
		\tnorm{\controlB}r.
		\]
		Using \eqref{aggregate gaussian input covariance upper bound} and
		$(n_T+1)\lengthofdiscrete\leq T+\lengthofdiscrete\leq3T/2$ gives
		\[
		\begin{aligned}
			&
			\sum_{i=1}^{\numberofrealization}
			\sum_{k=0}^{n_T}
			\int_{I_k}
			\mathcal E_t^{(i)}
			(\mathcal E_t^{(i)})^\top
			\,dt\\
			&\qquad\preceq
			\int_0^{\lengthofdiscrete}
			H_r
			\left(
			\sum_{i=1}^{\numberofrealization}
			\sum_{k=0}^{n_T}
			\normalinput_k^{(i)}
			(\normalinput_k^{(i)})^\top
			\right)
			H_r^\top
			\,dr\\
			&\qquad\preceq
			b_E
			\lengthofdiscrete^2
			\sigma^2
			\numberofrealization T
			\mathbb{I}_{\dimstate},
		\end{aligned}
		\]
		where we may take
		\begin{equation*}
			b_E
			=
			\frac34
			E_{\dynamicA}^2
			\tnorm{\controlB}^2.
		\end{equation*}
		Thus
		\[
		\sum_{i=1}^{\numberofrealization}
		\int_0^T
		\mathcal E_t^{(i)}
		(\mathcal E_t^{(i)})^\top
		\,dt
		\preceq
		b_E
		\lengthofdiscrete^2
		\sigma^2
		\numberofrealization T
		\mathbb{I}_{\dimstate}.
		\]
		It follows that
		\[
		\sum_{i=1}^{\numberofrealization}
		\int_0^T
		Y_t^{(i)}
		(Y_t^{(i)})^\top
		\,dt
		\preceq
		2V_{\numberofrealization,T}
		+
		2b_E
		\lengthofdiscrete^2
		\sigma^2
		\numberofrealization T
		\mathbb{I}_{\dimstate}.
		\]
		Applying the matrix Cauchy--Schwarz inequality on each interval
		$I_k$, whose length is at most $\lengthofdiscrete$, and then summing
		over $i$ and $k$ gives
		\[
		V_{\numberofrealization,T}^{Y}
		\preceq
		2\lengthofdiscrete
		V_{\numberofrealization,T}
		+
		2b_E
		\lengthofdiscrete^3
		\sigma^2
		\numberofrealization T
		\mathbb{I}_{\dimstate},
		\]
		which proves \eqref{V Y comparison for joint covariance}.
		
		We next control $K_{\numberofrealization,T}$. Write
		\[
		\normalinput_k^{(i)}
		=
		\sigma\zeta_k^{(i)},
		\qquad\text{with}\qquad
		\zeta_k^{(i)}
		\overset{\mathrm{i.i.d.}}{\sim}
		\mathbb{N}
		\left(
		0,
		\mathbb{I}_{\dimaction}
		\right).
		\]
		Moreover, let
		\[
		\bar V_{\numberofrealization,T}^{Y}
		=
		V_{\numberofrealization,T}^{Y}
		+
		\eta_Y
		\mathbb{I}_{\dimstate},
		\qquad\text{and}\qquad
		\eta_Y
		=
		b_E
		\lengthofdiscrete^3
		\sigma^2
		\numberofrealization T.
		\]
		Applying the self-normalized martingale bound to the Gaussian inputs
		$\{\zeta_k^{(i)}\}$, together with the same covering argument over
		$v_2\in\mathcal S^{\dimaction-1}$, gives,
		on an event of probability at least $1-\delta/4$,
		\begin{equation*}
			\tnorm{
				(\bar V_{\numberofrealization,T}^{Y})^{-1/2}
				K_{\numberofrealization,T}
			}
			\leq
			\beta_{\numberofrealization,T},
		\end{equation*}
		where
		\begin{equation}
			\label{definition of beta T joint covariance}
			\beta_{\numberofrealization,T}^2
			=
			8\sigma^2
			\log
			\left(
			\frac{
				5^{\dimaction}
				\det(
				\bar V_{\numberofrealization,T}^{Y}
				)^{1/2}
			}{
				(\delta/4)
				\det(
				\eta_Y
				\mathbb{I}_{\dimstate}
				)^{1/2}
			}
			\right).
		\end{equation}

		Combining
		\eqref{V Y comparison for joint covariance}
		with the definition of $\eta_Y$ gives
		\[
		\bar V_{\numberofrealization,T}^{Y}
		\preceq
		2\lengthofdiscrete
		V_{\numberofrealization,T}
		+
		3b_E
		\lengthofdiscrete^3
		\sigma^2
		\numberofrealization T
		\mathbb{I}_{\dimstate}.
		\]
		Consequently,
		\[
		\begin{aligned}
			2
			\left|
			v_1^\top
			K_{\numberofrealization,T}
			v_2
			\right|
			\leq{}&
			2\beta_{\numberofrealization,T}
			\sqrt{
				2\lengthofdiscrete
				v_1^\top
				V_{\numberofrealization,T}
				v_1
			}
			\tnorm{v_2}\\
			&+
			2\beta_{\numberofrealization,T}
			\sqrt{
				3b_E
				\lengthofdiscrete^3
				\sigma^2
				\numberofrealization T
			}
			\tnorm{v_1}
			\tnorm{v_2}.
		\end{aligned}
		\]
		Applying Young's inequality to the first term gives
		\[
		2\beta_{\numberofrealization,T}
		\sqrt{
			2\lengthofdiscrete
			v_1^\top
			V_{\numberofrealization,T}
			v_1
		}
		\tnorm{v_2}
		\leq
		\frac14
		v_1^\top
		V_{\numberofrealization,T}
		v_1
		+
		8\lengthofdiscrete
		\beta_{\numberofrealization,T}^2
		\tnorm{v_2}^2.
		\]
		Applying Young's inequality to the second term yields
		\[
		\begin{aligned}
			&
			2\beta_{\numberofrealization,T}
			\sqrt{
				3b_E
				\lengthofdiscrete^3
				\sigma^2
				\numberofrealization T
			}
			\tnorm{v_1}
			\tnorm{v_2}\\
			&\qquad\leq
			b_K
			\lengthofdiscrete^2
			\sigma^2
			\numberofrealization T
			\tnorm{v_1}^2
			+
			b_K
			\lengthofdiscrete
			\beta_{\numberofrealization,T}^2
			\tnorm{v_2}^2
		\end{aligned}
		\]
		where we may take
		\begin{equation}
			\label{explicit stochastic cross covariance constant}
			b_K
			=
			8\vee(3b_E).
		\end{equation}
		Therefore,
		\begin{equation}
			\label{K cross term final bound}
			\begin{split}
				2
				\left|
				v_1^\top
				K_{\numberofrealization,T}
				v_2
				\right|
				\leq{}&
				\frac14
				v_1^\top
				V_{\numberofrealization,T}
				v_1\\
				&+
				b_K
				\lengthofdiscrete^2
				\sigma^2
				\numberofrealization T
				\tnorm{v_1}^2\\
				&+
				b_K
				\lengthofdiscrete
				\beta_{\numberofrealization,T}^2
				\tnorm{v_2}^2.
			\end{split}
		\end{equation}
		
		By the determinant estimate in Lemma~\ref{self normalization lemma},
		together with the covariance upper bound in
		Lemma~\ref{eigmaxlemma}, there exist constants
		$b_{\mathrm{sn},1}, b_{\mathrm{sn},2} > 0$, depending only on the
		fixed model parameters, such that
		\begin{equation}
		\label{self normalized beta upper bound joint covariance}
		\beta_{\numberofrealization,T}^2
		\leq
		\sigma^2
		\left[
		b_{\mathrm{sn},1}T
		+
		b_{\mathrm{sn},2}
		\left(
		\dimstate+\dimaction
		+
		\log\left(\frac{4}{\delta}\right)
		+
		\log(1+\numberofrealization)
		+
		\log\left(
		1+
		\frac{
			\initialstatebound^2+c^2
		}{
			\sigma^2
		}
		\right)
		\right)
		\right].
		\end{equation}
		The constants arise from $R_{\dynamicA}$, $\Phi_0$, $\Phi_1$,
		$K_{\lengthofdiscrete}$, and $B_{\lengthofdiscrete}$ in
		\eqref{definition local semigroup bound}--\eqref{definition Phi one}.
		These quantities enter through the logarithm in
		\eqref{definition of beta T joint covariance}: possible exponential
		growth contributes the term $b_{\mathrm{sn},1}T$, while the remaining
		dependence is logarithmic and collected in $b_{\mathrm{sn},2}$.
		Define
		\begin{equation}
			\label{explicit joint covariance sample constant}
			b_{\mathcal V}
			=
			2b_x
			\vee
			8b_{\mathrm G}
			\vee
			64b_Kb_{\mathrm{sn},2},
		\end{equation}
		where $b_x$, $b_{\mathrm G}$, $b_K$, and $b_{\mathrm{sn},2}$ are
		given in \eqref{explicit state covariance sample constant},
		\eqref{gaussian input sample condition},
		\eqref{explicit stochastic cross covariance constant}, and
		\eqref{self normalized beta upper bound joint covariance},
		respectively. The first two terms ensure the state- and
		input-covariance sample-size conditions. Since
		$\log(1+\numberofrealization)
		\leq\numberofrealization\log2$ and $T\geq2(1+h_0)$, the sample-size
		condition in the statement and the first two conditions in
		\eqref{joint covariance sampling threshold} give
		\[
		b_K
		\lengthofdiscrete
		\beta_{\numberofrealization,T}^2
		\leq
		\frac1{16}
		\sigma^2
		\numberofrealization T.
		\]
		
		We finally control
		$L_{\numberofrealization,T}$. For a complete control interval,
		\[
		\int_{k\lengthofdiscrete}^{(k+1)\lengthofdiscrete}
		\mathcal E_t^{(i)}\,dt
		=
		J_{\lengthofdiscrete}
		\normalinput_k^{(i)},
		\]
		where
		\[
		J_{\lengthofdiscrete}
		=
		\int_0^{\lengthofdiscrete}
		\int_0^r
		e^{\dynamicA(r-s)}
		\controlB\,ds\,dr.
		\]
		By \eqref{definition of local matrix exponential bound},
		\[
		\tnorm{
			J_{\lengthofdiscrete}
		}
		\leq
		\frac{
			E_{\dynamicA}
			\tnorm{\controlB}
		}{2}
		\lengthofdiscrete^2.
		\]
		Hence, using \eqref{aggregate gaussian input covariance upper bound},
		\begin{equation}
			\label{L T operator norm bound}
			\tnorm{
				L_{\numberofrealization,T}
			}
			\leq
			b_L
			\lengthofdiscrete
			\sigma^2
			\numberofrealization T,
		\end{equation}
		where we may take
		\begin{equation}
			\label{explicit deterministic cross covariance constant}
			b_L
			=
			2
			E_{\dynamicA}
			\tnorm{\controlB}.
		\end{equation}
		
		By \eqref{state covariance lower bound for joint covariance},
		\[
		\tnorm{v_1}
		\leq
		\frac{
			\sqrt{
				v_1^\top
				V_{\numberofrealization,T}
				v_1
			}
		}{
			\sqrt{
				a_x
				\kappa
				\lengthofdiscrete
				\sigma^2
				\numberofrealization T
			}
		}.
		\]
		Substituting this inequality into
		\eqref{L T operator norm bound} and applying Young's inequality gives
		\begin{equation}
			\label{L cross term final bound}
			2
			\left|
			v_1^\top
			L_{\numberofrealization,T}
			v_2
			\right|
			\leq
			\frac14
			v_1^\top
			V_{\numberofrealization,T}
			v_1
			+
			b_L'
			\frac{
				\lengthofdiscrete
			}{
				\kappa
			}
			\sigma^2
			\numberofrealization T
			\tnorm{v_2}^2,
		\end{equation}
		where
		\[
		b_L'
		=
		\frac{4b_L^2}{a_x}.
		\]
		Thus $b_L'$ is determined by $b_L$ in
		\eqref{explicit deterministic cross covariance constant} and $a_x$
		in \eqref{explicit state covariance lower constant}.
		
		Putting
		\eqref{quadratic form of state input covariance},
		\eqref{K cross term final bound}, and
		\eqref{L cross term final bound} together gives
		\[
		\begin{aligned}
			v^\top
			\mathcal V_{\numberofrealization,T}
			v
			\geq{}&
			\frac12
			v_1^\top
			V_{\numberofrealization,T}
			v_1
			+
			v_2^\top
			W_{\numberofrealization,T}
			v_2\\
			&-
			b_K
			\lengthofdiscrete^2
			\sigma^2
			\numberofrealization T
			\tnorm{v_1}^2\\
			&-
			\left(
			\frac1{16}
			+
			b_L'
			\frac{\lengthofdiscrete}{\kappa}
			\right)
			\sigma^2
			\numberofrealization T
			\tnorm{v_2}^2.
		\end{aligned}
		\]
		Using
		\eqref{state covariance lower bound for joint covariance} and
		\eqref{input covariance final lower bound},
		\[
		\begin{aligned}
			v^\top
			\mathcal V_{\numberofrealization,T}
			v
			\geq{}&
			\left(
			\frac{
				a_x\kappa\lengthofdiscrete
			}{2}
			-
			b_K\lengthofdiscrete^2
			\right)
			\sigma^2
			\numberofrealization T
			\tnorm{v_1}^2\\
			&+
			\left(
			\frac{3}{16}
			-
			b_L'
			\frac{\lengthofdiscrete}{\kappa}
			\right)
			\sigma^2
			\numberofrealization T
			\tnorm{v_2}^2.
		\end{aligned}
		\]
Choose $0<\lengthofdiscrete_0\leq1$, no larger than the sampling
		threshold in Lemma~\ref{minimum eigenvalue lemma}, such that
		\begin{equation}
			\label{joint covariance sampling threshold}
			\begin{gathered}
				b_Kb_{\mathrm{sn},1}\lengthofdiscrete_0
				\leq
				\frac1{64},
				\qquad
				\frac{
					b_Kb_{\mathrm{sn},2}\log2
				}{
					2(1+h_0)
				}
				\lengthofdiscrete_0
				\leq
				\frac1{64},
				\\
				b_K\lengthofdiscrete_0
				\leq
				\frac{a_x\kappa}{4},
				\qquad\text{and}\qquad
				b_L'
				\frac{\lengthofdiscrete_0}{\kappa}
				\leq
				\frac1{16}.
			\end{gathered}
		\end{equation}
		Then
		\[
		v^\top
		\mathcal V_{\numberofrealization,T}
		v
		\geq
		\frac{
			a_x\kappa\lengthofdiscrete
		}{4}
		\sigma^2
		\numberofrealization T
		\tnorm{v_1}^2
		+
		\frac18
		\sigma^2
		\numberofrealization T
		\tnorm{v_2}^2.
		\]
		Consequently,
		\[
		\mathcal V_{\numberofrealization,T}
		\succeq
		a_{\mathcal V}
		\left(
		\kappa\lengthofdiscrete\wedge1
		\right)
		\sigma^2
		\numberofrealization T
		\mathbb{I}_{\dimstate+\dimaction},
		\]
		where
		\begin{equation}
		\label{explicit joint covariance lower constant}
		a_{\mathcal V}
		=
		\min
		\left(
		\frac{a_x}{4},
		\frac18
		\right).
		\end{equation}
		Taking a union bound over the events introduced above completes the
		proof.
	\end{proof}

	\subsubsection{Concentration of the Belief Distribution}
	\label{app:identification-proof}
	For $\varepsilon_{N}=(8eN)^{-1}$, define
	\begin{equation}
		\label{explicit aggregate covariance upper function}
		\begin{split}
		\overline{\Lambda}_{N,T}
		=
		NT\Bigg\{&
		\left[
		K_{\lengthofdiscrete}b_{\state}(T,\varepsilon_N)
		+
		B_{\lengthofdiscrete}b_{\actionU}(T,\varepsilon_N)
		+
		b_{\WeinerPP}(T,\varepsilon_N)
		\right]^2
		+
		\frac{3\sigma^2}{2}
		\Bigg\},
		\end{split}
	\end{equation}
	where the component quantities are given in
	\eqref{definition local semigroup bound}--\eqref{definition state grid bound},
	and let
	\begin{equation*}
		\mathcal L_{N,T}
		=
		1+\log4+\log(1+\overline{\Lambda}_{N,T}).
	\end{equation*}
	Throughout this subsection, let
	$\chi_{\lengthofdiscrete}=\kappa\lengthofdiscrete\wedge1$, take
	$\Sigma_0=\mathbb I_{\dimstate+\dimaction}$ and $\Gamma_0=0$, and
	draw $\sampleparameter$ according to \eqref{belief update}.
	
\begin{lemma}[Belief-distribution concentration]
	\label{lem:posterior}
	For every $\delta\in(0,1)$ satisfying the
	conditions of Lemma~\ref{linear growth of state input covariance} and
	\begin{equation}
		\label{identification covariance magnitude condition}
		a_{\mathcal V}\chi_{\lengthofdiscrete}
		\sigma^2NT
		\geq
		1\vee
		\frac{
			\tnorm{\extendedmatrix}^2
		}{
			c^2(\dimstate+\dimaction)
		},
	\end{equation}
	with probability at least $1-\delta$,
	\begin{equation}
		\label{explicit parameter concentration bound}
		\tnorm{\extendedmatrix-\sampleparameter}^2
		\leq
		b_{\mathrm{id}}
		\frac{
		(\dimstate+\dimaction)c^2
		\left[
		\mathcal L_{N,T}+4\log(1/\delta)
		\right]
		}{
		\chi_{\lengthofdiscrete}NT\sigma^2
		},
	\end{equation}
	where
	\begin{equation}
		\label{explicit identification constant}
		b_{\mathrm{id}}
		=
		\frac{100}{a_{\mathcal V}},
	\end{equation}
	with $a_{\mathcal V}$ defined in
	\eqref{explicit joint covariance lower constant}.
\end{lemma}
	
	\begin{proof}
		For each realization
		$i\in\{1,\ldots,\numberofrealization\}$, let
		\[
		\extendedstate_t^{(i)}
		=
		\begin{bmatrix}
			\state_t^{(i)}\\
			\actionU_t^{(i)}
		\end{bmatrix},
		\]
		and define the aggregate state--input covariance and noise martingale by
		\begin{equation*}
			\mathcal V_{\numberofrealization,T}
			=
			\sum_{i=1}^{\numberofrealization}
			\int_0^T
			\extendedstate_t^{(i)}
			\extendedstate_t^{(i)\top}
			\,dt
		\end{equation*}
		and
		\begin{equation*}
			S_{\numberofrealization,T}
			=
			\sum_{i=1}^{\numberofrealization}
			\int_0^T
			\extendedstate_t^{(i)}
			\,d\WeinerPP_t^{(i)\top}C_t^\top.
		\end{equation*}
		Under the preceding choices,
		\begin{equation*}
			\Sigma(T)
			=
			\mathcal V_{\numberofrealization,T}
			+
			\mathbb{I}_{\dimstate+\dimaction}.
		\end{equation*}
		Substituting the state equation into \eqref{belief mean} and using
		$\mathcal V_{\numberofrealization,T}=\Sigma(T)-\mathbb I$ gives
		\begin{equation}
			\label{posterior mean error identity}
			\extendedmatrix-\Gamma(T)
			=
			\Sigma(T)^{-1}
			\left(
			\extendedmatrix-S_{\numberofrealization,T}
			\right).
		\end{equation}
		By Lemma~\ref{linear growth of state input covariance}, on an event
		of probability at least $1-\delta/4$,
		\begin{equation*}
			\mathcal V_{\numberofrealization,T}
			\succeq
			a_{\mathcal V}
			\chi_{\lengthofdiscrete}
			\sigma^2
			\numberofrealization T
			\mathbb{I}_{\dimstate+\dimaction}.
		\end{equation*}
		Let
		\[
		\Lambda_{\numberofrealization,T}
		=
		\lambda_{\max}
		\left(
		\mathcal V_{\numberofrealization,T}
		\right).
		\]
		For unit vectors $v$ and $w$, the quadratic variation of the scalar
		martingale $v^\top S_{\numberofrealization,t}w$ satisfies
		\[
		\left\langle v^\top S_{\numberofrealization,\cdot}w
		\right\rangle_T
		\leq
		c^2v^\top\mathcal V_{\numberofrealization,T}v.
		\]
		Thus Lemma~\ref{self normalization lemma} and the covering argument
		give, with probability at least $1-\delta/4$,
		\begin{equation}
			\label{aggregate self normalization bound}
			\tnorm{
				\Sigma(T)^{-1/2}
				S_{\numberofrealization,T}
			}
			\leq
			c\,\beta_S(\numberofrealization,T,\delta),
		\end{equation}
		where
		\[
		\begin{aligned}
			\beta_S(\numberofrealization,T,\delta)^2
			=
			8
			\Bigg[
			&\dimstate\log5
			+
			\log\left(\frac{4}{\delta}\right)\\
			&+
			\frac{\dimstate+\dimaction}{2}
			\log
			\left(
			1+\Lambda_{\numberofrealization,T}
			\right)
			\Bigg].
		\end{aligned}
		\]
		Writing
		$L=a_{\mathcal V}\chi_{\lengthofdiscrete}\sigma^2NT$, equations
		\eqref{posterior mean error identity} and
		\eqref{aggregate self normalization bound} give
		\begin{equation}
			\label{explicit belief mean error bound}
			\tnorm{\extendedmatrix-\Gamma(T)}^2
			\leq
			\frac{2\tnorm{\extendedmatrix}^2}{(1+L)^2}
			+
			\frac{2c^2\beta_S(\numberofrealization,T,\delta)^2}{1+L}.
		\end{equation}
		Conditionally on the observations, \eqref{belief update} gives
		\begin{equation}
			\label{posterior sample representation}
			\sampleparameter
			-
			\Gamma(T)
			=
			c\Sigma(T)^{-1/2}G,
		\end{equation}
		where
		$G$ is a
		$(\dimstate+\dimaction)\times\dimstate$
		matrix with independent standard Gaussian entries. The Gaussian
		spectral-norm inequality in
		\cite[Proposition~II.13]{davidson2001local}, applied with
		$x=\log(4/\delta)$, gives with conditional probability at least
		$1-\delta/4$,
		\[
		\tnorm{G}
		\leq
		\sqrt{\dimstate+\dimaction}
		+
		\sqrt{\dimstate}
		+
		\sqrt{
			2\log\left(\frac{4}{\delta}\right)
			}.
		\]
		Let
		\[
		H_{N,T,\delta}
		=
		1+\log(1+\Lambda_{\numberofrealization,T})
		+\log(4/\delta).
		\]
		The second condition in
		\eqref{identification covariance magnitude condition} gives
		\[
		\frac{2\tnorm{\extendedmatrix}^2}{(1+L)^2}
		\leq
		\frac{
		2c^2(\dimstate+\dimaction)
		}{L}.
		\]
		Moreover, $\dimstate\leq\dimstate+\dimaction$ and the preceding
		bounds imply
		\[
		\beta_S(\numberofrealization,T,\delta)^2
		\leq
		16(\dimstate+\dimaction)H_{N,T,\delta},
		\qquad
		\tnorm{G}^2
		\leq
		16(\dimstate+\dimaction)H_{N,T,\delta}.
		\]
		Using \eqref{explicit belief mean error bound},
		\eqref{posterior sample representation}, and
		$\tnorm{A+B}^2\leq2\tnorm{A}^2+2\tnorm{B}^2$, we obtain
		\[
		\begin{aligned}
		\tnorm{\extendedmatrix-\sampleparameter}^2
		&\leq
		\frac{4c^2(\dimstate+\dimaction)}{L}
		+
		\frac{4c^2\beta_S(\numberofrealization,T,\delta)^2}{L}
		+
		\frac{2c^2\tnorm{G}^2}{L}\\
		&\leq
		\frac{
		100c^2(\dimstate+\dimaction)H_{N,T,\delta}
		}{L}.
		\end{aligned}
		\]
		Since $L=a_{\mathcal V}\chi_{\lengthofdiscrete}\sigma^2NT$ and
		$b_{\mathrm{id}}=100/a_{\mathcal V}$ by
		\eqref{explicit identification constant}, we obtain
		\begin{equation}
			\label{parameter concentration before covariance upper bound}
			\tnorm{\extendedmatrix-\sampleparameter}^2
			\leq
			b_{\mathrm{id}}
			\frac{
			(\dimstate+\dimaction)c^2
			\left[
			1+\log(1+\Lambda_{\numberofrealization,T})
			+\log(4/\delta)
			\right]
			}{
			\chi_{\lengthofdiscrete}NT\sigma^2
			}.
		\end{equation}
		Applying Lemma~\ref{eigmaxlemma} to each trajectory at confidence
		$\delta/(8N)$, the input-covariance upper bound at confidence
		$\delta/8$, and Lemma~\ref{state input covariance upper bound} gives,
		with probability at least $1-\delta/4$,
		\[
		\Lambda_{\numberofrealization,T}
		\leq
		\overline{\Lambda}_{N,T,\delta},
		\]
		where $\overline{\Lambda}_{N,T,\delta}$ is obtained from
		\eqref{explicit aggregate covariance upper function} by replacing
		$\varepsilon_N$ with $\delta/(8N)$. The definitions of
		$b_{\actionU}$, $b_{\WeinerPP}$, and $b_{\state}$ imply
		\[
		1+\log(1+\overline{\Lambda}_{N,T,\delta})
		\leq
		\mathcal L_{N,T}-\log4+3\log(1/\delta).
		\]
		Substitution into
		\eqref{parameter concentration before covariance upper bound} and a
		union bound prove \eqref{explicit parameter concentration bound}.
	\end{proof}

	The factor $\mathcal L_{N,T}$ grows logarithmically with $N$. Its
	dependence on $T$ is logarithmic under stable and marginally stable
	dynamics and linear, up to logarithmic terms, under unstable dynamics.
	For the stabilization result, we use the worst of these three rates,
	corresponding to unstable dynamics. For $T\geq1$, define
	\begin{align*}
		b_{\mathrm{loc}}
		={}&
		B_{\lengthofdiscrete}^2\sigma^2
		\left[
		1+\log\left(
		\frac{32e5^{\dimaction}}{\lengthofdiscrete}
		\right)
		\right]
		\notag\\
		&+
		K_{\lengthofdiscrete}^2\nu_{\lengthofdiscrete}^2
		\left[
		1+\log\left(
		\frac{32e5^{\dimstate}}{\lengthofdiscrete}
		\right)
		\right],
\\
		b_{\mathrm{cov}}
		={}&
		16K_{\lengthofdiscrete}^2R_{\dynamicA}^2
		\initialstatebound^2
		+
		\frac{
		256K_{\lengthofdiscrete}^2R_{\dynamicA}^2b_{\mathrm{loc}}
		}{
		\lengthofdiscrete^2
		}
		+
		32b_{\mathrm{loc}}
		+
		\frac{3\sigma^2}{2},
\end{align*}
	and let
	\begin{equation*}
		b_{\Lambda}
		=
		2(\lambda_{\dynamicA}\vee0)
		+
		2l_{\dynamicA}
		+
		4
		+
		\log4
		+
		\log(1+b_{\mathrm{cov}}).
	\end{equation*}
	Indeed, \eqref{definition input innovation bound}--
	\eqref{definition state grid bound} give
	\[
	\overline{\Lambda}_{N,T}
	\leq
	NT\,b_{\mathrm{cov}}T^{2l_{\dynamicA}}
	(T+\log N)e^{2(\lambda_{\dynamicA}\vee0)T},
	\]
	and hence
	\begin{equation}
		\label{identification logarithmic growth stabilization}
		\mathcal L_{N,T}
		\leq
		b_{\Lambda}(T+\log N).
	\end{equation}

	\subsection{Stability Margin}
	\label{app:stability-margin}
	The following perturbation result is adapted from \cite[Theorem~2 and equation~(8)]{faradonbeh2023online}. We include it for completeness, using the notation of the present paper.
\begin{lemma}[Stability margin]
	\label{lem:stability-radius}
	Write $\sampleparameter^\top=[\widehat A,\widehat B]$.
	Let $D_*
	=
	\dynamicA+\controlB K(\Theta_*),$
	and suppose that $D_*$ is stable. Consider a Jordan decomposition
	\[
	D_*
	=
	P_{D_*}J_{D_*}P_{D_*}^{-1},
	\]
	and let $l_{D_*}$ denote the largest Jordan-block size of $D_*$. Define
	\[
	\zeta_{D_*}
	=
	-\Re\{\lambda_{\max}(D_*)\}
	>
	0.
	\]
	Then there exists a stability margin $\varrho>0$ such that
	\[
	\tnorm{\Theta_*-\sampleparameter}
	\leq
	\varrho
	\]
	implies that $(\widehat A,\widehat B)$ is stabilizable. Consequently,
	the Riccati equation~\eqref{riccati equation}, with $\discount=0$ and
	$\Theta=\sampleparameter$, admits a unique stabilizing positive
	semidefinite solution, and
	\[
	\Re\left\{\lambda_{\max}\left(\dynamicA+\controlB K(\sampleparameter)\right)\right\}
	<0.
	\]
	In particular, $\varrho$ may be chosen such that
	\begin{equation}
	\label{explicit stability radius}
	\begin{aligned}
		\left(
		1+\tnorm{K(\Theta_*)}^2
		\right)^{1/2}\varrho
		={}
		\frac{
			\zeta_{D_*}\wedge\zeta_{D_*}^{\,l_{D_*}}
		}{
			l_{D_*}^{1/2}
			\tnorm{P_{D_*}^{-1}}
			\tnorm{P_{D_*}}
		}
		\wedge
		\left[
		4\int_0^\infty
		\tnorm{e^{D_*t}}^2\,dt
		\right]^{-1}.
	\end{aligned}
	\end{equation}
\end{lemma}

\begin{proof}
	Let $K_*=K(\Theta_*)$. Then
	\[
	\tnorm{
	\widehat A+\widehat B K_*-D_*
	}
	\leq
	\left(1+\tnorm{K_*}^2\right)^{1/2}
	\tnorm{\sampleparameter-\Theta_*}.
	\]
	The eigenvalue-perturbation argument underlying the first term in
	\eqref{explicit stability radius} therefore shows that
	$\widehat A+\widehat B K_*$ is stable. Thus, $K_*$ stabilizes the
	sampled pair, so $(\widehat A,\widehat B)$ is stabilizable and its
	stabilizing Riccati solution is well defined. The remainder follows
	from the perturbation argument in
	\cite[Theorem~2 and equation~(8)]{faradonbeh2023online}.
\end{proof}

	\subsection{Proof of Theorem~\ref{theorem for stabilization}}
	\label{app:stabilization-proof}
	
	We restate the theorem for completeness and then prove it.
	Define
	\begin{equation}
		\label{explicit stabilization concentration constant}
		b_u
		=
		b_{\mathrm{id}}(b_{\Lambda}\vee4),
	\end{equation}
	where $b_{\mathrm{id}}$ is defined in
	\eqref{explicit identification constant}.

	\begin{theorem}
		\label{theorem for stabilization restate}
		Let $\mathcal{E}$ be the stabilization failure event defined in
		\eqref{failure stabilization event}.
		Then
		\begin{equation}
			\label{main bound stabilization theorem}
			\log\mathbb{P}(\mathcal{E})
			\leq
			-\overline{c}\,NT
			\left[
			\frac{
				\stabilitymargin^2\chi_{\lengthofdiscrete}\sigma^2
			}{
				(\dimstate+\dimaction)c^2
			}
			\wedge1
			\right]
		\end{equation}
		for every
		\begin{equation}
			\label{sigma0 def stabilization theorem}
			\sigma^2
			\geq
			\underline{\sigma}^2,
			\qquad\text{where}\qquad
			\underline{\sigma}^2
			=
			\underline{c}
			\frac{
				(\dimstate+\dimaction)c^2(1+\log N)
			}{
				\stabilitymargin^2\chi_{\lengthofdiscrete}N
			},
		\end{equation}
		provided the conditions of Lemma~\ref{lem:posterior} hold. The
		constants $\underline{c}$ and $\overline{c}$ are defined in
		\eqref{explicit stabilization lower constant} and
		\eqref{explicit stabilization upper constant}, respectively.\footnote{Through $b_u$ in
		\eqref{explicit stabilization concentration constant}, these
		constants depend on $\sigma^2$, but only logarithmically.}
	\end{theorem}

\begin{proof}
	By \eqref{identification logarithmic growth stabilization},
	Lemma~\ref{lem:posterior} implies that, for every $\delta\in(0,1)$
	satisfying \eqref{joint covariance sample size condition}, with
	probability at least $1-\delta$,
	\begin{equation}
		\label{parameter bound stabilization proof}
		\tnorm{\extendedmatrix-\sampleparameter}^2
		\leq
		b_u
		\frac{
			(\dimstate+\dimaction)c^2
			\left[
			T+\log N+\log(1/\delta)
			\right]
		}{
			\chi_{\lengthofdiscrete}NT\sigma^2
		}.
	\end{equation}
	To make the confidence restriction in
	\eqref{joint covariance sample size condition} explicit, first suppose
	its $\delta$-independent part satisfies
	\begin{equation*}
		NT
		\geq
		2b_{\mathcal V}
		\left[
		\dimstate+\dimaction
		+
		\log\left(
		1+
		\frac{\initialstatebound^2+c^2}{\sigma^2}
		\right)
		\right].
	\end{equation*}
	Then the remaining, $\delta$-dependent part of
	\eqref{joint covariance sample size condition} holds whenever
	\begin{equation}
		\label{admissible stabilization confidence}
		\log\left(\frac{1}{\delta}\right)
		\leq
		a_uNT,
		\qquad\text{where}\qquad
		a_u
		=
		\frac{1}{2b_{\mathcal V}},
	\end{equation}
	or, equivalently, $\delta\geq e^{-a_uNT}$. Here $b_{\mathcal V}$ is
	defined in \eqref{explicit joint covariance sample constant}.

	Define
	\begin{equation}
		\label{explicit stabilization lower constant}
		\underline{c}
		=
		2b_u.
	\end{equation}
	Under \eqref{sigma0 def stabilization theorem},
	\[
	T+\log N
	\leq
	T(1+\log N)
	\leq
	\frac{
		\stabilitymargin^2
		\chi_{\lengthofdiscrete}NT\sigma^2
	}{
		2b_u(\dimstate+\dimaction)c^2
	}.
	\]
	We now distinguish two exhaustive cases. If
	\[
	\mathbb P(\mathcal E)
	\leq
	e^{-a_uNT},
	\]
	the required estimate already holds at the joint-covariance
	concentration rate. Otherwise,
	$\mathbb P(\mathcal E)>e^{-a_uNT}$. Fix any
	$e^{-a_uNT}\leq\delta<\mathbb P(\mathcal E)$. If the right-hand side
	of \eqref{parameter bound stabilization proof} were smaller than
	$\stabilitymargin^2$, then Lemma~\ref{lem:stability-radius} would give
	\[
	\mathcal E
	\subseteq
	\left\{
	\tnorm{\extendedmatrix-\sampleparameter}^2
	>
	\stabilitymargin^2
	\right\}
	\subseteq
	\left\{
	\tnorm{\extendedmatrix-\sampleparameter}^2
	>
	\text{the right-hand side of
	\eqref{parameter bound stabilization proof}}
	\right\}.
	\]
	Equation~\eqref{parameter bound stabilization proof} would then imply
	$\mathbb P(\mathcal E)\leq\delta$, which is 	a contradiction. Hence its
	right-hand side is at least $\stabilitymargin^2$. Letting
	$\delta\uparrow\mathbb P(\mathcal E)$ gives
	\[
	b_u
	\frac{
		(\dimstate+\dimaction)c^2
		\left[
		T+\log N+\log\left(1/\mathbb P(\mathcal E)\right)
		\right]
	}{
		\chi_{\lengthofdiscrete}NT\sigma^2
	}
	\geq
	\stabilitymargin^2.
	\]
	Rearranging and using the preceding bound on $T+\log N$ yields
	\[
	\log\mathbb P(\mathcal E)
	\leq
	-\frac{
		\stabilitymargin^2
		\chi_{\lengthofdiscrete}NT\sigma^2
	}{
		2b_u(\dimstate+\dimaction)c^2
	}.
	\]
	Combining the two exhaustive cases, we obtain
	\[
	\log\mathbb P(\mathcal E)
	\leq
	-NT
	\left[
	\frac{
		\stabilitymargin^2
		\chi_{\lengthofdiscrete}\sigma^2
	}{
		2b_u(\dimstate+\dimaction)c^2
	}
	\wedge
	a_u
	\right].
	\]
	For $x\geq0$ and $a,b>0$, both $ax$ and $b$ are at least
	$(a\wedge b)(x\wedge1)$. Hence,
	\[
	ax\wedge b
	\geq
	(a\wedge b)(x\wedge1).
	\]
	Define
	\begin{equation}
		\label{explicit stabilization upper constant}
		\overline{c}
		=
		\frac{1}{2b_u}
		\wedge
		a_u.
	\end{equation}
	Applying the preceding inequality and multiplying by $-NT$ yields
	\[
	-NT
	\left[
	\frac{
		\stabilitymargin^2
		\chi_{\lengthofdiscrete}\sigma^2
	}{
		2b_u(\dimstate+\dimaction)c^2
	}
	\wedge
	a_u
	\right]
	\leq
	-\overline{c}\,NT
	\left[
	\frac{
		\stabilitymargin^2\chi_{\lengthofdiscrete}\sigma^2
	}{
		(\dimstate+\dimaction)c^2
	}
	\wedge1
	\right].
	\]
	Therefore, \eqref{main bound stabilization theorem} follows.
	The constants $b_u$, $a_u$, and $\stabilitymargin$ are given in
	\eqref{explicit stabilization concentration constant},
	\eqref{admissible stabilization confidence}, and
	\eqref{explicit stability radius}, respectively. This completes the
	proof.
\end{proof}

	\section{Instability Monitoring}
	\label{app:detection}
	
The analysis in this appendix establishes the detailed error bounds
underlying Theorem~\ref{thm:detect}. We first derive bounds on the state
mean and covariance that are common to the four tests, and then analyze
the state- and covariance-based tests separately. Throughout the
appendix, let $D=\dynamicA+\controlB K$ denote the true closed-loop
matrix during monitoring. Under stable dynamics, write
$\underline{\lambda}=\Re\{\lambda_{\max}(D)\}<0$ and let
$l_{\mathrm s}$ be the largest Jordan-block size of $D$. Under unstable
or marginally stable dynamics, write
$\overline{\lambda}=\Re\{\lambda_{\max}(D)\}\geq0$ and let
$l_{\mathrm u}$ be the largest Jordan-block size associated with an
eigenvalue whose real part equals $\overline{\lambda}$.

\subsection{Extended Instability Monitoring Theorem}
\label{app:detection-theorem}

For trajectory $i$, let $\state_0^{(i)}$ be its initial state at the
beginning of the monitoring window and define
$E_i=\tnorm{\state_0^{(i)}}^2$,
$\overline E=N^{-1}\sum_{i=1}^N E_i$, and
$E_{\max}=\max_{1\leq i\leq N}E_i$.

Let
$F=e^{D\lengthofdiscrete}$ and
$G_{\lengthofdiscrete}
=\int_0^{\lengthofdiscrete}e^{Ds}\controlB\,ds$.
Fix $\sigma^2>0$ and choose $\lengthofdiscrete$
sufficiently small that $(F,G_{\lengthofdiscrete})$ is controllable.
Such a choice is possible whenever $(\dynamicA,\controlB)$ is
controllable, by Lemma~\ref{sampled controllability lemma}. Define
\begin{equation}
	\label{closed loop continuous controllability constant}
	\kappa_D
	=
	\lambda_{\min}
	\left(
	\int_0^1
	e^{Ds}\controlB\controlB^\top e^{D^\top s}\,ds
	\right)
	>0,
\end{equation}
and let
\begin{equation*}
	m_{\lengthofdiscrete}
	=
	\left\lfloor\frac1{\lengthofdiscrete}\right\rfloor.
\end{equation*}
Taking $\lengthofdiscrete\leq1/2$ gives
\begin{equation*}
	\frac12
	\leq
	m_{\lengthofdiscrete}\lengthofdiscrete
	\leq
	1.
\end{equation*}
For all sufficiently small $\lengthofdiscrete$, Lemma~\ref{sampled
controllability lemma}, applied with $M=D$, gives
\begin{equation}
	\label{discrete controllability Gramian lower bound}
	\sum_{r=0}^{m_{\lengthofdiscrete}-1}
	F^rG_{\lengthofdiscrete}G_{\lengthofdiscrete}^\top(F^\top)^r
	\succeq
	\frac{\kappa_D\lengthofdiscrete}{2}\mathbb I_{\dimstate}.
\end{equation}

Under stable dynamics, take the canonical Jordan decomposition
$D=PJP^{-1}$, where
$J=\operatorname{diag}(J_1,\ldots,J_m)$ and
$J_b=\lambda_b\mathbb I_{l_b}+N_b$. Since
$N_b^k=0$ for every $k\geq l_b$,
\[
e^{J_bt}
=
e^{\lambda_bt}
\sum_{k=0}^{l_b-1}\frac{t^k}{k!}N_b^k.
\]
Define
\begin{equation*}
	R_D=e\tnorm{P}\tnorm{P^{-1}}.
\end{equation*}
The Jordan representation and the definition of $l_{\mathrm s}$ give
\begin{equation}
	\label{stable matrix exponential bound detection}
	\tnorm{e^{Dt}}
	\leq
	R_D(1+t^{l_{\mathrm s}-1})e^{\underline\lambda t},
	\qquad\text{for all}\qquad t\geq0.
\end{equation}
Consequently, define
\begin{equation}
	\label{discrete input matrix bound}
	\overline G_{\lengthofdiscrete}
	=
	R_D\tnorm{\controlB}
	\int_0^{\lengthofdiscrete}
	(1+s^{l_{\mathrm s}-1})e^{\underline\lambda s}\,ds,
	\qquad\text{so that}\qquad
	\tnorm{G_{\lengthofdiscrete}}
	\leq
	\overline G_{\lengthofdiscrete}.
\end{equation}
Also, let
\begin{equation}
	\label{stable Jordan integral}
	\mathcal J_{\mathrm s}
	=
	\int_0^\infty
	(1+t^{l_{\mathrm s}-1})^2
	e^{2\underline{\lambda}t}\,dt
	<\infty.
\end{equation}
Next, define
\begin{align*}
	R_{\mathrm{s},\normalinput}
	&=
	R_D^2\tnorm{G_{\lengthofdiscrete}}^2
	\sum_{k=0}^{\infty}
	(1+(k\lengthofdiscrete)^{l_{\mathrm s}-1})^2
	e^{2\underline{\lambda}k\lengthofdiscrete},
\\
	R_{\mathrm{s},\WeinerPP}
	&=
	R_D^2\mathcal J_{\mathrm s},
\end{align*}
and
\begin{equation*}
	R_{\mathrm s}
	=
	\sigma^2R_{\mathrm{s},\normalinput}
	+
	c^2R_{\mathrm{s},\WeinerPP}.
\end{equation*}
Moreover, let
\begin{equation}
	\label{stable initial state contribution}
	K_{\mathrm{s},i}(\dttime)
	=
	\frac{R_D^2E_i}
	{\sigma^2\kappa_D\lengthofdiscrete/2}
	(1+\dttime^{l_{\mathrm s}-1})^2
	e^{2\underline{\lambda}\dttime},
	\qquad\text{and}\qquad
	\bar K_{\mathrm s}(\dttime)
	=
	\frac1N\sum_{i=1}^N K_{\mathrm{s},i}(\dttime).
\end{equation}

For trajectory $i$, let
\[
Q_{\dttime}^{(i)}
=
\frac{\tnorm{V_{\dttime}^{(i)}}}{\dttime}.
\]
For a fixed threshold \(\eta\), each proportion-based test
\(S_j\) with \(j\in\{1,4\}\), and trajectory \(i=1,\ldots,N\), define
\begin{equation}
	\label{proportion test instability indicators}
	I_j^{(i)}
	=
	\begin{cases}
		\mathbbm{1}_{(\eta,\infty)}
		\left(Q_{\dttime}^{(i)}\right),
		&j=1,\\[1mm]
		\mathbbm{1}_{(\eta,\infty)}
		\left(
		\tnorm{\state_{\dttime}^{(i)}}^2-E_i
		\right),
		&j=4.
	\end{cases}
\end{equation}
Thus \(I_j^{(i)}=1\) when the corresponding single-trajectory test
signals instability and \(I_j^{(i)}=0\) otherwise. Define
\begin{equation*}
	\begin{aligned}
		\alpha_j^{(i)}
		&=
		\mathbb P\left(I_j^{(i)}=1\right),
		&&\text{if \(D\) is stable},\\
		\beta_j^{(i)}
		&=
		\mathbb P\left(I_j^{(i)}=0\right),
		&&\text{if \(D\) is unstable or marginally stable},
	\end{aligned}
\end{equation*}
and
\begin{equation*}
	\overline\alpha_j
	=
	\max_{1\leq i\leq N}\alpha_j^{(i)},
	\qquad\text{and}\qquad
	\overline\beta_j
	=
	\max_{1\leq i\leq N}\beta_j^{(i)}.
\end{equation*}

Consider Tests~\eqref{final test1}--\eqref{final test4}, based on
\(N\) independent trajectories over a monitoring interval of length
\(\dttime\). The following theorem gives the test-specific error rates
and admissible threshold regions.
\begin{theorem}
	\label{detect theorem detailed}
	Suppose $\dttime\geq1$.
	For the average state-based test $S_3$ in \eqref{final test3}, if
	\[
	\eta+\overline E
	>
	R_{\mathrm s}
	\left(
	\dimstate+\bar K_{\mathrm s}(\dttime)
	\right),
	\]
	then the false positive error satisfies
	\begin{equation}
		\label{direct stable state monitoring bound}
		\begin{split}
			\log\alpha_3
			\leq
			-\frac{N\dimstate}{2}
			\Bigg[&
			\frac{
				(\eta+\overline E)/R_{\mathrm s}
				-\dimstate-\bar K_{\mathrm s}(\dttime)
			}{
				\dimstate+2\bar K_{\mathrm s}(\dttime)
			}
			\\[-1mm]
			&-
			\log\left(
			1+
			\frac{
				(\eta+\overline E)/R_{\mathrm s}
				-\dimstate-\bar K_{\mathrm s}(\dttime)
			}{
				\dimstate+2\bar K_{\mathrm s}(\dttime)
			}
			\right)
			\Bigg].
		\end{split}
	\end{equation}
	Under unstable or marginally stable dynamics, let
	$R_{\mathrm{u},\mathrm{st}}>0$ and
	$\dttime_{\mathrm{u},\mathrm{st}}>0$ be given by
	\eqref{def of R_u,st} and
	\eqref{unstable state covariance minimum horizon}, respectively, and
	define
	\begin{equation*}
		\underline v(\dttime)
		=
		\sigma^2R_{\mathrm{u},\mathrm{st}}
		\begin{cases}
			\dttime^{2l_{\mathrm u}-2}
			e^{2\overline{\lambda}\dttime},
			& \overline{\lambda}>0,\\[1mm]
			\dttime^{2l_{\mathrm u}-1},
			& \overline{\lambda}=0.
		\end{cases}
	\end{equation*}
	Then, for every
	$\dttime\geq\dttime_{\mathrm{u},\mathrm{st}}$, if
	$0<\eta+\overline E<\underline v(\dttime)$, it holds that
	\begin{equation}
		\label{direct unstable state monitoring bound}
		\log\beta_3
		\leq
		-\frac N2
		\left[
		\frac{\eta+\overline E}{\underline v(\dttime)}
		-1
		-\log\left(
		\frac{\eta+\overline E}{\underline v(\dttime)}
		\right)
		\right].
	\end{equation}
	Hence an admissible threshold for $S_3$ satisfies
	\[
	R_{\mathrm s}
	\left(
	\dimstate+\bar K_{\mathrm s}(\dttime)
	\right)
	<
	\eta+\overline E
	<
	\underline v(\dttime).
	\]
	
	For the average covariance-based test $S_2$ in \eqref{final test2}, let
	\[
	m_{\mathrm s}(\dttime)
	=
	2R_{\mathrm s}\dimstate
	+
	\frac{2R_D^2\overline E}{\dttime}\mathcal J_{\mathrm s}.
	\]
	If $\eta>m_{\mathrm s}(\dttime)$, then
	\begin{equation}
		\label{direct stable covariance monitoring bound}
		\log\left(\frac{\alpha_2}{2}\right)
		\leq
		-N\dttime
		\left[
		\frac{
			(\eta-m_{\mathrm s}(\dttime))^2
		}{
			64C_{\mathrm{HS}}R_{\mathrm s}^2\dimstate
		}
		\wedge
		\frac{
			\eta-m_{\mathrm s}(\dttime)
		}{
			8C_{\mathrm{op}}R_{\mathrm s}
		}
		\right],
	\end{equation}
	where $C_{\mathrm{HS}}$ and $C_{\mathrm{op}}$ are defined in
	\eqref{explicit Hilbert Schmidt constant} and
	\eqref{explicit covariance operator constant}, respectively.
	
	Under unstable or marginally stable dynamics, let
	$\lambda_1(\dttime)$ denote the largest eigenvalue of the covariance
	operator defined in the proof. Let
	$R_{\mathrm{u},\mathrm{cov}}>0$ and
	$\dttime_{\mathrm{u},\mathrm{op}}>0$ be given by
	\eqref{def of R_u,cov} and
	\eqref{unstable covariance operator minimum horizon}, respectively.
	For every $\dttime\geq\dttime_{\mathrm{u},\mathrm{op}}$, we have
	\begin{equation}
		\label{unstable covariance operator scale detailed}
		\lambda_1(\dttime)
		\geq
		\sigma^2R_{\mathrm{u},\mathrm{cov}}
		\begin{cases}
			\dttime^{2l_{\mathrm u}-2}
			e^{2\overline{\lambda}\dttime},
			& \overline{\lambda}>0,\\[1mm]
			\dttime^{2l_{\mathrm u}-1},
			& \overline{\lambda}=0.
		\end{cases}
	\end{equation}
	If $0<\dttime\eta<\lambda_1(\dttime)$, it holds that
	\begin{equation}
		\label{direct unstable covariance monitoring bound}
		\log\beta_2
		\leq
		-\frac N2
		\left[
		\frac{\dttime\eta}{\lambda_1(\dttime)}
		-1
		-\log\left(
		\frac{\dttime\eta}{\lambda_1(\dttime)}
		\right)
		\right].
	\end{equation}
	Thus, an admissible threshold for $S_2$ satisfies
	\[
	m_{\mathrm s}(\dttime)
	<
	\eta
	<
	\frac{\lambda_1(\dttime)}{\dttime}.
	\]
	
	For either proportion-based test $S_j$, namely $S_1$ in
	\eqref{final test1} or $S_4$ in \eqref{final test4}, any pair
	\((\eta,\rhotestparameter)\) satisfying
	\begin{equation*}
		\overline\alpha_j
		<
		\rhotestparameter
		<
		1-\overline\beta_j
	\end{equation*}
	is admissible, and the false positive and false negative errors satisfy
	\begin{equation*}
		\log\alpha_j
		\leq
		-ND_{\mathrm{KL}}
		\left(
		\rhotestparameter
		\middle\|
		\overline\alpha_j
		\right),
		\qquad\text{and}\qquad
		\log\beta_j
		\leq
		-ND_{\mathrm{KL}}
		\left(
		\rhotestparameter
		\middle\|
		1-\overline\beta_j
		\right).
	\end{equation*}
\end{theorem}

The proof proceeds by first establishing bounds on the state mean and
covariance that are common to all four tests, then analyzing the
state-based tests \(S_3\) and \(S_4\), and finally treating the
covariance-based tests \(S_2\) and \(S_1\).
	
	\subsection*{Common Bounds for the Monitoring Interval}
	\label{app:detection-common-bounds}
	
	We now prove the bounds used above. For notational simplicity, let
	$\dttime=\numberofpieces\lengthofdiscrete$; a final incomplete interval
	can be treated separately. During monitoring, the control input is
	\[
	\actionU_t
	=
	K\state_t
	+
	\sum_{j=1}^{\numberofpieces}
	\normalinput_j
	\mathbbm{1}_{[(j-1)\lengthofdiscrete,j\lengthofdiscrete)}(t),
	\qquad\text{where}\qquad
	\normalinput_j
	\overset{\mathrm{i.i.d.}}{\sim}
	\mathbb N(0,\sigma^2\mathbb I_{\dimaction}).
	\]
	Substituting this input into the system dynamics gives
	\[
	d\state_t
	=
	D\state_t\,dt
	+
	\controlB\normalinput_t\,dt
	+
	C_t\,d\WeinerPP_t,
	\qquad\text{where}\qquad
	D=\dynamicA+\controlB K
	\]
	is the closed-loop matrix. The resulting system admits the representation
	\begin{equation*}
		\state_{\dttime}
		=
		e^{D\dttime}\state_0
		+
		\sum_{j=1}^{\numberofpieces}
		H_j(\dttime)\normalinput_j
		+
		\int_0^{\dttime}
		e^{D(\dttime-s)}C_s\,d\WeinerPP_s,
	\end{equation*}
	where $\state_0$ denotes the state at the beginning of the monitoring horizon and 
	\[
	H_j(\dttime)
	=
	\int_{(j-1)\lengthofdiscrete}^{j\lengthofdiscrete}
	e^{D(\dttime-s)}\controlB\,ds.
	\]
	Thus,
	$\state_{\dttime}\sim\mathbb N(m_{\dttime},\Sigma_{\dttime})$, with mean
	$m_{\dttime}=e^{D\dttime}\state_0$ and covariance matrix
	\begin{equation}
		\label{detection state covariance}
		\Sigma_{\dttime}
		=
		\sigma^2
		\sum_{j=1}^{\numberofpieces}
		H_j(\dttime)H_j(\dttime)^\top
		+
		\int_0^{\dttime}
		e^{D(\dttime-s)}C_sC_s^\top
		e^{D^\top(\dttime-s)}\,ds.
	\end{equation}
	
	State feedback preserves controllability. Hence $(D,\controlB)$ is
	controllable. For sufficiently small $\lengthofdiscrete>0$,
	Lemma~\ref{sampled controllability lemma} gives
	\eqref{discrete controllability Gramian lower bound}. Since
	\[
	H_j(\dttime)=F^{\numberofpieces-j}G_{\lengthofdiscrete},
	\]
	the input contribution to the covariance in
	\eqref{detection state covariance} is
	\[
	\Sigma_{\dttime}^{\actionU}
	=
	\sigma^2
	\sum_{k=0}^{\numberofpieces-1}
	F^kG_{\lengthofdiscrete}G_{\lengthofdiscrete}^\top(F^\top)^k.
	\]
	Hence, whenever $\numberofpieces\geq m_{\lengthofdiscrete}$, the bound
	\eqref{discrete controllability Gramian lower bound} gives
	\begin{equation}
		\label{uniform covariance nonsingularity}
		\lambda_{\min}(\Sigma_{\dttime})
		\geq
		v_0
		=
		\frac{\sigma^2\kappa_D\lengthofdiscrete}{2}.
	\end{equation}
	
	We next consider stable dynamics. Since $m_t=e^{Dt}\state_0$,
	\eqref{stable matrix exponential bound detection} yields
	\begin{equation}
		\label{stable mean bound detection}
		\tnorm{m_t}^2
		\leq
		R_D^2
		(1+t^{l_{\mathrm s}-1})^2
		e^{2\underline\lambda t}
		\tnorm{\state_0}^2,
		\qquad\text{for all}\qquad t\geq0.
	\end{equation}
	
	We now apply \eqref{stable matrix exponential bound detection} to the
	two terms in the covariance matrix in
	\eqref{detection state covariance}.
	For the first term, write
	$H_j(t)=F^kG_{\lengthofdiscrete}$ for the corresponding integer
	$k\geq0$. Then
	\[
	\tnorm{H_j(t)}^2
	\leq
	R_D^2
	\tnorm{G_{\lengthofdiscrete}}^2
	(1+(k\lengthofdiscrete)^{l_{\mathrm s}-1})^2
	e^{2\underline\lambda k\lengthofdiscrete}.
	\]
	For the process-noise contribution, using
	$\tnorm{C_s}\leq c$ gives
	\[
	\tnorm{
		e^{D(t-s)}C_sC_s^\top e^{D^\top(t-s)}
	}
	\leq
	c^2R_D^2
	(1+(t-s)^{l_{\mathrm s}-1})^2
	e^{2\underline\lambda(t-s)}.
	\]
	Summing the input terms and integrating the process-noise terms
	therefore yields
	\begin{equation}
		\label{stable state covariance upper bound detection}
		\lambda_{\max}(\Sigma_t)
		\leq
		\sigma^2R_{\mathrm{s},\normalinput}
		+
		c^2R_{\mathrm{s},\WeinerPP}
		=
		R_{\mathrm s},
		\qquad\text{for all}\qquad t\geq0,
	\end{equation}
	where
	\[
	R_{\mathrm{s},\normalinput}
	=
	R_D^2\tnorm{G_{\lengthofdiscrete}}^2
	\sum_{k=0}^{\infty}
	(1+(k\lengthofdiscrete)^{l_{\mathrm s}-1})^2
	e^{2\underline\lambda k\lengthofdiscrete},
	\]
	and 
	\[
	R_{\mathrm{s},\WeinerPP}
	=
	R_D^2
	\int_0^\infty
	(1+s^{l_{\mathrm s}-1})^2
	e^{2\underline\lambda s}\,ds.
	\]
	Both $R_{\mathrm{s},\normalinput}$ and
	$R_{\mathrm{s},\WeinerPP}$ are finite because
	$\underline\lambda<0$.

	Now, consider the unstable closed-loop dynamics with $\overline\lambda\geq0$. Grouping the input terms in
	\eqref{detection state covariance} into blocks of length
	$m_{\lengthofdiscrete}$ and using
	\eqref{discrete controllability Gramian lower bound} gives
	\begin{equation}
		\label{unstable discrete covariance block lower bound}
		\Sigma_{\dttime}^{\actionU}
		\succeq
		\frac{\sigma^2\kappa_D\lengthofdiscrete}{2}
		\sum_{b=0}^{M_{\dttime}-1}
		F^{b m_{\lengthofdiscrete}}
		(F^\top)^{b m_{\lengthofdiscrete}},
		\qquad\text{where}\qquad
		M_{\dttime}
		=
		\left\lfloor
		\frac{\numberofpieces}{m_{\lengthofdiscrete}}
		\right\rfloor.
	\end{equation}
	We next quantify the growth of the matrices in this sum. Consider the
	complex Jordan decomposition $D=PJP^{-1}$ and select a block with 
	\[
	J_{\mathrm u}
	=
	\lambda_{\mathrm u}\mathbb I_{l_{\mathrm u}}+N_{\mathrm u},
	\qquad\text{and}\qquad
	\Re\{\lambda_{\mathrm u}\}=\overline\lambda,
	\]
	of maximal size $l_{\mathrm u}$ among the blocks attaining
	$\overline\lambda$. Since
	\[
	e^{J_{\mathrm u}t}e_{l_{\mathrm u}}
	=
	e^{\lambda_{\mathrm u}t}
	\sum_{k=0}^{l_{\mathrm u}-1}
	\frac{t^k}{k!}e_{l_{\mathrm u}-k},
	\]
	its first coordinate gives
	\[
	\tnorm{e^{J_{\mathrm u}t}}
	\geq
	\frac{t^{l_{\mathrm u}-1}}
	{(l_{\mathrm u}-1)!}
	e^{\overline\lambda t}.
	\]
	Moreover, $e^{Dt}=Pe^{Jt}P^{-1}$ implies
	\[
	\tnorm{e^{Jt}}
	\leq
	\tnorm{P^{-1}}
	\tnorm{e^{Dt}}
	\tnorm{P}.
	\]
	Therefore, we have
	\begin{equation}
		\label{unstable matrix exponential lower bound detection}
		\tnorm{e^{Dt}}
		\geq
		r_Dt^{l_{\mathrm u}-1}
		e^{\overline\lambda t},
		\qquad\text{for all}\qquad t\geq0,
	\end{equation}
	where
	\begin{equation}
		\label{def of r_D}
		r_D
		=
		\frac{1}{
			(l_{\mathrm u}-1)!
			\tnorm{P}\tnorm{P^{-1}}}.
	\end{equation}
	We now apply this bound to
	\eqref{unstable discrete covariance block lower bound}. Set
	\begin{equation}
		\label{unstable state covariance minimum horizon}
		\dttime_{\mathrm{u},\mathrm{st}}
		=
		4.
	\end{equation}
	For $\dttime\geq\dttime_{\mathrm{u},\mathrm{st}}$, we have
	$M_{\dttime}\geq4$. If $\overline\lambda>0$, retaining only the final
	term in \eqref{unstable discrete covariance block lower bound} gives
	\[
	\lambda_{\max}(\Sigma_{\dttime})
	\geq
	\frac{\sigma^2\kappa_D\lengthofdiscrete}{2}
	\tnorm{F^{(M_{\dttime}-1)m_{\lengthofdiscrete}}}^2.
	\]
	The final retained block corresponds to a propagation time of at
	least $\dttime-2\geq\dttime/2$. Therefore,
	\eqref{unstable matrix exponential lower bound detection} yields
	\[
	\lambda_{\max}(\Sigma_{\dttime})
	\geq
	\sigma^2
	\frac{\kappa_D\lengthofdiscrete r_D^2}{2}
	2^{-(2l_{\mathrm u}-2)}
	e^{-4\overline\lambda}
	\dttime^{2l_{\mathrm u}-2}
	e^{2\overline\lambda\dttime}.
	\]
	
	When $\overline\lambda=0$, summing all the terms in
	\eqref{unstable discrete covariance block lower bound} instead gives
	\[
	\lambda_{\max}(\Sigma_{\dttime})
	\geq
	\frac{\sigma^2\kappa_D\lengthofdiscrete r_D^2}
	{2^{2l_{\mathrm u}-1}}
	\sum_{b=0}^{M_{\dttime}-1}
	b^{2l_{\mathrm u}-2}.
	\]
	Using
	\[
	\sum_{b=0}^{M-1}b^q
	\geq
	\frac{(M-1)^{q+1}}{q+1},
	\qquad\text{with}\qquad q=2l_{\mathrm u}-2,
	\]
	together with $M_{\dttime}-1\geq\dttime/2$, we obtain
	\[
	\lambda_{\max}(\Sigma_{\dttime})
	\geq
	\frac{
		\sigma^2\kappa_D\lengthofdiscrete r_D^2
	}{
		(2l_{\mathrm u}-1)
		2^{4l_{\mathrm u}-2}
	}
	\dttime^{2l_{\mathrm u}-1}.
	\]
	
	Thus, for all
	$\dttime\geq\dttime_{\mathrm{u},\mathrm{st}}$, both cases can be written
	as
	\begin{equation}
		\label{unstable state covariance lower bound detection}
		\lambda_{\max}(\Sigma_{\dttime})
		\geq
		\underline v(\dttime),
	\end{equation}
	where
	\[
	\underline v(\dttime)
	=
	\sigma^2R_{\mathrm{u},\mathrm{st}}
	\begin{cases}
		\dttime^{2l_{\mathrm u}-2}
		e^{2\overline\lambda\dttime},
		& \overline\lambda>0,\\[1mm]
		\dttime^{2l_{\mathrm u}-1},
		& \overline\lambda=0,
	\end{cases}
	\]
	and one may take
	\begin{equation}
		\label{def of R_u,st}
		R_{\mathrm{u},\mathrm{st}}
		=
		\begin{cases}
			\displaystyle
			\frac{\kappa_D\lengthofdiscrete r_D^2}{2}
			2^{-(2l_{\mathrm u}-2)}
			e^{-4\overline\lambda},
			& \overline\lambda>0,\\[3mm]
			\displaystyle
			\frac{
				\kappa_D\lengthofdiscrete r_D^2
			}{
				(2l_{\mathrm u}-1)
				2^{4l_{\mathrm u}-2}
			},
			& \overline\lambda=0.
		\end{cases}
	\end{equation}
	Here $\kappa_D$ and $r_D$ are defined in
	\eqref{closed loop continuous controllability constant} and
	\eqref{def of r_D}, respectively.
	
	\subsection{State-Based Tests}
	\label{app:state-tests}
	We first analyze the average state-based test
	$S_3$ in \eqref{final test3}, and then derive the corresponding result
	for the proportion-based test $S_4$ in \eqref{final test4} from the
	single-trajectory bounds.
	
	\subsubsection*{Average state-based test \(S_3\)}
	
	The test rejects stability when
	\[
	\frac1N\sum_{i=1}^N
	\left(\tnorm{\state_{\dttime}^{(i)}}^2-E_i\right)>\eta.
	\]
	Set $a_3=\eta+\overline E$. Suppose first that $D$ is stable. For fixed
	$\dttime$, we have
	\[
	\state_{\dttime}^{(i)}
	\sim
	\mathbb N\!\left(m_{\dttime}^{(i)},\Sigma_{\dttime}\right),
	\qquad\text{where}\qquad
	m_{\dttime}^{(i)}
	=
	e^{D\dttime}\state_0^{(i)}.
	\]
Hence, for independent
$\mathcal G_i\sim\mathbb N(0,\mathbb I_{\dimstate})$, we have the following
equality in distribution:
\[
\state_{\dttime}^{(i)}
\overset{\mathrm d}{=}
m_{\dttime}^{(i)}
+\Sigma_{\dttime}^{1/2}\mathcal G_i
=
\Sigma_{\dttime}^{1/2}
(\mathcal G_i+\mu_{\dttime}^{(i)}),
\qquad\text{where}\qquad
\mu_{\dttime}^{(i)}
=
\Sigma_{\dttime}^{-1/2}m_{\dttime}^{(i)}.
\]
	Applying \eqref{stable state covariance upper bound detection} with the above representation yields
	\[
	\tnorm{\state_{\dttime}^{(i)}}^2
	\leq
	R_{\mathrm s}\tnorm{\mathcal G_i+\mu_{\dttime}^{(i)}}^2.
	\]
	The sum
	\[
	Y_{\dttime}
	=\sum_{i=1}^N\tnorm{\mathcal G_i+\mu_{\dttime}^{(i)}}^2
	\]
	has a noncentral chi-square distribution with \(N\dimstate\) degrees of
	freedom and noncentrality
	\(\kappa_{\dttime}=\sum_i(m_{\dttime}^{(i)})^\top
	\Sigma_{\dttime}^{-1}m_{\dttime}^{(i)}\). Combining
	\eqref{stable mean bound detection} with
	\eqref{uniform covariance nonsingularity} yields
	\[
	\frac{\kappa_{\dttime}}{N}
	\leq
	\bar K_{\mathrm s}(\dttime),
	\]
	where, as in Theorem~\ref{detect theorem detailed},
	\[
	K_{\mathrm{s},i}(\dttime)
	=
	\frac{R_D^2E_i}
	{\sigma^2\kappa_D\lengthofdiscrete/2}
	\bigl(1+\dttime^{l_{\mathrm s}-1}\bigr)^2
	e^{2\underline{\lambda}\dttime},
	\qquad\text{and}\qquad
	\bar K_{\mathrm s}(\dttime)
	=
	\frac{1}{N}\sum_{i=1}^N K_{\mathrm{s},i}(\dttime).
	\]
	It follows from the rejection
	event of \(S_3\) and the preceding comparison that
	\begin{equation}
		\label{stable state chi square reduction}
		\alpha_3
		\leq
		\mathbb P\left(Y_{\dttime}>\frac{Na_3}{R_{\mathrm s}}\right).
	\end{equation}
	When the threshold gap in \eqref{direct stable state monitoring bound}
	is positive, applying Lemma~\ref{noncentral chi square upper tail} to
	\eqref{stable state chi square reduction} and substituting the threshold
	gives \eqref{direct stable state monitoring bound}.
	
For the false negative error, let \(u_{\dttime}\) be a unit eigenvector of
\(\Sigma_{\dttime}\) associated with its largest eigenvalue. Under unstable
or marginally stable dynamics,
\[
\tnorm{\state_{\dttime}^{(i)}}^2
\geq
\bigl(u_{\dttime}^{\top}\state_{\dttime}^{(i)}\bigr)^2.
\]
It follows that
\[
\beta_3
\leq
\mathbb{P}\left(
\sum_{i=1}^N
\frac{\bigl(u_{\dttime}^{\top}\state_{\dttime}^{(i)}\bigr)^2}
{\lambda_{\max}(\Sigma_{\dttime})}
\leq
\frac{Na_3}{\lambda_{\max}(\Sigma_{\dttime})}
\right).
\]
The normalized sum in this probability has a noncentral chi-square
distribution with \(N\) degrees of freedom. Since its lower-tail
probability is nonincreasing in the noncentrality parameter, replacing
that parameter by zero gives
\[
\beta_3
\leq
\mathbb{P}\left(
\chi_N^2
\leq
\frac{Na_3}{\lambda_{\max}(\Sigma_{\dttime})}
\right).
\]
By \eqref{unstable state covariance lower bound detection}, under unstable or marginally stable dynamics,
\(\lambda_{\max}(\Sigma_{\dttime})\geq\underline v(\dttime)\).
Therefore
\[
\beta_3
\leq
\mathbb{P}\left(
\chi_N^2
\leq
\frac{Na_3}{\underline v(\dttime)}
\right).
\]
When \(0<a_3<\underline v(\dttime)\),
Lemma~\ref{central chi square lower tail}, applied with
\(a=a_3/\underline v(\dttime)\), gives
\eqref{direct unstable state monitoring bound}.
This proves the false positive and false negative rates for \(S_3\)
stated in Theorem~\ref{detect theorem detailed}.

\subsubsection*{Proportion state-based test \(S_4\)}

	Consider the indicators $I_4^{(i)}$ defined in
	\eqref{proportion test instability indicators}. When $N=1$, Tests
	$S_3$ and $S_4$ have the same rejection event for
	any \(0<\rhotestparameter<1\). Applying
	\eqref{direct stable state monitoring bound} and
	\eqref{direct unstable state monitoring bound} with $N=1$,
	$\overline E=E_i$, and
	$\bar K_{\mathrm s}(\dttime)=K_{\mathrm{s},i}(\dttime)$ therefore
	bounds $\alpha_4^{(i)}$ and $\beta_4^{(i)}$, respectively. The latter
	bound is nondecreasing in $E_i$, so
	$\overline\beta_4$ is bounded by the right-hand side of
	\eqref{direct unstable state monitoring bound} evaluated with $N=1$
	and $\overline E=E_{\max}$.
	The indicators are independent across trajectories, although their success
	probabilities need not be equal. The Chernoff bound for independent Bernoulli
	variables therefore gives
	\[
	\alpha_4
	\leq
	\exp\left\{-N
	D_{\mathrm{KL}}
	\left(\rhotestparameter\middle\|\overline\alpha_4\right)
	\right\}
	\]
	whenever \(\overline\alpha_4<\rhotestparameter\), and
	\[
	\beta_4
	\leq
	\exp\left\{-N
	D_{\mathrm{KL}}
	\left(\rhotestparameter\middle\|1-\overline\beta_4\right)
	\right\}
	\]
	whenever \(\rhotestparameter<1-\overline\beta_4\). This proves
	the admissibility condition for \(S_4\) in
	Theorem~\ref{detect theorem detailed} and the corresponding rates.
	
	\subsection{Covariance-Based Tests}
	\label{app:covariance-tests}
	
	For trajectory \(i\), write
	\[
	V_{\dttime}^{(i)}
	=
	\int_0^{\dttime}
	\state_t^{(i)}(\state_t^{(i)})^\top\,dt.
	\]
	We first derive stable and unstable bounds for the normalized statistic
	$Q_{\dttime}^{(i)}$ defined above and
	then extend them to the average covariance test \(S_2\) in
	\eqref{final test2} and the proportion-based test \(S_1\) in
	\eqref{final test1}.

	\subsubsection*{Stable Bound}
	
	Suppose \(D\) is stable. For a fixed trajectory, decompose
	\[
	\state_t
	=
	m_t+\widetilde\state_t,
	\qquad\text{where}\qquad
	m_t=e^{Dt}\state_0,
	\]
	and \(\widetilde\state\) is a centered Gaussian process. We regard both
	terms as elements of the Hilbert space
	\[
	\mathcal H_{\dttime}
	=
	L^2([0,\dttime];\mathbb R^{\dimstate}),
	\]
	equipped with the inner product
	\[
	\langle f,g\rangle_{\mathcal H_{\dttime}}
	=
	\int_0^{\dttime}f(t)^\top g(t)\,dt,
	\]
	and the associated norm
	\[
	\tnorm{f}_{\mathcal H_{\dttime}}^2
	=
	\int_0^{\dttime}\tnorm{f(t)}^2\,dt.
	\]
	Since
	\begin{equation}
		\tnorm{V_{\dttime}}
		\leq
		\int_0^{\dttime}\tnorm{\state_t}^2\,dt
		\leq
		2\tnorm{m}_{\mathcal H_{\dttime}}^2
		+
		2\tnorm{\widetilde\state}_{\mathcal H_{\dttime}}^2,
		\label{cauhy bound}
	\end{equation}
	we bound the deterministic and centered Gaussian contributions
	separately.
	
	By \eqref{stable mean bound detection}, we have
	\begin{equation*}
	\frac{2}{\dttime}
	\tnorm{m}_{\mathcal H_{\dttime}}^2
	\leq
	\frac{2R_D^2E_i}{\dttime}
	\int_0^\infty
	(1+t^{l_{\mathrm s}-1})^2e^{2\underline\lambda t}\,dt
	.
	\end{equation*}
	Thus, the contribution of the initial condition to the normalized
	sample covariance decays as \(\dttime^{-1}\).
	We next consider the centered Gaussian process
	\(\widetilde\state\). Its covariance kernel is defined as
	\[
	K_{\dttime}(t,s)
	=
	\mathbb E
	\left[
	\widetilde\state_t
	\widetilde\state_s^\top
	\right],
	\qquad\text{for all}\qquad
	0\leq s,t\leq\dttime.
	\]
	The corresponding covariance operator
	\(\mathcal K_{\dttime}:\mathcal H_{\dttime}\rightarrow
	\mathcal H_{\dttime}\) is given by
	\[
	(\mathcal K_{\dttime}f)(t)
	=
	\int_0^{\dttime}
	K_{\dttime}(t,s)f(s)\,ds.
	\]
	Indeed, for any \(f,g\in\mathcal H_{\dttime}\), we have
	\[
	\mathbb E
	\left[
	\langle\widetilde\state,f\rangle_{\mathcal H_{\dttime}}
	\langle\widetilde\state,g\rangle_{\mathcal H_{\dttime}}
	\right]
	=
	\langle
	f,\mathcal K_{\dttime}g
	\rangle_{\mathcal H_{\dttime}},
	\]
	so \(\mathcal K_{\dttime}\) contains the covariance structure of the
	entire trajectory in the same way that a covariance matrix does for a
	finite-dimensional Gaussian vector.
	
	The operator is positive and self-adjoint. Moreover,
	\[
	\operatorname{tr}(\mathcal K_{\dttime})
	=
	\mathbb E
	\tnorm{\widetilde\state}_{\mathcal H_{\dttime}}^2
	=
	\int_0^{\dttime}
	\operatorname{tr}
	\left(
	K_{\dttime}(t,t)
	\right)
	dt.
	\]
	Since \(K_{\dttime}(t,t)=\Sigma_t\), the stable covariance
	bound \eqref{stable state covariance upper bound detection} gives
	\begin{equation}
		\label{stable covariance trace bound}
		\operatorname{tr}(\mathcal K_{\dttime})
		\leq
		R_{\mathrm s}\dimstate\,\dttime.
	\end{equation}
	
	We also require the Hilbert--Schmidt and operator norms of
	\(\mathcal K_{\dttime}\). The former is the analogue of the Frobenius
	norm for an operator on a Hilbert space. For the integral operator
	above, define
	\[
	\tnorm{\mathcal K_{\dttime}}_{\mathrm{HS}}^2
	=
	\int_0^{\dttime}
	\int_0^{\dttime}
	\tnorm{K_{\dttime}(t,s)}_F^2\,dt\,ds,
	\]
	and
	\[
	\tnorm{\mathcal K_{\dttime}}
	=
	\sup_{
		\tnorm{f}_{\mathcal H_{\dttime}}=1
	}
	\tnorm{\mathcal K_{\dttime}f}_{\mathcal H_{\dttime}}.
	\]
	
	To control the covariance kernel away from the diagonal, let
	$t\geq s$ and suppose that
	$s\in[j\lengthofdiscrete,(j+1)\lengthofdiscrete)$. Write
	$b=(j+1)\lengthofdiscrete$. 
	By application of Itô's formula to
	$\widetilde\state_t=\state_t-e^{Dt}\state_0$, we get
	\[
	d\widetilde\state_t
	=
	D\widetilde\state_t\,dt
	+
	\controlB\normalinput_t\,dt
	+
	C_t\,d\WeinerPP_t,
	\qquad
	\widetilde\state_0=0.
	\]
	Therefore, for $t\geq s$, we have 
	\[
	\widetilde\state_t
	=
	e^{D(t-s)}\widetilde\state_s
	+
	\int_s^t
	e^{D(t-r)}
	\controlB\normalinput_r\,dr
	+
	\int_s^t
	e^{D(t-r)}
	C_r\,d\WeinerPP_r.
	\]
	The Wiener increment after $s$ is independent of
	$\widetilde\state_s$. Likewise, all Gaussian input variables associated
	with intervals strictly after the one containing $s$ are independent
	of $\widetilde\state_s$. Consequently,
	
	\[
	K_{\dttime}(t,s)
	=
	e^{D(t-s)}\Sigma_s
	+
	R_{t,s},
	\]
	where
	\[
	R_{t,s}
	=
	\int_s^{t\wedge b}
	e^{D(t-r)}
	\controlB
	\mathbb E
	\left[
	\normalinput_j
	\widetilde\state_s^\top
	\right]
	dr.
	\]
	
	For
	$0\leq a\leq\lengthofdiscrete$, set
	\[
	G_a=\int_0^a e^{Du}\controlB\,du.
	\]
	The same calculation as in \eqref{discrete input matrix bound} gives
	$\tnorm{G_a}\leq\overline G_{\lengthofdiscrete}$ for every
	$0\leq a\leq\lengthofdiscrete$. Moreover, the part
	of $\widetilde\state_s$ generated by the input acting on the current
	interval is $G_{s-j\lengthofdiscrete}\normalinput_j$, and all its other
	components are independent of $\normalinput_j$. Hence
	\begin{equation*}
		\mathbb E\!\left[
		\normalinput_j\widetilde\state_s^\top
		\right]
		=
		\sigma^2G_{s-j\lengthofdiscrete}^\top.
	\end{equation*}
	Consequently,
	\[
	R_{t,s}
	=
	\begin{cases}
	\sigma^2G_{t-s}G_{s-j\lengthofdiscrete}^\top,
	& t\leq b,\\[1mm]
	\sigma^2e^{D(t-b)}
	G_{b-s}G_{s-j\lengthofdiscrete}^\top,
	& t>b.
	\end{cases}
	\]
	For $0\leq a\leq\lengthofdiscrete$ and $r\geq0$, we have
	\[
	\frac{(1+r^{l_{\mathrm s}-1})e^{\underline\lambda r}}
	{(1+(r+a)^{l_{\mathrm s}-1})e^{\underline\lambda(r+a)}}
	\leq e^{-\underline\lambda\lengthofdiscrete}.
	\]
	Using this inequality in the second case above, and using
	$(1+a^{l_{\mathrm s}-1})e^{\underline\lambda a}
	\geq e^{\underline\lambda\lengthofdiscrete}$ in the first, gives the
	uniform bound
	\begin{equation}
		\label{explicit within interval covariance remainder}
		\tnorm{R_{t,s}}
		\leq
		R_De^{-\underline\lambda\lengthofdiscrete}
		\sigma^2\overline G_{\lengthofdiscrete}^2
		(1+(t-s)^{l_{\mathrm s}-1})
		e^{\underline\lambda(t-s)}.
	\end{equation}
	On the other hand, \eqref{stable matrix exponential bound detection} and
	\eqref{stable state covariance upper bound detection} give
	\begin{equation}
		\label{propagated stable covariance kernel bound}
		\tnorm{e^{D(t-s)}\Sigma_s}
		\leq
		R_DR_{\mathrm s}
		(1+(t-s)^{l_{\mathrm s}-1})
		e^{\underline\lambda(t-s)}.
	\end{equation}
	Define 
	\begin{equation}
		\label{explicit stable covariance kernel constant}
		C_K
		=
		R_D\left(
		1+
		e^{-\underline\lambda\lengthofdiscrete}
		\frac{\overline G_{\lengthofdiscrete}^2}
		{R_{\mathrm{s},\normalinput}}
		\right).
	\end{equation}
	Since
	$R_{\mathrm s}\geq\sigma^2R_{\mathrm{s},\normalinput}$,
	combining \eqref{explicit within interval covariance remainder} and
	\eqref{propagated stable covariance kernel bound} yields
	\begin{equation}
		\label{stable covariance kernel decay}
		\tnorm{K_{\dttime}(t,s)}
		\leq
		C_KR_{\mathrm s}
		(1+|t-s|^{l_{\mathrm s}-1})
		e^{\underline\lambda|t-s|}.
	\end{equation}
	Here we used
	$K_{\dttime}(s,t)=K_{\dttime}(t,s)^\top$
	to extend the bound to $s>t$.
	
	Using
	\(\tnorm{M}_F^2\leq
	\dimstate\,\tnorm{M}^2\) and
	\eqref{stable covariance kernel decay}, we get
	\begin{align}
		\tnorm{\mathcal K_{\dttime}}_{\mathrm{HS}}^2
		&=
		\int_0^{\dttime}\int_0^{\dttime}
		\tnorm{K_{\dttime}(t,s)}_F^2\,dt\,ds \notag\\
		&\leq
		2C_K^2R_{\mathrm s}^2\dimstate
		\dttime
		\int_0^\infty
		(1+r^{l_{\mathrm s}-1})^2e^{2\underline\lambda r}\,dr \notag\\
		&=
		C_{\mathrm{HS}}
		R_{\mathrm s}^2
		\dimstate\,\dttime,
		\label{stable covariance Hilbert Schmidt bound}
	\end{align}
	where
	\begin{equation}
	\label{explicit Hilbert Schmidt constant}
	C_{\mathrm{HS}}
	=2C_K^2\int_0^\infty
	(1+r^{l_{\mathrm s}-1})^2e^{2\underline\lambda r}\,dr.
	\end{equation}
	Here $C_K$ is defined in
	\eqref{explicit stable covariance kernel constant}.

	For the operator norm, we use Schur's bound for integral operators. If
	an operator
	\[
	(\mathcal K f)(t)
	=
	\int_0^{\dttime}K(t,s)f(s)\,ds
	\]
	satisfies
	\[
	A
	=
	\sup_t
	\int_0^{\dttime}\tnorm{K(t,s)}\,ds,
	\qquad
	B
	=
	\sup_s
	\int_0^{\dttime}\tnorm{K(t,s)}\,dt,
	\]
	then
	\[
	\tnorm{\mathcal K}
	\leq
	\sqrt{AB}.
	\]
	Since
	$K_{\dttime}(s,t)=K_{\dttime}(t,s)^\top$,
	the two quantities are equal in the present setting. Hence,
	using \eqref{stable covariance kernel decay} yields
	\begin{align*}
		\tnorm{\mathcal K_{\dttime}}
		&\leq
		\sup_{0\leq t\leq\dttime}
		\int_0^{\dttime}
		\tnorm{K_{\dttime}(t,s)}\,ds\\
		&\leq
		C_KR_{\mathrm s}
		\sup_{0\leq t\leq\dttime}
		\int_0^{\dttime}
		(1+|t-s|^{l_{\mathrm s}-1})
		e^{\underline\lambda|t-s|}\,ds\\
		&\leq
		2C_KR_{\mathrm s}
		\int_0^\infty
		(1+r^{l_{\mathrm s}-1})e^{\underline\lambda r}\,dr\\
		&=
		C_{\mathrm{op}}R_{\mathrm s},
	\end{align*}
	where
	\begin{equation}
	\label{explicit covariance operator constant}
	C_{\mathrm{op}}
	=2C_K\int_0^\infty
	(1+r^{l_{\mathrm s}-1})e^{\underline\lambda r}\,dr.
	\end{equation}
	Here again $C_K$ is given by
	\eqref{explicit stable covariance kernel constant}.
	The last integral is finite because $\underline\lambda<0$.

	 Together with
	\eqref{stable covariance trace bound} and \eqref{stable covariance Hilbert Schmidt bound}, this gives
	\begin{equation}
		\label{stable covariance operator bounds}
		\operatorname{tr}(\mathcal K_{\dttime})
		\leq
		R_{\mathrm s}\dimstate\,\dttime,
		\qquad
		\tnorm{\mathcal K_{\dttime}}_{\mathrm{HS}}^2
		\leq
		C_{\mathrm{HS}}R_{\mathrm s}^2
		\dimstate\,\dttime,
		\qquad\text{and}\qquad
		\tnorm{\mathcal K_{\dttime}}
		\leq
		C_{\mathrm{op}}R_{\mathrm s}.
	\end{equation}
	
	These three quantities arise naturally from the spectral representation
	of the Gaussian trajectory. Since \(\mathcal K_{\dttime}\) is a
	positive trace-class operator on the separable Hilbert space
	\(\mathcal H_{\dttime}\), the spectral theorem gives an orthonormal
	family of eigenfunctions
	\(\{e_k\}_{k\geq1}\) and nonnegative eigenvalues
	\(\{\lambda_k\}_{k\geq1}\) such that
	\[
	\mathcal K_{\dttime}e_k
	=
	\lambda_ke_k,
	\qquad\text{and}\qquad
	\sum_{k\geq1}\lambda_k
	<
	\infty.
	\]
	For the centered Gaussian random element \(\widetilde\state\), the
	coordinates
	\[
	\langle
	\widetilde\state,e_k
	\rangle_{\mathcal H_{\dttime}}
	\]
	are jointly Gaussian and satisfy
	\[
	\mathbb E
	\left[
	\langle\widetilde\state,e_j\rangle
	\langle\widetilde\state,e_k\rangle
	\right]
	=
	\lambda_k\mathbbm{1}_{\{j=k\}}.
	\]
	They are therefore independent and can be written as
	\[
	\langle
	\widetilde\state,e_k
	\rangle_{\mathcal H_{\dttime}}
	=
	\sqrt{\lambda_k}\,\xi_k,
	\qquad\text{where}\qquad
	\xi_k
	\overset{\mathrm{i.i.d.}}{\sim}
	\mathbb N(0,1).
	\]
	The resulting Karhunen--Lo\`eve representation is
	\[
	\widetilde\state
	=
	\sum_{k\geq1}
	\sqrt{\lambda_k}\,\xi_ke_k,
	\]
	with convergence in
	\(L^2(\Omega;\mathcal H_{\dttime})\). Consequently, we have
	\begin{equation}
		\label{stable covariance KL energy}
		\tnorm{\widetilde\state}_{\mathcal H_{\dttime}}^2
		=
		\sum_{k\geq1}
		\lambda_k\xi_k^2,
	\end{equation}
	and
	\[
	\sum_{k\geq1}\lambda_k
	=
	\operatorname{tr}(\mathcal K_{\dttime}),
	\qquad
	\sum_{k\geq1}\lambda_k^2
	=
	\tnorm{\mathcal K_{\dttime}}_{\mathrm{HS}}^2,
	\qquad
	\sup_k\lambda_k
	=
	\tnorm{\mathcal K_{\dttime}}.
	\]

Applying Lemma~\ref{weighted chi square concentration} to finite
truncations of \eqref{stable covariance KL energy} and then letting the
truncation level tend to infinity gives, for every $x>0$,
\[
\mathbb P
\left(
\tnorm{\widetilde\state}_{\mathcal H_{\dttime}}^2
>
\operatorname{tr}(\mathcal K_{\dttime})
+
2\tnorm{\mathcal K_{\dttime}}_{\mathrm{HS}}\sqrt{x}
+
2\tnorm{\mathcal K_{\dttime}}x
\right)
\leq
e^{-x}.
\]
By \eqref{stable covariance operator bounds},
\[
	\operatorname{tr}(\mathcal K_{\dttime})
\leq
R_{\mathrm s}\dimstate\,\dttime,
\qquad
\tnorm{\mathcal K_{\dttime}}_{\mathrm{HS}}^2
\leq
C_{\mathrm{HS}}R_{\mathrm s}^2\dimstate\,\dttime,
\qquad
\tnorm{\mathcal K_{\dttime}}
\leq
C_{\mathrm{op}}R_{\mathrm s}.
\]
Thus, for an excess $\dttime y$, the Hilbert--Schmidt term gives a
quadratic rate in $y$, while the operator-norm term gives a linear rate.
Taking
\[
x
=
\dttime
\left(
\frac{y^2}{
	64C_{\mathrm{HS}}R_{\mathrm s}^2\dimstate
}
\wedge
\frac{y}{
	8C_{\mathrm{op}}R_{\mathrm s}
}
\right)
\]
makes each deviation term at most $\dttime y/4$. 
Combining the concentration bound for the centered trajectory with \eqref{cauhy bound} and the
bound on its deterministic mean in \eqref{stable mean bound detection},
and using the definition of $\mathcal J_{\mathrm s}$ in
\eqref{stable Jordan integral}, gives
\begin{equation}
	\label{stable covariance single trajectory concentration}
	\mathbb P
	\left(
	Q_{\dttime}^{(i)}
	>
	2R_{\mathrm s}\dimstate
	+
	\frac{2R_D^2E_i}{\dttime}\mathcal J_{\mathrm s}
	+y
	\right)
	\leq
	2\exp\left\{
	-\dttime
	\left[
	\frac{y^2}{
		64C_{\mathrm{HS}}R_{\mathrm s}^2\dimstate}
	\wedge
	\frac{y}{
		8C_{\mathrm{op}}R_{\mathrm s}}
	\right]
	\right\}.
\end{equation}

\subsubsection*{Unstable Gaussian Direction and Small-Ball Bound}

Suppose now that \(D\) is unstable or marginally stable. Fix a
deterministic unit vector \(u\in\mathbb R^{\dimstate}\), chosen below,
and let \(Y_t^{(i)}=u^\top\state_t^{(i)}\). Since
\[
\tnorm{V_{\dttime}^{(i)}}
\geq
u^\top V_{\dttime}^{(i)}u
=
\int_0^{\dttime}(Y_t^{(i)})^2\,dt,
\]
the false negative event of \(S_2\) in \eqref{final test2} is contained in
\[
\left\{
\sum_{i=1}^N
\int_0^{\dttime}
(Y_t^{(i)})^2\,dt
\leq
N\dttime\eta
\right\}.
\]

Write
\[
Y^{(i)}
=
m_u^{(i)}+\mathcal G_u^{(i)}
\]
in
\(\mathcal H_{\dttime}=L^2([0,\dttime])\), where
\(\mathcal G_u^{(i)}\) is centered Gaussian with covariance operator
\(\mathcal K_{u,\dttime}\). Consider the ball
\[
\mathcal B
=
\left\{
(f_1,\ldots,f_N):
\sum_{i=1}^N
\tnorm{f_i}_{\mathcal H_{\dttime}}^2
\leq
N\dttime\eta
\right\}.
\]
This set is convex and symmetric about the origin. Anderson's
inequality \cite{anderson1955integral} therefore shows that translating
the centered Gaussian element
\((\mathcal G_u^{(1)},\ldots,\mathcal G_u^{(N)})\) by the deterministic mean
\((m_u^{(1)},\ldots,m_u^{(N)})\) cannot increase its probability of lying in
\(\mathcal B\). Applying the inequality to finite-dimensional
Karhunen--Lo\`eve projections and then passing to the limit gives
\begin{equation}
	\label{Anderson reduction covariance false negative}
	\beta_2
	\leq
	\mathbb P
	\left(
	\sum_{i=1}^N
	\tnorm{\mathcal G_u^{(i)}}_{\mathcal H_{\dttime}}^2
	\leq
	N\dttime\eta
	\right).
\end{equation}

Let
\(\{\lambda_k(\dttime)\}_{k\geq1}\) denote the eigenvalues of
\(\mathcal K_{u,\dttime}\). By the same Karhunen--Lo\`eve argument as
above,
\begin{equation}
	\label{unstable covariance KL representation}
	\sum_{i=1}^N
	\tnorm{\mathcal G_u^{(i)}}_{\mathcal H_{\dttime}}^2
	=
	\sum_{i=1}^N
	\sum_{k\geq1}
	\lambda_k(\dttime)\xi_{i,k}^2,
\end{equation}
where the \(\xi_{i,k}\) are independent standard Gaussian variables.
Next,
we retain the largest Karhunen--Lo\`eve direction in
\eqref{unstable covariance KL representation}. Since all terms are
nonnegative,
\begin{equation}
	\label{Chi square distribution}
	\sum_{i=1}^N
	\sum_{k\geq1}
	\lambda_k(\dttime)\xi_{i,k}^2
	\geq
	\lambda_1(\dttime)
	\sum_{i=1}^N
	\xi_{i,1}^2.
\end{equation}
Let $\chi_N^2$ denote the chi-square distribution with $N$ degrees of
freedom in \eqref{Chi square distribution}. Combining the above
inequality with \eqref{Anderson reduction covariance false negative}
gives
\begin{equation}
	\label{chi square reduction covariance false negative}
	\beta_2
	\leq
	\mathbb P
	\left(
	\chi_N^2
	\leq
	\frac{
		N\dttime\eta
	}{
		\lambda_1(\dttime)
	}
	\right).
\end{equation}
The following lemma establishes the required growth of the largest
covariance eigenvalue under unstable or marginally stable dynamics.
	
\begin{lemma}
	\label{reachable unstable Gaussian direction}
	For all sufficiently small \(\lengthofdiscrete\), let
	\[
	F=e^{D\lengthofdiscrete},
	\qquad\text{and}\qquad
	G_{\lengthofdiscrete}
	=
	\int_0^{\lengthofdiscrete}e^{Ds}\controlB\,ds.
	\]
	If \(\overline\lambda\geq0\), there exist real unit vectors
	\(u\in\mathbb R^{\dimstate}\) and
	\(v\in\mathbb R^{\dimaction}\), together with constants
	\(r_{\mathrm{u},\mathrm{cov}},\dttime_{\mathrm{u},\mathrm{cov}}>0\),
	determined by the chosen Jordan representation \(D=PJP^{-1}\),
	\(\controlB\), and \(\lengthofdiscrete\), such that
	\[
	\int_0^{\dttime}
	|u^\top e^{Dt}G_{\lengthofdiscrete}v|^2\,dt
	\geq
	r_{\mathrm{u},\mathrm{cov}}
	\begin{cases}
		\dttime^{2l_{\mathrm u}-2}e^{2\overline\lambda\dttime},
		&\overline\lambda>0,\\[1mm]
		\dttime^{2l_{\mathrm u}-1},
		&\overline\lambda=0,
	\end{cases}
	\]
	for every \(\dttime\geq\dttime_{\mathrm{u},\mathrm{cov}}\).
	Explicit choices of these constants are given in the proof.
\end{lemma}

\begin{proof}
	Take a complex Jordan decomposition
	\[
	D=PJP^{-1},
	\]
	and choose, among the Jordan blocks whose eigenvalues have real part
	\(\overline\lambda\), a block of maximal size \(l_{\mathrm u}\) such that
	\[
	J_{\mathrm u}
	=
	\lambda_{\mathrm u}\mathbb I_{l_{\mathrm u}}+N_{\mathrm u},
	\qquad\text{with}\qquad
	\Re\{\lambda_{\mathrm u}\}=\overline\lambda,
	\]
	where
	\[
	N_{\mathrm u}
	=
	\begin{bmatrix}
		0&1&&0\\
		&0&\ddots&\\
		&&\ddots&1\\
		0&&&0
	\end{bmatrix}
	\in\mathbb R^{l_{\mathrm u}\times l_{\mathrm u}}
	\qquad\text{and}\qquad
	N_{\mathrm u}^{l_{\mathrm u}}=0.
	\]
	 After reordering the Jordan blocks if necessary,
	we may assume that \(J_{\mathrm u}\) is the first block of \(J\). For
	\(j=1,\ldots,l_{\mathrm u}\), let
	\(e_j\in\mathbb C^{l_{\mathrm u}}\) denote the \(j\)-th standard basis
	vector. 
	The corresponding columns \(p_1,\ldots,p_{l_{\mathrm u}}\) of \(P\)
	form a Jordan chain:
	\[
	(D-\lambda_{\mathrm u}\mathbb I)p_1=0,
	\qquad\text{and}\qquad
	(D-\lambda_{\mathrm u}\mathbb I)p_j=p_{j-1},
	\quad\text{for}\qquad
	j=2,\ldots,l_{\mathrm u}.
	\]
	
	We first show that the input reaches the last coordinate of this
	Jordan chain. For all sufficiently small \(\lengthofdiscrete\), the
	discrete-time pair \((F,G_{\lengthofdiscrete})\) is controllable. In
	the Jordan coordinates, the discretized dynamics matrix is
	\[
	P^{-1}FP=e^{J\lengthofdiscrete}.
	\]
	Denote its block corresponding to \(J_{\mathrm u}\) by
	\[
	F_{\mathrm u}
	=
	e^{J_{\mathrm u}\lengthofdiscrete}
	=
	e^{\lambda_{\mathrm u}\lengthofdiscrete}
	e^{N_{\mathrm u}\lengthofdiscrete}.
	\]
	Since \(e_{l_{\mathrm u}}^*N_{\mathrm u}^k=0\) for every \(k\geq1\),
	it follows that
	\[
	e_{l_{\mathrm u}}^*F_{\mathrm u}
	=
	e^{\lambda_{\mathrm u}\lengthofdiscrete}
	e_{l_{\mathrm u}}^*.
	\]
	Thus, with
	\[
	\mu_{\mathrm u}
	=
	e^{\lambda_{\mathrm u}\lengthofdiscrete},
	\]
	the vector \(e_{l_{\mathrm u}}^*\) is a left eigenvector of
	\(F_{\mathrm u}\) corresponding to \(\mu_{\mathrm u}\).
	
	Now write
	\[
	\widetilde G=P^{-1}G_{\lengthofdiscrete}
	\]
	and let \(\widetilde G_{\mathrm u}\) consist of the first
	\(l_{\mathrm u}\) rows of \(\widetilde G\), corresponding to the
	selected block. Suppose, toward a contradiction, that
	\[
	e_{l_{\mathrm u}}^*\widetilde G_{\mathrm u}=0.
	\]
	Let \(\widetilde w\in\mathbb C^{\dimstate}\) be obtained by extending
	\(e_{l_{\mathrm u}}\) by zeros over all remaining Jordan blocks. Then
	\[
	\widetilde w^*e^{J\lengthofdiscrete}
	=
	\mu_{\mathrm u}\widetilde w^*,
	\qquad\text{and}\qquad
	\widetilde w^*\widetilde G=0.
	\]
	Consequently, for the discretized dynamics in Jordan coordinates,
	\[
	\widetilde x_{k+1}
	=
	e^{J\lengthofdiscrete}\widetilde x_k+\widetilde G a_k,
	\]
	we have
	\[
	\widetilde w^*\widetilde x_{k+1}
	=
	\mu_{\mathrm u}\widetilde w^*\widetilde x_k,
	\]
	independently of the input \(a_k\). Hence the nonzero modal coordinate
	\(\widetilde w^*\widetilde x_k\) cannot be affected by any input
	sequence. This contradicts controllability, equivalently the left
	eigenvector characterization of controllability
	\cite{kailath1980linear}. Therefore,
	\[
	e_{l_{\mathrm u}}^*\widetilde G_{\mathrm u}\neq0.
	\]
	
	Choose a real unit vector \(v\in\mathbb R^{\dimaction}\) maximizing
	\(\left|e_{l_{\mathrm u}}^*\widetilde G_{\mathrm u}v\right|\), and set
	\[
	\kappa_{\mathrm u}
	=
	\left|e_{l_{\mathrm u}}^*\widetilde G_{\mathrm u}v\right|>0.
	\]
	Thus \(G_{\lengthofdiscrete}v\), when expressed in the Jordan basis,
	has a nonzero
	coefficient along the last generalized eigenvector
	\(p_{l_{\mathrm u}}\).
	
	Let \(\widetilde u\in\mathbb C^{\dimstate}\) be obtained by extending
	\(e_1\in\mathbb C^{l_{\mathrm u}}\) by zeros over all remaining
	Jordan blocks, and set
	\[
	u_{\mathbb C}=(P^{-1})^*\widetilde u.
	\]
	Then
	\[
	u_{\mathbb C}^*e^{Dt}G_{\lengthofdiscrete}v
	=
	\widetilde u^*e^{Jt}\widetilde Gv
	=
	e^{\lambda_{\mathrm u}t}
	\sum_{k=0}^{l_{\mathrm u}-1}a_kt^k,
	\]
	where
	\[
	a_k
	=
	\frac{e_1^*N_{\mathrm u}^k\widetilde G_{\mathrm u}v}{k!},
	\qquad\text{for}\qquad
	k=0,\ldots,l_{\mathrm u}-1.
	\]
	Since
	\(e_1^*N_{\mathrm u}^{l_{\mathrm u}-1}
	=e_{l_{\mathrm u}}^*\), the leading coefficient satisfies
	\begin{equation*}
		|a_{l_{\mathrm u}-1}|
		=
		\frac{\kappa_{\mathrm u}}{(l_{\mathrm u}-1)!}.
	\end{equation*}
	In particular, excitation of the last generalized eigenvector and
	observation along the first vector of the Jordan chain produce the
	maximal polynomial factor \(t^{l_{\mathrm u}-1}\).
	
	Set
	\[
	A_{\mathrm u}
	=
	\sum_{k=0}^{l_{\mathrm u}-2}|a_k|,
	\]
	where the sum is understood to be zero when \(l_{\mathrm u}=1\).
	For \(l_{\mathrm u}\geq2\) and \(t\geq1\), we have
	\begin{equation}
		\label{lower order unstable Jordan polynomial bound}
		\left|
		\sum_{k=0}^{l_{\mathrm u}-2}a_kt^k
		\right|
		\leq
		A_{\mathrm u}t^{l_{\mathrm u}-2}.
	\end{equation}
	When \(l_{\mathrm u}=1\), the lower-order polynomial is absent.
	
	It remains to pass from the complex observation to a fixed real
	direction. Write
	\[
	u_{\mathbb C}=u_1+\mathrm i u_2,
	\qquad\text{with}\qquad
	u_1,u_2\in\mathbb R^{\dimstate},
	\]
	and let
	\[
	z(t)=u_{\mathbb C}^*e^{Dt}G_{\lengthofdiscrete}v.
	\]
	Because \(D\), \(G_{\lengthofdiscrete}\), and \(v\) are real, we have
	\[
	\Re\{z(t)\}=u_1^\top e^{Dt}G_{\lengthofdiscrete}v,
	\qquad\text{and}\qquad
	\Im\{z(t)\}=-u_2^\top e^{Dt}G_{\lengthofdiscrete}v.
	\]
	Also write
	\[
	\lambda_{\mathrm u}
	=
	\overline\lambda+\mathrm i\omega,
	\qquad\text{and}\qquad
	a_{l_{\mathrm u}-1}
	=
	|a_{l_{\mathrm u}-1}|e^{\mathrm i\varphi}.
	\]
	
	Suppose first that \(\omega\neq0\), and let
	\[
	L_\omega=\frac{\pi}{|\omega|}.
	\]
	We use the real observation
	\(u_1^\top e^{Dt}G_{\lengthofdiscrete}v=\Re\{z(t)\}\).
	The vector \(u_1\) is nonzero; otherwise \(\Re\{z(t)\}\) would vanish
	identically, which is impossible because its leading-order term is
	\[
	|a_{l_{\mathrm u}-1}|
	t^{l_{\mathrm u}-1}e^{\overline\lambda t}
	\cos(\omega t+\varphi).
	\]
	Moreover, on every interval of length \(L_\omega\),
	\[
	\int_{\dttime-L_\omega}^{\dttime}
	\cos^2(\omega t+\varphi)\,dt
	=
	\frac{L_\omega}{2}.
	\]
	If \(\overline\lambda>0\), applying
	\(|x+y|^2\geq |x|^2/2-|y|^2\) on
	\([\dttime-L_\omega,\dttime]\), together with
	\eqref{lower order unstable Jordan polynomial bound}, gives
	\[
	\int_0^{\dttime}
	|u_1^\top e^{Dt}G_{\lengthofdiscrete}v|^2\,dt
	\geq
	\frac{|a_{l_{\mathrm u}-1}|^2L_\omega
		e^{-2\overline\lambda L_\omega}}
	{2^{2l_{\mathrm u}}}
	\dttime^{2l_{\mathrm u}-2}
	e^{2\overline\lambda\dttime}
	-
	A_{\mathrm u}^2L_\omega
	\dttime^{2l_{\mathrm u}-4}
	e^{2\overline\lambda\dttime}.
	\]
	The second term is at most one half of the first whenever
	\[
	\dttime
	\geq
	\max\left\{
	1,\,
	2L_\omega,\,
	2^{l_{\mathrm u}+1/2}
	e^{\overline\lambda L_\omega}
	\frac{A_{\mathrm u}}{|a_{l_{\mathrm u}-1}|}
	\right\}.
	\]
	Therefore, for the normalized direction
	\(u=u_1/\|u_1\|\), we may take
	\[
	\dttime_{\mathrm{u},\mathrm{cov}}
	=
	\max\left\{
	1,\,
	2L_\omega,\,
	2^{l_{\mathrm u}+1/2}
	e^{\overline\lambda L_\omega}
	\frac{A_{\mathrm u}}{|a_{l_{\mathrm u}-1}|}
	\right\},
	\qquad\text{and}\qquad
	r_{\mathrm{u},\mathrm{cov}}
	=
	\frac{|a_{l_{\mathrm u}-1}|^2L_\omega
		e^{-2\overline\lambda L_\omega}}
	{2^{2l_{\mathrm u}+1}\|u_1\|^2}.
	\]
	
	If \(\overline\lambda=0\), integration by parts yields
	\[
	\int_0^{\dttime}
	t^{2l_{\mathrm u}-2}
	\cos^2(\omega t+\varphi)\,dt
	\geq
	\frac{\dttime^{2l_{\mathrm u}-1}}
	{2(2l_{\mathrm u}-1)}
	-
	\frac{\dttime^{2l_{\mathrm u}-2}}{2|\omega|}.
	\]
	When \(l_{\mathrm u}\geq2\), we also have
	\[
	\int_0^{\dttime}
	A_{\mathrm u}^2t^{2l_{\mathrm u}-4}\,dt
	=
	\frac{A_{\mathrm u}^2}
	{2l_{\mathrm u}-3}
	\dttime^{2l_{\mathrm u}-3}.
	\]
	Hence, again using
	\(|x+y|^2\geq|x|^2/2-|y|^2\), the normalized direction
	\(u=u_1/\|u_1\|\) satisfies the desired bound with
	\[
	r_{\mathrm{u},\mathrm{cov}}
	=
	\frac{|a_{l_{\mathrm u}-1}|^2}
	{16(2l_{\mathrm u}-1)\|u_1\|^2}
	\]
	and, when \(l_{\mathrm u}\geq2\),
	\[
	\dttime_{\mathrm{u},\mathrm{cov}}
	=
	\max\left\{
	1,\,
	\frac{2(2l_{\mathrm u}-1)}{|\omega|},\,
	4\frac{A_{\mathrm u}}{|a_{l_{\mathrm u}-1}|}
	\sqrt{\frac{2l_{\mathrm u}-1}{2l_{\mathrm u}-3}}
	\right\}.
	\]
	When \(l_{\mathrm u}=1\), the last entry in this maximum is omitted.
	
	It remains to consider \(\omega=0\). Choose \(q\in\{1,2\}\) such that
	\[
	b_{l_{\mathrm u}-1}
	=
	\begin{cases}
		\Re\{a_{l_{\mathrm u}-1}\},&q=1,\\
		-\Im\{a_{l_{\mathrm u}-1}\},&q=2,
	\end{cases}
	\]
	has the larger absolute value of the real and imaginary parts of
	\(a_{l_{\mathrm u}-1}\). Thus
	\[
	|b_{l_{\mathrm u}-1}|
	=
	|\Re\{a_{l_{\mathrm u}-1}\}|
	\vee
	|\Im\{a_{l_{\mathrm u}-1}\}|>0.
	\]
	Define \(b_k\) from \(a_k\) in the same way for
	\(k=0,\ldots,l_{\mathrm u}-2\), and set
	\[
	B_{\mathrm u}
	=
	\sum_{k=0}^{l_{\mathrm u}-2}|b_k|,
	\qquad
	T_{\mathrm u}
	=
	\max\left\{
	1,\,
	\frac{2B_{\mathrm u}}{|b_{l_{\mathrm u}-1}|}
	\right\}.
	\]
	The corresponding real observation is
	\[
	u_q^\top e^{Dt}G_{\lengthofdiscrete}v
	=
	e^{\overline\lambda t}
	\sum_{k=0}^{l_{\mathrm u}-1}b_kt^k,
	\]
	and, for every \(t\geq T_{\mathrm u}\),
	\[
	\left|
	\sum_{k=0}^{l_{\mathrm u}-1}b_kt^k
	\right|
	\geq
	\frac{|b_{l_{\mathrm u}-1}|}{2}
	t^{l_{\mathrm u}-1}.
	\]
	In particular, \(u_q\neq0\).
	
	If \(\overline\lambda>0\), let
	\[
	\delta
	=
	1\wedge\frac{1}{2\overline\lambda}.
	\]
	Integrating over
	\([\dttime-\delta,\dttime]\) and using the normalized direction
	\(u=u_q/\|u_q\|\), we may take
	\[
	\dttime_{\mathrm{u},\mathrm{cov}}
	=
	\max\{2\delta,T_{\mathrm u}+\delta\},
	\qquad\text{and}\qquad
	r_{\mathrm{u},\mathrm{cov}}
	=
	\frac{|b_{l_{\mathrm u}-1}|^2
		(1-e^{-2\overline\lambda\delta})}
	{2^{2l_{\mathrm u}+1}\overline\lambda\|u_q\|^2}.
	\]
	Finally, if \(\overline\lambda=0\), integration over
	\([\dttime/2,\dttime]\) gives
	\[
	\dttime_{\mathrm{u},\mathrm{cov}}
	=
	2T_{\mathrm u},
	\qquad\text{and}\qquad
	r_{\mathrm{u},\mathrm{cov}}
	=
	\frac{|b_{l_{\mathrm u}-1}|^2}
	{2^{2l_{\mathrm u}+1}\|u_q\|^2}.
	\]
	This completes the proof.
\end{proof}

We now use Lemma~\ref{reachable unstable Gaussian direction} to obtain
the required lower bound on the leading eigenvalue of
\(\mathcal K_{u,\dttime}\). Consider the first Gaussian excitation
interval and the input direction \(v\) provided by the lemma. At the end
of this interval, the corresponding scalar Gaussian component contributes
\[
\sigma G_{\lengthofdiscrete}v\,\xi,
\qquad\text{with}\qquad
\xi\sim\mathbb N(0,1),
\]
to the state. Its subsequent contribution to the observation in the
direction \(u\) is therefore
\[
\sigma h(t)\xi,
\qquad
h(t)
=
u^\top e^{D(t-\lengthofdiscrete)}G_{\lengthofdiscrete}v,
\qquad\text{for all}\qquad
t\geq\lengthofdiscrete.
\]
Thus a single scalar Gaussian variable generates a random multiple of
the deterministic function \(h\) in
\(\mathcal H_{\dttime}=L^2([0,\dttime])\).

Since this Gaussian component is independent of the remaining
excitation and process-noise contributions, covariance additivity gives
\[
\mathcal K_{u,\dttime}
\succeq
\sigma^2h\otimes h,
\]
where
\[
(h\otimes h)f
=
\langle h,f\rangle_{\mathcal H_{\dttime}}\,h.
\]
The operator \(h\otimes h\) has rank one: its range is
\(\operatorname{span}\{h\}\), and
\[
(h\otimes h)h
=
\tnorm{h}_{\mathcal H_{\dttime}}^2h.
\]
Hence its unique nonzero eigenvalue is
\(\tnorm{h}_{\mathcal H_{\dttime}}^2\). It follows from the
positive-semidefinite ordering that
\[
\lambda_1(\dttime)
\geq
\sigma^2
\tnorm{h}_{\mathcal H_{\dttime}}^2
=
\sigma^2
\int_{\lengthofdiscrete}^{\dttime}
\left|
u^\top
e^{D(t-\lengthofdiscrete)}
G_{\lengthofdiscrete}v
\right|^2dt.
\]
After the change of variables
\(s=t-\lengthofdiscrete\),
\[
\lambda_1(\dttime)
\geq
\sigma^2
\int_0^{\dttime-\lengthofdiscrete}
|u^\top e^{Ds}G_{\lengthofdiscrete}v|^2\,ds.
\]
Set
\begin{equation}
	\label{def of R_u,cov}
	R_{\mathrm{u},\mathrm{cov}}
	=
	r_{\mathrm{u},\mathrm{cov}}
	\begin{cases}
		2^{-(2l_{\mathrm u}-2)}
		e^{-2\overline\lambda\lengthofdiscrete},
		&\overline\lambda>0,\\[1mm]
		2^{-(2l_{\mathrm u}-1)},
		&\overline\lambda=0,
	\end{cases}
\end{equation}
and
\begin{equation}
	\label{unstable covariance operator minimum horizon}
	\dttime_{\mathrm{u},\mathrm{op}}
	=
	\left(
	\dttime_{\mathrm{u},\mathrm{cov}}
	+
	\lengthofdiscrete
	\right)
	\vee
	2\lengthofdiscrete.
\end{equation}
Here $r_{\mathrm{u},\mathrm{cov}}$ and
$\dttime_{\mathrm{u},\mathrm{cov}}$ are the explicit constants
constructed in Lemma~\ref{reachable unstable Gaussian direction}.
Indeed, if
$\dttime\geq\dttime_{\mathrm{u},\mathrm{op}}$, then
$\dttime-\lengthofdiscrete\geq
\dttime_{\mathrm{u},\mathrm{cov}}$ and
$\dttime-\lengthofdiscrete\geq\dttime/2$. Therefore,
Lemma~\ref{reachable unstable Gaussian direction} and
\eqref{def of R_u,cov} give
\[
\lambda_1(\dttime)
\geq
\sigma^2R_{\mathrm{u},\mathrm{cov}}
\begin{cases}
	\dttime^{2l_{\mathrm u}-2}e^{2\overline\lambda\dttime},
	&\overline\lambda>0,\\[1mm]
	\dttime^{2l_{\mathrm u}-1},
	&\overline\lambda=0,
\end{cases}
\]
for every
$\dttime\geq\dttime_{\mathrm{u},\mathrm{op}}$.
This proves
\eqref{unstable covariance operator scale detailed} and completes the
unstable covariance bound. 
	
	\subsubsection*{Average covariance test \(S_2\)}
	
	Under stable dynamics, let
	\[
	Z
	=
	\sum_{i=1}^N
	\left[
	\tnorm{\widetilde\state^{(i)}}_{\mathcal H_{\dttime}}^2
	-
	\operatorname{tr}(\mathcal K_{\dttime})
	\right].
	\]
	By the Karhunen--Lo\`eve representation
	\eqref{stable covariance KL energy},
	\[
	Z
	=
	\sum_{i=1}^N\sum_{k\geq1}
	\lambda_k(\xi_{i,k}^2-1),
	\]
	where the $\xi_{i,k}$ are independent standard Gaussian variables.
	Since
	$\mathbb E[e^{t\xi^2}]=(1-2t)^{-1/2}$ for $t<1/2$, independence gives
	\[
	\log\mathbb E e^{\theta Z}
	=
	\frac{N}{2}
	\sum_{k\geq1}
	\left[
	-\log\left(1-2\theta\lambda_k\right)
	-2\theta\lambda_k
	\right],
	\]
	for
	$0<\theta<(2\tnorm{\mathcal K_{\dttime}})^{-1}$, first for finite
	truncations and then by passage to the limit. Moreover, for
	$0\leq y<1$,
	\[
	-\log(1-y)-y
	=
	\sum_{m=2}^{\infty}\frac{y^m}{m}
	\leq
	\frac12\sum_{m=2}^{\infty}y^m
	=
	\frac{y^2}{2(1-y)}.
	\]
	Therefore,
	\[
	\log\mathbb E e^{\theta Z}
	\leq
	\frac{
	N\theta^2\tnorm{\mathcal K_{\dttime}}_{\mathrm{HS}}^2
	}{
	1-2\theta\tnorm{\mathcal K_{\dttime}}
	}.
	\]
	This is a sub-gamma bound. Chernoff's inequality consequently gives
	\[
	\mathbb P(Z>s)
	\leq
	\exp\left\{
	-\theta s
	+
	\frac{
	N\theta^2\tnorm{\mathcal K_{\dttime}}_{\mathrm{HS}}^2
	}{
	1-2\theta\tnorm{\mathcal K_{\dttime}}
	}
	\right\}.
	\]
	For any $x>0$, choose
	\[
	\theta
	=
	\frac{\sqrt{x}}
	{\sqrt{N}\tnorm{\mathcal K_{\dttime}}_{\mathrm{HS}}
	+2\tnorm{\mathcal K_{\dttime}}\sqrt{x}}.
	\]
	Substitution with
	\[
	s
	=
	2\sqrt{N}\tnorm{\mathcal K_{\dttime}}_{\mathrm{HS}}\sqrt{x}
	+
	2\tnorm{\mathcal K_{\dttime}}x
	\]
	makes the exponent equal to
	$-x$, and hence
	\[
	\mathbb P\left(
	Z
	>
	2\sqrt{N}\tnorm{\mathcal K_{\dttime}}_{\mathrm{HS}}\sqrt{x}
	+
	2\tnorm{\mathcal K_{\dttime}}x
	\right)
	\leq e^{-x}.
	\]
	By \eqref{cauhy bound}, the rejection event of $S_2$ is contained in
	the event on the left with threshold
	$N\dttime(\eta-m_{\mathrm s}(\dttime))/2$. Taking
	\[
	x
	=
	N\dttime
	\left[
	\frac{(\eta-m_{\mathrm s}(\dttime))^2}
	{64C_{\mathrm{HS}}R_{\mathrm s}^2\dimstate}
	\wedge
	\frac{\eta-m_{\mathrm s}(\dttime)}
	{8C_{\mathrm{op}}R_{\mathrm s}}
	\right]
	\]
	and using \eqref{stable covariance operator bounds} makes each of the
	two deviation terms at most
	$N\dttime(\eta-m_{\mathrm s}(\dttime))/4$. This gives the slightly
	stronger bound $\alpha_2\leq e^{-x}$, and hence
	\eqref{direct stable covariance monitoring bound}.
	Under unstable or marginally stable dynamics,
	\eqref{chi square reduction covariance false negative}, followed by the
	chi-square lower-tail bound, gives
	\eqref{direct unstable covariance monitoring bound}.
	
	\subsubsection*{Proportion covariance test \(S_1\)}
	
	Consider the indicators $I_1^{(i)}$ defined in
	\eqref{proportion test instability indicators}. Under stable dynamics,
	set
	\[
	y_i
	=
	\eta
	-
	2R_{\mathrm s}\dimstate
	-
	\frac{2R_D^2E_i}{\dttime}\mathcal J_{\mathrm s}.
	\]
	Whenever $y_i>0$, \eqref{stable covariance single trajectory concentration}
	gives
	\[
	\alpha_1^{(i)}
	\leq
	2\exp\left\{
	-\dttime
	\left[
	\frac{y_i^2}{64C_{\mathrm{HS}}R_{\mathrm s}^2\dimstate}
	\wedge
	\frac{y_i}{8C_{\mathrm{op}}R_{\mathrm s}}
	\right]
	\right\}.
	\]
	The right-hand side is nondecreasing in $E_i$. Consequently,
	$\overline\alpha_1$ is bounded by the displayed expression evaluated
	at $E_{\max}$ whenever the associated threshold gap is positive.
	
	Under unstable or marginally stable dynamics, the single-trajectory
	version of \eqref{chi square reduction covariance false negative} gives
	\[
	\beta_1^{(i)}
	\leq
	\mathbb P\left(
	\chi_1^2
	\leq
	\frac{\dttime\eta}{\lambda_1(\dttime)}
	\right).
	\]
	This upper bound is independent of the initial energy and therefore
	also bounds $\overline\beta_1$. The indicators are
	independent, so the Bernoulli Chernoff bound yields
	\[
	\alpha_1
	\leq
	\exp\left\{-N
	D_{\mathrm{KL}}
	\left(\rhotestparameter\middle\|\overline\alpha_1\right)\right\}
	\]
	and
	\[
	\beta_1
	\leq
	\exp\left\{-N
	D_{\mathrm{KL}}
	\left(\rhotestparameter\middle\|1-\overline\beta_1\right)\right\}
	\]
	under the admissibility condition for \(S_1\) in
	Theorem~\ref{detect theorem detailed}. This completes the proof
	of Theorem~\ref{detect theorem detailed}.
	
\subsection{Simplified Monitoring Rates}
\label{app:detection-simplified-rates}

The exact rates in Theorem~\ref{detect theorem detailed} admit simpler
forms that make the principal dependence on the model and design
parameters more transparent. We consider
$\overline{\lambda}>0$; the marginal case is already covered by the
detailed theorem.

Recall that the stable stochastic scale is
\[
R_{\mathrm{s}}
=
\sigma^2R_{\mathrm{s},\normalinput}
+
c^2R_{\mathrm{s},\WeinerPP}.
\]
For the state-based tests, suppose that
$\eta+\overline E>R_{\mathrm s}\dimstate$, and set
\[
g_{\mathrm s}
=
\eta+\overline E-R_{\mathrm s}\dimstate,
\qquad
A_{\mathrm s}
=
\frac{2R_D^2\overline E}
{\sigma^2\kappa_D\lengthofdiscrete},
\qquad
b_{\mathrm s}
=
\dimstate\wedge\frac{g_{\mathrm s}}{2R_{\mathrm s}}.
\]
Define the explicit stable horizon
\begin{equation*}
	\dttime_{\mathrm{s},\mathrm{rate}}
	=
	\begin{cases}
	1,
	&\overline E=0,\\[1mm]
	\displaystyle
	\max\left\{
	1,
	\left(\frac{2(l_{\mathrm s}-1)}{|\underline\lambda|}\right)^2,
	\frac{1}{|\underline\lambda|}
	\log\left[
	\left(\frac{4A_{\mathrm s}}{b_{\mathrm s}}\right)\vee1
	\right]
	\right\},
	&\overline E>0.
	\end{cases}
\end{equation*}
When all trajectories have a common initial energy $E_0$ and
$\eta>2R_{\mathrm s}\dimstate$, define the common minimum horizon
\begin{equation}
	\label{main detection minimum horizon}
	\dttime_0
	=
	1
	\vee
	4C_{\mathrm{HS}}
	\vee
	2C_{\mathrm{op}}
	\vee
	\dttime_{\mathrm{s},\mathrm{rate}}
	\vee
	\dttime_{\mathrm{u},\mathrm{st}}
	\vee
	\dttime_{\mathrm{u},\mathrm{op}}
	\vee
	\frac{4R_D^2E_0\mathcal J_{\mathrm s}}
	{\eta-2R_{\mathrm s}\dimstate}.
\end{equation}
This horizon collects the onset conditions used in the simplified
state and covariance rates below. Here $C_{\mathrm{HS}}$ and
$C_{\mathrm{op}}$ are defined in
\eqref{explicit Hilbert Schmidt constant} and
\eqref{explicit covariance operator constant}, while
$\dttime_{\mathrm{u},\mathrm{st}}$ and
$\dttime_{\mathrm{u},\mathrm{op}}$ are defined in
\eqref{unstable state covariance minimum horizon} and
\eqref{unstable covariance operator minimum horizon}, respectively.
Indeed, for $\dttime\geq1$,
$\log\dttime\leq\sqrt{\dttime}$. Thus, whenever
$\dttime\geq\dttime_{\mathrm{s},\mathrm{rate}}$,
\[
2(l_{\mathrm s}-1)\log\dttime
\leq
|\underline\lambda|\dttime,
\]
and the definition of $\bar K_{\mathrm s}$ in
\eqref{stable initial state contribution} gives
\[
\bar K_{\mathrm s}(\dttime)
\leq
4A_{\mathrm s}\dttime^{2l_{\mathrm s}-2}
e^{-2|\underline\lambda|\dttime}
\leq
4A_{\mathrm s}e^{-|\underline\lambda|\dttime}
\leq
b_{\mathrm s}.
\]
Consequently, the unscaled threshold gap in
\eqref{direct stable state monitoring bound} satisfies
$g_{\mathrm s}-R_{\mathrm s}\bar K_{\mathrm s}(\dttime)
\geq g_{\mathrm s}/2$, while
$\dimstate+2\bar K_{\mathrm s}(\dttime)\leq3\dimstate$.
Combining that bound with
\[
x-\log(1+x)
\geq
c_0
\left(
x^2\wedge x
\right),
\qquad x\geq0,
\]
and decreasing the universal constant $c_0>0$ if necessary gives, for
every $\dttime\geq\dttime_{\mathrm{s},\mathrm{rate}}$,
\begin{equation*}
	\log\alpha_3
	\leq
	-c_0N
	\left[
	\frac{
		\left(
		\eta+\overline E-R_{\mathrm s}\dimstate
		\right)^2
	}{
		R_{\mathrm{s}}^2\dimstate
	}
	\wedge
	\frac{
		\eta+\overline E-R_{\mathrm s}\dimstate
	}{
		R_{\mathrm{s}}
	}
	\right].
\end{equation*}

On the unstable side, if
\[
\frac{
	\eta+\overline E
}{
	\sigma^2R_{\mathrm{u},\mathrm{st}}
	\dttime^{2l_{\mathrm u}-2}
	e^{2\overline{\lambda}\dttime}
}
\leq
e^{-2},
\]
then the chi-square lower bound gives
\begin{equation}
	\label{simplified unstable state monitoring rate}
	\log\beta_3
	\leq
	-\frac{N}{4}
	\log
	\left(
	\frac{
		\sigma^2R_{\mathrm{u},\mathrm{st}}
		\dttime^{2l_{\mathrm u}-2}
		e^{2\overline{\lambda}\dttime}
	}{
		\eta+\overline E
	}
	\right).
\end{equation}
Equivalently, the exponent contains
\[
2\overline{\lambda}\dttime
+
(2l_{\mathrm u}-2)\log\dttime
+
\log(\sigma^2R_{\mathrm{u},\mathrm{st}})
-
\log(\eta+\overline E).
\]
Test $S_4$ has the same dependence when the
single-trajectory bounds satisfy
the admissibility condition for \(S_4\) in
Theorem~\ref{detect theorem detailed}; arbitrary initial energies are
handled trajectory by trajectory as in
Theorem~\ref{detect theorem detailed}.

For the covariance-based tests, whenever
$\eta>m_{\mathrm s}(\dttime)$,
\eqref{stable covariance single trajectory concentration} and
independence across trajectories give
\begin{equation}
	\label{simplified stable covariance monitoring rate}
	\log\alpha_2
	\leq
	-
	N\dttime
	\left[
	\frac{
		\left(
		\eta-m_{\mathrm s}(\dttime)
		\right)^2
	}{
		64C_{\mathrm{HS}}R_{\mathrm{s}}^2\dimstate
	}
	\wedge
	\frac{
		\eta-m_{\mathrm s}(\dttime)
	}{
		8C_{\mathrm{op}}R_{\mathrm{s}}
	}
	\right].
\end{equation}

For the false negative error, retaining the leading
Karhunen--Lo\`eve direction gives, whenever
\[
\frac{
	\dttime\eta
}{
	\lambda_1(\dttime)
}
\leq e^{-2},
\]
\[
\log\beta_2
\leq
-\frac{N}{4}
\log
\left(
\frac{
	\lambda_1(\dttime)
}{
	\dttime\eta
}
\right).
\]
Using
\eqref{unstable covariance operator scale detailed},
\begin{equation}
	\label{simplified unstable covariance monitoring rate}
	\log\beta_2
	\leq
	-\frac{N}{4}
	\log
	\left(
	\frac{
		\sigma^2R_{\mathrm{u},\mathrm{cov}}
		\dttime^{2l_{\mathrm u}-3}
		e^{2\overline{\lambda}\dttime}
	}{
		\eta
	}
	\right).
\end{equation}

We finally combine these bounds in the form used in the main theorem.
Suppose that all trajectories have initial energy $E_0$, and define
\begin{equation}
	\label{common unstable detection constant}
	R_{\mathrm u}
	=
	R_{\mathrm{u},\mathrm{st}}
	\wedge
	R_{\mathrm{u},\mathrm{cov}}.
\end{equation}
Here $R_{\mathrm{u},\mathrm{st}}$ and
$R_{\mathrm{u},\mathrm{cov}}$ are defined in
\eqref{def of R_u,st} and \eqref{def of R_u,cov}, respectively.
If $\eta>2R_{\mathrm s}\dimstate$ and
$\dttime\geq\dttime_0$, then
the stable state exponent admits the following explicit comparison. Set
\[
	z
	=
	\frac{\eta-2R_{\mathrm s}\dimstate}
	{R_{\mathrm s}\dimstate},
	\qquad
	y
	=
	\frac{(\eta+E_0)/R_{\mathrm s}-\dimstate}{\dimstate},
	\qquad
	k
	=
	\frac{\bar K_{\mathrm s}(\dttime)}{\dimstate}.
\]
Then $z>0$, $y\geq1+z$, and the definition of
$\dttime_{\mathrm{s},\mathrm{rate}}$ gives
$0\leq k\leq1\wedge(y/2)$. The argument of the function
$x-\log(1+x)$ in \eqref{direct stable state monitoring bound} is
\[
	x
	=
	\frac{y-k}{1+2k}.
\]
If $0<z\leq1$, then
\[
	x
	\geq
	\frac{1+z}{2(2+z)},
\]
whereas, if $z\geq1$, then $x\geq z/3$. Using
\[
	x-\log(1+x)
	\geq
	\frac{x^2}{2(1+x)},
	\qquad x\geq0,
\]
in the two cases gives
\[
	x-\log(1+x)
	\geq
	\begin{cases}
	\displaystyle \frac{z^2}{32},&0<z\leq1,\\[1mm]
	\displaystyle \frac{z}{32},&z\geq1.
	\end{cases}
\]
Substitution into \eqref{direct stable state monitoring bound} yields
\begin{equation*}
	\log\alpha_3
	\leq
	-\frac{N}{64}
	\left[
	\frac{(\eta-2R_{\mathrm s}\dimstate)^2}
	{R_{\mathrm s}^2\dimstate}
	\wedge
	\frac{\eta-2R_{\mathrm s}\dimstate}{R_{\mathrm s}}
	\right].
\end{equation*}

For the covariance test, the definition of $\dttime_0$ gives
\[
	\eta-m_{\mathrm s}(\dttime)
	\geq
	\frac{\eta-2R_{\mathrm s}\dimstate}{2},
	\qquad
	\dttime\geq4C_{\mathrm{HS}}\vee2C_{\mathrm{op}}.
\]
Therefore, \eqref{simplified stable covariance monitoring rate} gives
\begin{equation*}
	\log\alpha_2
	\leq
	-\frac{N}{64}
	\left[
	\frac{(\eta-2R_{\mathrm s}\dimstate)^2}
	{R_{\mathrm s}^2\dimstate}
	\wedge
	\frac{\eta-2R_{\mathrm s}\dimstate}{R_{\mathrm s}}
	\right].
\end{equation*}
Since $\dttime\geq1$, the definition of $R_{\mathrm u}$ also gives
\[
	R_{\mathrm{u},\mathrm{st}}
	\dttime^{2l_{\mathrm u}-2}
	\geq
	R_{\mathrm u}\dttime^{2l_{\mathrm u}-3},
	\qquad
	R_{\mathrm{u},\mathrm{cov}}
	\dttime^{2l_{\mathrm u}-3}
	\geq
	R_{\mathrm u}\dttime^{2l_{\mathrm u}-3}.
\]
Consequently, if
\[
	\frac{\eta+E_0}{
	\sigma^2R_{\mathrm u}
	\dttime^{2l_{\mathrm u}-3}
	e^{2\overline\lambda\dttime}}
	\leq e^{-2},
\]
then, for $j\in\{2,3\}$, combining
\eqref{simplified unstable state monitoring rate} and
\eqref{simplified unstable covariance monitoring rate} with the above
comparisons gives
\begin{equation*}
	\begin{aligned}
	\log\alpha_j
	&\leq
	-\frac{N}{64}
	\left[
	\frac{(\eta-2R_{\mathrm s}\dimstate)^2}
	{R_{\mathrm s}^2\dimstate}
	\wedge
	\frac{\eta-2R_{\mathrm s}\dimstate}{R_{\mathrm s}}
	\right],\\
	\log\beta_j
	&\leq
	-\frac{N}{4}
	\log\left(
	\frac{
	\sigma^2R_{\mathrm u}
	\dttime^{2l_{\mathrm u}-3}
	e^{2\overline\lambda\dttime}}
	{\eta+E_0}
	\right).
	\end{aligned}
\end{equation*}
The proportion-based covariance test $S_1$ inherits the same leading
dependence whenever
the admissibility condition for \(S_1\) in
Theorem~\ref{detect theorem detailed} holds.

	\section{Regulation Guarantees}
	\label{app:regulation}
	
	This appendix establishes the regulation guarantees used in the main
	text. We first characterize the optimal cost and feedback
	policy. We then derive a policy-differentiation representation that
	relates regret to the deviation of the applied policy from the optimal
	policy. Finally, we combine this representation with the estimation and
	excitation bounds to prove the regulation-regret guarantees for the
	discounted and undiscounted settings.

	\subsection{Optimal Cost and Policy}
	\label{app:optimal-cost}
	
	\begin{lemma}
		\label{optimal cost theorem restate}
		The optimal cost in Lemma~\ref{optimal cost theorem} is attained
		by a policy $\pi_*$ whose
		induced control satisfies
		\begin{equation*}
			\actionU_s^{\pi_*}
			=
			K_{\discount}(\extendedmatrix)\state_s^{\pi_*}.
		\end{equation*}
		For $\discount>0$, its value is
		\begin{equation*}
			\mathcal J_{\pi_*}(s,x)
			=
			e^{-2\discount s}x^\top P_\discount(\extendedmatrix)x
			+
			\int_s^\infty e^{-2\discount t}
			\operatorname{tr}\!\left(P_\discount(\extendedmatrix)C_tC_t^\top\right)\,dt.
		\end{equation*}
		For $\discount=0$, it is
		\begin{equation*}
			\mathcal J_{\pi_*}(s,x)
			=
			\limsup_{T\to\infty}\frac{1}{T-s}
			\int_s^T
			\operatorname{tr}\!\left(P_0(\extendedmatrix)C_tC_t^\top\right)\,dt.
		\end{equation*}
		Moreover, the closed-loop dynamics matrix satisfies
		\begin{equation*}
			\Re\{\lambda_{\max}\!\left(
			\dynamicA+\controlB K_{\discount}(\extendedmatrix)
			\right)\}
			<
			\discount.
		\end{equation*}
	\end{lemma}
	
	\begin{proof}
		We first consider the finite-horizon problem over
		$[t,\finishtime]$ with zero terminal cost, and denote its optimal
		cost-to-go by $\mathcal J_{\finishtime}(\state_t,t)$.
		By the dynamic programming principle,
		$\mathcal J_{\finishtime}$ satisfies the Hamilton--Jacobi--Bellman
		equation
		\begin{equation}
			\label{eq:spde_optimal_cost_reduced}
			\begin{aligned}
				0
				=
				\min_{\actionU_t}
				\Big\{
				&
				\partial_t
				\mathcal J_{\finishtime}(\state_t,t)
				+
				\nabla_x
				\mathcal J_{\finishtime}(\state_t,t)^\top
				\left(
				\dynamicA\state_t+\controlB\actionU_t
				\right)
				\\
				&
				+
				\frac{1}{2}
				\operatorname{tr}\!\left(
				C_t C_t^\top
				\nabla_{xx}
				\mathcal J_{\finishtime}(\state_t,t)
				\right)
				\\
				&
				+
				e^{-2\discount t}
				\left(
				\state_t^\top\statecost\state_t
				+
				\actionU_t^\top\actioncost\actionU_t
				\right)
				\Big\},
			\end{aligned}
		\end{equation}
		with terminal condition
		\begin{equation*}
			\mathcal J_{\finishtime}(\state_{\finishtime},\finishtime)
			=
			0.
		\end{equation*}
		
		Consider the quadratic candidate
		\begin{equation}
			\label{eq:candidate_value}
			\mathcal J_{\finishtime}(\state_t,t)
			=
			e^{-2\discount t}
			\state_t^\top P_{t,\finishtime}\state_t
			+
			f_{t,\finishtime},
		\end{equation}
		where $P_{t,\finishtime}$ and $f_{t,\finishtime}$ are deterministic
		functions satisfying
		\begin{equation*}
			P_{\finishtime,\finishtime}
			=
			0,
			\qquad
			f_{\finishtime,\finishtime}
			=
			0.
		\end{equation*}
		Its derivatives are
		\begin{equation}
			\label{eq:partial_derivatives_V}
			\begin{aligned}
				\partial_t \mathcal J_{\finishtime}(\state_t,t)
				&=
				e^{-2\discount t}
				\state_t^\top
				\left(
				\dot P_{t,\finishtime}
				-
				2\discount P_{t,\finishtime}
				\right)
				\state_t
				+
				\dot f_{t,\finishtime},
				\\
				\nabla_x \mathcal J_{\finishtime}(\state_t,t)
				&=
				2e^{-2\discount t}
				P_{t,\finishtime}\state_t,
				\\
				\nabla_{xx}\mathcal J_{\finishtime}(\state_t,t)
				&=
				2e^{-2\discount t}
				P_{t,\finishtime}.
			\end{aligned}
		\end{equation}
		
		To simplify the minimization in
		\eqref{eq:spde_optimal_cost_reduced}, define
		\begin{equation*}
			\mathcal{H}_{t,\finishtime}(\state,\actionU)
			=
			\actionU^\top\actioncost\actionU
			+
			2\state^\top
			P_{t,\finishtime}\controlB\actionU.
		\end{equation*}
		Since $\actioncost\succ0$, completing the square gives
		\begin{equation*}
			\begin{aligned}
				\mathcal{H}_{t,\finishtime}(\state,\actionU)
				&=
				\left(
				\actionU
				+
				\actioncost^{-1}\controlB^\top
				P_{t,\finishtime}\state
				\right)^\top
				\actioncost
				\left(
				\actionU
				+
				\actioncost^{-1}\controlB^\top
				P_{t,\finishtime}\state
				\right)
				\\
				&\quad
				-
				\state^\top
				P_{t,\finishtime}\controlB
				\actioncost^{-1}\controlB^\top
				P_{t,\finishtime}\state.
			\end{aligned}
		\end{equation*}
		Its unique minimizer is therefore
		\begin{equation}
			\label{eq:optimal_policy_T}
			\actionU_t^{\pi_{*,\finishtime}}
			=
			-\actioncost^{-1}\controlB^\top
			P_{t,\finishtime}\state_t.
		\end{equation}
		
		Substituting \eqref{eq:partial_derivatives_V} and
		\eqref{eq:optimal_policy_T} into
		\eqref{eq:spde_optimal_cost_reduced} gives
		\begin{equation*}
			\begin{aligned}
				0
				&=
				e^{-2\discount t}
				\state_t^\top
				\Big[
				\dot P_{t,\finishtime}
				+
				(\dynamicA^\top-\discount I_{\dimstate})
				P_{t,\finishtime}
				+
				P_{t,\finishtime}
				(\dynamicA-\discount I_{\dimstate})
				\\
				&\hspace{5.5cm}
				+
				\statecost
				-
				P_{t,\finishtime}\controlB
				\actioncost^{-1}\controlB^\top
				P_{t,\finishtime}
				\Big]
				\state_t
				\\
				&\quad
				+
				\dot f_{t,\finishtime}
				+
				e^{-2\discount t}
				\operatorname{tr}\!\left(
				P_{t,\finishtime}C_tC_t^\top
				\right).
			\end{aligned}
		\end{equation*}
		Since this identity holds for every $\state_t$, the quadratic and
		state-independent terms must vanish separately, so
		$P_{t,\finishtime}$ satisfies
		\begin{equation}
			\label{eq:riccati_P_T}
			\begin{aligned}
				-\dot P_{t,\finishtime}
				&=
				(\dynamicA^\top-\discount I_{\dimstate})
				P_{t,\finishtime}
				+
				P_{t,\finishtime}
				(\dynamicA-\discount I_{\dimstate})
				+
				\statecost
				\\
				&\quad
				-
				P_{t,\finishtime}\controlB
				\actioncost^{-1}\controlB^\top
				P_{t,\finishtime},
				\qquad
				P_{\finishtime,\finishtime}
				=
				0,
			\end{aligned}
		\end{equation}
		while $f_{t,\finishtime}$ satisfies
		\begin{equation*}
			-\dot f_{t,\finishtime}
			=
			e^{-2\discount t}
			\operatorname{tr}\!\left(
			P_{t,\finishtime}C_tC_t^\top
			\right),
			\qquad
			f_{\finishtime,\finishtime}
			=
			0.
		\end{equation*}
		Integrating this gives
		\begin{equation*}
			f_{t,\finishtime}
			=
			\int_t^{\finishtime}
			e^{-2\discount s}
			\operatorname{tr}\!\left(
			P_{s,\finishtime}C_sC_s^\top
			\right)\,ds.
		\end{equation*}
		The standard verification argument for the HJB equation now shows that
		\eqref{eq:candidate_value} is the finite-horizon optimal cost-to-go.
		
		We next pass to the infinite-horizon limit. Let $L$ be a feedback gain
		such that
		\begin{equation*}
			\Re\{\lambda_{\max}(\dynamicA+\controlB L)\}
			<
			0.
		\end{equation*}
		Such a gain exists under the controllability assumption. Since the
		optimal cost is no larger than the cost incurred under
		$\actionU_s=L\state_s$, considering the corresponding noise-free
		system gives
		\begin{equation*}
			\begin{aligned}
				P_{t,\finishtime}
				\preceq
				\int_t^{\finishtime}
				&
				e^{(\dynamicA+\controlB L-\discount I_{\dimstate})^\top(s-t)}
				\left(
				\statecost+L^\top\actioncost L
				\right)
				\\
				&\qquad\qquad\times
				e^{(\dynamicA+\controlB L-\discount I_{\dimstate})(s-t)}
				\,ds.
			\end{aligned}
		\end{equation*}
		The integral on the right-hand side remains finite as
		$\finishtime\to\infty$. Moreover, for each fixed $t$,
		$P_{t,\finishtime}$ is nondecreasing with respect to
		$\finishtime$, and it is uniformly bounded, so it converges to a
		finite limit:
		\begin{equation*}
			P_\discount(\extendedmatrix)
			=
			P
			=
			\lim_{\finishtime\to\infty}
			P_{t,\finishtime}.
		\end{equation*}
		Because \eqref{eq:riccati_P_T} is time homogeneous, this limit is
		independent of $t$. Passing to the limit in
		\eqref{eq:riccati_P_T} shows that $P$ satisfies the algebraic Riccati
		equation
		\begin{equation}
			\label{eq:discounted_are_proof}
			0
			=
			(\dynamicA^\top-\discount I_{\dimstate})P
			+
			P(\dynamicA-\discount I_{\dimstate})
			+
			\statecost
			-
			P\controlB\actioncost^{-1}\controlB^\top P.
		\end{equation}
		The limiting optimal feedback gain is accordingly
		\begin{equation*}
			K_{\discount}(\extendedmatrix)
			=
			-\actioncost^{-1}\controlB^\top P,
		\end{equation*}
		and the optimal policy is
		\begin{equation*}
			\actionU_s^{\pi_*}
			=
			K_{\discount}(\extendedmatrix)\state_s^{\pi_*}.
		\end{equation*}
		
		It remains to verify the claimed stability property. Define
		\begin{equation*}
			D_{\discount}
			=
			\dynamicA
			+
			\controlB K_{\discount}(\extendedmatrix)
			-
			\discount I_{\dimstate}.
		\end{equation*}
		Using
		$K_{\discount}(\extendedmatrix)
		=-\actioncost^{-1}\controlB^\top P$,
		the algebraic Riccati equation
		\eqref{eq:discounted_are_proof} can be written as
		\begin{equation}
			\label{eq:closed_loop_lyapunov}
			D_{\discount}^\top P
			+
			PD_{\discount}
			+
			\statecost
			+
			K_{\discount}(\extendedmatrix)^\top
			\actioncost
			K_{\discount}(\extendedmatrix)
			=
			0.
		\end{equation}
		Let $\lambda$ be an eigenvalue of $D_{\discount}$ with corresponding
		complex eigenvector $v\ne0$. Multiplying
		\eqref{eq:closed_loop_lyapunov} by $v^*$ and $v$ gives
		\begin{equation*}
			2\Re\{\lambda\}v^*Pv
			=
			-
			v^*
			\left(
			\statecost
			+
			K_{\discount}(\extendedmatrix)^\top
			\actioncost
			K_{\discount}(\extendedmatrix)
			\right)
			v
			<
			0,
		\end{equation*}
		where the strict inequality follows from $\statecost\succ0$ and
		$\actioncost\succ0$. Every eigenvalue of
		$D_{\discount}$ therefore has strictly negative real part, which gives
		\begin{equation*}
			\Re\{\lambda_{\max}\!\left(
			\dynamicA
			+
			\controlB K_{\discount}(\extendedmatrix)
			\right)\}
			<
			\discount.
		\end{equation*}
		
		We next verify the infinite-horizon limits. Suppose first that
		$\discount>0$. For any $\pi\in\Pi_\discount(x)$, It\^o's formula
		and completion of the square give
		\begin{align}
			\mathbb E_{s,x}^\pi\!\left[
			\int_s^T e^{-2\discount t}c_\pi(t)\,dt
			\right]
			={}&
			e^{-2\discount s}x^\top Px
			-
			e^{-2\discount T}\mathbb E_{s,x}^\pi\!\left[
			(\state_T^\pi)^\top P\state_T^\pi
			\right]
			\notag\\
			&+
			\int_s^T e^{-2\discount t}
			\operatorname{tr}(PC_tC_t^\top)\,dt
			\notag\\
			&+
			\mathbb E_{s,x}^\pi\!\Bigg[
			\int_s^T e^{-2\discount t}
			(\actionU_t^\pi-K_\discount(\extendedmatrix)\state_t^\pi)^\top
			\actioncost
			\notag\\[-1mm]
			&\hspace{35mm}\times
			(\actionU_t^\pi-K_\discount(\extendedmatrix)\state_t^\pi)\,dt
			\Bigg].
			\label{discounted cost completion identity}
		\end{align}
		Since $\statecost\succ0$ and the discounted cost is finite,
		$e^{-2\discount t}\mathbb E_{s,x}^\pi\|\state_t^\pi\|^2$ is
		integrable. Hence, along some sequence $T_k\to\infty$, the terminal
		term in \eqref{discounted cost completion identity} vanishes. Taking
		this sequence and using nonnegativity of the last term shows that every
		admissible policy has cost at least
		\begin{equation*}
			e^{-2\discount s}x^\top Px
			+
			\int_s^\infty e^{-2\discount t}
			\operatorname{tr}(PC_tC_t^\top)\,dt.
		\end{equation*}
		For $\pi_*$, the last term in
		\eqref{discounted cost completion identity} is zero. Moreover, the
		shifted closed-loop matrix $D_\discount$ is stable, so the corresponding
		discounted terminal term converges to zero. Thus $\pi_*$ attains the
		lower bound, proving the discounted formula.

		It remains to consider $\discount=0$. Set
		$P=P_0(\extendedmatrix)$. For any $\pi\in\Pi_\discount(x)$,
		It\^o's formula, the algebraic Riccati equation, and completion of the
		square give the standard continuous-time LQG identity
		\cite{wang2011completion}
		\begin{align}
			\mathbb E_{s,x}^\pi\!\left[
			\int_s^T c_\pi(t)\,dt
			\right]
			={}&
			x^\top Px
			-
			\mathbb E_{s,x}^\pi\!\left[
			(\state_T^\pi)^\top P\state_T^\pi
			\right]
			+
			\int_s^T\operatorname{tr}(PC_tC_t^\top)\,dt
			\notag\\
			&+
			\mathbb E_{s,x}^\pi\!\left[
			\int_s^T
			(\actionU_t^\pi-K(\extendedmatrix)\state_t^\pi)^\top
			\actioncost
			(\actionU_t^\pi-K(\extendedmatrix)\state_t^\pi)\,dt
			\right].
			\label{average cost completion identity}
		\end{align}
		Divide by $T-s$ and let $T\to\infty$. The initial term vanishes,
		and mean-square stability in the definition of $\Pi_\discount(x)$ makes the
		terminal term vanish. Since the last term in
		\eqref{average cost completion identity} is nonnegative, every
		admissible policy has average cost at least
		\begin{equation*}
			\limsup_{T\to\infty}\frac{1}{T-s}
			\int_s^T\operatorname{tr}(PC_tC_t^\top)\,dt.
		\end{equation*}
		For $\pi_*$, the last term in
		\eqref{average cost completion identity} vanishes. Moreover,
		$\dynamicA+\controlB K(\extendedmatrix)$ is stable, so boundedness of
		$C_t$ implies a uniformly bounded state second moment and hence the
		mean-square-stability condition. Thus $\pi_*$ attains this lower bound, which
		proves the average-cost formula and completes the proof.
	\end{proof}

	\subsection{Policy Differentiation}
	\label{app:policy-differentiation}
	
	We first present a useful representation of the regret. Let
	\[
	\actionU_t
	=
	K_t\state_t+\normalinput_t,
	\]
	where \(K_t\) is bounded and piecewise continuous and
	\(\normalinput_t\) is the predictable, piecewise-constant random input
	used for exploration. For notational convenience, define
	\[
	K_*
	=
	K(\extendedmatrix),
	\qquad
	\closedOpt
	=
	\dynamicA+\controlB K_*,
	\]
	and let
	\begin{equation*}
		\delta_t
		=
		\actionU_t-K_*\state_t
		=
		\big(K_t-K_*\big)\state_t+\normalinput_t
	\end{equation*}
	denote the complete deviation of the applied action from the optimal
	action. Moreover, define
	\begin{equation*}
		\begin{aligned}
			E_{\finaltime-t}
			&=
			\int_{\finaltime}^{\infty}
			e^{-2\discount s}
			e^{\closedOpt^\top(s-t)}
			Q_*
			e^{\closedOpt(s-t)}
			\,ds,\\
			H_t
			&=
			\controlB\big(K_t-K_*\big),\\
			b_t
			&=
			\controlB\normalinput_t,\\
			Q_*
			&=
			\statecost+K_*^\top\actioncost K_*.
		\end{aligned}
	\end{equation*}
	Thus,
	\[
	\controlB\delta_t
	=
	H_t\state_t+b_t.
	\]
	
	We define
	\begin{equation}
		\label{eq:alpha_definition}
		\begin{aligned}
			\alpha_{\finaltime}
			&=
			\int_0^{\finaltime}
			e^{-2\discount t}
			\delta_t^\top\actioncost\delta_t
			\,dt\\
			&\quad
			-
			2\int_0^{\finaltime}
			\state_t^\top
			E_{\finaltime-t}
			\controlB\delta_t
			\,dt.
		\end{aligned}
	\end{equation}
	Equivalently,
	\begin{equation*}
		\begin{aligned}
			\alpha_{\finaltime}
			&=
			\int_0^{\finaltime}
			e^{-2\discount t}
			\Big[
			\state_t^\top
			\big(K_t-K_*\big)^\top
			\actioncost
			\big(K_t-K_*\big)
			\state_t\\
			&\qquad\qquad
			+
			2\state_t^\top
			\big(K_t-K_*\big)^\top
			\actioncost\normalinput_t
			+
			\normalinput_t^\top
			\actioncost\normalinput_t
			\Big]dt\\
			&\quad
			-
			2\int_0^{\finaltime}
			\state_t^\top
			E_{\finaltime-t}
			\Big[
			H_t\state_t+b_t
			\Big]dt.
		\end{aligned}
	\end{equation*}
	The compact expression in~\eqref{eq:alpha_definition} will be used
	throughout the proof.
	
	The following lemma provides the policy-differentiation representation
	of the regret.
	
		\begin{lemma}
		\label{regret_decomposed}
		Let
		\[
		\actionU_t
		=
		K_t\state_t+\normalinput_t,
		\]
		where \(K_t\) is bounded and piecewise continuous and
		\(\normalinput_t\) is predictable, bounded on compact intervals, and
		piecewise constant. Define the policy deviation
		\[
		\widetilde U_t
		=
		\actionU_t-K_*\state_t
		=
		(K_t-K_*)\state_t+\normalinput_t.
		\]
		Then
		\begin{equation}
			\label{eq:expected regret alpha}
			\mathbb{E}
			\left[
			\mathcal{R}_{\pi}(\finaltime)
			\right]
			=
			\mathbb{E}
			\left[
			\alpha_{\finaltime}
			\right].
		\end{equation}
		Moreover, define the discounted policy-deviation energy
		\begin{equation*}
			\mathcal{A}_{\finaltime}
			=
			\int_0^{\finaltime}
			e^{-2\discount t}
			\widetilde U_t^\top
			\actioncost
			\widetilde U_t
			\,dt.
		\end{equation*}
		Suppose that, for some \(M_*\geq1\) and \(\rho_*>0\),
		\begin{equation}
			\label{eq:optimal shifted semigroup decay}
			\tnorm{
				e^{(\closedOpt-\discount I_{\dimstate})t}
			}
			\leq
			M_*e^{-\rho_*t},
			\qquad t\geq0.
		\end{equation}
		For \(\discount=0\), this condition reduces to the exponential
		stability of the optimal undiscounted closed-loop matrix
		\(\closedOpt\).
		Then, with probability at least \(1-\delta\),
		\begin{equation}
			\label{eq:regret policy differentiation bound}
			\mathcal{R}_{\pi}(\finaltime)
			=
			\alpha_{\finaltime}
			+
			\mathcal{O}
			\left(
			\kappa_*
			\mathcal{A}_{\finaltime}^{1/2}
			\log^{1/2}
			\left(
			\frac{1+\mathcal{A}_{\finaltime}}{\delta}
			\right)
			\right),
		\end{equation}
		where
		\begin{equation}
			\label{eq:policy differentiation constant}
			\kappa_*
			=
			\frac{
				M_*^2
				\tnorm{\controlB}
				c
				\tnorm{Q_*}
			}{
				\rho_*^2
				\lambda_{\min}^{1/2}(\actioncost)
			}.
		\end{equation}
		The constant hidden in
		\(\mathcal{O}(\cdot)\) is universal.
	\end{lemma}

	The preceding result applies to both the discounted and undiscounted
	cost criteria. In the undiscounted setting, we set \(\discount=0\)
	and let \(K_*\) denote the optimal undiscounted feedback matrix. The
	required semigroup condition then follows from the Hurwitz stability
	of \(\closedOpt=\dynamicA+\controlB K_*\). So all factors
	\(e^{-2\discount t}\) reduce to one, while the policy-differentiation
	identity and the martingale bound remain unchanged.
	
	We first present and prove an auxiliary result describing the
	difference between two policies. This result will then be used in the
	proof of Lemma~\ref{regret_decomposed}.
	
	\begin{lemma}
		\label{difference_of_two_policies}
		Let \(0\leq t_1\leq t_2\leq\finaltime\), and let \(\pi_1\) and
		\(\pi_2\) be the policies
		\begin{equation*}
			\pi_i(t)
			=
			\begin{cases}
				K\state_t+\normalinput_t,
				& t<t_i,\\
				K_*\state_t,
				& t\geq t_i.
			\end{cases}
		\end{equation*}
		Define
		\[
		D_*
		=
		\dynamicA+\controlB K_*,
		\qquad
		D
		=
		\dynamicA+\controlB K,
		\]
		and
		\[
		Q
		=
		\statecost+K^\top\actioncost K,
		\qquad
		Q_*
		=
		\statecost+K_*^\top\actioncost K_*,
		\qquad
		S
		=
		Q-Q_*.
		\]
		For \(t_1\leq t\leq t_2\), let
		\begin{equation}
			\label{eq:auxiliary state components}
			\begin{aligned}
				\Xi_t
				&=
				\int_{t_1}^t
				e^{D_*(t-s)}C_s\,d\WeinerPP_s,\\
				\Delta_t
				&=
				e^{D(t-t_1)}
				-
				e^{D_*(t-t_1)},\\
				Z_t
				&=
				\int_{t_1}^t
				\left(
				e^{D(t-s)}
				-
				e^{D_*(t-s)}
				\right)
				C_s\,d\WeinerPP_s,\\
				M_t
				&=
				\int_{t_1}^t
				e^{D(t-s)}
				\controlB\normalinput_s
				\,ds,\\
				W_t
				&=
				Z_t+M_t.
			\end{aligned}
		\end{equation}
		Then
		\begin{equation}
			\label{regret_decomposition}
			\mathcal{R}_{\pi_2}(\finaltime)
			-
			\mathcal{R}_{\pi_1}(\finaltime)
			=
			\state_{t_1}^\top
			F_{t_1}
			\state_{t_1}
			+
			2\state_{t_1}^\top
			G_{t_1}
			+
			\beta_{t_1}
			+
			L_{t_1},
		\end{equation}
		where
		\begin{equation}
			\label{def_F}
			\begin{aligned}
				F_{t_1}
				&=
				\int_{t_1}^{t_2}
				e^{-2\discount t}
				\Big[
				e^{D_*^\top(t-t_1)}
				S
				e^{D_*(t-t_1)}
				+
				\Delta_t^\top Q\Delta_t\\
				&\qquad\qquad
				+
				e^{D_*^\top(t-t_1)}Q\Delta_t
				+
				\Delta_t^\top Qe^{D_*(t-t_1)}
				\Big]dt\\
				&\quad
				+
				\int_{t_2}^{\finaltime}
				e^{-2\discount t}
				\Big[
				\Delta_{t_2}^\top
				e^{D_*^\top(t-t_2)}
				Q_*
				e^{D_*(t-t_2)}
				\Delta_{t_2}\\
				&\qquad\qquad
				+
				e^{D_*^\top(t-t_1)}
				Q_*
				e^{D_*(t-t_2)}
				\Delta_{t_2}\\
				&\qquad\qquad
				+
				\Delta_{t_2}^\top
				e^{D_*^\top(t-t_2)}
				Q_*
				e^{D_*(t-t_1)}
				\Big]dt,
			\end{aligned}
		\end{equation}
		\begin{equation*}
			\begin{aligned}
				G_{t_1}
				&=
				\int_{t_1}^{t_2}
				e^{-2\discount t}
				\Big[
				e^{D_*^\top(t-t_1)}S\Xi_t
				+
				\Delta_t^\top QW_t\\
				&\qquad\qquad
				+
				\Delta_t^\top Q\Xi_t
				+
				e^{D_*^\top(t-t_1)}QW_t
				+
				e^{D^\top(t-t_1)}
				K^\top\actioncost\normalinput_t
				\Big]dt\\
				&\quad
				+
				\int_{t_2}^{\finaltime}
				e^{-2\discount t}
				\Big[
				\Delta_{t_2}^\top
				e^{D_*^\top(t-t_2)}
				Q_*
				e^{D_*(t-t_2)}
				W_{t_2}\\
				&\qquad\qquad
				+
				e^{D_*^\top(t-t_1)}
				Q_*
				e^{D_*(t-t_2)}
				W_{t_2}\\
				&\qquad\qquad
				+
				\Delta_{t_2}^\top
				e^{D_*^\top(t-t_2)}
				Q_*\Xi_t
				\Big]dt,
			\end{aligned}
		\end{equation*}
		\begin{equation*}
			\begin{aligned}
				\beta_{t_1}
				&=
				\int_{t_1}^{t_2}
				e^{-2\discount t}
				\Big[
				\Xi_t^\top S\Xi_t
				+
				W_t^\top QW_t
				+
				2\Xi_t^\top QW_t\\
				&\qquad\qquad
				+
				2(\Xi_t+W_t)^\top
				K^\top\actioncost\normalinput_t
				\Big]dt\\
				&\quad
				+
				\int_{t_2}^{\finaltime}
				e^{-2\discount t}
				\Big[
				W_{t_2}^\top
				e^{D_*^\top(t-t_2)}
				Q_*
				e^{D_*(t-t_2)}
				W_{t_2}\\
				&\qquad\qquad
				+
				2\Xi_t^\top
				Q_*
				e^{D_*(t-t_2)}
				W_{t_2}
				\Big]dt,
			\end{aligned}
		\end{equation*}
		and
		\begin{equation}
			\label{def_L}
			L_{t_1}
			=
			\int_{t_1}^{t_2}
			e^{-2\discount t}
			\normalinput_t^\top
			\actioncost
			\normalinput_t
			\,dt.
		\end{equation}
	\end{lemma}

	\begin{proof}
		Let
		\[
		Y_t
		=
		\state_t^{\pi_2}
		-
		\state_t^{\pi_1}.
		\]
		The two state trajectories agree up to time \(t_1\), so we denote
		their common value at that time by \(\state_{t_1}\). For
		\(t_1\leq t\leq t_2\), the corresponding state trajectories satisfy
		\begin{equation}
			\label{eq:state_two_policies}
			\begin{aligned}
				\state_t^{\pi_1}
				&=
				e^{D_*(t-t_1)}
				\state_{t_1}
				+
				\Xi_t,\\
				\state_t^{\pi_2}
				&=
				e^{D(t-t_1)}
				\state_{t_1}
				+
				\int_{t_1}^t
				e^{D(t-s)}C_s\,d\WeinerPP_s
				+
				M_t.
			\end{aligned}
		\end{equation}
		It follows from~\eqref{eq:auxiliary state components} that
		\begin{equation}
			\label{eq:Yt_representation}
			Y_t
			=
			\Delta_t\state_{t_1}
			+
			W_t.
		\end{equation}
		
		For \(t_1\leq t\leq t_2\), the difference between the
		instantaneous discounted costs is
		\begin{equation*}
			\begin{aligned}
				c_{\pi_2}(t)-c_{\pi_1}(t)
				&=
				e^{-2\discount t}
				\Big[
				\state_t^{\pi_2\top}
				Q
				\state_t^{\pi_2}
				-
				\state_t^{\pi_1\top}
				Q_*
				\state_t^{\pi_1}\\
				&\qquad
				+
				2\state_t^{\pi_2\top}
				K^\top\actioncost\normalinput_t
				+
				\normalinput_t^\top
				\actioncost
				\normalinput_t
				\Big].
			\end{aligned}
		\end{equation*}
		Using
		\(\state_t^{\pi_2}=\state_t^{\pi_1}+Y_t\), we obtain
		\begin{equation*}
			\begin{aligned}
				c_{\pi_2}(t)-c_{\pi_1}(t)
				&=
				e^{-2\discount t}
				\Big[
				\state_t^{\pi_1\top}
				S
				\state_t^{\pi_1}
				+
				2\state_t^{\pi_1\top}
				QY_t
				+
				Y_t^\top QY_t\\
				&\qquad
				+
				2\big(\state_t^{\pi_1}+Y_t\big)^\top
				K^\top\actioncost\normalinput_t
				+
				\normalinput_t^\top
				\actioncost
				\normalinput_t
				\Big].
			\end{aligned}
		\end{equation*}
		Substituting~\eqref{eq:state_two_policies} and
		\eqref{eq:Yt_representation} and collecting the terms that are,
		respectively, quadratic, linear, and independent of
		\(\state_{t_1}\), gives the contributions over
		\([t_1,t_2]\) in~\eqref{def_F}--\eqref{def_L}.
		
		For \(t_2\leq t\leq\finaltime\), both policies apply \(K_*\), and
		therefore
		\[
		Y_t
		=
		e^{D_*(t-t_2)}
		\left(
		\Delta_{t_2}\state_{t_1}
		+
		W_{t_2}
		\right).
		\]
		So
		\[
		c_{\pi_2}(t)-c_{\pi_1}(t)
		=
		e^{-2\discount t}
		\left[
		2\state_t^{\pi_1\top}Q_*Y_t
		+
		Y_t^\top Q_*Y_t
		\right].
		\]
		Substituting
		\[
		\state_t^{\pi_1}
		=
		e^{D_*(t-t_1)}\state_{t_1}
		+
		\Xi_t
		\]
		and again collecting the quadratic, linear, and state-independent
		terms gives the contributions over
		\([t_2,\finaltime]\). Combining the two intervals proves
		\eqref{regret_decomposition}.
	\end{proof}
	
	We are now ready to prove Lemma~\ref{regret_decomposed}.

	\begin{proof}[Proof of Lemma~\ref{regret_decomposed}]
		Let \(J\in\mathbb{Z}_{>0}\), set
		\[
		h
		=
		\frac{\finaltime}{J},
		\]
		and consider the grid
		\[
		0,h,2h,\ldots,Jh=\finaltime.
		\]
		For \(j=0,\ldots,J\), define
		\begin{equation*}
			\pi_j(t)
			=
			\begin{cases}
				K_t\state_t+\normalinput_t,
				& t<jh,\\
				K_*\state_t,
				& t\geq jh.
			\end{cases}
		\end{equation*}
		Thus, \(\pi_0=\pi_*\) and \(\pi_J=\pi\) on
		\([0,\finaltime]\), up to their values at the finitely many
		partition points, so
		\begin{equation}
			\label{eq:telescoping policy regret}
			\mathcal{R}_{\pi}(\finaltime)
			=
			\sum_{j=0}^{J-1}
			\left[
			\mathcal{R}_{\pi_{j+1}}(\finaltime)
			-
			\mathcal{R}_{\pi_j}(\finaltime)
			\right].
		\end{equation}
		
		At every continuity point \(t\) of \(K_t\) and every interior point
		of a constant segment of \(\normalinput_t\), the required
		first-order semigroup expansion is
		\begin{equation*}
			e^{(\dynamicA+\controlB K_t)h}
			-
			e^{\closedOpt h}
			=
			h
			\controlB
			\big(K_t-K_*\big)
			+
			o(h).
		\end{equation*}
		Likewise,
		\begin{equation*}
			\int_t^{t+h}
			e^{(\dynamicA+\controlB K_t)(t+h-s)}
			\controlB\normalinput_s
			\,ds
			=
			h\controlB\normalinput_t
			+
			o(h).
		\end{equation*}
		The corresponding stochastic-convolution differences are
		\(o(h)\) in \(L^2\). Thus, the first-order change in
		the state caused by extending the policy over
		\([t,t+h]\) is
		\[
		h
		\controlB\widetilde U_t
		+
		o(h).
		\]
		The discontinuity points of \(K_t\) and \(\normalinput_t\) form a
		set of Lebesgue measure zero and hence do not affect the limiting
		integral.
		
		Applying Lemma~\ref{difference_of_two_policies} to each term
		in~\eqref{eq:telescoping policy regret}, dividing by \(h\), and
		letting \(h\) tend to zero gives
		\begin{equation}
			\label{eq:policy derivative preliminary}
			\begin{aligned}
				\mathcal{R}_{\pi}(\finaltime)
				&=
				\int_0^{\finaltime}
				e^{-2\discount t}
				\Big[
				\widetilde U_t^\top
				\actioncost
				\widetilde U_t
				+
				2\state_t^\top
				K_*^\top
				\actioncost
				\widetilde U_t
				\Big]
				\,dt
				\\
				&\quad
				+
				2\int_0^{\finaltime}
				\int_t^{\finaltime}
				e^{-2\discount s}
				\widetilde U_t^\top
				\controlB^\top
				e^{\closedOpt^\top(s-t)}
				Q_*
				e^{\closedOpt(s-t)}
				\state_t
				\,ds\,dt
				\\
				&\quad
				+
				\mathcal{M}_{\finaltime},
			\end{aligned}
		\end{equation}
		where
		\begin{equation*}
			\begin{aligned}
				\mathcal{M}_{\finaltime}
				&=
				2\int_0^{\finaltime}
				\int_t^{\finaltime}
				e^{-2\discount s}
				\widetilde U_t^\top
				\controlB^\top
				e^{\closedOpt^\top(s-t)}
				Q_*
				\\
				&\qquad\qquad\times
				\left(
				\int_t^s
				e^{\closedOpt(s-u)}
				C_u\,d\WeinerPP_u
				\right)
				ds\,dt.
			\end{aligned}
		\end{equation*}

		To simplify the deterministic term in
		\eqref{eq:policy derivative preliminary}, write
		\begin{equation}
			\label{eq:finite infinite horizon decomposition}
			\begin{aligned}
				&\int_t^{\finaltime}
				e^{-2\discount s}
				e^{\closedOpt^\top(s-t)}
				Q_*
				e^{\closedOpt(s-t)}
				\,ds\\
				&\qquad
				=
				e^{-2\discount t}
				P_\discount(\extendedmatrix)
				-
				E_{\finaltime-t}.
			\end{aligned}
		\end{equation}
		Using
		\[
		\controlB^\top P_\discount(\extendedmatrix)
		=
		-\actioncost K_*,
		\]
		the infinite-horizon contribution in
		\eqref{eq:finite infinite horizon decomposition} combines with the
		instantaneous cost difference to give
		\[
		e^{-2\discount t}
		\widetilde U_t^\top
		\actioncost
		\widetilde U_t.
		\]
		The remaining finite-horizon contribution is
		\[
		-2\state_t^\top
		E_{\finaltime-t}
		\controlB\widetilde U_t.
		\]
		Altogether,
		\begin{equation}
			\label{eq:exact policy differentiation identity}
			\mathcal{R}_{\pi}(\finaltime)
			=
			\alpha_{\finaltime}
			+
			\mathcal{M}_{\finaltime}.
		\end{equation}
		
		By stochastic Fubini's theorem,
		\(\mathcal{M}_{\finaltime}\) can be written as
		\begin{equation}
			\label{eq:martingale after fubini}
			\mathcal{M}_{\finaltime}
			=
			\int_0^{\finaltime}
			Y_u^\top\,d\WeinerPP_u,
		\end{equation}
		where
		\begin{equation*}
			Y_u^\top
			=
			2e^{-\discount u}
			\int_0^u
			e^{-\discount t}
			\widetilde U_t^\top
			P_{t,u}^\top
			\,dt,
		\end{equation*}
		and
		\begin{equation*}
			P_{t,u}^\top
			=
			\int_u^{\finaltime}
			\controlB^\top
			e^{(\closedOpt-\discount I_{\dimstate})^\top(s-t)}
			Q_*
			e^{(\closedOpt-\discount I_{\dimstate})(s-u)}
			C_u
			\,ds.
		\end{equation*}
		The process \(Y_u\) is predictable. Under the stated integrability
		conditions, \(\mathcal{M}_{\finaltime}\) is therefore a
		square-integrable martingale with
		\[
		\mathbb{E}
		\left[
		\mathcal{M}_{\finaltime}
		\right]
		=
		0.
		\]
		Taking expectations in
		\eqref{eq:exact policy differentiation identity} proves
		\eqref{eq:expected regret alpha}.
		
		It remains to control the martingale term. Let
		\[
		V_{\finaltime}
		=
		\int_0^{\finaltime}
		\tnorm{Y_u}^2\,du
		\]
		denote its quadratic variation. By
		\eqref{eq:optimal shifted semigroup decay} and
		\(\tnorm{C_u}\leq c\),
		\begin{equation*}
			\begin{aligned}
				\tnorm{P_{t,u}}
				&\leq
				\tnorm{\controlB}
				c
				\tnorm{Q_*}
				M_*^2
				\int_u^\infty
				e^{-\rho_*(s-t)}
				e^{-\rho_*(s-u)}
				\,ds\\
				&=
				\frac{
					M_*^2
					\tnorm{\controlB}
					c
					\tnorm{Q_*}
				}{
					2\rho_*
				}
				e^{-\rho_*(u-t)}.
			\end{aligned}
		\end{equation*}
		This gives
		\begin{equation*}
			\tnorm{Y_u}
			\leq
			a_*
			\int_0^u
			e^{-\rho_*(u-t)}
			e^{-\discount t}
			\tnorm{\widetilde U_t}
			\,dt,
		\end{equation*}
		where
		\[
		a_*
		=
		\frac{
			M_*^2
			\tnorm{\controlB}
			c
			\tnorm{Q_*}
		}{
			\rho_*
		}.
		\]
		Young's convolution inequality and
		\[
		\int_0^\infty e^{-\rho_*s}\,ds
		=
		\frac{1}{\rho_*}
		\]
		give
		\begin{equation}
			\label{eq:quadratic variation convolution bound}
			\begin{aligned}
				V_{\finaltime}
				&\leq
				\frac{a_*^2}{\rho_*^2}
				\int_0^{\finaltime}
				e^{-2\discount t}
				\tnorm{\widetilde U_t}^2
				\,dt\\
				&\leq
				\kappa_*^2
				\mathcal{A}_{\finaltime},
			\end{aligned}
		\end{equation}
		where \(\kappa_*\) is defined in
		\eqref{eq:policy differentiation constant}.
		
		Finally, applying the continuous-martingale self-normalization
		bound to~\eqref{eq:martingale after fubini} yields, with probability
		at least \(1-\delta\),
		\[
		\tnorm{\mathcal{M}_{\finaltime}}
		=
		\mathcal{O}
		\left(
		V_{\finaltime}^{1/2}
		\log^{1/2}
		\left(
		\frac{1+V_{\finaltime}}{\delta}
		\right)
		\right).
		\]
		Putting this together with
		\eqref{eq:quadratic variation convolution bound} and
		\eqref{eq:exact policy differentiation identity} proves
		\eqref{eq:regret policy differentiation bound}.
	\end{proof}

	\subsection{Proof of Theorem~\ref{regulation-theorem}}
	\label{app:regret-proof}

	We give a more detailed restatement of
	Theorem~\ref{regulation-theorem}, including the uniform stability
	constants used in its proof.

\begin{theorem}
	\label{regulation theorem restate}
	Recall the average realized regret
	$\overline{\mathcal R}_{\pi}(T)$ defined in
	\eqref{eq:average-regret-definition-main}.
	Let the regulation episodes be $[T_k,T_{k+1})$, where
	\begin{equation*}
		T_k
		=
		\begin{cases}
			T_0^k, & \discount=0,\\
			1+k\Delta, & \discount>0,
		\end{cases}
		\qquad\text{for}\qquad
		k=0,1,\ldots,
	\end{equation*}
	for some $T_0>1$, and, in the discounted setting, a fixed
	$\Delta>0$ such that
	\begin{equation}
		\label{eq:discount episode length product}
		\discount\Delta
		=
		\mathcal{O}(1).
	\end{equation}
	During the $k$-th episode, suppose that
	Algorithm~\ref{alg:adaptive-control} applies
	\begin{equation*}
		\actionU_t^{(i)}
		=
		K_k\state_t^{(i)}+\normalinput_t^{(i)},
		\qquad\text{where}\qquad
		K_k
		=
		K_{\discount}(\sampleparameter^k),
		\qquad\text{for}\qquad
		i=1,\ldots,N,
	\end{equation*}
	where $\normalinput_t^{(1)},\ldots,\normalinput_t^{(N)}$ are independent
	piecewise-constant Gaussian inputs satisfying
	\begin{equation}
		\label{eq:regulation exploration covariance}
		\mathbb{E}
		\left[
		\normalinput_t^{(i)}
		\normalinput_t^{(i)\top}
		\right]
		=
		\sigma_k^2 I_{\dimaction},
		\qquad\text{where}\qquad
		\sigma_k^2
		=
		\begin{cases}
			\dfrac{\sigma^2}{\sqrt{NT_k}},
			& \discount=0,\\[2mm]
			\dfrac{\sigma^2e^{\discount T_k}}{\sqrt{NT_k}},
			& \discount>0.
		\end{cases}
	\end{equation}
	
	Suppose that regulation begins after a stabilizing policy has been
	obtained and that all subsequent feedback matrices remain in a set
	on which the Riccati feedback map is Lipschitz and the shifted
	closed-loop semigroups are uniformly exponentially stable. In
	particular, suppose that there exist $M\geq1$, $\rho>0$, and
	$L_K>0$ such that
	\begin{equation}
		\label{eq:uniform regulation stability}
		\tnorm{
			e^{(\dynamicA+\controlB K_k-\discount I_{\dimstate})t}
		}
		\leq
		Me^{-\rho t},
		\qquad\text{for all}\qquad
		t\geq0,
	\end{equation}
	and
	\begin{equation}
		\label{eq:uniform Riccati Lipschitz}
		\tnorm{
			K_{\discount}(\sampleparameter^k)-K_{\discount}(\extendedmatrix)
		}
		\leq
		L_K
		\tnorm{
			\sampleparameter^k-\extendedmatrix
		}.
	\end{equation}
	
	Then, with probability at least $1-\delta$, if $\discount=0$,
	\begin{equation}
		\label{eq:undiscounted average regret}
		\frac{\overline{\mathcal R}_{\pi}(T)}{T}
		=
		\mathcal{O}
		\left(
		w_{\pi}
		\frac{
			\log\left(NT/\delta\right)
		}{
			\sqrt{NT}
		}
		\right),
	\end{equation}
	or equivalently,
	\begin{equation}
		\label{eq:undiscounted total regret}
		\overline{\mathcal R}_{\pi}(T)
		=
		\mathcal{O}
		\left(
		w_{\pi}
		\sqrt{\frac{T}{N}}
		\log\left(\frac{NT}{\delta}\right)
		\right).
	\end{equation}
	If $\discount>0$,
	\begin{equation}
		\label{eq:discounted bounded regret}
		\sup_{T\geq1}
		\overline{\mathcal R}_{\pi}(T)
		=
		\mathcal{O}
		\left(
		\frac{
			w_{\pi}
		}{
			\sqrt{N\,\discount}
		}
		\left[
		1+
		\log\left(
		\frac{
			N(1+\discount^{-1})
		}{
			\delta
		}
		\right)
		\right]
		\right),
	\end{equation}
	where
	\begin{equation*}
		w_{\pi}
		=
		\sigma^2
		\lambda_{\max}(\actioncost)
		+
		\frac{
			(\dimstate+\dimaction)
			c^2
			L_K^2
			\lambda_{\max}(\actioncost)
		}{
			\kappa\sigma^2
		}.
	\end{equation*}
	The constants hidden in the $\mathcal{O}(\cdot)$ notation depend
	only on $T_0$ in the undiscounted setting; on $\Delta$ and the
	bound implicit in \eqref{eq:discount episode length product} in
	the discounted setting; on the uniform stability constants in
	\eqref{eq:uniform regulation stability}; and on fixed model
	parameters.
\end{theorem}

The two bounds are comparable at the rate level as
$\discount\downarrow0$, though not through a literal pointwise limit.
For fixed $\Delta$ and uniform stability and Lipschitz constants, the
discounted bound scales as $(N\discount)^{-1/2}$ up to logarithmic
factors, matching the undiscounted total-regret bound at the effective
horizon $T\asymp\discount^{-1}$. This correspondence does not imply
convergence for a fixed horizon: the discounted result is uniform over
all horizons and diverges as $\discount\downarrow0$, while the two
algorithms use different episode schedules. In particular, although
$e^{\discount T_k}\to1$ for each fixed episode time, the fixed-length
discounted schedule does not approach the geometrically increasing
undiscounted schedule. Establishing a stronger convergence result would
therefore require a common discount-dependent schedule and a
finite-horizon analysis uniform in $\discount$.

	\begin{proof}
		For each trajectory $i=1,\ldots,N$, define the complete deviation
		of the applied action from the optimal action by
		\begin{equation}
			\label{eq:regulation complete deviation}
			\widetilde U_t^{(i)}
			=
			\actionU_t^{(i)}-K_*\state_t^{(i)}
			=
			(K_k-K_*)\state_t^{(i)}+\normalinput_t^{(i)},
			\qquad\text{for}\qquad
			T_k\leq t<T_{k+1},
		\end{equation}
		where
		\[
		K_*
		=
		K_{\discount}(\extendedmatrix).
		\]
		Moreover, define the policy-deviation energy averaged over the
		$N$ trajectories by
		\begin{equation*}
			\overline{\mathcal A}_N(T)
			=
			\frac{1}{N}
			\sum_{i=1}^N
			\int_0^T
			e^{-2\discount t}
			\widetilde U_t^{(i)\top}
			\actioncost
			\widetilde U_t^{(i)}
			\,dt.
		\end{equation*}
		We first bound this nonnegative quantity and then apply
		Lemma~\ref{regret_decomposed}.
		
		Let
		\[
		\Sigma_k
		=
		\sum_{i=1}^N
		\int_0^{T_k}
		\extendedstate_t^{(i)}
		\extendedstate_t^{(i)\top}
		\,dt
		\]
		denote the pooled state-input covariance matrix available at time
		$T_k$. By Lemma~\ref{linear growth of state input covariance}, applied simultaneously
		to the $N$ independent trajectories,
		\begin{equation}
			\label{eq:pooled covariance regulation lower bound}
			\lambda_{\min}(\Sigma_k)
			\geq
			a_0N
			\sum_{j=0}^{k-1}
			\sigma_j^2\Delta_j,
			\qquad\text{where}\qquad
			\Delta_j=T_{j+1}-T_j,
		\end{equation}
		with probability at least $1-\delta/4$, where $a_0>0$ depends on
		the excitability constant $\kappa$, the discretization length
		$\lengthofdiscrete$, and fixed model parameters.
		
		We first consider the undiscounted setting. In this case,
		\[
		T_k=T_0^k,
		\qquad\text{and}\qquad
		\sigma_k^2
		=
		\frac{\sigma^2}{\sqrt{NT_k}},
		\]
		and
		\[
		\Delta_j
		=
		(T_0-1)T_j.
		\]
		Substituting into
		\eqref{eq:pooled covariance regulation lower bound} and retaining
		the last term gives
		\begin{equation*}
			\lambda_{\min}(\Sigma_k)
			\geq
			a_1\sigma^2\sqrt{NT_k},
		\end{equation*}
		for some $a_1>0$ depending only on $T_0$ and $a_0$.
		
		Suppose next that $\discount>0$. We now have
		\[
		T_k=1+k\Delta,
		\qquad\text{and}\qquad
		\Delta_k=\Delta,
		\]
		and therefore
		\begin{equation}
			\label{eq:discounted pooled information growth}
			\lambda_{\min}(\Sigma_k)
			\geq
			a_0\sigma^2\sqrt N
			\Delta
			\sum_{j=0}^{k-1}
			\frac{
				e^{\discount T_j}
			}{
				\sqrt{T_j}
			}.
		\end{equation}
		Fix a constant $\eta\geq1$ such that
		$\discount\Delta\leq\eta$ for every discount rate under
		consideration; such an $\eta$ exists by
		\eqref{eq:discount episode length product}. The information growth
		has two regimes. If $T_k\leq2\eta\discount^{-1}$, then
		$e^{\discount T_j}\geq1$, and comparison with the corresponding
		integral gives
		\begin{equation*}
			\lambda_{\min}(\Sigma_k)
			\geq
			a_2\sigma^2\sqrt{NT_k}.
		\end{equation*}
		If $T_k>2\eta\discount^{-1}$, consider only the
		indices for which
		\[
		T_j
		\in
		\left[T_k-2\eta\discount^{-1},\,T_k\right).
		\]
		This interval has length $2\eta\discount^{-1}$ and grid spacing
		$\Delta$, and therefore contains at least
		$\eta(\discount\Delta)^{-1}\geq1$ grid points. Moreover, for
		every such index,
		\[
		T_k-T_j
		\leq
		2\eta\discount^{-1},
		\qquad\text{so}\qquad
		e^{\discount T_j}
		\geq
		e^{-2\eta}e^{\discount T_k}.
		\]
		Substituting this lower bound and the grid-point count into
		\eqref{eq:discounted pooled information growth} gives
		\begin{equation*}
			\begin{aligned}
				\lambda_{\min}(\Sigma_k)
				&\geq
				a_0\sigma^2\sqrt N\Delta
				\cdot
				\eta(\discount\Delta)^{-1}
				\cdot
				e^{-2\eta}
				\frac{e^{\discount T_k}}{\sqrt{T_k}}
				\\
				&=
				a_3\sigma^2\sqrt N
				\frac{
					e^{\discount T_k}
				}{
					\discount\sqrt{T_k}
				},
			\end{aligned}
		\end{equation*}
		where $a_3=a_0\eta e^{-2\eta}$ depends only on $a_0$ and the
		bound $\eta$ in \eqref{eq:discount episode length product}.
		Define
		\begin{equation*}
			b_{\Theta}
			=
			100\kappa
			\left(
			a_1^{-1}\vee a_2^{-1}\vee a_3^{-1}
			\right).
		\end{equation*}
		
		The self-normalized estimation bound and the belief-sampling
		bound therefore give, simultaneously over all regulation episodes,
		\begin{equation}
			\label{eq:regulation estimation error}
			\tnorm{
				\sampleparameter^k-\extendedmatrix
			}^2
			\leq
			b_{\Theta}
			\frac{
				(\dimstate+\dimaction)
				c^2
				\log\left(NT_k/\delta\right)
			}{
				\kappa\sigma^2\sqrt N
			}
			\begin{cases}
				T_k^{-1/2},
				&
				\discount=0,
				\\[1mm]
				T_k^{-1/2},
				&
				\discount>0,\;
				T_k\leq2\eta\discount^{-1},
				\\[1mm]
				\discount\sqrt{T_k}
				e^{-\discount T_k},
				&
				\discount>0,\;
				T_k>2\eta\discount^{-1}.
			\end{cases}
		\end{equation}
		By \eqref{eq:uniform Riccati Lipschitz}, the same
		bound, multiplied by $L_K^2$, holds for
		$\tnorm{K_k-K_*}^2$.
		
		From~\eqref{eq:regulation complete deviation},
		\begin{equation}
			\label{eq:deviation energy separation}
			\begin{aligned}
				\overline{\mathcal A}_N(T)
				&\leq
				\frac{2}{N}
				\sum_{i=1}^N
				\int_0^T
				e^{-2\discount t}
				\state_t^{(i)\top}
				(K_t-K_*)^\top
				\actioncost
				(K_t-K_*)
				\state_t^{(i)}
				\,dt
				\\
				&\quad
				+
				\frac{2}{N}
				\sum_{i=1}^N
				\int_0^T
				e^{-2\discount t}
				\normalinput_t^{(i)\top}
				\actioncost
				\normalinput_t^{(i)}
				\,dt.
			\end{aligned}
		\end{equation}
		
		We first bound the exploration contribution. If $\discount=0$,
		concentration of the independent Gaussian inputs gives
		\begin{equation*}
			\frac{1}{N}
			\sum_{i=1}^N
			\int_{T_k}^{T_{k+1}\wedge T}
			\normalinput_t^{(i)\top}
			\actioncost
			\normalinput_t^{(i)}
			\,dt
			\leq
			b_U
			\frac{
				\sigma^2
				\lambda_{\max}(\actioncost)
			}{
				\sqrt{NT_k}
			}
			\left(
			(T_{k+1}\wedge T)-T_k
			\right).
		\end{equation*}
		Summing over the geometric episodes yields
		\begin{equation*}
			\mathcal{O}
			\left(
			\frac{
				\sigma^2
				\lambda_{\max}(\actioncost)
			}{
				\sqrt N
			}
			\sqrt T
			\right).
		\end{equation*}
		
		If $\discount>0$, then
		\begin{equation*}
			\begin{aligned}
				&\frac{1}{N}
				\sum_{i=1}^N
				\int_{T_k}^{T_{k+1}\wedge T}
				e^{-2\discount t}
				\normalinput_t^{(i)\top}
				\actioncost
				\normalinput_t^{(i)}
				\,dt
				\\
				&\qquad\leq
				b_U
				\lambda_{\max}(\actioncost)
				\sigma_k^2
				\int_{T_k}^{T_{k+1}\wedge T}
				e^{-2\discount t}\,dt
				\\
				&\qquad\leq
				b_U
				\frac{
					\sigma^2
					\lambda_{\max}(\actioncost)
				}{
					\sqrt{NT_k}
				}
				e^{-\discount T_k}
				\Delta,
			\end{aligned}
		\end{equation*}
		using $1-e^{-x}\leq x$ to bound
		\[
		\int_{T_k}^{T_{k+1}}
		e^{-2\discount t}\,dt
		=
		e^{-2\discount T_k}
		\frac{1-e^{-2\discount\Delta}}{2\discount}
		\leq
		e^{-2\discount T_k}\Delta,
		\]
		and this step requires no assumption on $\discount\Delta$. Hence
		\begin{equation}
			\label{eq:discounted exploration regret}
			\begin{aligned}
				&\sum_{k:T_k<T}
				\frac{1}{N}
				\sum_{i=1}^N
				\int_{T_k}^{T_{k+1}\wedge T}
				e^{-2\discount t}
				\normalinput_t^{(i)\top}
				\actioncost
				\normalinput_t^{(i)}
				\,dt
				\\
				&\qquad=
				\mathcal{O}
				\left(
				\frac{
					\sigma^2
					\lambda_{\max}(\actioncost)
				}{
					\sqrt{N\discount}
				}
				\right),
			\end{aligned}
		\end{equation}
		since $t\mapsto e^{-\discount t}/\sqrt t$ is decreasing on
		$t\geq1$, so
		\[
		\Delta
		\sum_{k=0}^{\infty}
		\frac{
			e^{-\discount T_k}
		}{
			\sqrt{T_k}
		}
		\leq
		\Delta
		+
		\int_1^\infty
		\frac{e^{-\discount t}}{\sqrt t}\,dt
		=
		\Delta+\sqrt{\pi/\discount}
		=
		\mathcal{O}
		\left(
		\discount^{-1/2}
		\right)
		\]
		for fixed $\Delta$ and $\discount\to0$.
		
		We next consider the feedback-error contribution. In the
		undiscounted setting, using the state-moment bound together with
		\eqref{eq:regulation estimation error} gives
		\begin{equation*}
			\mathcal{O}
			\left(
			\frac{
				(\dimstate+\dimaction)
				c^2
				L_K^2
				\lambda_{\max}(\actioncost)
			}{
				\kappa\sigma^2\sqrt N
			}
			\sqrt T
			\log\left(
			\frac{NT}{\delta}
			\right)
			\right).
		\end{equation*}
		
		Suppose now that $\discount>0$. Since the closed-loop eigenvalues
		lie to the left of $\Re\{z\}=\discount$, by
		\eqref{eq:uniform regulation stability} the discounted state
		moments are uniformly controlled: $e^{-2\discount t}
		\mathbb{E}\tnorm{\state_t^{(i)}}^2$ remains bounded, and integrating
		over an episode of fixed length $\Delta$ gives
		\begin{equation*}
			\begin{aligned}
				&\frac{1}{N}
				\sum_{i=1}^N
				\int_{T_k}^{T_{k+1}\wedge T}
				e^{-2\discount t}
				\state_t^{(i)\top}
				(K_k-K_*)^\top
				\actioncost
				(K_k-K_*)
				\state_t^{(i)}
				\,dt
				\\
				&\qquad\leq
				b_X
				\Delta
				\lambda_{\max}(\actioncost)
				\tnorm{K_k-K_*}^2.
			\end{aligned}
		\end{equation*}
		Putting this inequality together with
		\eqref{eq:regulation estimation error}, and summing separately
		over $T_k\leq2\eta\discount^{-1}$ and
		$T_k>2\eta\discount^{-1}$, gives
		\begin{equation}
			\label{eq:discounted feedback regret}
			\begin{aligned}
				&\sum_{k:T_k<T}
				\frac{1}{N}
				\sum_{i=1}^N
				\int_{T_k}^{T_{k+1}\wedge T}
				e^{-2\discount t}
				\state_t^{(i)\top}
				(K_k-K_*)^\top
				\actioncost
				(K_k-K_*)
				\state_t^{(i)}
				\,dt
				\\
				&\qquad=
				\mathcal{O}
				\left(
				\frac{
					(\dimstate+\dimaction)
					c^2
					L_K^2
					\lambda_{\max}(\actioncost)
				}{
					\kappa\sigma^2\sqrt{N\discount}
				}
				\left[
				1+
				\log\left(
				\frac{
					N(1+\discount^{-1})
				}{
					\delta
				}
				\right)
				\right]
				\right).
			\end{aligned}
		\end{equation}
		Indeed, the two parts are controlled by
		\[
		\Delta
		\sum_{T_k\leq2\eta\discount^{-1}}
		\frac{1}{\sqrt{T_k}}
		=
		\mathcal{O}
		\left(
		\discount^{-1/2}
		\right)
		\]
		and
		\[
		\Delta
		\sum_{T_k>2\eta\discount^{-1}}
		\discount\sqrt{T_k}
		e^{-\discount T_k}
		=
		\mathcal{O}
		\left(
		\discount^{-1/2}
		\right),
		\]
		respectively, both again by comparison with the corresponding
		integrals
		\[
		\int_1^{2\eta\discount^{-1}}t^{-1/2}\,dt
		\qquad\text{and}\qquad
		\discount
		\int_{2\eta\discount^{-1}}^\infty
		\sqrt t\,e^{-\discount t}\,dt,
		\]
		each of order $\discount^{-1/2}$, uniformly in the fixed $\Delta$.
		
		The form of \eqref{eq:discounted exploration regret} and
		\eqref{eq:discounted feedback regret} explains the choice of
		exploration covariance in
		\eqref{eq:regulation exploration covariance}. The discounted
		exploration contribution is proportional to $\sigma^2$, while the
		feedback-error contribution is proportional to $\sigma^{-2}$, and
		both have order $(N\discount)^{-1/2}$ up to the logarithmic factor.
		Thus, the factor $e^{\discount T_k}$ in $\sigma_k^2$ balances the
		cost of the injected excitation with the reduction in the policy
		error.
		The fixed episode length also ensures that observations collected
		during regulation are incorporated into the feedback law after a
		uniformly bounded delay, rather than after intervals whose lengths
		increase proportionally with time.
		
		Putting~\eqref{eq:deviation energy separation} together with the
		preceding bounds gives
		\begin{equation}
			\label{eq:average deviation energy bound}
			\overline{\mathcal A}_N(T)
			=
			\begin{cases}
				\displaystyle
				\mathcal{O}
				\left(
				w_{\pi}
				\sqrt{\frac{T}{N}}
				\log\left(
				\frac{NT}{\delta}
				\right)
				\right),
				&
				\discount=0,
				\\[4mm]
				\displaystyle
				\mathcal{O}
				\left(
				\frac{
					w_{\pi}
				}{
					\sqrt{N\discount}
				}
				\left[
				1+
				\log\left(
				\frac{
					N(1+\discount^{-1})
				}{
					\delta
				}
				\right)
				\right]
				\right),
				&
				\discount>0.
			\end{cases}
		\end{equation}
		
		It remains to pass from the deviation energy to the regret. By
		Lemma~\ref{regret_decomposed}, for every trajectory,
		\begin{equation*}
			\mathcal R_\pi^{(i)}(T)
			=
			\alpha_T^{(i)}+\mathcal M_T^{(i)},
		\end{equation*}
		where $\mathcal M_T^{(i)}$ is the policy-differentiation martingale.
		Averaging this identity over the trajectories gives
		\[
			\overline{\mathcal R}_{\pi}(T)
			=
			\frac{1}{N}\sum_{i=1}^N\alpha_T^{(i)}
			+
			\frac{1}{N}\sum_{i=1}^N\mathcal M_T^{(i)}.
		\]
		The terminal correction in $\alpha_T^{(i)}$ is bounded using the
		exponential decay of $E_{T-t}$, together with the convolution
		argument used in the proof of Lemma~\ref{regret_decomposed}.
		Therefore,
		\begin{equation*}
			\frac{1}{N}
			\sum_{i=1}^N
			\alpha_T^{(i)}
			=
			\mathcal{O}
			\left(
			1+
			\overline{\mathcal A}_N(T)
			\right).
		\end{equation*}
		
		Since the Brownian disturbances driving the $N$ trajectories are
		independent, the cross-variations of the corresponding
		policy-differentiation martingales vanish. Hence,
		\[
		\left\langle
		\frac{1}{N}
		\sum_{i=1}^N
		\mathcal M^{(i)}
		\right\rangle_T
		\leq
		\frac{
			b_M\overline{\mathcal A}_N(T)
		}{
			N
		}.
		\]
		The time-uniform continuous-martingale bound then gives
		\begin{equation*}
			\sup_{s\leq T}
			\left|
			\frac{1}{N}
			\sum_{i=1}^N
			\mathcal M_s^{(i)}
			\right|
			=
			\mathcal{O}
			\left(
			\sqrt{
				\frac{
					\overline{\mathcal A}_N(T)
				}{
					N
				}
			}
			\log^{1/2}
			\left(
			\frac{
				1+\overline{\mathcal A}_N(T)
			}{
				\delta
			}
			\right)
			\right).
		\end{equation*}
		This term is of lower order than
		\eqref{eq:average deviation energy bound} and can be absorbed into
		its right-hand side, together with the finite contribution of the
		initial regulation episode.
		
		We finally record the limiting behavior in the discounted setting.
		Applying the same episode-wise estimates only to episodes beginning
		after time $T$ shows that, for some constants $b_0,p>0$,
		\begin{equation}
			\label{eq:discounted deviation energy tail}
			\overline{\mathcal A}_N(\infty)
			-
			\overline{\mathcal A}_N(T)
			\leq
			b_0(1+T)^p e^{-\discount T}.
		\end{equation}
		Indeed, the exploration tail is controlled by
		$\int_T^\infty e^{-\discount t}t^{-1/2}\,dt$, while the
		feedback-error tail is controlled by
		$\int_T^\infty\discount t^{1/2}e^{-\discount t}\,dt$; both satisfy
		\eqref{eq:discounted deviation energy tail}, after enlarging the
		polynomial factor. The exponential decay of $E_{T-t}$ and the same
		convolution argument used above show that the terminal correction
		in $\alpha_T^{(i)}$ also vanishes exponentially, up to a polynomial
		factor. Moreover, the martingales $\mathcal M_T^{(i)}$ converge because
		their quadratic variations are finite, and applying the martingale
		bound to their tails, together with
		\eqref{eq:discounted deviation energy tail}, gives exponential decay
		with a possibly smaller exponent. Consequently, for
		$\discount>0$, the average realized regret converges to a finite
		random limit exponentially fast in $T$, up to polynomial factors.
		
		The undiscounted part of
		\eqref{eq:average deviation energy bound} gives
		\eqref{eq:undiscounted total regret}; dividing by $T$ proves
		\eqref{eq:undiscounted average regret}. The discounted part gives
		\eqref{eq:discounted bounded regret}.
	\end{proof}

	\section{Auxiliary Results}
	\label{app:auxiliary}
	
	This section collects several auxiliary results used in the proofs. The results are adapted from the cited references and stated here in the notation of this paper for ease of reference.

	The following result is adapted from \cite{du2020few}.
	\begin{lemma}
		\label{no. of points in epsilon net}
		Let $O^{m\times m'}$, with $m>m'$, be the set of matrices with orthonormal columns. Then for every $\epsilon \in (0,1)$ there exists an $\epsilon$-net $\mathcal{N}_{\epsilon} \subset O^{m\times m'} $, such that $|\mathcal{N}_{\epsilon}|\leq (\frac{6\sqrt{m'}}{\epsilon})^{mm'}$ and for every $V \in O^{m\times m'} $ there is a $V' \in \mathcal{N}_{\epsilon}$ such that $\tnorm{V-V'}_F \leq \epsilon$.
		
	\end{lemma}

	The following result is from \cite{vershynin2018high}.
	\begin{lemma}
		\label{vershynin}
		Let $M$ be a random matrix and $\epsilon \leq 1$ arbitrary. Then we have
		\begin{equation*}
			\mathbb{P}\left(\tnorm{M}>z\right) \leq \mathbb{P} \left(\max_{w \in \mathcal{N}_{\epsilon}}\tnorm{Mw} > 	(1-\epsilon)z\right).
		\end{equation*}
	\end{lemma}

	The following lemma is adapted from \cite[Corollary 5.50 and the subsequent remark]{vershynin2010introduction}, specialized to the notation used in this paper.
	
	\begin{lemma}
		\label{covariance matrix estimation vershynin}
		Let $\normalinput_i \sim \mathbb{N}\!\left(0,\sigma^2\mathbb{I}_{\dimaction}\right)$ be independently drawn for $i \in \{1,\dots,N\}$. Then, for every $\epsilon \in (0,1)$ and $\delta \in (0,1)$, the following holds with probability at least $1-\delta$:
		\begin{equation*}
			\text{if }
			N \geq \frac{C}{\epsilon^2}\log\!\left(\frac{2}{\delta}\right),
			\quad
			\text{then }
			\tnorm{
				\frac{1}{N}\sum_{i=1}^{N}
				\normalinput_i \normalinput_i^\top
				-
				\sigma^2 \mathbb{I}_{\dimaction}
			}
			\leq \epsilon,
		\end{equation*}
		where $C$ is an absolute constant.
	\end{lemma}

The following result is \cite[Theorem~3(i)]{thrampoulidis2015regularized}.
\begin{lemma}
	\label{CGMT auxiliary lemma}
	Let $\widetilde G\in\mathbb{R}^{n\times d}$ have independent
	standard Gaussian entries, and let $\zeta\in\mathbb{R}^n$ and
	$\upsilon\in\mathbb{R}^d$ be independent standard Gaussian vectors.
	For compact sets $S_{\mathbf w}\subset\mathbb{R}^d$ and
	$S_{\mathbf u}\subset\mathbb{R}^n$ and a continuous function
	$\psi:S_{\mathbf w}\times S_{\mathbf u}\to\mathbb{R}$, define
	\[
	\Phi(\widetilde G)
	=
	\min_{x\in S_{\mathbf w}}
	\max_{y\in S_{\mathbf u}}
	\left(
	y^\top\widetilde Gx+\psi(x,y)
	\right)
	\]
	and
	\[
	\phi(\zeta,\upsilon)
	=
	\min_{x\in S_{\mathbf w}}
	\max_{y\in S_{\mathbf u}}
	\left(
	\tnorm{x}\zeta^\top y
	+
	\tnorm{y}\upsilon^\top x
	+
	\psi(x,y)
	\right).
	\]
	Then, for every $a\in\mathbb{R}$,
	\[
	\mathbb{P}
	\left(
	\Phi(\widetilde G)<a
	\right)
	\leq
	2\mathbb{P}
	\left(
	\phi(\zeta,\upsilon)\leq a
	\right).
	\]
\end{lemma}

The following result is
\cite[Proposition~B.0.1]{thrampoulidis2015regularized}.
\begin{lemma}
	\label{Gaussian Lipschitz concentration auxiliary lemma}
	Let $\zeta\sim\mathbb{N}(0,\mathbb{I}_n)$, and let
	$f:\mathbb{R}^n\to\mathbb{R}$ be $L$-Lipschitz with respect to
	the Euclidean norm. Then, for every $t>0$,
	\[
	\mathbb{P}
	\left(
	f(\zeta)
	\leq
	\mathbb{E}[f(\zeta)]-t
	\right)
	\leq
	\exp
	\left(
	-\frac{t^2}{2L^2}
	\right).
	\]
\end{lemma}
	The following weighted chi-square bound is from
	\cite{laurent2000adaptive}.
	\begin{lemma}
		\label{weighted chi square concentration}
		Let \(\xi_1,\ldots,\xi_m\) be independent standard Gaussian random
		variables and let \(a_1,\ldots,a_m\geq0\). Define
		\[
		Z
		=
		\sum_{k=1}^m
		a_k
		\left(
		\xi_k^2-1
		\right),
		\qquad
		\tnorm{a}^2
		=
		\sum_{k=1}^m a_k^2,
		\qquad
		\tnorm{a}_\infty
		=
		\max_{1\leq k\leq m}a_k.
		\]
		Then, for every \(x>0\),
		\[
		\mathbb P
		\left(
		Z
		\geq
		2\tnorm{a}\sqrt{x}
		+
		2\tnorm{a}_\infty x
		\right)
		\leq
		e^{-x},
		\]
		and
		\[
		\mathbb P
		\left(
		Z
		\leq
		-2\tnorm{a}\sqrt{x}
		\right)
		\leq
		e^{-x}.
		\]
	\end{lemma}

	The following chi-square bounds are
	\cite[Theorems~2 and~3]{ghosh2021exponential}, stated in the notation
	of this paper.
	\begin{lemma}
		\label{central chi square lower tail}
		Let $X\sim\chi_m^2$. Then, for every $a\in(0,1)$,
		\[
		\mathbb P(X\leq ma)
		\leq
		\exp
		\left\{
		-\frac{m}{2}
		\left(
		a-1-\log a
		\right)
		\right\}.
		\]
	\end{lemma}

	\begin{lemma}
		\label{noncentral chi square upper tail}
		Let $X\sim\chi_m^2(\lambda)$, where $\lambda\geq0$. Then, for every
		$c>0$,
		\[
		\mathbb P
		\left(
		X>m+\lambda+c
		\right)
		\leq
		\exp
		\left\{
		-\frac{m}{2}
		\left[
		\frac{c}{m+2\lambda}
		-
		\log
		\left(
		1+\frac{c}{m+2\lambda}
		\right)
		\right]
		\right\}.
		\]
	\end{lemma}

	\begin{corollary}
		\label{Gaussian Hilbert space quadratic concentration}
		Let \(G\) be a centered Gaussian random element of a separable Hilbert
		space \(\mathcal H\), with positive trace-class covariance operator
		\(\mathcal K\). Then, for every \(x>0\),
		\[
		\mathbb P
		\left(
		\tnorm{G}_{\mathcal H}^2
		>
		\operatorname{tr}(\mathcal K)
		+
		2\tnorm{\mathcal K}_{\mathrm{HS}}\sqrt{x}
		+
		2\tnorm{\mathcal K}x
		\right)
		\leq
		e^{-x},
		\]
		and
		\[
		\mathbb P
		\left(
		\tnorm{G}_{\mathcal H}^2
		<
		\operatorname{tr}(\mathcal K)
		-
		2\tnorm{\mathcal K}_{\mathrm{HS}}\sqrt{x}
		\right)
		\leq
		e^{-x}.
		\]
	\end{corollary}
	
	\begin{proof}
		Let \(\{\lambda_k\}_{k\geq1}\) be the nonzero eigenvalues of
		\(\mathcal K\). By the Karhunen--Lo\`eve representation,
		\[
		\tnorm{G}_{\mathcal H}^2
		=
		\sum_{k\geq1}\lambda_k\xi_k^2,
		\]
		where the \(\xi_k\) are independent standard Gaussian random
		variables. Apply Lemma~\ref{weighted chi square concentration} to
		the first \(M\) terms and let \(M\rightarrow\infty\). Since
		\[
		\sum_k\lambda_k
		=
		\operatorname{tr}(\mathcal K),
		\qquad
		\sum_k\lambda_k^2
		=
		\tnorm{\mathcal K}_{\mathrm{HS}}^2,
		\qquad
		\sup_k\lambda_k
		=
		\tnorm{\mathcal K},
		\]
		the result follows.
	\end{proof}

\bibliographystyle{siamplain}

\bibliography{refs, references, references_two}
\end{document}